%% file: main.tex
\PassOptionsToPackage{table}{xcolor}
\documentclass[10pt]{article}
\usepackage{microtype}
\usepackage[preprint]{tmlr_report}
\reportheader{EventFM: Zero-Shot Forecasting of What Happens When}

\input{math_commands.tex}

\usepackage{hyperref}
\usepackage{url}
\usepackage{longtable}
\usepackage{booktabs}
\usepackage{array}
\usepackage{pdflscape}
\usepackage{graphicx}
\usepackage{tabularx}
\usepackage{amsmath}
\usepackage{algorithm}
\usepackage{algpseudocode}
\usepackage{xspace}
\usepackage{multirow}
\usepackage{amssymb, amsthm, bm}
\usepackage{enumitem}
\usepackage{xcolor}
\usepackage[hyperpageref]{backref}
\usepackage[font=small]{caption}
\usepackage[bottom]{footmisc}
\usepackage{xkcdcolors}

\newtheorem{theorem}{Theorem}
\newtheorem{proposition}{Proposition}
\newtheorem{lemma}{Lemma}
\newtheorem{definition}{Definition}
\newtheorem{assumption}{Assumption}

\newtheorem{corollary}{Corollary}
\theoremstyle{remark}
\newtheorem{remark}{Remark}
\theoremstyle{plain}

\definecolor{AccentColor}{HTML}{916CB4}
\definecolor{CiteColor}{HTML}{7340A2}
\hypersetup{
    colorlinks=true,
    linkcolor=xkcdOcean,
    urlcolor=xkcdBluish,
    linktoc=all,
    citecolor=CiteColor
}
\newcommand{\efm}{EventFM\xspace}
\title{EventFM: Zero-Shot Forecasting of What Happens When}

\author{\name Theodore Glavas\textnormal{\textsuperscript{1,2}}\thanks{Work done during an internship at Amazon.},
Ritwik Sadhu\textnormal{\textsuperscript{1}},
Hanyu Zhang\textnormal{\textsuperscript{1}},
Alexandra Djorno\textnormal{\textsuperscript{1}},
Prateek Sasan\textnormal{\textsuperscript{1}}, \\
Zhishi Wang\textnormal{\textsuperscript{1}}, 
Youxin Zhang\textnormal{\textsuperscript{1}},
Mayank Jauhari\textnormal{\textsuperscript{1}},
Mengfei Cao\textnormal{\textsuperscript{1}},
Mark Coates\textnormal{\textsuperscript{2}}, \\
Michael W. Mahoney\textnormal{\textsuperscript{1}},
Dmitry Efimov\textnormal{\textsuperscript{1}},
Boris N. Oreshkin\textnormal{\textsuperscript{1}} \\[10pt]
\addr \textsuperscript{1}Amazon \quad
\textsuperscript{2}McGill University, Canada}

\begin{document}

\maketitle

\begin{abstract}
Foundation models promise train-once zero-shot forecasting, yet \emph{event forecasting} remains far less developed than regular time-series forecasting. The obstacle is structural: event streams unfold as irregular occurrences in continuous time, lacking a shared grid, fixed output space, and large interoperable corpora that make regular time-series foundation models possible. Moreover, an event forecaster must predict both \emph{what} happens next and \emph{when} it happens, by inferring sequence-local relations among event types and arrival times. 
These challenges motivate \efm, an \emph{event foundation model} for sequence-level zero-shot forecasting of marked temporal point processes. \efm's event-native architecture normalizes time within each history, constructs one candidate query for each observed mark, and jointly predicts the next mark and its conditional occurrence time. To resolve the pretraining problem, we introduce the \emph{Event Structural Simulator} (EventSS), an on-the-fly synthetic prior over event relations. EventSS captures trigger-response relations, overlapping workflows, delayed and cancellable consequences, recurrence, and non-additive event interactions. We pretrain \efm on an EventSS prior, and we evaluate it in a strict sequence-level zero-shot setting, where each prediction uses only the observed history of the target sequence. Across five real-world benchmarks and structured synthetic scenarios, a single frozen \efm shows strong zero-shot transfer; and targeted ablations show that both the event-native architecture and the EventSS prior are important for transfer.

\end{abstract}

\section{Introduction}
\label{sec:intro}

Event sequences are the natural representation of many systems that evolve through discrete, typed occurrences in continuous time. Each event is a pair consisting of a real-valued timestamp, \emph{when} something happens, and a categorical mark, \emph{what} kind of event it is. Neural spikes~\citep{truccolo2005point}, clinical events~\citep{lee2021clinical,wei2023granger}, financial events~\citep{aitsahalia2015modeling}, customer purchases~\citep{lysenko2019temporal}, and supply-chain workflows~\citep{liu2007formal} all occur irregularly and asynchronously, while also carrying categorical identities such as spike source, intervention type, transaction type, purchase category, or workflow stage. Marked temporal point processes (MTPPs) have become a canonical framework for modeling such data~\citep{shchur2021neural}. In parallel, time series foundation models (TSFMs) have transformed regular time-series forecasting via a zero-shot single forward pass on an unseen context, without target-side data collection, training, or tuning~\citep{ansari2025chronos2,jain2026timesfm3}. The success of TSFMs rests on shared structure across tasks: ordered grids, numerical targets, and reusable patterns such as trend, seasonality, and autocorrelation. Their pretraining benefits from broad public corpora and synthetic data, including scalable, privacy-free fully synthetic priors in ForecastPFN, CauKer, TempoPFN, and SarSim0~\citep{dooley2023forecastpfn,xie2026cauker,moroshan2025tempopfn,oreshkin2026sarsim0}. Event forecasting is a natural candidate for the same paradigm, but it lacks these conveniences.

Indeed, event forecasting violates each of these regularities. Events occur at irregular times, and relevant time scales can vary by orders of magnitude across processes. The prediction space is also process-specific: event-type vocabularies differ across sequences, labels need not align semantically, and the model must predict both the next time and mark. Finally, event dynamics are often relational rather than purely temporal, depending on which event types occurred, in what order, and through mechanisms such as excitation, inhibition, delayed effects, or multi-event interactions. This creates a three-fold gap. First, conventional TSFM architectures do not directly support this input-output structure. Second, event forecasting lacks a standardized cross-domain pretraining corpus: real event logs are fragmented, proprietary, or privacy-sensitive. Third, synthetic priors for regularly sampled data do not model the event-level dependencies needed to generate event processes.

\begin{figure}[t]
\centering
\includegraphics[width=\linewidth]{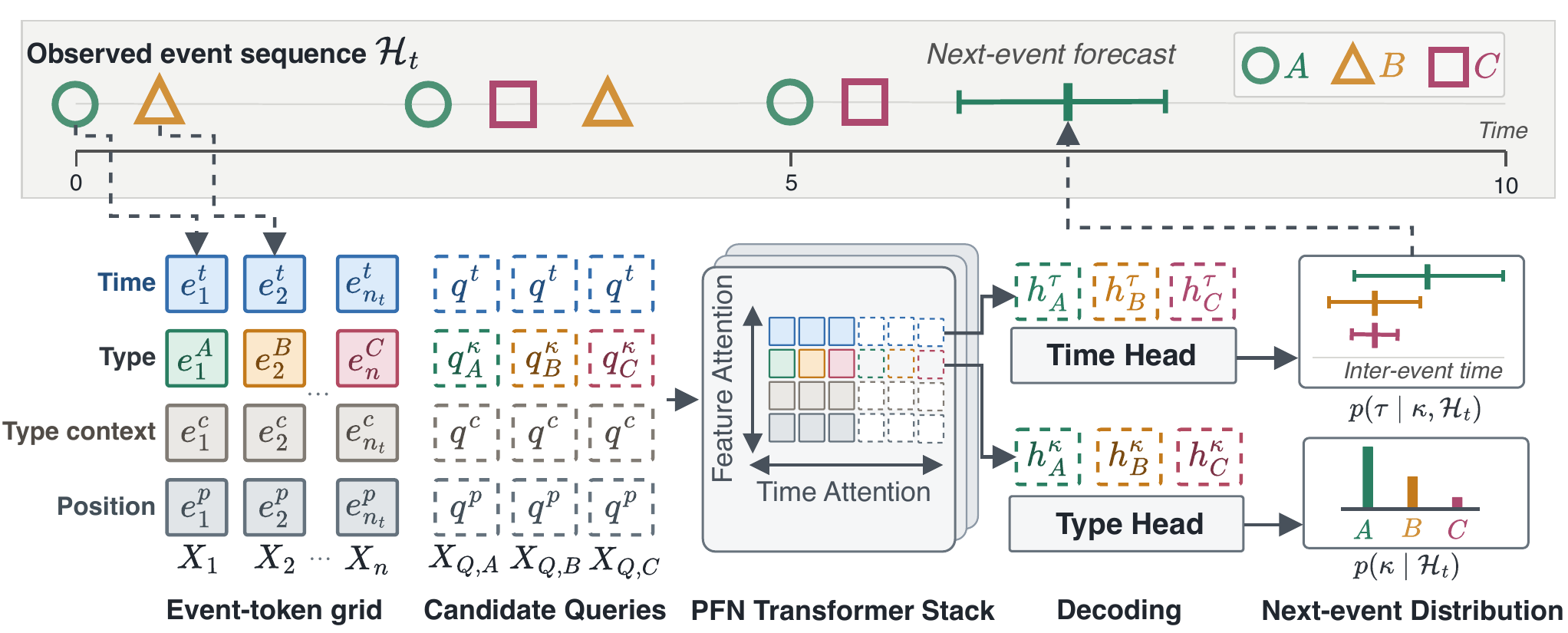}
\caption{\textbf{\efm zero-shot event forecasting.}
From an observed marked event history, \efm encodes each event's time, anonymous type, type context, and position. It then constructs one query per observed type, using a PFN transformer to predict the next-type distribution and type-conditional inter-event-time distributions, shown here as capped bars for P10-90 quantiles.}
\label{fig:architecture}
\end{figure}

In this paper, we bridge this gap with an event foundation model that infers a previously unseen event process from a single observed sequence, without assuming a shared time scale, event vocabulary, or target-side training data. We make two complementary contributions. (1) We introduce \textbf{\efm}, an event-native PFN architecture for transfer across heterogeneous event sequences. \efm treats time and event type as sequence-local coordinates, normalizing timestamps and constructing one candidate query for each observed event type, so it can infer event dynamics in context and predict both \emph{what} happens next and \emph{when} it happens.  See Figure~\ref{fig:architecture}. Thus, one backbone transfers across time scales, history lengths, and event-type dictionaries, with predictions driven by the sequence context rather than by fixed labels or target-specific parameters. (2) We introduce \textbf{Event Structural Simulator (EventSS)}, a fast on-the-fly synthetic prior for learning this inference procedure without a large cross-domain event corpus. For each training sequence, EventSS samples a complete event process: event-type graph, source processes, transition and scheduling mechanisms, as well as delay laws. It simulates the process through a queue of pending future opportunities that events create, modify, or cancel. This queue-based instance-level semantics lets EventSS express trigger-response relations, overlapping workflows, gating, recurrence, and non-additive interactions, complementing Hawkes-style generators that aggregate past-event influence only through aggregate type intensities. On five real benchmarks, \efm ranks in the top two for both mark accuracy and time CRPS and leads CRPS on four. On three groups of synthetic scenarios, it leads CRPS on all three.

\section{Background and Related Work}
\label{sec:related_work}

\textbf{Neural Temporal Point Processes.} Classical MTPPs specify mark-specific conditional intensities, ranging from classical parametric choices like Poisson~\citep{kingman1992poisson} to Hawkes~\citep{hawkes1971spectra} and ETAS excitation kernels~\citep{ogata1988etas}. Some parameterize the conditional intensity with recurrent or attention-based architectures~\citep{du2016rnnpp,chang2025s2p2}; others model the next-event time distribution directly~\citep{omi2019fullynn,kerrigan2026eventflow}; and some others extend point-process models to spatial or relational event settings~\citep{chen2021neuralstpp,trivedi2019dyrep}. Most neural TPPs remain target-fitted: a new dataset typically requires its own training and tuning. MetaTPP amortizes adaptation across target-domain sequences~\citep{bae2023metatpp}, while HyperHawkes performs zero-shot prediction using textual side information~\citep{dubey2022hyperhawkes}. \efm targets a stricter foundation-model setting: pretrain once on a broad synthetic prior, and then apply the frozen model to target sequences with no target-dataset training or side information.

\textbf{In-Context Event Models.} Several event foundation models are pretrained within a single domain, such as electronic health records~\citep{pang2021cehrbert,renc2025ethos} or financial transaction histories~\citep{hu2023bert4eth,ostroukhov2026pragma}; and these models transfer within a fixed domain and event vocabulary. Another line of work infers new event processes from test-time context: FIM-PP~\citep{berghaus2026fimpp} estimates a target conditional intensity from multiple context sequences; and EVIL searches for a short parameter-free Python program that computes predictive statistics from the same kind of context~\citep{berghaus2026evil}. FIM-PP and EVIL infer from multiple target-process sequences supplied at test time. We target the single-sequence regime: the frozen model forecasts from only the observed prefix of the sequence to be continued.

\textbf{Synthetic Pretraining Data.} TSFMs increasingly rely on synthetic pretraining, with priors based on Gaussian processes, causal generators, and stochastic processes~\citep{ansari2024chronos,dooley2023forecastpfn,xie2026cauker,oreshkin2026sarsim0}. These priors generate fixed-grid numerical sequences rather than marked events. The closest event analogue is Hawkes-style simulation, which aggregates pairwise mark interactions into intensities and samples by thinning~\citep{ogata1981lewis}; this underlies FIM-PP pretraining~\citep{berghaus2026fimpp} and the generated datasets used by EVIL~\citep{berghaus2026evil}. These Hawkes-style priors aggregate history into mark-level rates. EventSS operates over scheduled event queues, making one-to-one triggers, overlapping workflows, and history-dependent gating natural to express. Remarkably, this queue semantics is already standard in discrete-event and business-process simulation, where pending events are maintained explicitly and executed in scheduled order for a specified system~\citep{law2015simulation,palmer2017ciw,qbp2026site,prosimos2026repo}. EventSS samples many random systems during pretraining, so that \efm learns to generalize across graphs, sources, schedules, and delay laws.

\textbf{Next-event forecasting.}
We focus on categorical marked event sequences, where each event $(\tau_i,\kappa_i)$ consists of a continuous occurrence time $\tau_i, \ 0 < \tau_1 < \tau_2 < \cdots$,  and a categorical label, or \emph{mark} $\kappa_i \in \mathcal{K}$. The mark space $\mathcal{K}$ contains $K=|\mathcal{K}|$ event types and may differ across sequences. 
Given the observed history, $\mathcal{H}_n = \big((\tau_i,\kappa_i)\big)_{i=1}^{n},$ the next-event forecasting task is to predict both the time $\tau_{n+1}$ and mark $\kappa_{n+1}$ of the next event. Formally, we model the joint conditional law, representing it through the chain-rule factorization for measurable $A\subset(\tau_n,\infty)$ and $k\in\mathcal K$:
\begin{equation}
P_n(A,k)
=
\Pr(\kappa_{n+1}=k\mid\mathcal H_n)\,
F(\tau_{n+1}\in A \mid k,\mathcal H_n).
\label{eq:next_event_factorization}
\end{equation}
\efm parameterizes $\Pr(\kappa_{n+1}=k\mid\mathcal H_n)$ as a categorical distribution over candidate marks and represents $F(\cdot\mid k,\mathcal H_n)$ through conditional quantiles, $Q_\alpha(k,\mathcal H_n)
=
F^{-1}_{\tau\mid k,\mathcal H_n}(\alpha), \alpha\in\mathcal A$. The mark distribution is trained by cross-entropy, and the mark-conditional time distribution is trained by multi-quantile loss using the realized next mark.

\paragraph{Sequence-level zero-shot forecasting.}
We call a forecasting model \emph{zero-shot} when a frozen model is applied to a previously-unseen target sequence, using only that sequence's observed history $\mathcal{H}_n$: no additional sequences from the target process, target-side parameter updates, model selection, or hyperparameter tuning are permitted. 
Thus, all information about the target event process available to \efm at prediction time must be inferred in context from the single history being forecast.

\section{\efm}
\label{sec:method}

\efm is built around the joint nature of events: each event couples a categorical mark, \emph{what} occurs, with a continuous timestamp, \emph{when} it occurs. Both acquire meaning through their relation to the preceding event history. This distinguishes event forecasting from: conventional time-series models, which operate on numerical values over a shared temporal grid; language models, which operate on discrete tokens from a global vocabulary; and tabular models whose feature columns have fixed semantics for a single prediction target. Consequently, both the architecture and the pretraining prior of \efm are designed around the joint structure of time, mark, and sequence history.

\subsection{\efm Architecture}

Architecturally, \efm treats time and marks as process-local: time has no fixed origin or scale; mark identifiers carry no global semantics; and prediction conditions time on type. Figure~\ref{fig:architecture} summarizes the event-token representation, candidate-query construction, dual-axis transformer, and joint decoding procedure.

\textbf{Event encoding.} Given an observed history, $\mathcal{H}_n=\big((\tau_i,\kappa_i)\big)_{i=1}^{n},$ let $s_n=\tau_n-\tau_1$ denote the observed time span and $\bar\Delta_n=s_n/(n-1)$ the mean context inter-event time. Each event $(\tau_i,\kappa_i)$ is represented by four embedding blocks: a time embedding, a mark-identity embedding, a mark-context embedding, and an ordinal-position embedding:
\begin{align*}
  e_i^{\mathrm{time}}
  &=
  E_{\mathrm{time}}(\tau_i\mid\mathcal{H}_n)
  =
  \operatorname{Proj}_{\mathrm{time}}\!\left(
    \frac{\tau_i-\tau_1}{s_n},
    \frac{\Delta \tau_i}{\bar\Delta_n}
  \right),
  \quad
  e_i^{\mathrm{type}}
  =
  E_{\mathrm{type}}(\kappa_i)
  =
  \omega_{\pi_n(\kappa_i)},
  \\
  e_i^{\mathrm{context}}
  &=
  E_{\mathrm{context}}(\kappa_i\mid\mathcal{H}_i),
  \quad
  e_i^{\mathrm{position}}
  =
  E_{\mathrm{position}}(i-n).
\end{align*}
Here, $\Delta \tau_1=0$ and $\Delta \tau_i=\tau_i-\tau_{i-1}$ for $i>1$. The time embedding records the event's location within the observed span and its inter-event time relative to the mean context gap. Both quantities are invariant to the absolute origin and units of the timeline. For the mark-identity embedding, let
$\mathcal{K}_n=\{\kappa_1,\ldots,\kappa_n\}$ denote the marks observed in $\mathcal{H}_n$, and the $K_n=|\mathcal K_n|$. At each forward pass, a fresh permutation $\pi$ maps each type ID to a code vector $\omega_{\pi(\kappa_i)}$ from a dictionary $\{\omega_j\}_{j=1}^{K_{\max}}$. This preserves type equality within the pass while preventing persistent type-specific embeddings across training. The mark-context embedding $e_i^{\mathrm{context}}$ summarizes sequence-local usage of $\kappa_i$ through its prefix frequency and distance to the previous occurrence. Previous occurrences $d$ events back are mapped to $d/(d+1)$, with the first occurrences assigned one. The position embedding $e_i^{\mathrm{position}}$ encodes the ordinal offset from the forecast origin using sinusoidal features at multiple periods. The four embedding blocks are stacked as separate feature streams: $X_i = [e_i^{\mathrm{time}}, e_i^{\mathrm{type}}, e_i^{\mathrm{context}}, e_i^{\mathrm{position}}] \in\mathbb R^{4\times d}$. A deterministic feature-position encoding is added so that the shared feature-attention operation can distinguish the four streams.

\textbf{Candidate-query construction.}
The model predicts only among the marks in $\mathcal K_n$. For every candidate $k\in\mathcal K_n$, it creates a query with the same unknown-time, mark-context, and next-position streams, but with the candidate's anonymous type code in the mark stream: $X_{\mathrm{Q},k} =   [q^{\mathrm{time}},\, \omega_{\pi_n(k)},\,q^{\mathrm{context}}, \, E_{\mathrm{position}}(1)],$
where $q^{\mathrm{time}}$ and $q^{\mathrm{context}}$ are shared learned query embeddings. The backbone input concatenates the observed events and all candidate queries along the event axis: $Z^{(0)} = [    X_1,\ldots,X_n, X_{\mathrm{Q},k_1},\ldots,X_{\mathrm{Q},k_{K_n}}] \in\mathbb R^{(n+K_n)\times4\times d}.$ Across a batch, candidate rows are padded to the largest visible candidate count and invalid rows are masked. Types absent from a sequence's context are not candidate queries and receive zero probability.

\textbf{Dual-Axis In-Context Backbone.}
Following the PFN principle of in-context prediction by attention~\citep{hollmann2023tabpfn}, each backbone layer alternates feature and event attention. Feature attention combines the time, mark, context, and position streams within each event or query; and event attention then propagates information across the observed history and candidate queries:
\begin{align*}
  \widetilde{Z}^{(\ell)}
  =
  \operatorname{Attn}_{\mathrm{feature},\ell}
  \bigl(Z^{(\ell)}\bigr),
  \quad
  \overline{Z}^{(\ell)}
  =
  \operatorname{Attn}_{\mathrm{event},\ell}
  \bigl(\widetilde{Z}^{(\ell)};\mathcal{M}_n\bigr),
  \quad
  Z^{(\ell+1)}
  =
  \operatorname{Update}_{\ell}
  \bigl(\overline{Z}^{(\ell)}\bigr).
\end{align*}
Here, $\operatorname{Update}_{\ell}$ denotes the residual, normalization, and pointwise transformations of layer $\ell$. The mask $\mathcal{M}_n$ restricts context events to context, while candidate queries attend to both context and one another, letting alternative next-event types compete within each layer. With no candidate-order encoding and a shared next-event position, candidate attention is permutation equivariant and naturally handles varying numbers of candidate event types with the same learned backbone.

\textbf{Direct candidate type head.}
Let $h_{\mathrm{Q},k}^{\kappa}=Z^{(L)}_{\mathrm{Q},k,1}$ denote the final type-stream state of candidate query $k$. A shared MLP assigns each candidate a logit,
\begin{equation}
  \ell_k
  =
  \operatorname{TypeHead}\!\left(h_{\mathrm{Q},k}^{\kappa}\right),
  \qquad
  p(\kappa_{n+1}=k\mid\mathcal H_n)
  =
  \frac{\exp(\ell_k)}
  {\sum_{k'\in\mathcal K_n}\exp(\ell_{k'})}.
  \label{eq:direct_candidate_type_decoder}
\end{equation}
Sharing the head across candidate marks makes prediction permutation equivariant in mark order and agnostic to the number of observed event types.

\textbf{Candidate-conditional time head.}
Let $h_{\mathrm{Q},k}^{\tau}=Z^{(L)}_{\mathrm{Q},k,0}$ denote the final time-stream state of candidate $k$. A shared MLP maps it to strictly increasing, median-anchored normalized-delay quantiles $(q_{k,\alpha})_{\alpha\in\mathcal A}$. The corresponding absolute-time quantiles are
\begin{equation}
  \widehat Q_\alpha
  \left(
    \tau_{n+1}
    \mid
    \kappa_{n+1}=k,\mathcal H_n
  \right)
  =
  \tau_n+\bar\Delta_n q_{k,\alpha},
  \qquad
  k\in\mathcal K_n .
  \label{eq:time_quantile_decoder}
\end{equation}
Interpolating these quantiles gives the mark-conditional CDF $F(\tau\mid k,\mathcal H_n)$.

Together, these outputs instantiate the joint law in \eqref{eq:next_event_factorization}. Marks outside $\mathcal K_n$ receive zero probability.

\subsection{\efm Pretraining Prior: Event Structural Simulator}
\label{sec:ses}

\begin{figure}[t]
\centering
\includegraphics[width=\linewidth]{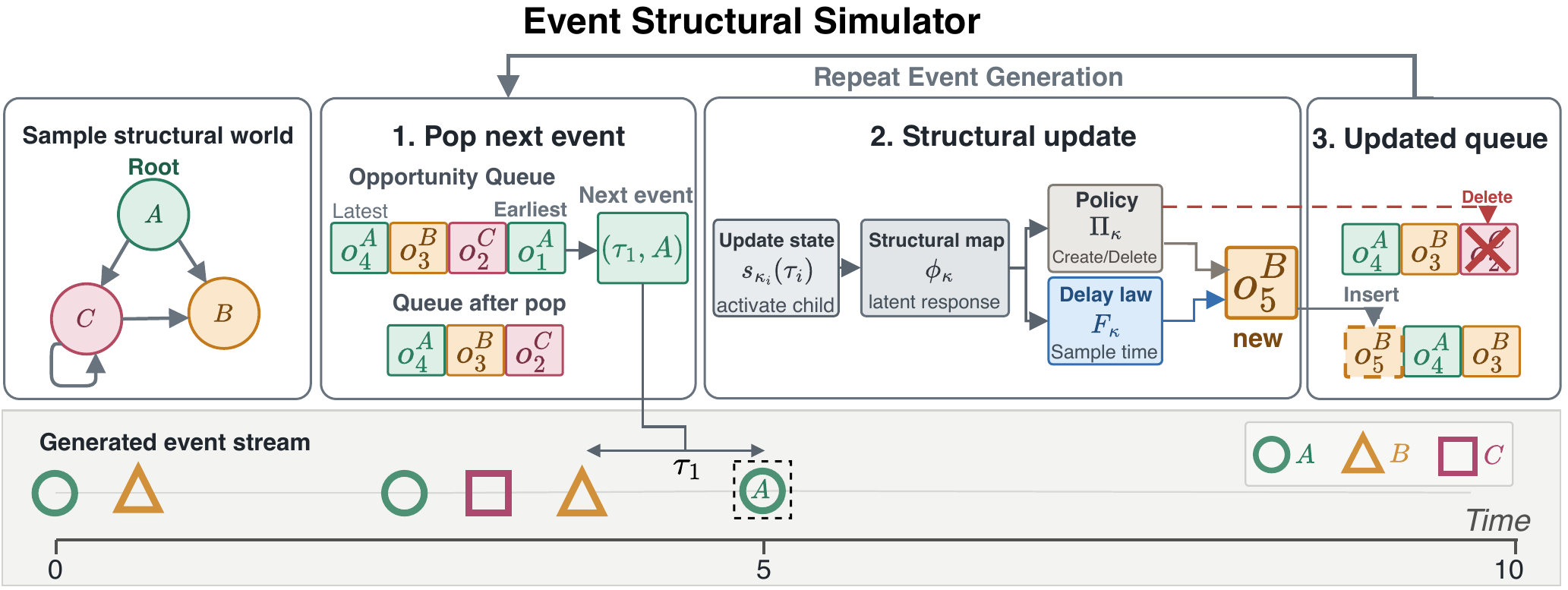}
\caption{\textbf{Event Structural Simulator (EventSS).}
EventSS samples an event-dependency graph and repeatedly emits the earliest queued opportunity. Each event updates structural state, creates, deletes, or schedules future opportunities, and is appended to the generated event stream.}
\label{fig:ses}
\end{figure}

We design a prior over \emph{event-instance relations}, rather than over aggregate event rates. \emph{EventSS (Event Structural Simulator)} is an on-the-fly synthetic prior that samples a new event process for each training sequence, varying its graph, time scale, mark vocabulary, delay laws, and history length. Unlike additive Hawkes-style priors that superpose past-event effects into aggregate intensities (Appendix~\ref{app:kernel_relation}), EventSS maintains distinct pending event instances that can create, modify, or resolve future opportunities. This naturally expresses one-to-one triggers, overlapping workflows, delayed or cancellable consequences, recurrence, and non-additive interactions, while enabling direct simulation without thinning. Training on these random systems teaches \efm to infer event dynamics from context. Figure~\ref{fig:ses} summarizes the cycle. Appendix~\ref{app:ses_details} gives full details.

\paragraph{Sampled worlds.}
EventSS samples a \emph{world}, an event-generating process fixed within a sequence and resampled across sequences. Shared hyperparameters $\xi\sim P(\xi)$ coordinate temporal scales, graph structure, and mechanism complexity, encouraging coherent combinations rather than independently sampled components. The dependency structure is a directed graph $G=(\mathcal V,\mathcal E)$ over event types $\mathcal V=\{1,\ldots,K\}$. For structural worlds, EventSS samples $G$ from DAG archetypes including pipelines, fan-in/out graphs, diamonds, layered DAGs, cascade trees, and grown DAGs; see Appendix~\ref{app:ses_details}. For each type $\kappa$, let $\mathcal P_\kappa=\{j:(j,\kappa)\in\mathcal E\}$ denote its parents, inducing roots $\mathcal R=\{\kappa:\mathcal P_\kappa=\emptyset\}$ and non-roots $\mathcal N=\mathcal V\setminus\mathcal R$. An edge $j\!\to\!\kappa$ means that an event of type $j$ may activate type $\kappa$'s generative mechanism. Self-activation is sampled separately through the recurrence policy. Root types $r\in\mathcal R$ initiate activity exogenously through sampled source processes $B_r$.

For each structural world, EventSS samples a dependency graph $G$, a state encoder $S_\kappa$ for each event type, a source process $B_r$ for each root type $r\in\mathcal R$, and for each non-root type $\kappa\in\mathcal N$ a structural map $\phi_\kappa$, opportunity policy $\Pi_\kappa$, and delay law $F_\kappa$. These components are coupled through shared world-level hyperparameters $\xi$:
\begin{equation}
\left(
G,
\{S_\kappa\}_{\kappa=1}^{K},
\{B_r\}_{r\in\mathcal R},
\{(\phi_\kappa,\Pi_\kappa,F_\kappa)\}_{\kappa\in\mathcal N}
\right)
\sim P(\,\cdot\mid\xi),
\qquad
\xi\sim P(\xi).
\label{eq:ses_world_hierarchy}
\end{equation}
Markov worlds use a restricted parameterization consisting of a transition matrix and per-mark delay laws. Each event creates exactly one successor opportunity, whose type is sampled from the transition matrix and whose delay is drawn from the corresponding law. Both modes use the same event queue and produce the same marked-sequence representation.

\paragraph{Opportunity scheduling.}
EventSS executes each sampled world as a discrete-event simulation over a set $\mathcal O$ of pending \emph{opportunities}. Each opportunity represents a scheduled candidate event with a target mark, proposed occurrence time, and state determining whether it occurs, expires, or is modified before execution. Maintaining these opportunities separately preserves instance-level event relations rather than collapsing historical influence into aggregate rates.

\emph{State encoder.}
Each mark $\kappa$ maintains a latent state $s_\kappa(t)$ summarizing its recent activity. When $\kappa$ is triggered, its state together with those of its parents parameterizes the structural map, opportunity policy, and delay law used to update the event queue.  The state encoder is parameterized through a perceptron operating on a vector of summary statistics of type specific event history; see Appendix~\ref{ssec:state_encoder_appendix} for details.

Root types $r\in\mathcal R$ receive exogenous sources $B_r$ that seed $\mathcal O$ with parentless opportunities; see Appendix~\ref{ssec:ses_root_process_appendix}. Each non-root type $\kappa\in\mathcal N$ receives a generative mechanism $(\phi_\kappa,\Pi_\kappa,F_\kappa)$ comprising a structural map, opportunity policy, and conditional delay law, introduced next.

\emph{Structural map $\phi_\kappa$.}
When an event of parent type $j\in\mathcal P_\kappa$ occurs, $\phi_\kappa$ maps the current target, parent-set, and triggering-parent states to a latent response
\begin{equation}
z_{\kappa\leftarrow j}(t)
=
\phi_\kappa\!\left(
s_\kappa(t),
\mathbf{s}_{\mathcal P_\kappa}(t),
s_j(t)
\right).
\label{eq:ses_structural_state}
\end{equation}
This response conditions both the opportunity policy and delay law, determining how the trigger affects future events of type $\kappa$. In practice, $\phi_\kappa$ also receives persistent mark attributes and is sampled with the world as a random projection with complexity-dependent nonlinearity; see Appendix~\ref{ssec:structural_map_appendix}.

\emph{Opportunity policy $\Pi_\kappa$.}
Let $\mathcal{O}^{-}$ and $\mathcal{O}^{+}$ denote the opportunity set
immediately before and after applying the mechanism for type $\kappa$. The policy updates the queue according to
\begin{equation}
\mathcal O^{+}
=
\Pi_\kappa\!\left(
\mathcal O^{-},
z_{\kappa\leftarrow j}(t)
\right).
\label{eq:ses_policy}
\end{equation}
It may create, remove, or modify pending opportunities, enabling delayed effects, cancellation, gating, and interactions among overlapping event relations; see Appendix~\ref{ssec:opportunity_policy_appendix}.

\emph{Delay law $F_\kappa$.} Each newly created opportunity $o$ of type $\kappa$ is scheduled by drawing $u_o\sim\operatorname{Uniform}(0,1)$ and adding a positive, state-dependent delay to the triggering time:
\begin{equation}
\widetilde{\tau}_o
=
t
+
F_\kappa^{-1}\!\left(
u_o
\,\middle|\,
z_{\kappa\leftarrow j}(t)
\right).
\label{eq:ses_schedule}
\end{equation}
Thus, event timing depends on the target mark, triggering parent, and current event-history state, with delay laws drawn from exponential, gamma, Weibull and other families; see Appendix~\ref{ssec:delay_law_appendix}.

\emph{Event selection.}
EventSS executes the earliest scheduled opportunity,
\begin{equation}
o^\star=\arg\min_{o\in\mathcal O}\widetilde{\tau}_o,
\qquad
(\tau_i,\kappa_i)=
(\widetilde{\tau}_{o^\star},\kappa_{o^\star}).
\label{eq:ses_next_opportunity}
\end{equation}
EventSS consumes $o^\star$, emits the event, and updates type states. In structural worlds, each outgoing edge $\kappa_i\!\to\!\kappa$ activates the child mechanism: $\phi_\kappa$ produces the response, $\Pi_\kappa$ updates the queue, and $F_\kappa$ schedules new or rescheduled opportunities. In Markov worlds, $\kappa_i$ selects one successor mark and schedules one opportunity from its delay law. The cycle repeats to the target sequence length.

\subsection{Pretraining and Zero-Shot Inference}
\label{subsec:training_inference}

\textbf{Training objective.}
\efm is trained on next-event triples $(\mathcal H_n,\tau_{n+1},\kappa_{n+1})$. Candidate-type logits use cross-entropy, while the time head uses multi-quantile loss for the realized next mark. Let $\widehat Q_\alpha(\kappa_{n+1},\mathcal H_n)$ denote its predicted type-conditioned time $\alpha$-quantile, $\rho_{\alpha}(u)=u(\alpha-\mathbf{1}\{u<0\})$, the pinball loss, and $\lambda_{\tau}$ and $\lambda_{\kappa}$ time and type weights; then:
\begin{equation}
\mathcal L
=
\frac{\lambda_\tau}{|\mathcal A|}
\sum_{\alpha\in\mathcal A}
\rho_\alpha\!\left(
\tau_{n+1}
-
\widehat Q_\alpha(\kappa_{n+1},\mathcal H_n)
\right)
-
\lambda_\kappa
\log p(\kappa_{n+1}\mid\mathcal H_n).
\label{eq:efm_pretraining_loss}
\end{equation}
Both arguments of $\rho_\alpha$ are divided by the context mean gap
$\bar\Delta_n$ before the loss is evaluated. Training data come entirely from EventSS; see Appendix~\ref{app:training_details} for the full training details.

\textbf{Zero-shot inference.}
At inference, \efm is fully frozen: a target sequence only determines its normalized inputs, randomized mark assignment, and candidate queries. No parameter updates, model selection, or tuning are performed. For mark accuracy, prediction uses $\widehat{\kappa}_{n+1}=\arg\max_{k\in\mathcal K_n}p(\kappa_{n+1}=k\mid\mathcal H_n)$.
For point forecast, we use the predictive median, including for RMSE, which is directly available from the predicted quantiles. For autoregressive decoding, we sample the mark from $p(\kappa\mid\mathcal H_n)$, optionally applying temperature $T_\kappa$ to the mark logits, and use the corresponding mark-conditional predictive median for time. Autoregressive forecasts append each resulting event and repeat with the frozen model.

\paragraph{Theoretical Analysis.} Appendices~\ref{app:problem}--\ref{app:misspec} analyze an idealized abstraction of EventSS and the objective in~\eqref{eq:efm_pretraining_loss}. Because EventFM normalizes time and relabels marks, the population minimizer is a Bayesian posterior predictive for the \emph{normalized} next event. The world, time scale, and mark identities are latent, and the outputs are mark probabilities and conditional quantiles. Relative to an oracle that knows the world, its cumulative excess log loss on EventSS data is at most $\log(1/P(S^\star))+\tfrac p2\log N+O(1)$, where $S^\star$ is the world's discrete structure and $p$ its effective number of continuous parameters (Thm.~\ref{thm:K-main}). Thus, structure has bounded cost and parameters are learned at average rate $O(p\log N/N)$. On real data, our oracle inequality (Thm.~\ref{thm:M-oracle}) adds a prior-determined misspecification gap that longer contexts cannot remove. These results characterize the form of in-context learning and the role of the prior, rather than provide numerical guarantees for short contexts. We adapt classical techniques~\citep{clarke1990information,barron1999information} to EventFM's normalized, quantile-trained PFN setting~\citep{muller2022transformers,nagler2023statistical}.

\begin{figure}[t]
\centering
\includegraphics[width=0.9\linewidth]{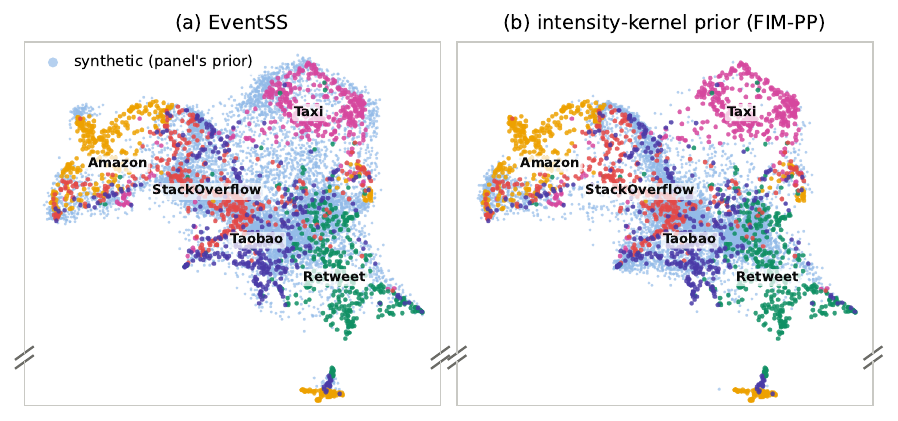}
\caption{\textbf{Synthetic-prior coverage.}
In a shared 32-feature UMAP, EventSS covers more of the real-data manifold than the intensity-kernel prior. UMAP is fit on 2000 real sequences, with 9926 prior samples projected afterward.}
\label{fig:eventss_coverage}
\end{figure}

\section{Empirical Results}
\label{sec:experiments}

We evaluate \efm on five MTPP benchmarks: Retweet, Taxi, Taobao, StackOverflow, and Amazon, using EasyTPP splits~\citep{xue2024easytpp}. These benchmarks cover social, mobility, e-commerce, and online-community processes, and they contain between three and 22 event types. The synthetic suite isolates deterministic cycles and counting patterns, stochastic excitation and seasonality, and mixed request-response and shipment-delivery workflows. All targeted scenarios use purpose-built generators outside EventSS and are intentionally out of distribution, with the strongest shift in the fully deterministic cases. Appendix~\ref{subsec:datasets} provides detailed dataset descriptions and statistics.

\textbf{Tasks and metrics.}
For next-event prediction, each $i\in\{2,\ldots,N-1\}$ defines a forecast origin: the model observes events through $i$ and predicts $i+1$. We report mark accuracy, time MAE, time RMSE, time CRPS, and mark Brier score. For long-horizon forecasting, the model observes through $N-8$ and predicts the final $8$ events, appending each before the next. We report optimal transport distance (OTD) and per-type count RMSE. Appendix~\ref{subsec:eval_procedure} gives scoring details.

\textbf{Baselines.}
All methods follow the same sequence-level zero-shot protocol, conditioning only on the observed target-sequence history. We compare \efm with mean/mode and last-event baselines, Qwen3.5-9B, and zero-shot adaptations of FIM-PP and EVIL; see Appendix~\ref{subsec:baselines} for details. FIM-PP and EVIL were introduced for few-shot inference, where other sequences from the target dataset provide context. Here they receive only the observed history, so their results do not reflect their native few-shot performance, which Appendix~\ref{app:fewshot_baselines} reports.

\subsection{EventSS Coverage of Real Event Data}
\label{subsec:ses_coverage}

Figure~\ref{fig:eventss_coverage} compares EventSS with an additive intensity-kernel prior across five real corpora in a scale-invariant 32-feature space. EventSS covers substantially more of the real-data manifold. Its nearest synthetic neighbour has mean rank 13.2 versus 19.0, is closer in raw distance for 69.4\% of sequences, and yields lower normalized energy distance on every corpus (0.14 versus 0.21 on average). Appendix~\ref{app:generator_coverage} gives the protocol and corpus-level results.

\providecommand{\mainresult}[1]{#1}
\providecommand{\mainbest}[1]{\textbf{#1}}
\providecommand{\mainsecond}[1]{\underline{#1}}
\begin{table}[t]
\centering
\caption{Next-event prediction on real and synthetic datasets. Accuracy scores the predicted type ($\uparrow$); CRPS scores the time distribution ($\downarrow$). Synthetic results average scenarios by group, with CRPS normalized by mean inter-arrival time. Ablations replace EventSS with an intensity-kernel prior or remove context/position features. Best and second-best zero-shot results are bold and underlined.}
\label{tab:main_results}
\small
\setlength{\tabcolsep}{0pt}
\begin{tabular*}{\textwidth}{@{\extracolsep{\fill}}l ccccc ccc@{}}
\toprule
& \multicolumn{5}{c}{\textbf{Real}} & \multicolumn{3}{c}{\textbf{Synthetic}} \\
\cmidrule(lr){2-6} \cmidrule(lr){7-9}
\textbf{Model} & Retweet & Taxi & Taobao & StackOv. & Amazon & Det. & Stoch. & Mixed \\
\midrule
\multicolumn{9}{c}{\emph{Type accuracy} $\uparrow$} \\
\midrule
Mean/mode & \mainsecond{0.589} & \mainresult{0.191} & \mainresult{0.515} & \mainbest{0.430} & \mainbest{0.338} & \mainresult{0.277} & \mainresult{0.384} & \mainresult{0.364} \\
Last & \mainresult{0.534} & \mainresult{0.000} & \mainbest{0.602} & \mainresult{0.303} & \mainresult{0.218} & \mainresult{0.233} & \mainbest{0.553} & \mainresult{0.055} \\
Qwen3.5 9B & \mainresult{0.582} & \mainresult{0.749} & \mainresult{0.567} & \mainresult{0.401} & \mainresult{0.318} & \mainresult{0.647} & \mainresult{0.466} & \mainresult{0.548} \\
FIM-PP (zs) & \mainresult{0.521} & \mainresult{0.280} & \mainresult{0.373} & \mainresult{0.330} & \mainresult{0.255} & \mainresult{0.377} & \mainresult{0.342} & \mainresult{0.342} \\
EVIL (zs) & \mainresult{0.571} & \mainbest{0.858} & \mainresult{0.564} & \mainresult{0.376} & \mainresult{0.292} & \mainsecond{0.789} & \mainresult{0.487} & \mainbest{0.714} \\
\efm & \mainbest{0.592} & \mainsecond{0.855} & \mainsecond{0.596} & \mainsecond{0.414} & \mainsecond{0.319} & \mainbest{0.801} & \mainsecond{0.515} & \mainsecond{0.687} \\
\midrule
Ablation w/o EventSS & \mainresult{0.594} & \mainresult{0.182} & \mainresult{0.599} & \mainresult{0.421} & \mainresult{0.329} & \mainresult{0.286} & \mainresult{0.510} & \mainresult{0.283} \\
Ablation w/o ctx./pos. & \mainresult{0.584} & \mainresult{0.814} & \mainresult{0.553} & \mainresult{0.415} & \mainresult{0.320} & \mainresult{0.521} & \mainresult{0.443} & \mainresult{0.530} \\
\midrule
\multicolumn{9}{c}{\emph{CRPS} $\downarrow$} \\
\midrule
Mean/mode & \mainresult{2.5k} & \mainresult{0.174} & \mainresult{0.061} & \mainresult{0.757} & \mainresult{0.282} & \mainresult{0.346} & \mainresult{0.975} & \mainresult{0.924} \\
Last & \mainresult{2.8k} & \mainresult{0.216} & \mainresult{0.067} & \mainresult{0.896} & \mainresult{0.301} & \mainresult{0.542} & \mainresult{1.136} & \mainresult{1.313} \\
Qwen3.5 9B & \mainresult{2.7k} & \mainresult{0.163} & \mainresult{0.044} & \mainresult{0.717} & \mainresult{0.320} & \mainsecond{0.234} & \mainresult{0.869} & \mainresult{0.795} \\
FIM-PP (zs) & \mainresult{2.5k} & \mainresult{0.166} & \mainbest{0.042} & \mainsecond{0.642} & \mainresult{0.440} & \mainresult{0.488} & \mainsecond{0.736} & \mainsecond{0.717} \\
EVIL (zs) & \mainsecond{2.4k} & \mainsecond{0.158} & \mainresult{0.049} & \mainresult{0.714} & \mainsecond{0.270} & \mainresult{0.292} & \mainresult{0.881} & \mainresult{0.732} \\
\efm & \mainbest{2.2k} & \mainbest{0.137} & \mainsecond{0.042} & \mainbest{0.556} & \mainbest{0.225} & \mainbest{0.145} & \mainbest{0.701} & \mainbest{0.525} \\
\midrule
Ablation w/o EventSS & \mainresult{2.3k} & \mainresult{0.127} & \mainresult{0.041} & \mainresult{0.516} & \mainresult{0.248} & \mainresult{0.361} & \mainresult{0.679} & \mainresult{0.672} \\
Ablation w/o ctx./pos. & \mainresult{2.2k} & \mainresult{0.135} & \mainresult{0.042} & \mainresult{0.554} & \mainresult{0.224} & \mainresult{0.246} & \mainresult{0.698} & \mainresult{0.621} \\
\bottomrule
\end{tabular*}
\end{table}

\subsection{Quantitative Forecasting Performance}
\label{subsec:results_metrics}

\paragraph{Next-event prediction.}
Table~\ref{tab:main_results} reports type accuracy from the point prediction and CRPS from the time distribution. Appendix~\ref{app:calibration} shows that \efm's time distribution is calibrated on held-out EventSS sequences and evaluates its calibration on each real dataset.
Overall, we observe that, although the leading accuracy method varies among \efm, mean/mode, the last-event heuristic, and EVIL, \efm is the only method that is almost always competitive, e.g., within the top-two. 
On the five real datasets, \efm ranks in the top two in all ten accuracy and CRPS comparisons, and the next-highest count is EVIL with four. \efm has the best CRPS on four real datasets. Its accuracy is highest on Retweet and second on the other four. On Retweet, StackOverflow and Amazon, mean/mode is within two points of \efm's accuracy. On the three synthetic groups, which use generators outside EventSS, \efm has the best CRPS on all three, the highest accuracy on the deterministic group, and the second-highest on the other two.
Appendix Tables~\ref{tab:appendix_next_event_metrics},
\ref{tab:appendix_distribution_metrics}, and
\ref{tab:appendix_long_horizon_metrics} report all seven metrics with sequence-bootstrap 95\%
confidence intervals. 
Across all seven metrics and eight columns, \efm ranks in the top two in 50
of 56 comparisons (89.3\%); EVIL is next with 25 of 56 (44.6\%). Their leaders vary more by
dataset and metric, particularly for long-horizon forecasting.

\begin{figure}[t]
\centering
\includegraphics[width=\linewidth]{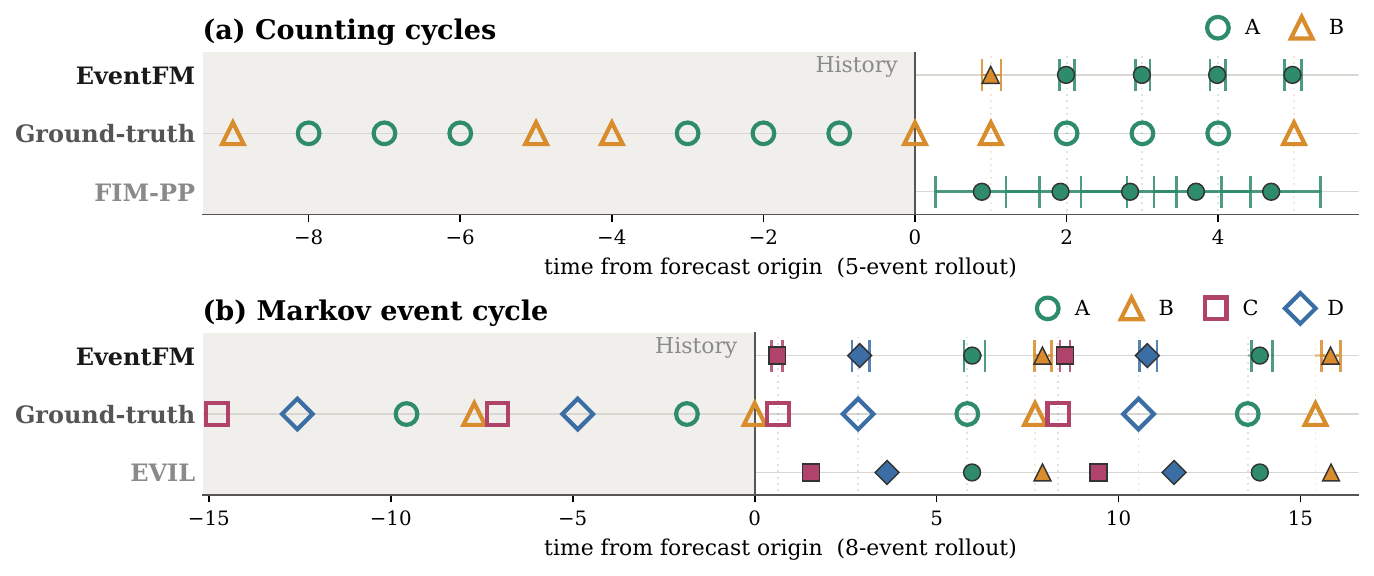}
\caption{\textbf{Zero-shot trajectory comparisons.}
Filled markers show model medians, hollow markers show ground truth, and capped bars show P10--P90 intervals. Dashed bars are widened only enough to remain visible without moving their medians. (a) \efm continues a 3A/2B counting cycle, whereas FIM-PP falls back to modal/mean behavior. (b) \efm recovers a type-dependent Markov cycle. EVIL predicts the event types but not their narrow timing.}
\label{fig:synthetic_trajectories}
\end{figure}

\subsection{EventSS Reconstruction and Distribution Shifts}
On held-out EventSS sequences, \efm outperforms mean/mode and last on mark accuracy, time RMSE, CRPS, and Brier score. It retains this next-event lead under shifts in event-type cardinality, temporal scale, delay-law family, and mechanism composition. For eight-event rollouts, it matches mean/mode on OTD and leads on count RMSE both in and out of distribution. Appendices~\ref{app:experimental_details} and \ref{app:synthetic_evaluation} give protocols and results.

\subsection{Forecast Trajectories}
\label{subsec:results_trajectories}

Figure~\ref{fig:synthetic_trajectories} exposes complementary failures. FIM-PP's training prior lets each past event change a target intensity only through a fixed source--target type-pair kernel. It has no state that counts position within a run, so it cannot represent the 3A/2B rule and falls back to a mean/mode-like forecast. Although every event is exactly one time unit apart, FIM-PP's mean P10--P90 distance is $1.363$ versus $0.034$ for \efm. EVIL has the opposite problem. It classifies all eight Markov-cycle events correctly, but it misses their narrow type-dependent timing, consistent with its worse deterministic-dataset CRPS ($0.292$ versus $0.145$ for \efm). The shown errors were selected to represent each model's average metrics on the corresponding dataset. Appendix~\ref{app:synthetic_forecasts} provides further examples.

\subsection{EventFM and EventSS Ablations}
\label{subsec:ablations}

\paragraph{EventFM.}
The w/o context/position ablation in Table~\ref{tab:main_results} removes $e_i^{\mathrm{context}}$ and $e_i^{\mathrm{position}}$, retaining the time and type streams. It preserves most real-data results, but it lowers Taxi, Taobao, and all three synthetic-group accuracies. Timing degrades mainly on deterministic and mixed groups, showing that these sequence-relative embeddings primarily aid event-type structure. Further ablations show that isolating feature streams sharply harms mark prediction, while concatenating them restores competitive accuracy. Appendix~\ref{subsubsec:architecture_ablations} gives full results.

\paragraph{EventSS.}
The w/o EventSS ablation holds the architecture fixed and replaces EventSS with the additive intensity-kernel prior used by FIM-PP~\citep{berghaus2026fimpp}. It preserves several real-data results but sharply lowers Taxi and deterministic and mixed synthetic accuracy, indicating narrower transfer. EventSS's improvements are associated with predictable type transitions and slowing activity in the target sequences, the properties generated by its Markov worlds and decaying root sources (Appendix~\ref{app:target_properties}). Component ablations support complementary structural and Markov pathways and multi-event memory, while finer prior removals have mixed effects. Appendix~\ref{subsubsec:eventss_component_ablations} gives full results.

\section{Conclusion}
\label{sec:conclusion}

We have introduced \efm, an event-native foundation model for sequence-level zero-shot forecasting, and EventSS, a synthetic prior over queue-based event relations. On five real benchmarks, one frozen \efm ranks in the top two in every accuracy and CRPS comparison and leads CRPS on four. It also leads CRPS on all three synthetic groups. EventSS covers real event processes more broadly than an additive intensity-kernel prior, while controlled shifts and ablations show that the event representation, structural and Markov pathways, and multi-event memory support transfer. These results move event forecasting toward the train-once inference paradigm that has made foundation models useful in language, time series, and tabular data, while opening a practical path for cold-start and privacy-constrained domains, where target-specific training is difficult. Improving long-horizon mark forecasts and incorporating event metadata remain important directions.

\clearpage

\subsection*{AI use statement}

We used generative AI tools for implementing
methods, programming assistance, results visualizations, and paper drafting and editing. We have not used generative AI tools for generating datasets, designing methods, proposing hypotheses, interpreting results, and the rest of the required disclosure tasks are not applicable to this work.
We have reviewed all AI-assisted work. LLM-generated content was verified and tested for correctness
by the authors. We take responsibility for the final content of this work, including text, claims or artifacts produced with the aid of generative AI.

\bibliography{main}
\bibliographystyle{tmlr}

\clearpage
\appendix

\section{Relation to Additive Intensity-Kernel Priors}
\label{app:kernel_relation}
\label{app:kernel_limitations}

The standard approach to synthetic event-sequence generation samples data from
additive intensity-kernel processes \citep{berghaus2026fimpp, berghaus2026evil}.
The conditional intensity of type $\kappa$ takes the form
\begin{equation}
  \lambda(t, \kappa \mid \mathcal{H}_t)
  =
  g\Big(
  \mu_\kappa(t)
  +
  \sum_{(\tau_j, \kappa_j) \in \mathcal{H}_t}
  \gamma_{\kappa \kappa_j}(t - \tau_j)
  \Big),
  \label{eq:additive_kernel}
\end{equation}
where $\mu_\kappa(t)$ is a base intensity, $\gamma_{\kappa \kappa'}(\cdot)$ is a
signed interaction kernel describing the exciting or inhibiting effect of source
type $\kappa'$ on target type $\kappa$, and $g$ is a monotone link ensuring
nonnegativity. Diversity comes from sampling the base intensities and kernels
from parametric families, such as constant, sinusoidal, or gamma-shaped baselines
with exponential or Rayleigh kernels. This family covers classical and signed
Hawkes processes and, in particular, the pretraining prior of FIM-PP
\citep{berghaus2026fimpp}. Its defining structural property is that the
contribution of every past event is a fixed function of its type pair and elapsed
time, pooled additively into a single rate per target type.

This appendix relates \textsf{EventSS} to that family from two directions.
\S\ref{subsec:kernel_limits} describes what the pooling in
\eqref{eq:additive_kernel} does not represent, and points to the empirical
evidence for the resulting coverage gap. \S\ref{subsec:kernel_containment} then
establishes the one formal relation between the two families that we prove: a
restricted non-negative linear Hawkes subfamily is contained in the
\textsf{EventSS} formalism.

\subsection{What additive pooling does not represent}
\label{subsec:kernel_limits}

Both limitations below follow from the same property: every past contribution is
pooled into one rate per target type.

\paragraph{No link between an event and the event that triggered it.}
In \eqref{eq:additive_kernel} each past event contributes to an aggregate rate,
and events are drawn from that pooled rate. The contribution retains the
\emph{type} of the contributing event and its elapsed time, so the history is not
discarded; what the parameterization does not carry is a link between
a generated event and the particular earlier occurrence that triggered it, which a
later event could then consume.

Suppose two types, orders and confirmations, where each order is answered by one
confirmation. Let $n_{\mathrm{ord}}(t)$ and $n_{\mathrm{con}}(t)$ count the orders
and the confirmations that have occurred by time $t$. A kernel that holds a constant value over the observation window
contributes that value once per past event, so its pooled contribution is
proportional to a count. Taking one such kernel positive from orders and one
negative from confirmations therefore gives a confirmation rate proportional to
$n_{\mathrm{ord}}(t) - n_{\mathrm{con}}(t)$, with the link $g$ holding it at zero
if the difference goes negative. That rate is high while orders are waiting and
drops to zero once every order has been confirmed, so an additive model can indeed
make the number of confirmations track the number of orders.

What it cannot do is say \emph{which} order a given confirmation settles. The rate
depends on the two totals alone, so no individual order is ever singled out and
retired, and nothing prevents a confirmation from being generated long after the
order it would nominally answer. \textsf{EventSS} carries the attachment directly:
an order event inserts one pending confirmation opportunity, and it is that
specific opportunity which the later confirmation consumes.

\paragraph{No history-dependent change of direction.}
Adding one event $(\tau', \kappa')$ to the history changes the intensity in a
fixed way,
\begin{equation}
  \lambda\big(t, \kappa \mid \mathcal{H}_t \cup \{(\tau', \kappa')\}\big)
  =
  g\Big( \eta_\kappa(t \mid \mathcal{H}_t) + \gamma_{\kappa \kappa'}(t - \tau') \Big),
  \label{eq:fixed_increment}
\end{equation}
where $\eta_\kappa(t \mid \mathcal{H}_t)$ denotes the pooled sum inside $g$ in
\eqref{eq:additive_kernel}. The increment
$\gamma_{\kappa \kappa'}(t - \tau')$ inside $g$ does not depend on
$\mathcal{H}_t$ and $g$ is monotone, so the added event cannot move the intensity
in opposite directions according to which other events are present. The claim is
confined to that increment. A nonlinear $g$ does introduce non-additive behaviour of its own
through thresholding and saturation, and it makes the realized effect of an event
depend on the rest of the history; what monotonicity rules out is a
\emph{reversal of sign}. Gating, in which a trigger matters only once an enabling
event has occurred, can therefore arise through clipping, but only as a function
of the aggregate rate rather than as a relation between two event instances.

\paragraph{Evidence.}
These are statements about what the two priors parameterize, not about what a
model trained on either can ultimately fit, and the measurements below are
consistent with the distinction rather than isolating it: the two priors differ
in several respects at once, so neither attributes an observed gap to the
pooled rate alone. Appendix~\ref{app:generator_coverage} compares the event-sequence feature
distributions of the sampled \textsf{EventSS} prior and of an additive
intensity-kernel prior against real benchmarks.
\S\ref{subsec:ablation_models} specifies the ablation that replaces
\textsf{EventSS} with such a prior while holding the architecture fixed, and
Table~\ref{tab:main_results} reports its downstream effect.

\subsection{Containment of a non-negative linear Hawkes subfamily}
\label{subsec:kernel_containment}

The containment result uses the opportunity-scheduling formulation of
\textsf{EventSS} from Section~\ref{sec:ses}, specified formally in
Appendix~\ref{app:problem}. We show that for every non-negative linear Hawkes
process with root-confined immigration and an excitation graph that is acyclic up
to self-loops, there exists a structural world $W$ inducing the same observable
sequence law. The simulator prior of \citet{berghaus2026fimpp} lies in the
broader signed family and is \emph{not} covered by this result.

Let $\mathcal{A}_\pm$ denote the family of \eqref{eq:additive_kernel},
and let
\begin{equation}
  \mathcal{A}_+
  =
  \Big\{
    \lambda(t, \kappa \mid \mathcal{H}_t)
    =
    \mu_\kappa + \textstyle\sum_{(\tau_j, \kappa_j) \in \mathcal{H}_t}
      \gamma_{\kappa \kappa_j}(t - \tau_j)
    \;:\;
    \mu_\kappa \ge 0, \; \gamma_{\kappa \kappa'} \ge 0
  \Big\}
  \subset \mathcal{A}_\pm
  \label{eq:additive_positive}
\end{equation}
be the non-negative sub-family of classical linear multivariate Hawkes
processes, obtained with the identity link and constant baselines. Write
$\Gamma_{\kappa \kappa'} = \int_0^\infty \gamma_{\kappa \kappa'}(u)\,du$ for the
total branching mass of a kernel and $\Gamma = (\Gamma_{\kappa \kappa'})$ for the
branching matrix.

The claim compares observable sequence distributions. For a generator $G$, let
$\mathbb{P}_G$ denote its induced law over finite marked sequences on $[0, T]$
from empty prehistory \citep{daley2003point}. Thus
$\mathbb{P}_W = \mathbb{P}_\lambda$ means that the two generators produce the
same observable law; it does not require their latent mechanisms to agree.

One point of bookkeeping must be settled first, because it bounds what the
proposition can assert. Definition~\ref{def:world} makes a world a pair
$(S,\vartheta)$ with $S$ ranging over a \emph{finite} set of structures and
$\vartheta$ over a finite-dimensional parameter space, so its delay laws are
drawn from a fixed parametric vocabulary and its pending capacities are bounded.
The construction below needs neither of those restrictions: it installs the
normalized kernel $\gamma_{\kappa \kappa'}/\Gamma_{\kappa \kappa'}$ as a delay
density, which for an arbitrary $\lambda \in \mathcal{A}_+$ need not belong to
any fixed family, and it inserts $\mathrm{Poisson}(\Gamma_{\kappa \kappa'})$
opportunities at once, which is unbounded. The same applies to the creation rule: the
policy vocabulary of Appendix~\ref{ssec:opportunity_policy_appendix} exposes a
mean per \emph{type}, whereas the construction needs one Poisson mean per
\emph{edge}, $\Gamma_{\kappa \kappa'}$, selected by the triggering parent.

We therefore state the result against $\widetilde{\mathcal{W}}$, the class
obtained from Definition~\ref{def:world} by three relaxations, with the execution
semantics of Appendix~\ref{app:problem} left unchanged: an arbitrary delay
density per edge, unbounded pending capacity, and parent-conditioned Poisson
creation with one mean per edge. Throughout, the mark vocabulary $\mathcal{V}$ and
the dependency graph are fixed and admitted by the finite structure set of
Definition~\ref{def:world}; the relaxations concern only the three components
just named. The containment is thus a statement about the scheduling semantics,
not about the finitely parameterized worlds the pretraining prior samples.
Restricting each $\gamma_{\kappa \kappa'}$ so that its normalization lies in the
delay vocabulary of Appendix~\ref{ssec:delay_law_appendix} removes the first
mismatch, but not the other two: a finite pending capacity assigns zero
probability to offspring counts above the cap, so except in degenerate cases such
as all-zero branching, capping generally yields an approximation rather than the
equality $\mathbb{P}_W = \mathbb{P}_\lambda$.

\begin{proposition}[Linear Hawkes is a structural world]
\label{prop:hawkes_containment}
Let $\lambda \in \mathcal{A}_+$ have finite branching masses
$\Gamma_{\kappa \kappa'} < \infty$ and a subcritical branching matrix
$\rho(\Gamma) < 1$. Let
$\mathcal{R} = \{\kappa : \Gamma_{\kappa \kappa'} = 0 \;\, \forall \kappa' \in
\mathcal{V}\}$ and $\mathcal{N} = \mathcal{V} \setminus \mathcal{R}$. Suppose
that
\begin{enumerate}[label=(\roman*),leftmargin=*]
  \item $\mathcal{R} \neq \varnothing$, and immigration is confined to root marks
    and active there, i.e.\ $\mu_\kappa > 0$ exactly for $\kappa \in \mathcal{R}$.
    Positivity on every root is needed because a source in
    Appendix~\ref{app:problem} always holds one pending opportunity, so a root
    with $\mu_r = 0$ has no admissible source; a nonempty root set is needed
    because otherwise the construction has no source at all and the queue never
    fills, which the infinite-event convention of Appendix~\ref{app:problem}
    excludes. This rules out, for instance, a purely self-exciting single mark
    with zero background; and
  \item the excitation graph
    $G_\Gamma = (\mathcal{V}, \mathcal{E}_\Gamma)$ with
    $\mathcal{E}_\Gamma = \{(\kappa', \kappa) \in \mathcal{V} \times \mathcal{N}
    : \Gamma_{\kappa \kappa'} > 0\}$ is acyclic once its self-loops are removed.
\end{enumerate}
Then there exists $W \in \widetilde{\mathcal{W}}$, with randomized opportunity
policies, such that $\mathbb{P}_W = \mathbb{P}_\lambda$.
\end{proposition}

\begin{proof}
We construct $W$ componentwise and then apply the cluster representation.

\emph{Graph.} Set $(\kappa', \kappa) \in \mathcal{E}$ if and only if
$\Gamma_{\kappa \kappa'} > 0$. Edges are defined by positive branching mass
rather than by $\gamma_{\kappa \kappa'} \not\equiv 0$, excluding kernels nonzero
only on a Lebesgue-null set. Such a kernel has $\Gamma_{\kappa \kappa'} = 0$,
contributes nothing to $\lambda$, and must not induce an edge because the
normalization below would otherwise divide by zero. With this convention
$\mathcal{P}_\kappa = \emptyset$ exactly when $\kappa$ receives no excitation, so
the graph-theoretic root set in Appendix~\ref{app:problem} coincides with the
$\mathcal{R}$ in the proposition.

\emph{Sources.} For each $r \in \mathcal{R}$, let $B_r$ be a homogeneous Poisson
process of rate $\mu_r > 0$, which is a stationary renewal source in the sense of
Appendix~\ref{app:problem} and so always holds one pending opportunity. Pending
capacities are unbounded, which is the unbounded-capacity relaxation defining
$\widetilde{\mathcal{W}}$, needed because the offspring counts below are
unbounded. The per-edge Poisson means used below likewise invoke the
parent-conditioned-creation relaxation.

\emph{State encoders.} For each $\kappa$, let $S_\kappa \equiv e_\kappa$ be a
constant map to a fixed vector distinct for each mark. These encoders carry no
history but remain mutually distinguishable, allowing the delay law below to
depend on the identity of the triggering parent.

\emph{Policies and delays.} For $\kappa \in \mathcal{N}$ and each parent
$\kappa' \in \mathcal{P}_\kappa$, let $\Pi_\kappa$ respond to a $\kappa'$-event
at time $t$ by inserting
$N_{\kappa \kappa'} \sim \mathrm{Poisson}(\Gamma_{\kappa \kappa'})$ new
opportunities of mark $\kappa$ and deleting none. This policy is a
\emph{randomized} queue-update operator: the relation
$\mathcal{O}^+ = \Pi_\kappa(\mathcal{O}^-, z_{\kappa \leftarrow \kappa'}(t))$ in
Appendix~\ref{app:problem} permits $\Pi_\kappa$ to be read as a Markov kernel
from $(\mathcal{O}^-, z)$ to queue states, with randomization independent of
everything else conditional on $z$. Each inserted opportunity independently draws
its delay from the normalized kernel
$f_{\kappa \kappa'}(u) = \gamma_{\kappa \kappa'}(u) / \Gamma_{\kappa \kappa'}$,
which is well defined because $\Gamma_{\kappa \kappa'} > 0$ on every edge. This
invokes the arbitrary-delay-density relaxation defining
$\widetilde{\mathcal{W}}$: for arbitrary $\gamma_{\kappa \kappa'}$ the density
$f_{\kappa \kappa'}$ need not lie in the delay vocabulary of
Appendix~\ref{ssec:delay_law_appendix}. The
latent response
$z_{\kappa \leftarrow \kappa'}(t) = \phi_\kappa(s_\kappa(t),
\mathbf{s}_{\mathcal{P}_\kappa}(t), s_{\kappa'}(t))$ identifies $\kappa'$ through
its third argument because the constant encoders are distinct. Consequently
$\Pi_\kappa$ and $F_\kappa$ may depend on $\kappa'$ as required.

\emph{Conclusion.} The resulting events are the superposition of independent
immigrant clusters. An event of mark $\kappa'$ at time $t$ produces
$\mathrm{Poisson}(\Gamma_{\kappa \kappa'})$ offspring of mark $\kappa$ at
displacements drawn i.i.d.\ from $f_{\kappa \kappa'}$, recursively and
independently across parents. By the cluster (immigration--birth) representation
of multivariate linear Hawkes processes \citep{adamopoulos1975some}, this
superposition has law $\mathbb{P}_\lambda$. The condition $\rho(\Gamma) < 1$
makes every cluster a.s.\ finite with finite mean size, so the superposition is
well defined. Hence $\mathbb{P}_W = \mathbb{P}_\lambda$.
\end{proof}

\begin{corollary}[Containment of laws]
\label{cor:containment}
Let $\mathcal{A}_+^{\mathrm{root}}$ denote the subfamily of $\mathcal{A}_+$
satisfying the hypotheses of Proposition~\ref{prop:hawkes_containment}. Then
\begin{equation}
  \{\mathbb{P}_\lambda : \lambda \in \mathcal{A}_+^{\mathrm{root}}\}
  \;\subseteq\;
  \{\mathbb{P}_W : W \in \widetilde{\mathcal{W}}\} .
  \label{eq:containment}
\end{equation}
\end{corollary}

We do not determine whether the inclusion in \eqref{eq:containment} is strict,
and we do not pursue a separation from the full family $\mathcal{A}_+$, nor from
$\mathcal{A}_\pm$.

\begin{remark}[On the immigration and acyclicity restrictions]
\label{rem:restriction}
Hypothesis (i) follows from the rule for structural worlds in
Appendix~\ref{app:problem} that source processes attach only to parentless types:
the tuple contains $\{B_r\}_{r \in \mathcal{R}}$, so a mark with parents cannot
also carry a background, whereas a general member of $\mathcal{A}_+$ may have
$\mu_\kappa > 0$ for every mark. Hypothesis (ii) matches the same
specification, which requires dependency graphs to be acyclic once self-loops are
removed; the cluster representation itself needs only $\rho(\Gamma) < 1$, which
gives almost surely finite clusters of finite mean size whether or not the
excitation graph has cycles. Removing either restriction is therefore not a
reparameterization but an extension of Definition~\ref{def:world}: one would have
to admit source processes on non-root marks and cyclic dependency graphs. We
leave that to future work. The Poisson cluster construction relies on
non-negative kernels throughout and does not extend directly to inhibitory
kernels.
\end{remark}

\section{Experimental Details}
\label{app:experimental_details}

This appendix provides the complete task definitions, metrics, dataset descriptions, baseline adaptations, experimental limitations, and ablation specifications for the experiments summarized in Section~\ref{sec:experiments}.

\subsection{Datasets}
\label{subsec:datasets}
We evaluate \efm on two groups of datasets: standard real-world temporal point process benchmarks; and controlled synthetic processes.

\paragraph{Real-world benchmarks.}
We use five event-sequence datasets in the standardized form provided by the EasyTPP benchmark \citep{xue2024easytpp}, which fixes preprocessing and train/validation/test splits for cross-model comparability:
\begin{itemize}
  \item \textbf{Retweet}: retweet cascades, with marks indicating small, medium, or large-influence users ($K = 3$).
  \item \textbf{Taxi}: New York City taxi trips, with marks given by the Cartesian product of pickup/drop-off borough and action ($K = 10$).
  \item \textbf{Taobao}: user click behavior on an e-commerce platform, with marks given by item category ($K = 17$).
  \item \textbf{StackOverflow}: user badge awards over a two-year period, with marks given by badge type ($K = 22$).
  \item \textbf{Amazon}: user product-review sequences, with marks given by product category ($K = 16$).
\end{itemize}
These span $K=3$ (Retweet) through $K=22$ (StackOverflow) and cover social, mobility, e-commerce, and online-community domains.

\paragraph{Synthetic processes.}

To evaluate \efm under known ground-truth generative processes, we construct a suite of structured synthetic scenarios. Each scenario isolates a single event dynamic that is easily identifiable to a human, so that success or failure on it can be attributed to a specific in-context capability. The scenarios are grouped by the nature of their dynamics.

\emph{Deterministic scenarios.} In these processes the target pattern has no intrinsic randomness, so a model that identifies it can predict the next event exactly.
\begin{itemize}
  \item \textbf{Event Cycle (Markov)}: each sequence samples a random cyclic order over four event types, a random initial type, and one fixed outgoing delay per type from $[0,5)$. After these parameters are sampled, both the next type and its time are deterministic.
  \item \textbf{Overlapping Cycles}: two deterministic three-type cycles with disjoint type sets, giving six event types in total, run concurrently. Each cycle independently samples its order, initial type, and type-specific delays from $[0,5)$; the second cycle also samples an initial offset from $[0,5)$. Their events are merged in time, requiring the model to separate the two superimposed cycles.
  \item \textbf{Counting Cycle}: each sequence repeats a two-type cycle containing $D$ consecutive weekday events followed by $W$ consecutive weekend events, where $D$ is sampled uniformly from $\{3,\ldots,7\}$ and $W$ from $\{1,2,3\}$. The starting position is sampled uniformly within the cycle and every inter-arrival time is one. Tests counting over longer horizons.
\end{itemize}

\emph{Stochastic scenarios.} These processes are random but governed by a single recognizable mechanism, so the model should recover the correct predictive distribution rather than an exact answer.
\begin{itemize}
  \item \textbf{Event Bursts}: three independent same-type Hawkes components are superimposed. Each type has a Poisson immigrant stream, and every event recursively produces a Poisson number of same-type offspring at exponentially distributed delays. The branching ratio and decay timescale vary by type, with one fast, one medium, and one slow timescale in each sequence. Tests in-context estimation of self-excitation strength and timescale.
  \item \textbf{Type-Specific Seasonality}: three independent event types follow periodic inhomogeneous Poisson processes with squared raised-cosine intensities. Each type has a small constant floor and a dominant seasonal component, a distinct short, medium, or long period, and a random phase. The streams interleave according to their time-varying intensities, so the model must associate each type with its season and infer which type is likely next.
\end{itemize}

\emph{Mixed scenarios.} These combine stochastic triggers with deterministic or structured consequences, mimicking recognizable real-world workflows.
\begin{itemize}
  \item \textbf{Stochastic Request--Response}: requests arrive as a homogeneous Poisson process and independently take one of two equally likely request types. Every request produces exactly one shared response type after a deterministic request-type-specific delay; each sequence randomly assigns one short delay from $[0.5,1.0)$ and one long delay from $[1.5,2.5)$ to the two request types. Requests and pending responses may overlap, so the model must infer both the trigger relation and its type-conditioned timing.
  \item \textbf{Shipment Deliveries}: shipment orders have Rayleigh-distributed inter-arrival times and each initiates the ordered chain confirmation, shipped, and delivered. The sequence samples characteristic stage delays relative to its mean order gap, while every stage occurrence receives independent multiplicative jitter from $[0.8,1.2)$. Multiple shipments can overlap, requiring the model to track several in-flight workflows.
\end{itemize}

\paragraph{Out-of-distribution design.} All seven scenarios use purpose-built generators rather than EventSS samples and are intentionally out of distribution, even when their mechanisms resemble parts of the prior. The distinction is strongest for the deterministic scenarios. EventSS assigns zero probability to fully deterministic worlds, although individual delays can be deterministic. Its Markov worlds sample successors from stochastic transition distributions, whereas Event Cycle follows an exact cycle after its parameters are drawn. EventSS stateful policies condition on at most three recent events per mark, whereas Counting Cycle contains same-type runs of up to seven events. Overlapping Cycles likewise superimposes two exact deterministic cycles, a construction not sampled during training.

\paragraph{Fundamental pattern understanding and composition.} The targeted suite is designed to expose whether a frozen model can infer fundamental event patterns directly from context: cyclic order, type-conditioned timing, concurrent periodic streams, run-length counting, self-excitation, periodic intensities, and typed trigger--response delays. The deterministic and stochastic scenarios isolate these mechanisms so that success can be attributed to recognizing a specific local event law. The mixed scenarios then compose stochastic arrivals with structured consequences: Request--Response combines Poisson triggers with type-conditioned delayed responses, while Shipment Deliveries combines Rayleigh arrivals with jittered multi-stage chains and overlapping workflows. Success on both levels tests whether the model can identify unfamiliar event patterns in context and compose multiple patterns into more complex systems that mimic real-world event processes.

\begin{table}[t]
\centering
\caption{Real-world datasets used in our experiments. $K$ is the number of event types (marks); sequence and event counts are computed from the EasyTPP test splits hosted on Hugging Face.}
\label{tab:datasets}
\begin{tabular}{@{}llrrr@{}}
\toprule
\textbf{Dataset} & \textbf{Domain} & \textbf{$K$} & \textbf{\# Sequences} & \textbf{\# Events} \\
\midrule
Retweet       & Social         & 3  & 2,000 & 218,465 \\
Taxi          & Mobility       & 10 & 400   & 14,820 \\
Taobao        & E-commerce     & 17 & 500   & 28,455 \\
StackOverflow & Q\&A badges    & 22 & 401   & 26,518 \\
Amazon        & Reviews        & 16 & 1,851 & 84,048 \\
\bottomrule
\end{tabular}
\end{table}

\subsection{Evaluation Procedure}
\label{subsec:eval_procedure}

We evaluate \efm on two prediction tasks, both conditioned on the observed history $\mathcal{H}_t$ at a forecast origin $t$: a next-event prediction task, which is scored at every eligible event position; and long-horizon task, which predicts the final eight events of each sequence from a single earlier origin.

\subsubsection{Next-event prediction}
\label{subsubsec:task_nextevent}
For a sequence of $N$ events, we use every origin $t=\tau_i$ for $i\in\{2,\ldots,N-1\}$. Thus, every history contains at least two observed events and every origin has a true next-event target. Given the history $\mathcal{H}_t$, \efm predicts the next event from the model distribution $h_{\text{EFM}}(\tau, \kappa \mid \mathcal{H}_t)$, consistent with the joint-law factorization in \eqref{eq:next_event_factorization},
\begin{equation}
  \widehat{(\tau, \kappa)}_{n_t+1} \sim h_{\text{EFM}}(\tau, \kappa \mid \mathcal{H}_t).
  \label{eq:task_nextevent}
\end{equation}
We report point-estimate metrics and distributional metrics, scored against the true next event $(\tau, \kappa)_{n_t+1}$.

\emph{Point-estimate metrics.} Both time metrics use the marginal predictive median:
\begin{itemize}
  \item \textbf{MAE}: mean absolute error between the true time $\tau_{n_t+1}$ and the median of the marginal time distribution.
  \item \textbf{RMSE}: root mean squared error between the true time $\tau_{n_t+1}$ and the same median. Although the mean is optimal for squared error, recovering it from finite quantiles requires tail assumptions. We use the median as a simpler approximation.
  \item \textbf{Accuracy}: $\mathbf{1}[\hat\kappa_{n_t+1} = \kappa_{n_t+1}]$, the predicted type against $\kappa_{n_t+1}$, regardless of time.
\end{itemize}

\emph{Distributional metrics.} We evaluate the two marginals of $h_{\text{EFM}}$ separately: the \emph{time} marginal density $f_{\text{EFM}}$ (ignoring type) and the \emph{type} marginal mass $p_{\text{EFM}}$ (ignoring time),
\begin{equation}
  f_{\text{EFM}}(\tau \mid \mathcal{H}_t) = \sum_{\kappa} h_{\text{EFM}}(\tau, \kappa \mid \mathcal{H}_t),
  \qquad
  p_{\text{EFM}}(\kappa \mid \mathcal{H}_t) = \int_t^{\infty} h_{\text{EFM}}(\tau, \kappa \mid \mathcal{H}_t)\, \mathrm{d}\tau,
  \label{eq:marginals}
\end{equation}
The corresponding marginal time CDF is
\begin{equation}
  F_{\mathrm{EFM}}(z\mid\mathcal H_t)
  =
  \sum_{k\in\mathcal K_{n_t}}
  p_{\mathrm{EFM}}(k\mid\mathcal H_t)
  F_{\tau\mid k,\mathcal H_t}(z).
  \label{eq:time_marginal_cdf}
\end{equation}
All quantile-based forecasts are evaluated on the common grid $\mathcal A=\{0.1,0.2,\ldots,0.9\}$; point-only baselines are represented by the corresponding point-mass distribution on this grid. All methods are scored with the same nine-level estimator; FIM-PP's quantiles are empirical quantiles of 100 Monte Carlo samples, and for point forecasts the estimator equals the absolute error.
We score each marginal against the true event:
\begin{itemize}
  \item \textbf{CRPS}: continuous ranked probability score~\citep{gneiting2007strictly} of the marginal time CDF $F_{\mathrm{EFM}}$ against $\tau_{n_t+1}$,
    \begin{equation}
      \mathrm{CRPS}(F_{\mathrm{EFM}},\tau_{n_t+1})
      =
      \int_{-\infty}^{\infty}
      \left(
        F_{\mathrm{EFM}}(z\mid\mathcal H_t)
        -
        \mathbf{1}[z\geq\tau_{n_t+1}]
      \right)^2
      \mathrm dz.
      \label{eq:time_crps}
    \end{equation}
  \item \textbf{Brier}: Brier score of the type marginal $p_{\text{EFM}}$ against $\kappa_{n_t+1}$,
    \begin{equation}
      \mathrm{Brier} = \sum_{\kappa'=1}^{K}
        \big(p_{\text{EFM}}(\kappa' \mid \mathcal{H}_t) - \mathbf{1}[\kappa' = \kappa_{n_t+1}]\big)^2 .
      \label{eq:type_metrics}
    \end{equation}
\end{itemize}
Table~\ref{tab:main_results} evaluates the CRPS of \eqref{eq:time_crps} through its quantile representation, $2\int_0^1\rho_\alpha\big(\tau_{n_t+1}-F^{-1}_{\mathrm{EFM}}(\alpha)\big)\,\mathrm d\alpha$, approximated on the grid $\mathcal A$ by $\frac{2}{9}\sum_{\alpha\in\mathcal A}\rho_\alpha\big(\tau_{n_t+1}-\widehat Q_\alpha\big)$, where $\widehat Q_\alpha$ are the marginal quantiles and $\rho_\alpha(e)=e(\alpha-\mathbf 1\{e<0\})$ is the pinball loss. Appendix~\ref{app:calibration} also reports the exact integral for \efm.
CRPS and the Brier score are proper scoring rules for the time and mark marginals, respectively; MAE, RMSE, and accuracy evaluate metric-specific point summaries.

\subsubsection{Long-horizon prediction}
\label{subsubsec:task_longhorizon}
For each sequence, the final eight ground-truth events form the forecast target. We set the origin to the event immediately preceding them, $t=\tau_{N-8}$, and condition on $\mathcal{H}_t=\{(\tau_i,\kappa_i)\}_{i=1}^{N-8}$. The true continuation and predicted forecast are
\begin{equation}
  S = \{(\tau_i,\kappa_i)\}_{i=N-7}^{N},
  \qquad
  \hat S = \{\widehat{(\tau,\kappa)}_j\}_{j=1}^{8}.
  \label{eq:task_longhorizon}
\end{equation}
The forecast is generated \emph{autoregressively}: starting from $\hat{\mathcal{H}}=\mathcal{H}_t$, each model produces its next event, appends that prediction to the running history, and repeats this procedure exactly eight times. Metrics:
\begin{itemize}
  \item \textbf{OTD}: optimal transport distance \citep{mei2019imputing} between $\hat S$ and the true eight-event continuation $S$. This edit-style distance aligns same-type events (charging their time difference) and charges fixed costs $C_{\mathrm{ins}}$ and $C_{\mathrm{del}}$ for each unmatched predicted and true event, respectively, penalizing errors in timing and type jointly.
  \item \textbf{Per-type count RMSE}: RMSE over the per-type event counts in the predicted and true eight-event continuations \citep{xue2022hypro, berghaus2026fimpp}, measuring whether the model recovers the correct mark mix.
\end{itemize}

\subsection{Synthetic Evaluation Protocols}
\label{subsec:synthetic_eval_protocols}

\subsubsection{In-distribution sequence reconstruction}

\paragraph{Sampling protocol.}
We draw held-out sequences from the same EventSS training mixture used to pretrain the
reference model, using structural/Markov modes 0.50/0.50 and the graph, source, state,
policy, and eight-family delay priors in Appendix~\ref{app:ses_details}. Each sequence contains $64$
events; we generate $1000$ evaluation sequences, re-based so the first event occurs at time
zero. Sequences are scored by the identical evaluation pipeline used for the real-data
benchmarks. The results are reported in Appendix~\ref{app:synthetic_evaluation}.

\paragraph{Reconstruction and scoring.}
For next-event reconstruction, each valid interior origin yields one held-out target,
giving $7{,}750$ next-event predictions across the $1000$ sequences; we report type
accuracy, time RMSE, CRPS, and mark Brier. For multi-event
reconstruction, the model observes the prefix through event $N-8$ and autoregressively
predicts the final eight events, appending each prediction before the next step; we score
the rollout by sequence-level OTD and per-type count RMSE. Each entry reports the point
estimate and its 95\% sequence-bootstrap confidence interval.

\subsubsection{Synthetic distribution shifts}

\paragraph{In-distribution reference.}
The reference point is the in-distribution dataset described above, comprising $1000$
sequences of $64$ events from the EventFM training mixture.
Each lever perturbs a single generative factor while all other settings, the frozen model,
and the evaluator are held fixed.

\paragraph{Levers and sweep levels.}
\begin{itemize}
  \item \emph{Event-type cardinality.} Increase the number of event types that exist in
    each world. Because a $64$-event sequence realizes only about five distinct types under
    the training prior, we control cardinality directly by replacing the active-mark-count prior and fixing
    the world to contain exactly $K$ event types, sweeping $K\in\{7,8,10\}$
    ($1.3\times/1.6\times/2\times$ the in-distribution realized mark count).
  \item \emph{Temporal scale.} Multiply all inter-event times by $a\in\{0.01,0.1,10,100\}$.
  \item \emph{Unseen delay laws.} Force every delay to a family absent from pretraining---
    Pareto and log-logistic (heavy, polynomial tails) and triangular (bounded)---plus a
    mixed dataset drawing one family per sequence.
  \item \emph{Unseen mechanism compositions.} Enrich the creation-policy mixture toward an
    excitation and a many-to-one regime.
\end{itemize}

\paragraph{Baselines and metrics.}
Every dataset comprises $1000$ sequences of $64$ events. The datasets
are held-out from pretraining and generated by an EventSS variant that modifies
only the perturbed factor, leaving the trained simulator otherwise unchanged. We
evaluate the frozen \efm against the mean/mode and last zero-shot predictors, measuring
type accuracy, time RMSE, CRPS, mark Brier, sequence-level OTD, and per-type count RMSE.
The results are reported in Appendix~\ref{app:synthetic_evaluation}.

\subsubsection{Targeted scenarios}

\paragraph{Generators and datasets.} Each of the seven targeted scenarios
defined above (three deterministic, two stochastic, two mixed) is realized as
a test-only benchmark of $512$ sequences of $128$ events each, exported in the
EasyTPP event-sequence format and scored by the identical evaluation pipeline
used for the real-data benchmarks. Scenario parameters---cycle orders, periods,
stage delays, and decay timescales---are resampled per sequence, so
the governing pattern must be inferred in context rather than memorized.

\paragraph{Forecast origins and rollout.} We apply two protocols to the same
sequences. For next-event prediction, every interior origin $i\in\{2,\dots,N-1\}$
yields one teacher-forced target, giving $126$ targets per sequence and $64{,}512$
in total per scenario. For long-horizon prediction, the model observes the prefix
through event $N-8$ and autoregressively predicts the final eight events,
appending each predicted event before the next step; event types are sampled
at temperature $1.0$, times are taken at the predictive median, and the rollout
is scored with an OTD cost of $0.25$.

\paragraph{Models and baselines.} All methods are evaluated zero-shot with
frozen weights. \efm uses last-$5$ checkpoint averaging. We compare against the baselines described in
\S\ref{subsec:baselines}: the mean/mode and last-event heuristics, FIM-PP, EVIL
(synthetic variant), and an LLM (Qwen3.5-9B) prompted with the event
history.

\paragraph{Metrics and aggregation.} We score the targeted scenarios with a
subset of the metrics defined for the real datasets in
\S\ref{subsec:eval_procedure}: type accuracy, time RMSE, Brier score, and CRPS for next-event
prediction, and the eight-event autoregressive OTD for long-horizon prediction.
Per-scenario results are reported in Table~\ref{tab:synthetic_dataset_results},
and the main results table (Table~\ref{tab:main_results}) summarizes each
group (deterministic, stochastic, and mixed) by its type accuracy and CRPS.
Type accuracy is averaged unweighted across the scenarios in a group, whereas
CRPS is first normalized by each scenario's mean inter-arrival time before
averaging, so the group summary is not dominated by scenarios with larger time scales.

\subsection{Baselines}
\label{subsec:baselines}
We call a method \emph{zero-shot} if, at each forecast origin $t=\tau_i$, it uses only the history through event $i$ to predict event $i+1$.
We call a method \emph{few-shot} if, instead, it also receives other sequences from the target dataset as in-context examples, but still does not update its weights.
Like \efm, every baseline is evaluated zero-shot. 

To our knowledge, no prior dedicated zero-shot event forecasting model exists. We therefore compare against naive predictors and zero-shot adaptations of foundation models designed for other data formats or inference regimes:
\begin{itemize}
  \item \textbf{Mean/mode}: predicts the mean inter-event time and the most-common event type in $\mathcal{H}_t$.
  \item \textbf{Last}: predicts the last inter-event time and the last event type in $\mathcal{H}_t$.
  \item \textbf{LLM (Qwen3.5-9B)}: prompts a pretrained language model with the observed event history and asks it to emit the next event time and type, with no fine-tuning.
  \item \textbf{FIM-PP (zs)} \citep{berghaus2026fimpp}: adapts a model designed for few-shot foundation inference on temporal point processes. FIM-PP normally receives target-domain training sequences as context. For zero-shot evaluation, we instead provide only the partially observed test sequence $\mathcal{H}_t$ as both query and context.
  \item \textbf{EVIL (zs)} \citep{berghaus2026evil}: adapts an in-context program-synthesis model designed to infer event dynamics from target-domain training sequences. For zero-shot evaluation, we provide only the partially observed test sequence $\mathcal{H}_t$ in place of those training sequences. The variant created from synthetic data is used.
\end{itemize}
For the long-horizon task, every baseline uses the same recursive procedure: its predicted event is appended to its own history before the next prediction, and this is repeated for eight steps.

\subsection{Experimental Limitations}
\label{subsec:experimental_limitations}

\paragraph{Benchmark coverage.}
Widely available MTPP datasets are limited, and the five real-world benchmarks used here do not cover the full range of event sequences for which forecasting may be relevant. Their test sequences are also relatively short, averaging approximately 37--109 events per sequence from the counts in Table~\ref{tab:datasets}. Some datasets provide little separation on individual metrics; for example, Taobao CRPS ranges only from $0.042$ to $0.067$ across the zero-shot methods in Table~\ref{tab:main_results}, making small differences difficult to interpret.

\paragraph{Baseline coverage and adaptation.}
There is also a lack of dedicated zero-shot event-sequence forecasting models in the literature, so we include naive baselines that remain competitive on several datasets and metrics. FIM-PP and EVIL were introduced for few-shot inference, where separate target-domain training sequences provide context. To evaluate them zero-shot, we coarsely adapt each method by using only the observed history of the query sequence as its context. Appendix~\ref{app:fewshot_baselines} evaluates both models in their native few-shot setting for reference.

\paragraph{Configuration coverage.}
We do not exhaustively study EventFM and EventSS configurations. The reported analyses vary a limited set of important architecture, training, and prior settings one at a time; they do not cover all settings, interactions, or random initializations. The sensitivity results in Appendix~\ref{subsubsec:ses_ablations} and Table~\ref{tab:training_sensitivity} therefore support local robustness around the reported configuration rather than global insensitivity to design choices.

\subsection{EventFM and EventSS Ablations}
\label{subsec:ablation_models}
The following sections define and evaluate the EventFM and EventSS ablations.

\subsubsection{EventFM Ablations}
\label{subsubsec:architecture_ablations}
Table~\ref{tab:arch_ablations} compares the final \efm{} reference with three ablations.
\emph{No context/position} removes $e_i^{\mathrm{context}}$ and
$e_i^{\mathrm{position}}$ from $X_i$. \emph{Concatenated feature streams} embeds each feature
stream separately and concatenates the resulting embeddings into one event representation before
the backbone, replacing feature attention. \emph{No feature attention} preserves the separate
stream embeddings but disables their feature-axis interaction.

\begin{enumerate}[leftmargin=*]
  \item \textbf{Context and position provide a useful representation for mark prediction.}
  Removing them lowers accuracy on Taxi from $0.855$ to $0.814$ and Taobao from $0.596$ to
  $0.553$, while deterministic, stochastic, and mixed synthetic accuracy fall from $0.801$,
  $0.515$, and $0.687$ to $0.521$, $0.443$, and $0.530$. CRPS changes little on the real datasets
  and stochastic scenarios, but worsens from $0.145$ to $0.246$ on deterministic scenarios and
  from $0.525$ to $0.621$ on mixed scenarios. Context and position therefore supply
  sequence-relative cues that are broadly useful for learning type structure and selectively
  useful for modeling structured timing distributions.

  \item \textbf{Event time and type must be interpreted jointly.} Disabling feature attention
  without otherwise combining the streams lowers Taxi accuracy to $0.269$ and deterministic and
  mixed accuracy to $0.291$ and $0.293$. Taxi Brier score rises from $0.263$ to $0.640$, and
  deterministic Brier score from $0.277$ to $0.678$, even though real-data time RMSE changes much
  less. Keeping the streams isolated can preserve coarse timing accuracy while losing the
  dependencies needed to predict and calibrate event types.

  \item \textbf{Combining the streams is essential, but attention is not the only mechanism.}
  Concatenation attains mean real accuracy $0.553$ versus $0.555$ for \efm{} and deterministic
  accuracy $0.802$ versus $0.801$. This recovery shows that the main requirement is an integrated
  event representation from which the model can learn time--type dependencies. Feature attention
  remains preferable because it lowers deterministic Brier score from $0.349$ to $0.277$ and OTD
  from $8.289$ to $5.902$, permits adaptive stream weighting, and keeps the backbone independent
  of the number and representation size of the input features.
\end{enumerate}

\providecommand{\archvalue}[1]{#1}
\providecommand{\archbest}[1]{\textbf{#1}}
\providecommand{\archsecond}[1]{\underline{#1}}
\begin{table}[p]
\centering
\caption{EventFM ablations on the five EasyTPP datasets and grouped synthetic scenarios, evaluated zero-shot. The \efm{} row uses the final reference reported in Table~\ref{tab:main_results}; each ablation changes one EventFM component. Synthetic accuracy, Brier score, and per-type count RMSE are averaged within each length-128 scenario group; RMSE, CRPS, and OTD are normalized by scenario mean inter-arrival time before averaging. The last two metric blocks are the eight-event autoregressive rollout. Best results are bold and second-best results are underlined.}
\label{tab:arch_ablations}
\small
\setlength{\tabcolsep}{0pt}
\begin{tabular*}{\textwidth}{@{\extracolsep{\fill}}l ccccc ccc@{}}
\toprule
& \multicolumn{5}{c}{\textbf{Real}} & \multicolumn{3}{c}{\textbf{Synthetic}} \\
\cmidrule(lr){2-6} \cmidrule(lr){7-9}
\textbf{EventFM variant} & \textbf{Retweet} & \textbf{Taxi} & \textbf{Taobao} & \textbf{StackOv.} & \textbf{Amazon} & \textbf{Det.} & \textbf{Stoch.} & \textbf{Mixed} \\
\midrule
\multicolumn{9}{c}{\emph{Type accuracy} $\uparrow$} \\
\midrule
\efm & \archsecond{0.592} & \archbest{0.855} & \archsecond{0.596} & \archvalue{0.414} & \archvalue{0.319} & \archsecond{0.801} & \archsecond{0.515} & \archbest{0.687} \\
No context/position & \archvalue{0.584} & \archvalue{0.814} & \archvalue{0.553} & \archsecond{0.415} & \archvalue{0.320} & \archvalue{0.521} & \archvalue{0.443} & \archvalue{0.530} \\
Concatenated feature streams & \archbest{0.592} & \archsecond{0.844} & \archbest{0.597} & \archvalue{0.413} & \archsecond{0.320} & \archbest{0.802} & \archbest{0.523} & \archsecond{0.673} \\
No feature attention & \archvalue{0.588} & \archvalue{0.269} & \archvalue{0.518} & \archbest{0.426} & \archbest{0.329} & \archvalue{0.291} & \archvalue{0.384} & \archvalue{0.293} \\
\midrule
\multicolumn{9}{c}{\emph{Time RMSE} $\downarrow$} \\
\midrule
\efm & \archbest{16.1k} & \archsecond{0.315} & \archsecond{0.131} & \archvalue{1.136} & \archvalue{0.370} & \archbest{0.284} & \archvalue{1.528} & \archbest{1.257} \\
No context/position & \archvalue{16.2k} & \archbest{0.314} & \archbest{0.131} & \archsecond{1.132} & \archsecond{0.367} & \archvalue{0.453} & \archsecond{1.527} & \archvalue{1.416} \\
Concatenated feature streams & \archsecond{16.1k} & \archvalue{0.316} & \archvalue{0.131} & \archbest{1.127} & \archbest{0.365} & \archsecond{0.316} & \archbest{1.525} & \archsecond{1.308} \\
No feature attention & \archvalue{16.4k} & \archvalue{0.317} & \archvalue{0.131} & \archvalue{1.148} & \archvalue{0.370} & \archvalue{0.456} & \archvalue{1.552} & \archvalue{1.440} \\
\midrule
\multicolumn{9}{c}{\emph{Brier score} $\downarrow$} \\
\midrule
\efm & \archsecond{0.510} & \archbest{0.263} & \archsecond{0.560} & \archsecond{0.759} & \archsecond{0.840} & \archbest{0.277} & \archsecond{0.610} & \archbest{0.438} \\
No context/position & \archvalue{0.517} & \archvalue{0.464} & \archvalue{0.606} & \archvalue{0.759} & \archvalue{0.842} & \archvalue{0.656} & \archvalue{0.642} & \archvalue{0.633} \\
Concatenated feature streams & \archvalue{0.512} & \archsecond{0.275} & \archbest{0.560} & \archvalue{0.760} & \archvalue{0.841} & \archsecond{0.349} & \archbest{0.607} & \archsecond{0.478} \\
No feature attention & \archbest{0.508} & \archvalue{0.640} & \archvalue{0.637} & \archbest{0.751} & \archbest{0.830} & \archvalue{0.678} & \archvalue{0.673} & \archvalue{0.712} \\
\midrule
\multicolumn{9}{c}{\emph{CRPS} $\downarrow$} \\
\midrule
\efm & \archsecond{2.2k} & \archvalue{0.137} & \archvalue{0.042} & \archvalue{0.556} & \archvalue{0.225} & \archbest{0.145} & \archvalue{0.701} & \archbest{0.525} \\
No context/position & \archvalue{2.2k} & \archbest{0.135} & \archsecond{0.042} & \archsecond{0.554} & \archsecond{0.224} & \archvalue{0.246} & \archsecond{0.698} & \archvalue{0.621} \\
Concatenated feature streams & \archbest{2.2k} & \archsecond{0.136} & \archbest{0.042} & \archvalue{0.555} & \archvalue{0.231} & \archsecond{0.166} & \archvalue{0.699} & \archsecond{0.554} \\
No feature attention & \archvalue{2.3k} & \archvalue{0.137} & \archvalue{0.042} & \archbest{0.553} & \archbest{0.200} & \archvalue{0.256} & \archbest{0.695} & \archvalue{0.656} \\
\midrule
\multicolumn{9}{c}{\emph{OTD} $\downarrow$} \\
\midrule
\efm & \archvalue{421.9k} & \archsecond{4.259} & \archbest{1.086} & \archvalue{21.213} & \archvalue{11.005} & \archbest{5.902} & \archvalue{21.602} & \archbest{16.097} \\
No context/position & \archbest{416.2k} & \archvalue{4.590} & \archsecond{1.095} & \archvalue{21.095} & \archsecond{10.951} & \archvalue{13.582} & \archbest{21.091} & \archvalue{18.370} \\
Concatenated feature streams & \archvalue{427.3k} & \archbest{4.226} & \archvalue{1.100} & \archsecond{21.059} & \archbest{10.941} & \archsecond{8.289} & \archvalue{21.732} & \archsecond{16.660} \\
No feature attention & \archsecond{420.8k} & \archvalue{4.663} & \archvalue{1.109} & \archbest{21.046} & \archvalue{11.277} & \archvalue{14.079} & \archsecond{21.340} & \archvalue{20.379} \\
\midrule
\multicolumn{9}{c}{\emph{Per-type count RMSE} $\downarrow$} \\
\midrule
\efm & \archvalue{1.742} & \archsecond{0.860} & \archvalue{1.857} & \archvalue{1.544} & \archvalue{1.527} & \archbest{0.488} & \archvalue{2.347} & \archbest{0.876} \\
No context/position & \archbest{1.620} & \archvalue{1.446} & \archsecond{1.854} & \archbest{1.533} & \archbest{1.509} & \archvalue{1.002} & \archsecond{2.161} & \archvalue{1.284} \\
Concatenated feature streams & \archvalue{1.803} & \archbest{0.832} & \archbest{1.840} & \archsecond{1.535} & \archsecond{1.517} & \archsecond{0.627} & \archvalue{2.386} & \archsecond{1.057} \\
No feature attention & \archsecond{1.626} & \archvalue{1.493} & \archvalue{1.866} & \archvalue{1.544} & \archvalue{1.562} & \archvalue{1.055} & \archbest{2.138} & \archvalue{1.317} \\
\bottomrule
\end{tabular*}
\end{table}

\subsubsection{EventSS Component Ablations}
\label{subsubsec:eventss_component_ablations}
Table~\ref{tab:eventss_component_ablations} evaluates replacement and component ablations of the
EventSS pretraining prior while holding the architecture, optimization, and evaluation fixed. Each
model is trained once from initialization, so we focus on broad changes rather than small
differences between individual entries.

\begin{enumerate}[leftmargin=*]
  \item \textbf{EventSS provides broad structural coverage.} The w/o EventSS control retains the
  complete \efm architecture but replaces EventSS with the additive intensity-kernel prior used by
  FIM-PP~\citep{berghaus2026fimpp}. Relative to this control, EventSS raises Taxi type accuracy
  from $0.182$ to $0.855$, deterministic synthetic accuracy from $0.286$ to $0.801$, and mixed
  synthetic accuracy from $0.283$ to $0.687$. It also lowers normalized CRPS from $0.361$ to
  $0.145$ on deterministic scenarios and from $0.672$ to $0.525$ on mixed scenarios. The control
  performs better on several StackOverflow next-event metrics, suggesting that its narrower prior
  can be better suited to a subset of event processes. Its sharp losses on Taxi and the structured
  synthetic scenarios nevertheless show that it does not transfer as broadly as EventSS. These
  results support using a broad prior with instance-level structure rather than relying only on
  additive type-intensity interactions.

  \item \textbf{The complete EventSS prior benefits from complementary structural and Markov
  pathways.} Its mean real type accuracy is $0.555$, compared with $0.530$ for structural-only
  pretraining and $0.537$ for Markov-only pretraining. The same pattern holds on deterministic
  synthetic scenarios ($0.801$ versus $0.763$ and $0.730$) and mixed scenarios ($0.687$ versus
  $0.632$ and $0.650$). Structural-only pretraining particularly degrades Taxi and Taobao accuracy
  and timing on Markov-style cycles, whereas Markov-only pretraining produces broader losses in
  type prediction on overlapping cycles and shipment workflows. These mechanism-aligned failures
  support retaining both pathways to cover qualitatively different event processes.

  \item \textbf{Multi-event state memory helps recover structured dependencies.} Restricting each
  state to one event leaves the real-data averages nearly unchanged but lowers deterministic
  synthetic accuracy from $0.801$ to $0.766$ and raises deterministic OTD from $5.902$ to $6.784$.
  The largest losses occur on overlapping and counting cycles, where forecasting requires
  distinguishing multiple active or recurring event relationships rather than reacting only to the
  latest event.

  \item \textbf{The remaining ablations have mixed effects, consistent with a robust prior.}
  Removing heavy-tailed delays or nonstationary root processes improves some entries while
  worsening others, providing limited evidence for either component on the evaluated tasks. We
  nevertheless retain both because the goal of EventSS is to define a broad prior over possible
  event processes, and these mechanisms introduce temporal behaviors that may be beneficial in
  settings not represented by the current benchmarks. Their mixed effects indicate robustness and
  redundancy in the prior rather than dependence on either component.
\end{enumerate}

\providecommand{\eventssvalue}[1]{#1}
\providecommand{\eventssbest}[1]{\textbf{#1}}
\providecommand{\eventsssecond}[1]{\underline{#1}}
\begin{table}[p]
\centering
\caption{EventSS component ablations on the five EasyTPP datasets and grouped synthetic scenarios, evaluated zero-shot. The w/o EventSS control replaces EventSS with an additive intensity-kernel prior; the remaining ablations remove one EventSS component. All models are retrained from initialization with non-prior settings fixed. Synthetic accuracy and Brier score are averaged within each length-128 scenario group; RMSE, CRPS, and OTD are normalized by scenario mean inter-arrival time before averaging. Best results are bold and second-best results are underlined.}
\label{tab:eventss_component_ablations}
\small
\setlength{\tabcolsep}{0pt}
\begin{tabular*}{\textwidth}{@{\extracolsep{\fill}}l ccccc ccc@{}}
\toprule
& \multicolumn{5}{c}{\textbf{Real}} & \multicolumn{3}{c}{\textbf{Synthetic}} \\
\cmidrule(lr){2-6} \cmidrule(lr){7-9}
\textbf{EventSS prior} & \textbf{Retweet} & \textbf{Taxi} & \textbf{Taobao} & \textbf{StackOv.} & \textbf{Amazon} & \textbf{Det.} & \textbf{Stoch.} & \textbf{Mixed} \\
\midrule
\multicolumn{9}{c}{\emph{Type accuracy} $\uparrow$} \\
\midrule
\efm & \eventssvalue{0.592} & \eventssvalue{0.855} & \eventssvalue{0.596} & \eventssvalue{0.414} & \eventssvalue{0.319} & \eventssvalue{0.801} & \eventssvalue{0.515} & \eventsssecond{0.687} \\
w/o EventSS & \eventssbest{0.594} & \eventssvalue{0.182} & \eventssbest{0.599} & \eventssbest{0.421} & \eventssbest{0.329} & \eventssvalue{0.286} & \eventssvalue{0.510} & \eventssvalue{0.283} \\
Structural only & \eventsssecond{0.593} & \eventssvalue{0.759} & \eventssvalue{0.555} & \eventsssecond{0.421} & \eventsssecond{0.323} & \eventssvalue{0.763} & \eventssvalue{0.502} & \eventssvalue{0.632} \\
Markov only & \eventssvalue{0.583} & \eventssvalue{0.845} & \eventssvalue{0.586} & \eventssvalue{0.381} & \eventssvalue{0.290} & \eventssvalue{0.730} & \eventssvalue{0.511} & \eventssvalue{0.650} \\
No heavy tails & \eventssvalue{0.591} & \eventsssecond{0.861} & \eventsssecond{0.597} & \eventssvalue{0.413} & \eventssvalue{0.321} & \eventsssecond{0.810} & \eventsssecond{0.518} & \eventssbest{0.694} \\
Stationary roots & \eventssvalue{0.584} & \eventssvalue{0.859} & \eventssvalue{0.596} & \eventssvalue{0.413} & \eventssvalue{0.318} & \eventssbest{0.823} & \eventssbest{0.520} & \eventssvalue{0.685} \\
1-event history & \eventssvalue{0.591} & \eventssbest{0.862} & \eventssvalue{0.594} & \eventssvalue{0.411} & \eventssvalue{0.320} & \eventssvalue{0.766} & \eventssvalue{0.514} & \eventssvalue{0.676} \\
\midrule
\multicolumn{9}{c}{\emph{Time RMSE} $\downarrow$} \\
\midrule
\efm & \eventssbest{16.1k} & \eventssvalue{0.315} & \eventssvalue{0.131} & \eventssvalue{1.136} & \eventssvalue{0.370} & \eventssvalue{0.284} & \eventssvalue{1.528} & \eventsssecond{1.257} \\
w/o EventSS & \eventssvalue{16.3k} & \eventsssecond{0.312} & \eventssbest{0.127} & \eventssbest{1.046} & \eventssvalue{0.374} & \eventssvalue{0.566} & \eventsssecond{1.515} & \eventssvalue{1.430} \\
Structural only & \eventsssecond{16.2k} & \eventssvalue{0.407} & \eventssvalue{0.148} & \eventssvalue{1.773} & \eventssvalue{0.493} & \eventssvalue{0.622} & \eventssvalue{1.668} & \eventssvalue{1.348} \\
Markov only & \eventssvalue{16.6k} & \eventssbest{0.310} & \eventsssecond{0.129} & \eventsssecond{1.081} & \eventssbest{0.359} & \eventssvalue{0.275} & \eventssbest{1.514} & \eventssvalue{1.269} \\
No heavy tails & \eventssvalue{16.2k} & \eventssvalue{0.315} & \eventssvalue{0.130} & \eventssvalue{1.126} & \eventssvalue{0.372} & \eventsssecond{0.267} & \eventssvalue{1.531} & \eventssbest{1.254} \\
Stationary roots & \eventssvalue{16.7k} & \eventssvalue{0.315} & \eventssvalue{0.130} & \eventssvalue{1.124} & \eventsssecond{0.364} & \eventssbest{0.266} & \eventssvalue{1.529} & \eventssvalue{1.261} \\
1-event history & \eventssvalue{16.2k} & \eventssvalue{0.315} & \eventssvalue{0.131} & \eventssvalue{1.139} & \eventssvalue{0.365} & \eventssvalue{0.294} & \eventssvalue{1.534} & \eventssvalue{1.266} \\
\midrule
\multicolumn{9}{c}{\emph{Brier score} $\downarrow$} \\
\midrule
\efm & \eventssbest{0.510} & \eventssvalue{0.263} & \eventssbest{0.560} & \eventsssecond{0.759} & \eventsssecond{0.840} & \eventssvalue{0.277} & \eventssvalue{0.610} & \eventssvalue{0.438} \\
w/o EventSS & \eventssvalue{0.513} & \eventssvalue{0.644} & \eventssvalue{0.579} & \eventssbest{0.755} & \eventssbest{0.831} & \eventssvalue{0.679} & \eventssbest{0.605} & \eventssvalue{0.720} \\
Structural only & \eventssvalue{0.510} & \eventssvalue{0.424} & \eventssvalue{0.618} & \eventssvalue{0.762} & \eventssvalue{0.858} & \eventssvalue{0.328} & \eventssvalue{0.622} & \eventssvalue{0.504} \\
Markov only & \eventssvalue{0.514} & \eventssbest{0.241} & \eventssvalue{0.568} & \eventssvalue{0.772} & \eventssvalue{0.850} & \eventssvalue{0.370} & \eventssvalue{0.613} & \eventssvalue{0.471} \\
No heavy tails & \eventssvalue{0.511} & \eventssvalue{0.266} & \eventsssecond{0.562} & \eventssvalue{0.759} & \eventssvalue{0.841} & \eventsssecond{0.262} & \eventsssecond{0.607} & \eventsssecond{0.436} \\
Stationary roots & \eventssvalue{0.516} & \eventsssecond{0.259} & \eventssvalue{0.565} & \eventssvalue{0.760} & \eventssvalue{0.842} & \eventssbest{0.248} & \eventssvalue{0.609} & \eventssbest{0.433} \\
1-event history & \eventsssecond{0.510} & \eventssvalue{0.259} & \eventssvalue{0.564} & \eventssvalue{0.759} & \eventssvalue{0.842} & \eventssvalue{0.307} & \eventssvalue{0.611} & \eventssvalue{0.449} \\
\midrule
\multicolumn{9}{c}{\emph{CRPS} $\downarrow$} \\
\midrule
\efm & \eventssbest{2.2k} & \eventssvalue{0.137} & \eventssvalue{0.042} & \eventssvalue{0.556} & \eventssvalue{0.225} & \eventssvalue{0.145} & \eventssvalue{0.701} & \eventssbest{0.525} \\
w/o EventSS & \eventssvalue{2.3k} & \eventssbest{0.127} & \eventssbest{0.041} & \eventssbest{0.516} & \eventssvalue{0.248} & \eventssvalue{0.361} & \eventssbest{0.679} & \eventssvalue{0.672} \\
Structural only & \eventsssecond{2.2k} & \eventssvalue{0.179} & \eventssvalue{0.045} & \eventssvalue{0.655} & \eventssvalue{0.293} & \eventssvalue{0.317} & \eventssvalue{0.727} & \eventssvalue{0.617} \\
Markov only & \eventssvalue{2.5k} & \eventsssecond{0.127} & \eventssvalue{0.042} & \eventsssecond{0.535} & \eventssbest{0.215} & \eventssvalue{0.142} & \eventssvalue{0.703} & \eventssvalue{0.528} \\
No heavy tails & \eventssvalue{2.2k} & \eventssvalue{0.138} & \eventssvalue{0.042} & \eventssvalue{0.553} & \eventssvalue{0.228} & \eventssbest{0.135} & \eventsssecond{0.697} & \eventsssecond{0.525} \\
Stationary roots & \eventssvalue{2.5k} & \eventssvalue{0.135} & \eventsssecond{0.042} & \eventssvalue{0.553} & \eventssvalue{0.228} & \eventsssecond{0.136} & \eventssvalue{0.702} & \eventssvalue{0.528} \\
1-event history & \eventssvalue{2.2k} & \eventssvalue{0.136} & \eventssvalue{0.042} & \eventssvalue{0.556} & \eventsssecond{0.224} & \eventssvalue{0.151} & \eventssvalue{0.698} & \eventssvalue{0.533} \\
\midrule
\multicolumn{9}{c}{\emph{OTD} $\downarrow$} \\
\midrule
\efm & \eventsssecond{421.9k} & \eventssvalue{4.259} & \eventssbest{1.086} & \eventssvalue{21.213} & \eventssvalue{11.005} & \eventssvalue{5.902} & \eventssvalue{21.602} & \eventssbest{16.097} \\
w/o EventSS & \eventssvalue{433.4k} & \eventssvalue{4.793} & \eventssvalue{1.125} & \eventssvalue{21.888} & \eventssvalue{11.702} & \eventssvalue{15.507} & \eventsssecond{21.490} & \eventssvalue{19.851} \\
Structural only & \eventssvalue{422.6k} & \eventssvalue{4.320} & \eventssvalue{1.109} & \eventssbest{20.879} & \eventssbest{10.768} & \eventssvalue{6.809} & \eventssvalue{21.607} & \eventssvalue{17.731} \\
Markov only & \eventssvalue{437.3k} & \eventssvalue{4.323} & \eventssvalue{1.104} & \eventssvalue{21.664} & \eventssvalue{11.462} & \eventssvalue{7.141} & \eventssbest{21.325} & \eventssvalue{16.283} \\
No heavy tails & \eventssvalue{423.2k} & \eventsssecond{4.228} & \eventssvalue{1.100} & \eventssvalue{21.140} & \eventssvalue{11.053} & \eventsssecond{5.596} & \eventssvalue{21.866} & \eventssvalue{16.162} \\
Stationary roots & \eventssvalue{443.9k} & \eventssbest{4.202} & \eventssvalue{1.098} & \eventsssecond{21.000} & \eventssvalue{10.988} & \eventssbest{5.246} & \eventssvalue{21.692} & \eventsssecond{16.142} \\
1-event history & \eventssbest{421.0k} & \eventssvalue{4.291} & \eventsssecond{1.092} & \eventssvalue{21.111} & \eventsssecond{10.873} & \eventssvalue{6.784} & \eventssvalue{21.607} & \eventssvalue{16.195} \\
\bottomrule
\end{tabular*}
\end{table}

\subsubsection{EventSS Hyperparameter Sensitivity Analysis}
\label{subsubsec:ses_ablations}
Tables~\ref{tab:sesv3_prior_ablations} and~\ref{tab:sesv3_prior_ablations_rollout} perturb the reference EventSS prior described in Appendix~\ref{app:ses_details}.
The three ablated levers are as follows. \emph{Heavy-tail weight} shifts probability mass between the
two heavy-tailed delay families (log-normal and inverse-Gaussian) and their light-tailed
counterweights (gamma and Rayleigh), moving the heavy share of all sampled delays from its default
$25\%$ to either $18\%$ or $32\%$, a relative change of $\pm 28\%$, with all shape parameters held
fixed. \emph{Delay dispersion} instead holds the family weights fixed and moves three shape bounds
that set how variable the most dispersed sampled world can be: the gamma shape floor
($\alpha_{\min}$ $1.2 \rightarrow 1.6$ or $0.9$, i.e.\ a maximum coefficient of variation of $0.79$
or $1.05$ against $0.91$ by default), the Weibull shape floor ($\kappa_{\min}$
$0.5 \rightarrow 0.7$ or $0.4$, CV $1.46$ or $3.14$ against $2.24$), and the log-normal scale ceiling
($s_{\max}$ $1.3 \rightarrow 1.0$ or $1.6$, CV $1.31$ or $3.46$ against $2.10$). \emph{Markov
world proportion} moves the fraction of sampled worlds executed through the Markov transition
pathway rather than the structural pathway from $50\%$ to $40\%$ or $60\%$, a $\pm 10$
percentage-point change.

Across both tables, the one-at-a-time changes to heavy-tail weight, delay dispersion, and the
Markov-world fraction produce broadly similar performance across real and synthetic datasets,
including point-prediction, distributional, and rollout metrics. The changes do not cause a
consistent or large degradation across tasks, indicating that the EventSS prior is stable throughout
the tested neighborhood rather than depending on finely tuned hyperparameters. The clearest effect
is a tangible but small trade-off in the Markov-world fraction: increasing it from $50\%$ to $60\%$
modestly improves several real-data timing metrics while reducing accuracy on the deterministic and
mixed synthetic groups, whereas decreasing it to $40\%$ generally shifts this balance in the
opposite direction. This localized trade-off does not alter the broader stability conclusion.

\providecommand{\sensitivityvalue}[1]{#1}
\providecommand{\sensitivitybest}[1]{\textbf{#1}}
\providecommand{\sensitivitysecond}[1]{\underline{#1}}
\begin{table}[p]
\centering
\caption{Sensitivity of \efm{} to the EventSS prior on five EasyTPP datasets and grouped synthetic scenarios. The variants perturb one prior lever at a time around the EventFM prior. Synthetic accuracy and Brier score are averaged within each length-128 scenario group; MAE, RMSE, and CRPS are normalized by scenario mean inter-arrival time before averaging. Best results are bold and second-best results are underlined.}
\label{tab:sesv3_prior_ablations}
\small
\setlength{\tabcolsep}{0pt}
\begin{tabular*}{\textwidth}{@{\extracolsep{\fill}}l ccccc ccc@{}}
\toprule
& \multicolumn{5}{c}{\textbf{Real}} & \multicolumn{3}{c}{\textbf{Synthetic}} \\
\cmidrule(lr){2-6} \cmidrule(lr){7-9}
\textbf{EventSS prior variant} & \textbf{Retweet} & \textbf{Taxi} & \textbf{Taobao} & \textbf{StackOv.} & \textbf{Amazon} & \textbf{Det.} & \textbf{Stoch.} & \textbf{Mixed} \\
\midrule
\multicolumn{9}{c}{\emph{Type accuracy} $\uparrow$} \\
\midrule
\efm & \sensitivityvalue{0.592} & \sensitivityvalue{0.855} & \sensitivitybest{0.596} & \sensitivityvalue{0.414} & \sensitivityvalue{0.319} & \sensitivityvalue{0.801} & \sensitivitysecond{0.515} & \sensitivityvalue{0.687} \\
Fewer heavy-tailed delays & \sensitivityvalue{0.592} & \sensitivityvalue{0.856} & \sensitivitysecond{0.596} & \sensitivityvalue{0.412} & \sensitivityvalue{0.320} & \sensitivitysecond{0.809} & \sensitivityvalue{0.512} & \sensitivitybest{0.694} \\
More heavy-tailed delays & \sensitivityvalue{0.592} & \sensitivitysecond{0.858} & \sensitivityvalue{0.595} & \sensitivityvalue{0.413} & \sensitivitybest{0.325} & \sensitivityvalue{0.797} & \sensitivityvalue{0.514} & \sensitivityvalue{0.691} \\
Tighter delay dispersion & \sensitivityvalue{0.590} & \sensitivityvalue{0.851} & \sensitivityvalue{0.596} & \sensitivityvalue{0.411} & \sensitivitysecond{0.322} & \sensitivityvalue{0.806} & \sensitivityvalue{0.513} & \sensitivityvalue{0.694} \\
Looser delay dispersion & \sensitivityvalue{0.592} & \sensitivitybest{0.859} & \sensitivityvalue{0.596} & \sensitivitysecond{0.415} & \sensitivityvalue{0.317} & \sensitivityvalue{0.806} & \sensitivitybest{0.515} & \sensitivitysecond{0.694} \\
Fewer Markov worlds & \sensitivitybest{0.592} & \sensitivityvalue{0.846} & \sensitivityvalue{0.593} & \sensitivitybest{0.416} & \sensitivityvalue{0.321} & \sensitivitybest{0.815} & \sensitivityvalue{0.514} & \sensitivityvalue{0.692} \\
More Markov worlds & \sensitivitysecond{0.592} & \sensitivityvalue{0.856} & \sensitivityvalue{0.588} & \sensitivityvalue{0.410} & \sensitivityvalue{0.315} & \sensitivityvalue{0.754} & \sensitivityvalue{0.514} & \sensitivityvalue{0.651} \\
\midrule
\multicolumn{9}{c}{\emph{Time MAE} $\downarrow$} \\
\midrule
\efm & \sensitivityvalue{2.4k} & \sensitivityvalue{0.160} & \sensitivityvalue{0.047} & \sensitivityvalue{0.677} & \sensitivitysecond{0.285} & \sensitivityvalue{0.175} & \sensitivityvalue{0.842} & \sensitivitybest{0.641} \\
Fewer heavy-tailed delays & \sensitivityvalue{2.4k} & \sensitivityvalue{0.159} & \sensitivityvalue{0.047} & \sensitivitysecond{0.674} & \sensitivitybest{0.285} & \sensitivitybest{0.172} & \sensitivitysecond{0.837} & \sensitivitysecond{0.645} \\
More heavy-tailed delays & \sensitivityvalue{2.4k} & \sensitivityvalue{0.159} & \sensitivityvalue{0.047} & \sensitivityvalue{0.676} & \sensitivityvalue{0.287} & \sensitivityvalue{0.176} & \sensitivityvalue{0.841} & \sensitivityvalue{0.650} \\
Tighter delay dispersion & \sensitivityvalue{2.4k} & \sensitivityvalue{0.159} & \sensitivityvalue{0.047} & \sensitivityvalue{0.676} & \sensitivityvalue{0.290} & \sensitivitysecond{0.175} & \sensitivityvalue{0.841} & \sensitivityvalue{0.648} \\
Looser delay dispersion & \sensitivitysecond{2.4k} & \sensitivitysecond{0.159} & \sensitivitybest{0.046} & \sensitivityvalue{0.675} & \sensitivityvalue{0.290} & \sensitivityvalue{0.177} & \sensitivitybest{0.837} & \sensitivityvalue{0.649} \\
Fewer Markov worlds & \sensitivitybest{2.4k} & \sensitivityvalue{0.163} & \sensitivityvalue{0.047} & \sensitivityvalue{0.683} & \sensitivityvalue{0.302} & \sensitivityvalue{0.183} & \sensitivityvalue{0.841} & \sensitivityvalue{0.653} \\
More Markov worlds & \sensitivityvalue{2.4k} & \sensitivitybest{0.157} & \sensitivitysecond{0.046} & \sensitivitybest{0.671} & \sensitivityvalue{0.292} & \sensitivityvalue{0.176} & \sensitivityvalue{0.840} & \sensitivityvalue{0.657} \\
\midrule
\multicolumn{9}{c}{\emph{Time RMSE} $\downarrow$} \\
\midrule
\efm & \sensitivitybest{16.1k} & \sensitivityvalue{0.315} & \sensitivityvalue{0.131} & \sensitivityvalue{1.136} & \sensitivityvalue{0.370} & \sensitivityvalue{0.284} & \sensitivityvalue{1.528} & \sensitivitybest{1.257} \\
Fewer heavy-tailed delays & \sensitivityvalue{16.2k} & \sensitivitysecond{0.315} & \sensitivityvalue{0.130} & \sensitivitysecond{1.124} & \sensitivitybest{0.365} & \sensitivitybest{0.276} & \sensitivityvalue{1.530} & \sensitivityvalue{1.261} \\
More heavy-tailed delays & \sensitivityvalue{16.2k} & \sensitivityvalue{0.315} & \sensitivityvalue{0.131} & \sensitivityvalue{1.132} & \sensitivityvalue{0.374} & \sensitivityvalue{0.286} & \sensitivityvalue{1.528} & \sensitivityvalue{1.269} \\
Tighter delay dispersion & \sensitivityvalue{16.2k} & \sensitivityvalue{0.315} & \sensitivitysecond{0.130} & \sensitivityvalue{1.128} & \sensitivitysecond{0.366} & \sensitivityvalue{0.279} & \sensitivitysecond{1.527} & \sensitivityvalue{1.261} \\
Looser delay dispersion & \sensitivityvalue{16.2k} & \sensitivityvalue{0.316} & \sensitivityvalue{0.131} & \sensitivityvalue{1.132} & \sensitivityvalue{0.374} & \sensitivityvalue{0.289} & \sensitivityvalue{1.534} & \sensitivityvalue{1.266} \\
Fewer Markov worlds & \sensitivitysecond{16.1k} & \sensitivityvalue{0.321} & \sensitivityvalue{0.132} & \sensitivityvalue{1.173} & \sensitivityvalue{0.376} & \sensitivityvalue{0.305} & \sensitivityvalue{1.540} & \sensitivitysecond{1.259} \\
More Markov worlds & \sensitivityvalue{16.2k} & \sensitivitybest{0.313} & \sensitivitybest{0.130} & \sensitivitybest{1.105} & \sensitivityvalue{0.371} & \sensitivitysecond{0.278} & \sensitivitybest{1.526} & \sensitivityvalue{1.274} \\
\midrule
\multicolumn{9}{c}{\emph{CRPS} $\downarrow$} \\
\midrule
\efm & \sensitivitysecond{2.2k} & \sensitivityvalue{0.137} & \sensitivityvalue{0.042} & \sensitivityvalue{0.556} & \sensitivityvalue{0.225} & \sensitivityvalue{0.145} & \sensitivityvalue{0.701} & \sensitivitybest{0.525} \\
Fewer heavy-tailed delays & \sensitivityvalue{2.2k} & \sensitivitysecond{0.136} & \sensitivityvalue{0.042} & \sensitivitysecond{0.552} & \sensitivitybest{0.223} & \sensitivitybest{0.142} & \sensitivitybest{0.697} & \sensitivitysecond{0.530} \\
More heavy-tailed delays & \sensitivityvalue{2.2k} & \sensitivityvalue{0.136} & \sensitivityvalue{0.042} & \sensitivityvalue{0.555} & \sensitivityvalue{0.224} & \sensitivityvalue{0.146} & \sensitivityvalue{0.699} & \sensitivityvalue{0.535} \\
Tighter delay dispersion & \sensitivityvalue{2.2k} & \sensitivityvalue{0.136} & \sensitivityvalue{0.042} & \sensitivityvalue{0.554} & \sensitivityvalue{0.225} & \sensitivityvalue{0.144} & \sensitivityvalue{0.699} & \sensitivityvalue{0.533} \\
Looser delay dispersion & \sensitivityvalue{2.2k} & \sensitivityvalue{0.137} & \sensitivitysecond{0.041} & \sensitivityvalue{0.556} & \sensitivityvalue{0.226} & \sensitivityvalue{0.146} & \sensitivityvalue{0.698} & \sensitivityvalue{0.533} \\
Fewer Markov worlds & \sensitivitybest{2.2k} & \sensitivityvalue{0.141} & \sensitivityvalue{0.042} & \sensitivityvalue{0.566} & \sensitivityvalue{0.235} & \sensitivityvalue{0.155} & \sensitivityvalue{0.702} & \sensitivityvalue{0.541} \\
More Markov worlds & \sensitivityvalue{2.2k} & \sensitivitybest{0.133} & \sensitivitybest{0.041} & \sensitivitybest{0.547} & \sensitivitysecond{0.224} & \sensitivitysecond{0.143} & \sensitivitysecond{0.697} & \sensitivityvalue{0.539} \\
\midrule
\multicolumn{9}{c}{\emph{Brier score} $\downarrow$} \\
\midrule
\efm & \sensitivityvalue{0.510} & \sensitivityvalue{0.263} & \sensitivitybest{0.560} & \sensitivityvalue{0.759} & \sensitivityvalue{0.840} & \sensitivityvalue{0.277} & \sensitivityvalue{0.610} & \sensitivitybest{0.438} \\
Fewer heavy-tailed delays & \sensitivityvalue{0.510} & \sensitivityvalue{0.262} & \sensitivityvalue{0.561} & \sensitivityvalue{0.758} & \sensitivitysecond{0.840} & \sensitivitysecond{0.259} & \sensitivityvalue{0.611} & \sensitivityvalue{0.438} \\
More heavy-tailed delays & \sensitivitybest{0.509} & \sensitivityvalue{0.251} & \sensitivityvalue{0.562} & \sensitivityvalue{0.759} & \sensitivitybest{0.838} & \sensitivityvalue{0.275} & \sensitivitysecond{0.609} & \sensitivityvalue{0.442} \\
Tighter delay dispersion & \sensitivityvalue{0.511} & \sensitivityvalue{0.256} & \sensitivityvalue{0.562} & \sensitivityvalue{0.758} & \sensitivityvalue{0.840} & \sensitivityvalue{0.268} & \sensitivityvalue{0.611} & \sensitivityvalue{0.442} \\
Looser delay dispersion & \sensitivityvalue{0.510} & \sensitivityvalue{0.259} & \sensitivitysecond{0.560} & \sensitivitysecond{0.758} & \sensitivityvalue{0.842} & \sensitivityvalue{0.268} & \sensitivitybest{0.608} & \sensitivitysecond{0.438} \\
Fewer Markov worlds & \sensitivitysecond{0.509} & \sensitivitysecond{0.250} & \sensitivityvalue{0.564} & \sensitivitybest{0.758} & \sensitivityvalue{0.841} & \sensitivitybest{0.254} & \sensitivityvalue{0.610} & \sensitivityvalue{0.443} \\
More Markov worlds & \sensitivityvalue{0.510} & \sensitivitybest{0.248} & \sensitivityvalue{0.567} & \sensitivityvalue{0.760} & \sensitivityvalue{0.844} & \sensitivityvalue{0.326} & \sensitivityvalue{0.611} & \sensitivityvalue{0.466} \\
\bottomrule
\end{tabular*}
\end{table}

\begin{table}[p]
\centering
\caption{Eight-event rollout sensitivity to the EventSS prior on the same real datasets and grouped synthetic scenarios as Table~\ref{tab:sesv3_prior_ablations}. Synthetic OTD is normalized by scenario mean inter-arrival time before averaging; per-type count RMSE is averaged unweighted. Best results are bold and second-best results are underlined.}
\label{tab:sesv3_prior_ablations_rollout}
\small
\setlength{\tabcolsep}{0pt}
\begin{tabular*}{\textwidth}{@{\extracolsep{\fill}}l ccccc ccc@{}}
\toprule
& \multicolumn{5}{c}{\textbf{Real}} & \multicolumn{3}{c}{\textbf{Synthetic}} \\
\cmidrule(lr){2-6} \cmidrule(lr){7-9}
\textbf{EventSS prior variant} & \textbf{Retweet} & \textbf{Taxi} & \textbf{Taobao} & \textbf{StackOv.} & \textbf{Amazon} & \textbf{Det.} & \textbf{Stoch.} & \textbf{Mixed} \\
\midrule
\multicolumn{9}{c}{\emph{OTD} $\downarrow$} \\
\midrule
\efm & \sensitivityvalue{421.9k} & \sensitivityvalue{4.259} & \sensitivitybest{1.086} & \sensitivityvalue{21.213} & \sensitivityvalue{11.005} & \sensitivityvalue{5.902} & \sensitivityvalue{21.602} & \sensitivityvalue{16.097} \\
Fewer heavy-tailed delays & \sensitivitysecond{418.7k} & \sensitivityvalue{4.253} & \sensitivityvalue{1.097} & \sensitivityvalue{21.165} & \sensitivityvalue{11.036} & \sensitivitybest{5.487} & \sensitivityvalue{21.641} & \sensitivitybest{16.036} \\
More heavy-tailed delays & \sensitivityvalue{420.5k} & \sensitivityvalue{4.240} & \sensitivityvalue{1.092} & \sensitivitysecond{20.946} & \sensitivityvalue{11.011} & \sensitivityvalue{6.327} & \sensitivityvalue{21.625} & \sensitivityvalue{16.322} \\
Tighter delay dispersion & \sensitivityvalue{421.6k} & \sensitivityvalue{4.242} & \sensitivityvalue{1.097} & \sensitivityvalue{20.954} & \sensitivitysecond{10.950} & \sensitivityvalue{6.002} & \sensitivitysecond{21.581} & \sensitivityvalue{16.215} \\
Looser delay dispersion & \sensitivityvalue{425.4k} & \sensitivitysecond{4.234} & \sensitivityvalue{1.095} & \sensitivityvalue{20.950} & \sensitivityvalue{11.013} & \sensitivitysecond{5.660} & \sensitivityvalue{21.676} & \sensitivitysecond{16.036} \\
Fewer Markov worlds & \sensitivityvalue{420.6k} & \sensitivitybest{4.205} & \sensitivitysecond{1.087} & \sensitivitybest{20.942} & \sensitivitybest{10.924} & \sensitivityvalue{5.933} & \sensitivityvalue{21.635} & \sensitivityvalue{16.171} \\
More Markov worlds & \sensitivitybest{418.3k} & \sensitivityvalue{4.271} & \sensitivityvalue{1.107} & \sensitivityvalue{21.085} & \sensitivityvalue{11.041} & \sensitivityvalue{6.815} & \sensitivitybest{21.564} & \sensitivityvalue{16.361} \\
\midrule
\multicolumn{9}{c}{\emph{Per-type count RMSE} $\downarrow$} \\
\midrule
\efm & \sensitivityvalue{1.742} & \sensitivityvalue{0.860} & \sensitivitybest{1.857} & \sensitivityvalue{1.544} & \sensitivityvalue{1.527} & \sensitivityvalue{0.488} & \sensitivityvalue{2.347} & \sensitivitybest{0.876} \\
Fewer heavy-tailed delays & \sensitivitysecond{1.686} & \sensitivityvalue{0.873} & \sensitivityvalue{1.914} & \sensitivitysecond{1.512} & \sensitivityvalue{1.530} & \sensitivitybest{0.461} & \sensitivityvalue{2.327} & \sensitivityvalue{0.889} \\
More heavy-tailed delays & \sensitivityvalue{1.690} & \sensitivitysecond{0.815} & \sensitivityvalue{1.908} & \sensitivityvalue{1.519} & \sensitivityvalue{1.532} & \sensitivityvalue{0.571} & \sensitivitysecond{2.325} & \sensitivityvalue{0.951} \\
Tighter delay dispersion & \sensitivityvalue{1.709} & \sensitivityvalue{0.860} & \sensitivityvalue{1.917} & \sensitivityvalue{1.515} & \sensitivitysecond{1.524} & \sensitivityvalue{0.531} & \sensitivitybest{2.322} & \sensitivityvalue{0.952} \\
Looser delay dispersion & \sensitivityvalue{1.764} & \sensitivityvalue{0.868} & \sensitivitysecond{1.870} & \sensitivitybest{1.512} & \sensitivityvalue{1.531} & \sensitivityvalue{0.481} & \sensitivityvalue{2.335} & \sensitivitysecond{0.885} \\
Fewer Markov worlds & \sensitivityvalue{1.702} & \sensitivitybest{0.787} & \sensitivityvalue{1.884} & \sensitivityvalue{1.530} & \sensitivitybest{1.519} & \sensitivitysecond{0.473} & \sensitivityvalue{2.333} & \sensitivityvalue{0.940} \\
More Markov worlds & \sensitivitybest{1.685} & \sensitivityvalue{0.855} & \sensitivityvalue{1.943} & \sensitivityvalue{1.526} & \sensitivityvalue{1.528} & \sensitivityvalue{0.547} & \sensitivityvalue{2.341} & \sensitivityvalue{0.962} \\
\bottomrule
\end{tabular*}
\end{table}

\clearpage
\section{EventFM Training Details}
\label{app:training_details}

\paragraph{Training-setting selection.}
Training uses batches generated on the fly by EventSS, so the model receives newly sampled synthetic sequences throughout optimization. Held-out EventSS data were the only validation data used to select training settings; no real-world or targeted synthetic benchmark results were consulted. The learning rate, mark-loss weight, schedule, and related optimization settings were chosen to avoid sharp spikes in training and validation loss. We reduced the number of backbone layers and the embedding size to make training and inference as computationally efficient as possible, stopping when further reductions caused clear degradation on EventSS validation. Table~\ref{tab:eventfm_training} reports the selected configuration. To check that these choices are not narrowly tuned, Table~\ref{tab:training_sensitivity} varies learning rate, batch size, training duration, embedding size, depth, and mark-loss weight one at a time.

\begin{table}[H]
\centering
\caption{Architecture and training configuration for \efm.}
\label{tab:eventfm_training}
\begin{tabular}{@{}ll@{}}
\toprule
\textbf{Setting} & \textbf{Value} \\
\midrule
Training steps & 200,000 \\
Batch size & 128 \\
Accelerator & 1 GPU \\
Optimizer & AdamW \\
Peak learning rate & $5\times10^{-5}$ \\
Learning-rate schedule & 10,000-step linear warmup, then cosine decay \\
Minimum learning rate & $5\times10^{-6}$ \\
Time-loss weight & 1.0 \\
Mark-loss weight & 0.1 \\
Embedding size & 96 \\
Backbone layers & 6 \\
Attention heads & 3 \\
Training precision & 32-bit floating point \\
Gradient clipping & 0.1 \\
\bottomrule
\end{tabular}
\end{table}

\paragraph{Training-setting sensitivity.}
Most perturbations remain close to the selected configuration across the real and synthetic evaluations. Increasing the learning rate, batch size, training duration, embedding size, or depth does not yield a consistent improvement across metrics or datasets. The smaller 64-dimensional and three-layer models remain competitive on the real datasets but lose more accuracy and OTD performance on structured synthetic scenarios, supporting the selected model as a compact efficiency--performance trade-off. The main exception is the $10^{-5}$ learning rate, which substantially degrades type prediction, especially on Taxi and the deterministic and mixed synthetic groups, consistent with under-training rather than sensitivity around the selected setting. Overall, the broad stability of the remaining variants indicates that the reported configuration is not overtuned.

\clearpage
\providecommand{\trainingsensvalue}[1]{#1}
\providecommand{\trainingsensbest}[1]{\textbf{#1}}
\begingroup
\scriptsize
\setlength{\tabcolsep}{2.2pt}
\renewcommand{\arraystretch}{0.88}
\begin{longtable}{@{}l ccccc ccc@{}}
\caption{Training-setting sensitivity on five EasyTPP datasets and grouped synthetic scenarios. Each variant changes one setting relative to the chosen \efm{} configuration. Synthetic accuracy and Brier score are averaged within each length-128 scenario group; RMSE, CRPS, and OTD are normalized by scenario mean inter-arrival time before averaging. OTD uses the eight-event autoregressive rollout. Best results are bold.}
\label{tab:training_sensitivity}\\
\toprule
& \multicolumn{5}{c}{\textbf{Real}} & \multicolumn{3}{c}{\textbf{Synthetic}} \\
\cmidrule(lr){2-6} \cmidrule(lr){7-9}
\textbf{Setting} & \textbf{Retweet} & \textbf{Taxi} & \textbf{Taobao} & \textbf{StackOv.} & \textbf{Amazon} & \textbf{Det.} & \textbf{Stoch.} & \textbf{Mixed} \\
\midrule
\endfirsthead
\caption[]{Training-setting sensitivity (continued).}\\
\toprule
& \multicolumn{5}{c}{\textbf{Real}} & \multicolumn{3}{c}{\textbf{Synthetic}} \\
\cmidrule(lr){2-6} \cmidrule(lr){7-9}
\textbf{Setting} & \textbf{Retweet} & \textbf{Taxi} & \textbf{Taobao} & \textbf{StackOv.} & \textbf{Amazon} & \textbf{Det.} & \textbf{Stoch.} & \textbf{Mixed} \\
\midrule
\endhead
\midrule
\multicolumn{9}{r}{\emph{Continued on next page}}\\
\endfoot
\bottomrule
\endlastfoot
\multicolumn{9}{c}{\emph{Type accuracy} $\uparrow$} \\
\midrule
\efm{} (chosen) & \trainingsensvalue{0.592} & \trainingsensvalue{0.855} & \trainingsensvalue{0.596} & \trainingsensvalue{0.414} & \trainingsensvalue{0.319} & \trainingsensvalue{0.801} & \trainingsensvalue{0.515} & \trainingsensvalue{0.687} \\
LR $1{\times}10^{-5}$ & \trainingsensbest{0.594} & \trainingsensvalue{0.372} & \trainingsensvalue{0.527} & \trainingsensbest{0.422} & \trainingsensbest{0.332} & \trainingsensvalue{0.350} & \trainingsensvalue{0.383} & \trainingsensvalue{0.339} \\
LR $1{\times}10^{-4}$ & \trainingsensvalue{0.594} & \trainingsensvalue{0.861} & \trainingsensvalue{0.592} & \trainingsensvalue{0.414} & \trainingsensvalue{0.317} & \trainingsensvalue{0.806} & \trainingsensvalue{0.515} & \trainingsensvalue{0.675} \\
Batch size 64 & \trainingsensvalue{0.590} & \trainingsensvalue{0.854} & \trainingsensvalue{0.598} & \trainingsensvalue{0.415} & \trainingsensvalue{0.323} & \trainingsensbest{0.822} & \trainingsensvalue{0.514} & \trainingsensvalue{0.691} \\
Batch size 256 & \trainingsensvalue{0.593} & \trainingsensbest{0.867} & \trainingsensvalue{0.591} & \trainingsensvalue{0.413} & \trainingsensvalue{0.319} & \trainingsensvalue{0.809} & \trainingsensvalue{0.510} & \trainingsensvalue{0.690} \\
100k steps & \trainingsensvalue{0.588} & \trainingsensvalue{0.845} & \trainingsensvalue{0.597} & \trainingsensvalue{0.413} & \trainingsensvalue{0.323} & \trainingsensvalue{0.788} & \trainingsensvalue{0.515} & \trainingsensvalue{0.678} \\
400k steps & \trainingsensvalue{0.594} & \trainingsensvalue{0.854} & \trainingsensvalue{0.590} & \trainingsensvalue{0.414} & \trainingsensvalue{0.319} & \trainingsensvalue{0.808} & \trainingsensvalue{0.512} & \trainingsensvalue{0.688} \\
Embedding size 64 & \trainingsensvalue{0.589} & \trainingsensvalue{0.850} & \trainingsensvalue{0.595} & \trainingsensvalue{0.413} & \trainingsensvalue{0.326} & \trainingsensvalue{0.788} & \trainingsensvalue{0.511} & \trainingsensvalue{0.682} \\
Embedding size 192 & \trainingsensvalue{0.594} & \trainingsensvalue{0.850} & \trainingsensvalue{0.589} & \trainingsensvalue{0.416} & \trainingsensvalue{0.320} & \trainingsensvalue{0.818} & \trainingsensvalue{0.513} & \trainingsensbest{0.703} \\
3 layers & \trainingsensvalue{0.585} & \trainingsensvalue{0.847} & \trainingsensbest{0.600} & \trainingsensvalue{0.412} & \trainingsensvalue{0.320} & \trainingsensvalue{0.775} & \trainingsensbest{0.524} & \trainingsensvalue{0.679} \\
12 layers & \trainingsensvalue{0.594} & \trainingsensvalue{0.862} & \trainingsensvalue{0.589} & \trainingsensvalue{0.413} & \trainingsensvalue{0.315} & \trainingsensvalue{0.812} & \trainingsensvalue{0.509} & \trainingsensvalue{0.676} \\
Mark weight 0.05 & \trainingsensvalue{0.590} & \trainingsensvalue{0.854} & \trainingsensvalue{0.597} & \trainingsensvalue{0.415} & \trainingsensvalue{0.323} & \trainingsensvalue{0.781} & \trainingsensvalue{0.522} & \trainingsensvalue{0.685} \\
Mark weight 0.2 & \trainingsensvalue{0.592} & \trainingsensvalue{0.854} & \trainingsensvalue{0.590} & \trainingsensvalue{0.414} & \trainingsensvalue{0.315} & \trainingsensvalue{0.766} & \trainingsensvalue{0.511} & \trainingsensvalue{0.659} \\
\midrule
\multicolumn{9}{c}{\emph{Time RMSE} $\downarrow$} \\
\midrule
\efm{} (chosen) & \trainingsensvalue{16.1k} & \trainingsensvalue{0.315} & \trainingsensvalue{0.131} & \trainingsensvalue{1.136} & \trainingsensvalue{0.370} & \trainingsensvalue{0.284} & \trainingsensvalue{1.528} & \trainingsensvalue{1.257} \\
LR $1{\times}10^{-5}$ & \trainingsensvalue{16.3k} & \trainingsensvalue{0.318} & \trainingsensvalue{0.131} & \trainingsensvalue{1.152} & \trainingsensvalue{0.368} & \trainingsensvalue{0.474} & \trainingsensvalue{1.532} & \trainingsensvalue{1.448} \\
LR $1{\times}10^{-4}$ & \trainingsensvalue{16.1k} & \trainingsensvalue{0.315} & \trainingsensvalue{0.130} & \trainingsensvalue{1.131} & \trainingsensvalue{0.371} & \trainingsensvalue{0.279} & \trainingsensvalue{1.530} & \trainingsensvalue{1.263} \\
Batch size 64 & \trainingsensvalue{16.2k} & \trainingsensvalue{0.317} & \trainingsensvalue{0.130} & \trainingsensbest{1.125} & \trainingsensbest{0.367} & \trainingsensvalue{0.300} & \trainingsensvalue{1.529} & \trainingsensvalue{1.274} \\
Batch size 256 & \trainingsensvalue{16.1k} & \trainingsensvalue{0.315} & \trainingsensvalue{0.131} & \trainingsensvalue{1.133} & \trainingsensvalue{0.371} & \trainingsensvalue{0.273} & \trainingsensvalue{1.536} & \trainingsensvalue{1.259} \\
100k steps & \trainingsensvalue{16.2k} & \trainingsensvalue{0.320} & \trainingsensvalue{0.131} & \trainingsensvalue{1.172} & \trainingsensvalue{0.371} & \trainingsensvalue{0.324} & \trainingsensvalue{1.535} & \trainingsensvalue{1.279} \\
400k steps & \trainingsensvalue{16.2k} & \trainingsensbest{0.315} & \trainingsensbest{0.130} & \trainingsensvalue{1.127} & \trainingsensvalue{0.368} & \trainingsensvalue{0.266} & \trainingsensvalue{1.526} & \trainingsensvalue{1.267} \\
Embedding size 64 & \trainingsensvalue{16.2k} & \trainingsensvalue{0.320} & \trainingsensvalue{0.132} & \trainingsensvalue{1.163} & \trainingsensvalue{0.368} & \trainingsensvalue{0.311} & \trainingsensvalue{1.532} & \trainingsensvalue{1.291} \\
Embedding size 192 & \trainingsensvalue{16.1k} & \trainingsensvalue{0.315} & \trainingsensvalue{0.130} & \trainingsensvalue{1.134} & \trainingsensvalue{0.376} & \trainingsensbest{0.266} & \trainingsensbest{1.521} & \trainingsensbest{1.246} \\
3 layers & \trainingsensvalue{16.1k} & \trainingsensvalue{0.316} & \trainingsensvalue{0.131} & \trainingsensvalue{1.148} & \trainingsensvalue{0.367} & \trainingsensvalue{0.313} & \trainingsensvalue{1.530} & \trainingsensvalue{1.301} \\
12 layers & \trainingsensvalue{16.2k} & \trainingsensvalue{0.317} & \trainingsensvalue{0.131} & \trainingsensvalue{1.140} & \trainingsensvalue{0.372} & \trainingsensvalue{0.273} & \trainingsensvalue{1.524} & \trainingsensvalue{1.257} \\
Mark weight 0.05 & \trainingsensbest{16.1k} & \trainingsensvalue{0.317} & \trainingsensvalue{0.131} & \trainingsensvalue{1.139} & \trainingsensvalue{0.367} & \trainingsensvalue{0.297} & \trainingsensvalue{1.531} & \trainingsensvalue{1.270} \\
Mark weight 0.2 & \trainingsensvalue{16.2k} & \trainingsensvalue{0.317} & \trainingsensvalue{0.131} & \trainingsensvalue{1.139} & \trainingsensvalue{0.372} & \trainingsensvalue{0.294} & \trainingsensvalue{1.534} & \trainingsensvalue{1.291} \\
\midrule
\multicolumn{9}{c}{\emph{CRPS} $\downarrow$} \\
\midrule
\efm{} (chosen) & \trainingsensvalue{2.2k} & \trainingsensvalue{0.137} & \trainingsensvalue{0.042} & \trainingsensvalue{0.556} & \trainingsensvalue{0.225} & \trainingsensvalue{0.145} & \trainingsensvalue{0.701} & \trainingsensvalue{0.525} \\
LR $1{\times}10^{-5}$ & \trainingsensvalue{2.2k} & \trainingsensvalue{0.136} & \trainingsensvalue{0.042} & \trainingsensbest{0.550} & \trainingsensvalue{0.222} & \trainingsensvalue{0.265} & \trainingsensvalue{0.704} & \trainingsensvalue{0.650} \\
LR $1{\times}10^{-4}$ & \trainingsensvalue{2.2k} & \trainingsensvalue{0.137} & \trainingsensvalue{0.042} & \trainingsensvalue{0.557} & \trainingsensvalue{0.224} & \trainingsensvalue{0.142} & \trainingsensvalue{0.700} & \trainingsensvalue{0.519} \\
Batch size 64 & \trainingsensvalue{2.2k} & \trainingsensvalue{0.137} & \trainingsensbest{0.042} & \trainingsensvalue{0.553} & \trainingsensbest{0.220} & \trainingsensvalue{0.155} & \trainingsensbest{0.697} & \trainingsensvalue{0.540} \\
Batch size 256 & \trainingsensvalue{2.2k} & \trainingsensvalue{0.136} & \trainingsensvalue{0.042} & \trainingsensvalue{0.555} & \trainingsensvalue{0.230} & \trainingsensvalue{0.137} & \trainingsensvalue{0.698} & \trainingsensvalue{0.520} \\
100k steps & \trainingsensvalue{2.2k} & \trainingsensvalue{0.137} & \trainingsensvalue{0.042} & \trainingsensvalue{0.554} & \trainingsensvalue{0.223} & \trainingsensvalue{0.163} & \trainingsensvalue{0.700} & \trainingsensvalue{0.553} \\
400k steps & \trainingsensvalue{2.2k} & \trainingsensbest{0.135} & \trainingsensvalue{0.042} & \trainingsensvalue{0.554} & \trainingsensvalue{0.224} & \trainingsensvalue{0.136} & \trainingsensvalue{0.700} & \trainingsensvalue{0.521} \\
Embedding size 64 & \trainingsensvalue{2.2k} & \trainingsensvalue{0.137} & \trainingsensvalue{0.042} & \trainingsensvalue{0.555} & \trainingsensvalue{0.223} & \trainingsensvalue{0.159} & \trainingsensvalue{0.698} & \trainingsensvalue{0.550} \\
Embedding size 192 & \trainingsensvalue{2.2k} & \trainingsensvalue{0.137} & \trainingsensvalue{0.042} & \trainingsensvalue{0.558} & \trainingsensvalue{0.226} & \trainingsensbest{0.134} & \trainingsensvalue{0.703} & \trainingsensbest{0.512} \\
3 layers & \trainingsensbest{2.2k} & \trainingsensvalue{0.136} & \trainingsensvalue{0.042} & \trainingsensvalue{0.555} & \trainingsensvalue{0.222} & \trainingsensvalue{0.156} & \trainingsensvalue{0.698} & \trainingsensvalue{0.546} \\
12 layers & \trainingsensvalue{2.2k} & \trainingsensvalue{0.136} & \trainingsensvalue{0.042} & \trainingsensvalue{0.558} & \trainingsensvalue{0.229} & \trainingsensvalue{0.137} & \trainingsensvalue{0.703} & \trainingsensvalue{0.523} \\
Mark weight 0.05 & \trainingsensvalue{2.2k} & \trainingsensvalue{0.137} & \trainingsensvalue{0.042} & \trainingsensvalue{0.557} & \trainingsensvalue{0.224} & \trainingsensvalue{0.151} & \trainingsensvalue{0.699} & \trainingsensvalue{0.550} \\
Mark weight 0.2 & \trainingsensvalue{2.2k} & \trainingsensvalue{0.136} & \trainingsensvalue{0.042} & \trainingsensvalue{0.555} & \trainingsensvalue{0.229} & \trainingsensvalue{0.148} & \trainingsensvalue{0.697} & \trainingsensvalue{0.529} \\
\midrule
\multicolumn{9}{c}{\emph{Brier score} $\downarrow$} \\
\midrule
\efm{} (chosen) & \trainingsensvalue{0.510} & \trainingsensvalue{0.263} & \trainingsensvalue{0.560} & \trainingsensvalue{0.759} & \trainingsensvalue{0.840} & \trainingsensvalue{0.277} & \trainingsensvalue{0.610} & \trainingsensvalue{0.438} \\
LR $1{\times}10^{-5}$ & \trainingsensbest{0.506} & \trainingsensvalue{0.630} & \trainingsensvalue{0.628} & \trainingsensbest{0.752} & \trainingsensbest{0.830} & \trainingsensvalue{0.681} & \trainingsensvalue{0.676} & \trainingsensvalue{0.711} \\
LR $1{\times}10^{-4}$ & \trainingsensvalue{0.508} & \trainingsensvalue{0.247} & \trainingsensvalue{0.568} & \trainingsensvalue{0.757} & \trainingsensvalue{0.843} & \trainingsensvalue{0.268} & \trainingsensvalue{0.609} & \trainingsensvalue{0.440} \\
Batch size 64 & \trainingsensvalue{0.512} & \trainingsensvalue{0.255} & \trainingsensvalue{0.560} & \trainingsensvalue{0.758} & \trainingsensvalue{0.839} & \trainingsensvalue{0.272} & \trainingsensvalue{0.609} & \trainingsensvalue{0.453} \\
Batch size 256 & \trainingsensvalue{0.509} & \trainingsensvalue{0.247} & \trainingsensvalue{0.566} & \trainingsensvalue{0.759} & \trainingsensvalue{0.841} & \trainingsensvalue{0.258} & \trainingsensvalue{0.611} & \trainingsensvalue{0.427} \\
100k steps & \trainingsensvalue{0.515} & \trainingsensvalue{0.265} & \trainingsensvalue{0.560} & \trainingsensvalue{0.760} & \trainingsensvalue{0.839} & \trainingsensvalue{0.327} & \trainingsensvalue{0.609} & \trainingsensvalue{0.473} \\
400k steps & \trainingsensvalue{0.509} & \trainingsensvalue{0.246} & \trainingsensvalue{0.567} & \trainingsensvalue{0.758} & \trainingsensvalue{0.844} & \trainingsensvalue{0.261} & \trainingsensvalue{0.611} & \trainingsensvalue{0.435} \\
Embedding size 64 & \trainingsensvalue{0.512} & \trainingsensvalue{0.261} & \trainingsensvalue{0.562} & \trainingsensvalue{0.758} & \trainingsensvalue{0.837} & \trainingsensvalue{0.317} & \trainingsensvalue{0.612} & \trainingsensvalue{0.466} \\
Embedding size 192 & \trainingsensvalue{0.508} & \trainingsensvalue{0.247} & \trainingsensvalue{0.572} & \trainingsensvalue{0.756} & \trainingsensvalue{0.842} & \trainingsensbest{0.249} & \trainingsensvalue{0.612} & \trainingsensbest{0.409} \\
3 layers & \trainingsensvalue{0.515} & \trainingsensvalue{0.272} & \trainingsensbest{0.559} & \trainingsensvalue{0.759} & \trainingsensvalue{0.840} & \trainingsensvalue{0.321} & \trainingsensvalue{0.607} & \trainingsensvalue{0.457} \\
12 layers & \trainingsensvalue{0.508} & \trainingsensvalue{0.245} & \trainingsensvalue{0.569} & \trainingsensvalue{0.757} & \trainingsensvalue{0.844} & \trainingsensvalue{0.265} & \trainingsensvalue{0.613} & \trainingsensvalue{0.441} \\
Mark weight 0.05 & \trainingsensvalue{0.512} & \trainingsensvalue{0.261} & \trainingsensvalue{0.560} & \trainingsensvalue{0.758} & \trainingsensvalue{0.837} & \trainingsensvalue{0.322} & \trainingsensbest{0.605} & \trainingsensvalue{0.471} \\
Mark weight 0.2 & \trainingsensvalue{0.510} & \trainingsensbest{0.243} & \trainingsensvalue{0.567} & \trainingsensvalue{0.757} & \trainingsensvalue{0.845} & \trainingsensvalue{0.309} & \trainingsensvalue{0.612} & \trainingsensvalue{0.458} \\
\midrule
\multicolumn{9}{c}{\emph{OTD} $\downarrow$} \\
\midrule
\efm{} (chosen) & \trainingsensvalue{421.9k} & \trainingsensvalue{4.259} & \trainingsensbest{1.086} & \trainingsensvalue{21.213} & \trainingsensvalue{11.005} & \trainingsensvalue{5.902} & \trainingsensvalue{21.602} & \trainingsensvalue{16.097} \\
LR $1{\times}10^{-5}$ & \trainingsensvalue{418.4k} & \trainingsensvalue{4.701} & \trainingsensvalue{1.095} & \trainingsensvalue{21.169} & \trainingsensvalue{11.088} & \trainingsensvalue{14.102} & \trainingsensbest{20.967} & \trainingsensvalue{18.984} \\
LR $1{\times}10^{-4}$ & \trainingsensvalue{420.6k} & \trainingsensvalue{4.304} & \trainingsensvalue{1.108} & \trainingsensvalue{21.090} & \trainingsensvalue{10.933} & \trainingsensvalue{6.276} & \trainingsensvalue{21.664} & \trainingsensvalue{16.173} \\
Batch size 64 & \trainingsensvalue{421.4k} & \trainingsensvalue{4.239} & \trainingsensvalue{1.102} & \trainingsensvalue{20.910} & \trainingsensvalue{10.856} & \trainingsensvalue{6.447} & \trainingsensvalue{21.684} & \trainingsensvalue{16.387} \\
Batch size 256 & \trainingsensvalue{421.2k} & \trainingsensvalue{4.244} & \trainingsensvalue{1.095} & \trainingsensvalue{21.135} & \trainingsensvalue{10.963} & \trainingsensvalue{5.579} & \trainingsensvalue{21.700} & \trainingsensbest{16.035} \\
100k steps & \trainingsensvalue{427.8k} & \trainingsensvalue{4.215} & \trainingsensvalue{1.107} & \trainingsensvalue{20.999} & \trainingsensvalue{11.063} & \trainingsensvalue{7.997} & \trainingsensvalue{21.686} & \trainingsensvalue{16.597} \\
400k steps & \trainingsensvalue{421.5k} & \trainingsensvalue{4.322} & \trainingsensvalue{1.092} & \trainingsensvalue{20.981} & \trainingsensbest{10.830} & \trainingsensvalue{5.652} & \trainingsensvalue{21.646} & \trainingsensvalue{16.147} \\
Embedding size 64 & \trainingsensvalue{421.3k} & \trainingsensvalue{4.222} & \trainingsensvalue{1.099} & \trainingsensvalue{20.893} & \trainingsensvalue{11.014} & \trainingsensvalue{7.468} & \trainingsensvalue{21.555} & \trainingsensvalue{16.341} \\
Embedding size 192 & \trainingsensvalue{418.8k} & \trainingsensvalue{4.365} & \trainingsensvalue{1.101} & \trainingsensvalue{21.068} & \trainingsensvalue{10.881} & \trainingsensvalue{5.497} & \trainingsensvalue{21.298} & \trainingsensvalue{16.043} \\
3 layers & \trainingsensvalue{420.4k} & \trainingsensbest{4.204} & \trainingsensvalue{1.112} & \trainingsensvalue{21.085} & \trainingsensvalue{11.148} & \trainingsensvalue{7.224} & \trainingsensvalue{21.744} & \trainingsensvalue{16.611} \\
12 layers & \trainingsensvalue{419.9k} & \trainingsensvalue{4.259} & \trainingsensvalue{1.100} & \trainingsensbest{20.836} & \trainingsensvalue{10.861} & \trainingsensbest{5.403} & \trainingsensvalue{21.445} & \trainingsensvalue{16.112} \\
Mark weight 0.05 & \trainingsensbest{417.3k} & \trainingsensvalue{4.262} & \trainingsensvalue{1.091} & \trainingsensvalue{20.915} & \trainingsensvalue{10.926} & \trainingsensvalue{6.828} & \trainingsensvalue{21.649} & \trainingsensvalue{16.438} \\
Mark weight 0.2 & \trainingsensvalue{419.1k} & \trainingsensvalue{4.209} & \trainingsensvalue{1.106} & \trainingsensvalue{21.099} & \trainingsensvalue{11.016} & \trainingsensvalue{6.861} & \trainingsensvalue{21.561} & \trainingsensvalue{16.484} \\
\end{longtable}
\endgroup

\paragraph{Loss and predictive distribution.}
The time loss is evaluated on next-event delays normalized by the context mean inter-event time, using the same scale as the normalized time quantiles in \eqref{eq:time_quantile_decoder}. The timing and mark losses are combined using the weights in \eqref{eq:efm_pretraining_loss}; examples whose target mark has not appeared in the context do not contribute to either term. Candidate-conditional CDFs are formed by linear interpolation between quantile knots, with zero delay as the lower endpoint and the upper endpoint $q_{0.9}+(q_{0.9}-q_{0.8})$ (Appendix~\ref{app:problem}). Their type-probability-weighted mixture is inverted to obtain the marginal quantiles used for prediction.

\section{Extended Results}
\label{app:extended_results}

\subsection{Targeted Scenario Metrics}

Each targeted scenario is constructed as described in \S\ref{subsec:datasets}
(``Synthetic processes'') and evaluated with the protocol in
\S\ref{subsec:synthetic_eval_protocols} (``Targeted scenarios'').
Table~\ref{tab:synthetic_dataset_results} reports per-scenario type accuracy,
time RMSE, Brier score, CRPS, and eight-event OTD. The grouped synthetic columns of
Table~\ref{tab:main_results} instead summarize type accuracy and CRPS.

Because the scenarios' mean inter-arrival times span more than a factor of five,
an unweighted average of raw CRPS values would be dominated by scenarios with
larger time scales. Table~\ref{tab:main_results} therefore normalizes each
scenario's CRPS by its mean inter-arrival time before averaging, whereas type
accuracy is averaged unweighted. The per-scenario RMSE and CRPS values here remain in raw
units so their absolute magnitudes are interpretable.

\providecommand{\synthvalue}[1]{#1}
\providecommand{\synthbest}[1]{\textbf{#1}}
\providecommand{\synthsecond}[1]{\underline{#1}}
\begin{table}[p]
\centering
\caption{Results on the targeted length-128 synthetic datasets. Columns are Event Cycle, Overlapping Cycles, Counting Cycle, Event Bursts, Type-Specific Seasonality, Stochastic Request--Response, and Shipment Deliveries. Higher is better for accuracy. Lower is better for RMSE, Brier score, CRPS, and OTD. Best results are bold and second-best results are underlined.}
\label{tab:synthetic_dataset_results}
\small
\setlength{\tabcolsep}{0pt}
\begin{tabular*}{\textwidth}{@{\extracolsep{\fill}}l ccccccc@{}}
\toprule
& \multicolumn{3}{c}{\textbf{Deterministic}} & \multicolumn{2}{c}{\textbf{Stochastic}} & \multicolumn{2}{c}{\textbf{Mixed}} \\
\cmidrule(lr){2-4} \cmidrule(lr){5-6} \cmidrule(lr){7-8}
\textbf{Model} & \textbf{Event Cycle} & \textbf{Overlap.} & \textbf{Counting} & \textbf{Bursts} & \textbf{Season.} & \textbf{Request--Resp.} & \textbf{Shipment} \\
\midrule
\multicolumn{8}{c}{\emph{Type accuracy} $\uparrow$} \\
\midrule
Mean/mode & \synthvalue{0.063} & \synthvalue{0.061} & \synthvalue{0.706} & \synthvalue{0.415} & \synthvalue{0.354} & \synthvalue{0.479} & \synthvalue{0.249} \\
Last & \synthvalue{0.000} & \synthvalue{0.000} & \synthvalue{0.700} & \synthbest{0.634} & \synthbest{0.471} & \synthvalue{0.072} & \synthvalue{0.038} \\
Qwen3.5 9B & \synthvalue{0.909} & \synthvalue{0.305} & \synthvalue{0.729} & \synthvalue{0.550} & \synthvalue{0.382} & \synthvalue{0.490} & \synthvalue{0.605} \\
FIM-PP (zs) & \synthvalue{0.247} & \synthvalue{0.171} & \synthvalue{0.714} & \synthvalue{0.349} & \synthvalue{0.334} & \synthvalue{0.415} & \synthvalue{0.269} \\
EVIL (zs) & \synthsecond{0.978} & \synthsecond{0.634} & \synthsecond{0.755} & \synthvalue{0.573} & \synthvalue{0.402} & \synthbest{0.662} & \synthbest{0.765} \\
\efm & \synthbest{0.979} & \synthbest{0.648} & \synthbest{0.775} & \synthsecond{0.602} & \synthsecond{0.428} & \synthsecond{0.657} & \synthsecond{0.718} \\
\midrule
\multicolumn{8}{c}{\emph{Time RMSE} $\downarrow$} \\
\midrule
Mean/mode & \synthvalue{1.260} & \synthsecond{0.918} & \synthbest{0.000} & \synthbest{2.470} & \synthbest{1.677} & \synthvalue{10.840} & \synthvalue{1.579} \\
Last & \synthvalue{2.000} & \synthvalue{1.485} & \synthsecond{0.000} & \synthvalue{3.180} & \synthvalue{2.257} & \synthvalue{16.789} & \synthvalue{2.126} \\
Qwen3.5 9B & \synthsecond{0.654} & \synthvalue{1.115} & \synthvalue{0.000} & \synthvalue{2.721} & \synthvalue{1.901} & \synthvalue{12.091} & \synthvalue{1.895} \\
FIM-PP (zs) & \synthvalue{1.909} & \synthvalue{1.120} & \synthvalue{0.391} & \synthsecond{2.508} & \synthvalue{1.763} & \synthvalue{11.153} & \synthvalue{1.740} \\
EVIL (zs) & \synthvalue{0.860} & \synthvalue{0.948} & \synthvalue{0.000} & \synthvalue{2.544} & \synthvalue{1.763} & \synthsecond{10.562} & \synthsecond{1.439} \\
\efm & \synthbest{0.404} & \synthbest{0.768} & \synthvalue{0.044} & \synthvalue{2.512} & \synthsecond{1.732} & \synthbest{10.169} & \synthbest{1.404} \\
\midrule
\multicolumn{8}{c}{\emph{Brier score} $\downarrow$} \\
\midrule
Mean/mode & \synthvalue{0.782} & \synthvalue{0.859} & \synthsecond{0.404} & \synthsecond{0.665} & \synthsecond{0.687} & \synthsecond{0.648} & \synthvalue{0.781} \\
Last & \synthvalue{2.000} & \synthvalue{2.000} & \synthvalue{0.599} & \synthvalue{0.732} & \synthvalue{1.057} & \synthvalue{1.856} & \synthvalue{1.923} \\
Qwen3.5 9B & \synthvalue{0.182} & \synthvalue{1.391} & \synthvalue{0.543} & \synthvalue{0.900} & \synthvalue{1.236} & \synthvalue{1.019} & \synthvalue{0.790} \\
FIM-PP (zs) & \synthvalue{0.973} & \synthvalue{1.017} & \synthvalue{0.488} & \synthvalue{0.774} & \synthvalue{0.788} & \synthvalue{0.698} & \synthvalue{0.856} \\
EVIL (zs) & \synthbest{0.044} & \synthsecond{0.731} & \synthvalue{0.490} & \synthvalue{0.854} & \synthvalue{1.197} & \synthvalue{0.676} & \synthsecond{0.470} \\
\efm & \synthsecond{0.045} & \synthbest{0.469} & \synthbest{0.318} & \synthbest{0.552} & \synthbest{0.667} & \synthbest{0.450} & \synthbest{0.425} \\
\midrule
\multicolumn{8}{c}{\emph{CRPS} $\downarrow$} \\
\midrule
Mean/mode & \synthvalue{1.042} & \synthvalue{0.734} & \synthbest{0.000} & \synthvalue{1.578} & \synthvalue{1.130} & \synthvalue{7.147} & \synthvalue{1.111} \\
Last & \synthvalue{1.623} & \synthvalue{1.152} & \synthsecond{0.000} & \synthvalue{1.724} & \synthvalue{1.419} & \synthvalue{10.709} & \synthvalue{1.446} \\
Qwen3.5 9B & \synthsecond{0.172} & \synthvalue{0.752} & \synthvalue{0.000} & \synthvalue{1.322} & \synthvalue{1.084} & \synthvalue{5.722} & \synthvalue{1.054} \\
FIM-PP (zs) & \synthvalue{1.379} & \synthvalue{0.724} & \synthvalue{0.297} & \synthsecond{1.137} & \synthsecond{0.901} & \synthsecond{5.165} & \synthvalue{0.949} \\
EVIL (zs) & \synthvalue{0.657} & \synthsecond{0.724} & \synthvalue{0.000} & \synthvalue{1.360} & \synthvalue{1.081} & \synthvalue{5.535} & \synthsecond{0.908} \\
\efm & \synthbest{0.137} & \synthbest{0.431} & \synthvalue{0.018} & \synthbest{1.103} & \synthbest{0.839} & \synthbest{4.081} & \synthbest{0.624} \\
\midrule
\multicolumn{8}{c}{\emph{Eight-event autoregressive OTD} $\downarrow$} \\
\midrule
Mean/mode & \synthvalue{35.999} & \synthvalue{22.219} & \synthsecond{8.418} & \synthbest{31.156} & \synthbest{25.077} & \synthsecond{119.542} & \synthvalue{26.072} \\
Last & \synthvalue{64.019} & \synthvalue{35.152} & \synthvalue{13.359} & \synthvalue{36.665} & \synthvalue{33.931} & \synthvalue{180.126} & \synthvalue{40.658} \\
Qwen3.5 9B & \synthvalue{22.873} & \synthvalue{31.771} & \synthvalue{9.379} & \synthvalue{41.729} & \synthvalue{35.821} & \synthvalue{181.677} & \synthvalue{38.642} \\
FIM-PP (zs) & \synthvalue{49.787} & \synthvalue{27.033} & \synthvalue{9.426} & \synthsecond{31.948} & \synthvalue{26.977} & \synthvalue{124.385} & \synthvalue{28.813} \\
EVIL (zs) & \synthsecond{7.879} & \synthsecond{13.407} & \synthvalue{9.289} & \synthvalue{36.696} & \synthvalue{31.907} & \synthvalue{129.720} & \synthbest{19.108} \\
\efm & \synthbest{3.861} & \synthbest{9.576} & \synthbest{8.089} & \synthvalue{33.097} & \synthsecond{26.714} & \synthbest{118.873} & \synthsecond{20.642} \\
\bottomrule
\end{tabular*}
\end{table}

\subsection{Additional Benchmark Metrics}
\label{app:additional_metrics}

Tables~\ref{tab:appendix_next_event_metrics},
\ref{tab:appendix_distribution_metrics}, and
\ref{tab:appendix_long_horizon_metrics} report all evaluation metrics with
sequence-bootstrap confidence intervals for the five EasyTPP datasets and grouped synthetic
scenarios. They include the zero-shot baseline block and \efm{} from
Table~\ref{tab:main_results}; ablation results are reported separately in the preceding ablation
sections. In accordance with Appendix~\ref{subsec:baselines}, the EVIL row uses the synthetic-data
variant.

\providecommand{\appendixresultci}[3]{\begin{tabular}[t]{@{}c@{}}#1\\[-2pt]{\scriptsize [#2,#3]}\end{tabular}}
\providecommand{\appendixbestci}[3]{\begin{tabular}[t]{@{}c@{}}\textbf{#1}\\[-2pt]{\scriptsize [#2,#3]}\end{tabular}}
\providecommand{\appendixsecondci}[3]{\begin{tabular}[t]{@{}c@{}}\underline{#1}\\[-2pt]{\scriptsize [#2,#3]}\end{tabular}}
\begin{table}[p]
\centering
\caption{Type accuracy and point-time errors on the five EasyTPP datasets and grouped synthetic scenarios. Entries report point estimates and sequence-bootstrap 95\% confidence intervals. Synthetic accuracy is averaged unweighted; MAE and RMSE are normalized by scenario mean inter-arrival time before group averaging. Best point estimates are bold and second-best point estimates are underlined.}
\label{tab:appendix_next_event_metrics}
\small
\setlength{\tabcolsep}{0pt}
\begin{tabular*}{\textwidth}{@{\extracolsep{\fill}}l ccccc ccc@{}}
\toprule
& \multicolumn{5}{c}{\textbf{Real}} & \multicolumn{3}{c}{\textbf{Synthetic}} \\
\cmidrule(lr){2-6} \cmidrule(lr){7-9}
\textbf{Model} & \textbf{Retweet} & \textbf{Taxi} & \textbf{Taobao} & \textbf{StackOv.} & \textbf{Amazon} & \textbf{Det.} & \textbf{Stoch.} & \textbf{Mixed} \\
\midrule
\multicolumn{9}{c}{\emph{Type accuracy} $\uparrow$} \\
\midrule
Mean/mode & \appendixsecondci{0.589}{0.584}{0.594} & \appendixresultci{0.191}{0.173}{0.209} & \appendixresultci{0.515}{0.494}{0.537} & \appendixbestci{0.430}{0.415}{0.445} & \appendixbestci{0.338}{0.331}{0.345} & \appendixresultci{0.277}{0.271}{0.282} & \appendixresultci{0.384}{0.381}{0.388} & \appendixresultci{0.364}{0.363}{0.365} \\
Last & \appendixresultci{0.534}{0.530}{0.538} & \appendixresultci{0.000}{0.000}{0.000} & \appendixbestci{0.602}{0.583}{0.621} & \appendixresultci{0.303}{0.290}{0.316} & \appendixresultci{0.218}{0.212}{0.225} & \appendixresultci{0.233}{0.231}{0.236} & \appendixbestci{0.553}{0.549}{0.556} & \appendixresultci{0.055}{0.054}{0.057} \\
Qwen3.5 9B & \appendixresultci{0.582}{0.577}{0.587} & \appendixresultci{0.749}{0.731}{0.766} & \appendixresultci{0.567}{0.548}{0.587} & \appendixresultci{0.401}{0.384}{0.417} & \appendixresultci{0.318}{0.311}{0.326} & \appendixresultci{0.647}{0.643}{0.652} & \appendixresultci{0.466}{0.462}{0.470} & \appendixresultci{0.548}{0.544}{0.551} \\
FIM-PP (zs) & \appendixresultci{0.521}{0.515}{0.528} & \appendixresultci{0.280}{0.266}{0.294} & \appendixresultci{0.373}{0.351}{0.397} & \appendixresultci{0.330}{0.313}{0.345} & \appendixresultci{0.255}{0.247}{0.263} & \appendixresultci{0.377}{0.374}{0.380} & \appendixresultci{0.342}{0.337}{0.346} & \appendixresultci{0.342}{0.340}{0.345} \\
EVIL (zs) & \appendixresultci{0.571}{0.566}{0.576} & \appendixbestci{0.858}{0.848}{0.868} & \appendixresultci{0.564}{0.543}{0.584} & \appendixresultci{0.376}{0.362}{0.391} & \appendixresultci{0.292}{0.286}{0.299} & \appendixsecondci{0.789}{0.785}{0.793} & \appendixresultci{0.487}{0.484}{0.491} & \appendixbestci{0.714}{0.710}{0.717} \\
\efm & \appendixbestci{0.592}{0.587}{0.596} & \appendixsecondci{0.855}{0.844}{0.865} & \appendixsecondci{0.596}{0.577}{0.615} & \appendixsecondci{0.414}{0.399}{0.429} & \appendixsecondci{0.319}{0.312}{0.327} & \appendixbestci{0.801}{0.797}{0.805} & \appendixsecondci{0.515}{0.511}{0.519} & \appendixsecondci{0.687}{0.684}{0.691} \\
\midrule
\multicolumn{9}{c}{\emph{Time MAE} $\downarrow$} \\
\midrule
Mean/mode & \appendixresultci{2.5k}{2.5k}{2.6k} & \appendixresultci{0.174}{0.167}{0.182} & \appendixresultci{0.061}{0.058}{0.065} & \appendixresultci{0.757}{0.726}{0.789} & \appendixsecondci{0.282}{0.278}{0.287} & \appendixresultci{0.346}{0.340}{0.353} & \appendixresultci{0.975}{0.962}{0.989} & \appendixresultci{0.924}{0.911}{0.938} \\
Last & \appendixresultci{2.8k}{2.7k}{2.9k} & \appendixresultci{0.216}{0.209}{0.224} & \appendixresultci{0.067}{0.064}{0.071} & \appendixresultci{0.896}{0.860}{0.933} & \appendixresultci{0.301}{0.297}{0.307} & \appendixresultci{0.542}{0.531}{0.554} & \appendixresultci{1.136}{1.120}{1.152} & \appendixresultci{1.313}{1.294}{1.332} \\
Qwen3.5 9B & \appendixresultci{2.7k}{2.6k}{2.8k} & \appendixresultci{0.163}{0.159}{0.168} & \appendixbestci{0.044}{0.042}{0.047} & \appendixresultci{0.717}{0.688}{0.747} & \appendixresultci{0.320}{0.313}{0.328} & \appendixsecondci{0.234}{0.227}{0.241} & \appendixsecondci{0.869}{0.858}{0.881} & \appendixresultci{0.795}{0.784}{0.806} \\
FIM-PP (zs) & \appendixresultci{2.5k}{2.5k}{2.6k} & \appendixresultci{0.177}{0.173}{0.182} & \appendixresultci{0.048}{0.045}{0.051} & \appendixsecondci{0.698}{0.671}{0.726} & \appendixresultci{0.466}{0.462}{0.471} & \appendixresultci{0.532}{0.525}{0.540} & \appendixresultci{0.878}{0.867}{0.891} & \appendixresultci{0.856}{0.845}{0.869} \\
EVIL (zs) & \appendixbestci{2.4k}{2.3k}{2.4k} & \appendixbestci{0.158}{0.154}{0.164} & \appendixresultci{0.049}{0.046}{0.051} & \appendixresultci{0.714}{0.685}{0.743} & \appendixbestci{0.270}{0.265}{0.275} & \appendixresultci{0.292}{0.285}{0.298} & \appendixresultci{0.881}{0.869}{0.893} & \appendixsecondci{0.732}{0.722}{0.742} \\
\efm & \appendixsecondci{2.4k}{2.3k}{2.5k} & \appendixsecondci{0.160}{0.155}{0.165} & \appendixsecondci{0.047}{0.045}{0.050} & \appendixbestci{0.677}{0.649}{0.705} & \appendixresultci{0.285}{0.280}{0.291} & \appendixbestci{0.175}{0.171}{0.179} & \appendixbestci{0.842}{0.831}{0.854} & \appendixbestci{0.641}{0.633}{0.650} \\
\midrule
\multicolumn{9}{c}{\emph{Time RMSE} $\downarrow$} \\
\midrule
Mean/mode & \appendixresultci{16.5k}{16.0k}{17.1k} & \appendixsecondci{0.314}{0.297}{0.337} & \appendixbestci{0.129}{0.124}{0.135} & \appendixbestci{1.101}{1.057}{1.148} & \appendixbestci{0.338}{0.335}{0.341} & \appendixresultci{0.428}{0.420}{0.435} & \appendixbestci{1.492}{1.472}{1.513} & \appendixresultci{1.367}{1.348}{1.388} \\
Last & \appendixresultci{16.6k}{16.1k}{17.3k} & \appendixresultci{0.403}{0.379}{0.432} & \appendixresultci{0.171}{0.164}{0.178} & \appendixresultci{1.398}{1.346}{1.451} & \appendixresultci{0.460}{0.455}{0.464} & \appendixresultci{0.686}{0.674}{0.700} & \appendixresultci{1.958}{1.931}{1.986} & \appendixresultci{2.011}{1.982}{2.043} \\
Qwen3.5 9B & \appendixresultci{18.2k}{17.2k}{19.7k} & \appendixresultci{0.328}{0.311}{0.349} & \appendixresultci{0.133}{0.127}{0.139} & \appendixresultci{1.220}{1.174}{1.269} & \appendixresultci{0.476}{0.470}{0.482} & \appendixresultci{0.401}{0.391}{0.411} & \appendixresultci{1.664}{1.642}{1.687} & \appendixresultci{1.569}{1.547}{1.594} \\
FIM-PP (zs) & \appendixresultci{16.4k}{15.9k}{17.0k} & \appendixresultci{0.343}{0.327}{0.363} & \appendixsecondci{0.130}{0.124}{0.135} & \appendixresultci{1.184}{1.142}{1.226} & \appendixresultci{0.540}{0.537}{0.543} & \appendixresultci{0.702}{0.694}{0.710} & \appendixresultci{1.538}{1.518}{1.559} & \appendixresultci{1.445}{1.425}{1.467} \\
EVIL (zs) & \appendixbestci{15.8k}{15.3k}{16.4k} & \appendixbestci{0.314}{0.297}{0.335} & \appendixresultci{0.132}{0.127}{0.138} & \appendixsecondci{1.122}{1.079}{1.167} & \appendixresultci{0.377}{0.373}{0.380} & \appendixsecondci{0.382}{0.375}{0.390} & \appendixresultci{1.550}{1.529}{1.571} & \appendixsecondci{1.299}{1.280}{1.319} \\
\efm & \appendixsecondci{16.1k}{15.6k}{16.7k} & \appendixresultci{0.315}{0.299}{0.336} & \appendixresultci{0.131}{0.125}{0.137} & \appendixresultci{1.136}{1.086}{1.196} & \appendixsecondci{0.370}{0.366}{0.373} & \appendixbestci{0.284}{0.279}{0.290} & \appendixsecondci{1.528}{1.507}{1.549} & \appendixbestci{1.257}{1.239}{1.276} \\
\bottomrule
\end{tabular*}
\end{table}

\providecommand{\appendixresultci}[3]{\begin{tabular}[t]{@{}c@{}}#1\\[-2pt]{\scriptsize [#2,#3]}\end{tabular}}
\providecommand{\appendixbestci}[3]{\begin{tabular}[t]{@{}c@{}}\textbf{#1}\\[-2pt]{\scriptsize [#2,#3]}\end{tabular}}
\providecommand{\appendixsecondci}[3]{\begin{tabular}[t]{@{}c@{}}\underline{#1}\\[-2pt]{\scriptsize [#2,#3]}\end{tabular}}
\begin{table}[p]
\centering
\caption{Distributional next-event metrics on the five EasyTPP datasets and grouped synthetic scenarios. Entries report point estimates and sequence-bootstrap 95\% confidence intervals; lower is better. Synthetic Brier score is averaged unweighted; CRPS is normalized by scenario mean inter-arrival time before group averaging. Best point estimates are bold and second-best point estimates are underlined.}
\label{tab:appendix_distribution_metrics}
\small
\setlength{\tabcolsep}{0pt}
\begin{tabular*}{\textwidth}{@{\extracolsep{\fill}}l ccccc ccc@{}}
\toprule
& \multicolumn{5}{c}{\textbf{Real}} & \multicolumn{3}{c}{\textbf{Synthetic}} \\
\cmidrule(lr){2-6} \cmidrule(lr){7-9}
\textbf{Model} & \textbf{Retweet} & \textbf{Taxi} & \textbf{Taobao} & \textbf{StackOv.} & \textbf{Amazon} & \textbf{Det.} & \textbf{Stoch.} & \textbf{Mixed} \\
\midrule
\multicolumn{9}{c}{\emph{Brier score} $\downarrow$} \\
\midrule
Mean/mode & \appendixbestci{0.508}{0.505}{0.512} & \appendixresultci{0.640}{0.633}{0.648} & \appendixsecondci{0.638}{0.614}{0.660} & \appendixbestci{0.747}{0.735}{0.760} & \appendixbestci{0.831}{0.825}{0.836} & \appendixresultci{0.682}{0.679}{0.684} & \appendixsecondci{0.676}{0.674}{0.677} & \appendixresultci{0.715}{0.715}{0.715} \\
Last & \appendixresultci{0.933}{0.925}{0.940} & \appendixresultci{2.000}{2.000}{2.000} & \appendixresultci{0.796}{0.758}{0.833} & \appendixresultci{1.394}{1.369}{1.421} & \appendixresultci{1.563}{1.550}{1.576} & \appendixresultci{1.533}{1.529}{1.538} & \appendixresultci{0.895}{0.888}{0.901} & \appendixresultci{1.890}{1.887}{1.893} \\
Qwen3.5 9B & \appendixresultci{0.836}{0.826}{0.846} & \appendixresultci{0.502}{0.468}{0.538} & \appendixresultci{0.865}{0.825}{0.904} & \appendixresultci{1.199}{1.166}{1.231} & \appendixresultci{1.363}{1.348}{1.377} & \appendixresultci{0.705}{0.696}{0.714} & \appendixresultci{1.068}{1.061}{1.075} & \appendixresultci{0.905}{0.898}{0.911} \\
FIM-PP (zs) & \appendixresultci{0.601}{0.596}{0.606} & \appendixresultci{0.832}{0.820}{0.844} & \appendixresultci{0.805}{0.788}{0.822} & \appendixresultci{0.848}{0.837}{0.859} & \appendixresultci{0.923}{0.917}{0.929} & \appendixresultci{0.826}{0.821}{0.832} & \appendixresultci{0.781}{0.777}{0.785} & \appendixresultci{0.777}{0.775}{0.779} \\
EVIL (zs) & \appendixresultci{0.858}{0.848}{0.868} & \appendixsecondci{0.283}{0.264}{0.304} & \appendixresultci{0.872}{0.832}{0.913} & \appendixresultci{1.247}{1.217}{1.277} & \appendixresultci{1.416}{1.402}{1.429} & \appendixsecondci{0.422}{0.414}{0.430} & \appendixresultci{1.025}{1.018}{1.033} & \appendixsecondci{0.573}{0.566}{0.580} \\
\efm & \appendixsecondci{0.510}{0.506}{0.513} & \appendixbestci{0.263}{0.249}{0.279} & \appendixbestci{0.560}{0.537}{0.581} & \appendixsecondci{0.759}{0.747}{0.771} & \appendixsecondci{0.840}{0.834}{0.845} & \appendixbestci{0.277}{0.273}{0.282} & \appendixbestci{0.610}{0.607}{0.612} & \appendixbestci{0.438}{0.433}{0.442} \\
\midrule
\multicolumn{9}{c}{\emph{CRPS} $\downarrow$} \\
\midrule
Mean/mode & \appendixresultci{2.5k}{2.5k}{2.6k} & \appendixresultci{0.174}{0.167}{0.182} & \appendixresultci{0.061}{0.058}{0.065} & \appendixresultci{0.757}{0.726}{0.789} & \appendixresultci{0.282}{0.278}{0.287} & \appendixresultci{0.346}{0.340}{0.353} & \appendixresultci{0.975}{0.962}{0.989} & \appendixresultci{0.924}{0.911}{0.938} \\
Last & \appendixresultci{2.8k}{2.7k}{2.9k} & \appendixresultci{0.216}{0.209}{0.224} & \appendixresultci{0.067}{0.064}{0.071} & \appendixresultci{0.896}{0.860}{0.933} & \appendixresultci{0.301}{0.297}{0.307} & \appendixresultci{0.542}{0.531}{0.554} & \appendixresultci{1.136}{1.120}{1.152} & \appendixresultci{1.313}{1.294}{1.332} \\
Qwen3.5 9B & \appendixresultci{2.7k}{2.6k}{2.8k} & \appendixresultci{0.163}{0.159}{0.168} & \appendixresultci{0.044}{0.042}{0.047} & \appendixresultci{0.717}{0.688}{0.747} & \appendixresultci{0.320}{0.313}{0.328} & \appendixsecondci{0.234}{0.227}{0.241} & \appendixresultci{0.869}{0.858}{0.881} & \appendixresultci{0.795}{0.784}{0.806} \\
FIM-PP (zs) & \appendixresultci{2.5k}{2.4k}{2.5k} & \appendixresultci{0.166}{0.162}{0.171} & \appendixbestci{0.042}{0.039}{0.044} & \appendixsecondci{0.642}{0.616}{0.670} & \appendixresultci{0.440}{0.436}{0.445} & \appendixresultci{0.488}{0.482}{0.495} & \appendixsecondci{0.736}{0.726}{0.746} & \appendixsecondci{0.717}{0.707}{0.727} \\
EVIL (zs) & \appendixsecondci{2.4k}{2.3k}{2.4k} & \appendixsecondci{0.158}{0.154}{0.164} & \appendixresultci{0.049}{0.046}{0.051} & \appendixresultci{0.714}{0.685}{0.743} & \appendixsecondci{0.270}{0.265}{0.275} & \appendixresultci{0.292}{0.285}{0.298} & \appendixresultci{0.881}{0.869}{0.893} & \appendixresultci{0.732}{0.722}{0.742} \\
\efm & \appendixbestci{2.2k}{2.2k}{2.3k} & \appendixbestci{0.137}{0.133}{0.142} & \appendixsecondci{0.042}{0.040}{0.045} & \appendixbestci{0.556}{0.533}{0.580} & \appendixbestci{0.225}{0.222}{0.228} & \appendixbestci{0.145}{0.142}{0.148} & \appendixbestci{0.701}{0.691}{0.710} & \appendixbestci{0.525}{0.518}{0.532} \\
\bottomrule
\end{tabular*}
\end{table}

\providecommand{\appendixresultci}[3]{\begin{tabular}[t]{@{}c@{}}#1\\[-2pt]{\scriptsize [#2,#3]}\end{tabular}}
\providecommand{\appendixbestci}[3]{\begin{tabular}[t]{@{}c@{}}\textbf{#1}\\[-2pt]{\scriptsize [#2,#3]}\end{tabular}}
\providecommand{\appendixsecondci}[3]{\begin{tabular}[t]{@{}c@{}}\underline{#1}\\[-2pt]{\scriptsize [#2,#3]}\end{tabular}}
\begin{table}[p]
\centering
\caption{Eight-event rollout metrics on the five EasyTPP datasets and grouped synthetic scenarios. Entries report point estimates and sequence-bootstrap 95\% confidence intervals; lower is better. Synthetic OTD is normalized by scenario mean inter-arrival time before group averaging; per-type count RMSE is averaged unweighted. Best point estimates are bold and second-best point estimates are underlined.}
\label{tab:appendix_long_horizon_metrics}
\small
\setlength{\tabcolsep}{0pt}
\begin{tabular*}{\textwidth}{@{\extracolsep{\fill}}l ccccc ccc@{}}
\toprule
& \multicolumn{5}{c}{\textbf{Real}} & \multicolumn{3}{c}{\textbf{Synthetic}} \\
\cmidrule(lr){2-6} \cmidrule(lr){7-9}
\textbf{Model} & \textbf{Retweet} & \textbf{Taxi} & \textbf{Taobao} & \textbf{StackOv.} & \textbf{Amazon} & \textbf{Det.} & \textbf{Stoch.} & \textbf{Mixed} \\
\midrule
\multicolumn{9}{c}{\emph{OTD} $\downarrow$} \\
\midrule
Mean/mode & \appendixsecondci{428.0k}{412.5k}{443.5k} & \appendixresultci{4.543}{4.217}{4.929} & \appendixbestci{1.080}{0.982}{1.190} & \appendixbestci{20.371}{19.262}{21.545} & \appendixsecondci{10.829}{10.643}{11.024} & \appendixresultci{13.899}{13.645}{14.154} & \appendixbestci{20.308}{19.475}{21.166} & \appendixresultci{17.955}{17.382}{18.597} \\
Last & \appendixresultci{527.8k}{508.3k}{547.5k} & \appendixresultci{6.159}{5.788}{6.583} & \appendixresultci{1.177}{1.063}{1.306} & \appendixresultci{26.421}{25.005}{27.894} & \appendixresultci{13.345}{13.112}{13.594} & \appendixresultci{22.959}{22.565}{23.358} & \appendixresultci{25.577}{24.462}{26.700} & \appendixresultci{27.511}{26.723}{28.359} \\
Qwen3.5 9B & \appendixresultci{509.7k}{491.0k}{529.1k} & \appendixresultci{5.617}{5.262}{6.028} & \appendixresultci{1.188}{1.079}{1.316} & \appendixresultci{26.234}{24.837}{27.711} & \appendixresultci{13.728}{13.497}{13.961} & \appendixresultci{15.122}{14.732}{15.510} & \appendixresultci{28.048}{26.869}{29.258} & \appendixresultci{26.961}{26.149}{27.840} \\
FIM-PP (zs) & \appendixresultci{475.8k}{458.7k}{493.0k} & \appendixresultci{5.567}{5.220}{5.971} & \appendixresultci{1.253}{1.143}{1.376} & \appendixresultci{24.380}{23.028}{25.791} & \appendixresultci{14.026}{13.800}{14.259} & \appendixresultci{17.449}{17.161}{17.744} & \appendixsecondci{21.304}{20.435}{22.233} & \appendixresultci{19.243}{18.645}{19.895} \\
EVIL (zs) & \appendixresultci{494.3k}{476.2k}{512.6k} & \appendixbestci{4.180}{3.826}{4.598} & \appendixresultci{1.123}{1.018}{1.246} & \appendixresultci{21.777}{20.523}{23.104} & \appendixbestci{10.470}{10.283}{10.666} & \appendixsecondci{7.919}{7.709}{8.147} & \appendixresultci{24.820}{23.656}{25.983} & \appendixsecondci{16.429}{15.776}{17.141} \\
\efm & \appendixbestci{421.9k}{406.7k}{437.5k} & \appendixsecondci{4.259}{3.903}{4.663} & \appendixsecondci{1.086}{0.986}{1.201} & \appendixsecondci{21.213}{19.982}{22.506} & \appendixresultci{11.005}{10.808}{11.208} & \appendixbestci{5.902}{5.723}{6.087} & \appendixresultci{21.602}{20.614}{22.617} & \appendixbestci{16.097}{15.487}{16.763} \\
\midrule
\multicolumn{9}{c}{\emph{Per-type count RMSE} $\downarrow$} \\
\midrule
Mean/mode & \appendixbestci{1.653}{1.601}{1.704} & \appendixresultci{1.462}{1.387}{1.535} & \appendixsecondci{1.952}{1.854}{2.060} & \appendixbestci{1.479}{1.426}{1.536} & \appendixsecondci{1.579}{1.551}{1.606} & \appendixresultci{1.069}{1.040}{1.098} & \appendixbestci{2.138}{2.072}{2.206} & \appendixresultci{1.332}{1.293}{1.374} \\
Last & \appendixresultci{3.341}{3.260}{3.421} & \appendixresultci{3.874}{3.827}{3.924} & \appendixresultci{2.614}{2.440}{2.794} & \appendixresultci{3.407}{3.310}{3.501} & \appendixresultci{3.354}{3.309}{3.399} & \appendixresultci{3.339}{3.287}{3.396} & \appendixresultci{3.739}{3.636}{3.843} & \appendixresultci{3.517}{3.485}{3.551} \\
Qwen3.5 9B & \appendixresultci{2.878}{2.807}{2.954} & \appendixresultci{2.918}{2.802}{3.027} & \appendixresultci{2.550}{2.382}{2.725} & \appendixresultci{3.190}{3.106}{3.277} & \appendixresultci{2.938}{2.898}{2.980} & \appendixresultci{1.892}{1.845}{1.940} & \appendixresultci{4.126}{4.025}{4.227} & \appendixresultci{3.127}{3.089}{3.162} \\
FIM-PP (zs) & \appendixresultci{2.239}{2.190}{2.290} & \appendixresultci{1.753}{1.677}{1.833} & \appendixresultci{2.260}{2.186}{2.340} & \appendixresultci{1.711}{1.655}{1.770} & \appendixresultci{1.739}{1.713}{1.767} & \appendixresultci{1.778}{1.744}{1.815} & \appendixresultci{2.630}{2.547}{2.712} & \appendixresultci{1.816}{1.769}{1.862} \\
EVIL (zs) & \appendixresultci{2.541}{2.472}{2.612} & \appendixbestci{0.711}{0.631}{0.799} & \appendixresultci{2.384}{2.218}{2.552} & \appendixresultci{2.248}{2.152}{2.346} & \appendixresultci{1.925}{1.884}{1.966} & \appendixsecondci{0.936}{0.900}{0.976} & \appendixresultci{3.581}{3.474}{3.685} & \appendixsecondci{0.949}{0.907}{0.992} \\
\efm & \appendixsecondci{1.742}{1.690}{1.795} & \appendixsecondci{0.860}{0.783}{0.948} & \appendixbestci{1.857}{1.749}{1.965} & \appendixsecondci{1.544}{1.487}{1.610} & \appendixbestci{1.527}{1.503}{1.554} & \appendixbestci{0.488}{0.458}{0.519} & \appendixsecondci{2.347}{2.273}{2.426} & \appendixbestci{0.876}{0.841}{0.912} \\
\bottomrule
\end{tabular*}
\end{table}

\clearpage
\section{Event Structural Simulator Details}
\label{app:ses_details}
This appendix provides a detailed description of the EventSS prior from Section~\ref{sec:ses} and specifies the configuration used for the results in Table~\ref{tab:main_results}. Following the hierarchy in \eqref{eq:ses_world_hierarchy}, EventSS samples a new event-generating world for each training sequence. Structural and Markov worlds are sampled with equal probability as two parameterizations of the same queue simulator. Structural worlds use a directed dependency graph, while Markov worlds restrict each event to one successor sampled from a transition matrix. The sections below detail the graph, source, state, policy, and delay components.

\subsection{Dependency Graph for Structural Worlds}
\label{ssec:dependency_graph}
Conditional on structural mode, EventSS samples the following:
\begin{enumerate}
    \item A directed acyclic graph structure with a hyperprior on several different types of DAGs defined in Table~\ref{tab:ses_graph_space},
    \item An active mark count $K$, sampled from a geometric distribution with probability 0.55 and uniformly from $\{2,\ldots,K_{\mathrm{req}}\}$ otherwise. The geometric draw is clipped at the batch cap $K_{\mathrm{req}}$. Markov worlds use the same prior.
    \item A root count equal to one with probability 0.60, two with probability 0.25, and three to five with total probability 0.15, clipped at $K$. Edges are removed or added to realize this count.
\end{enumerate}

Together, these choices define a dependency graph $G$ that determines which event types can affect the future generation of other types.
The graph is acyclic. Self-triggering is sampled separately by the recurrence policy in Appendix~\ref{ssec:opportunity_policy_appendix}.

\paragraph{Chain motifs.}
With probability 0.35, EventSS selects a subset of a structural graph and converts it into a chain that follows the graph's topological order. Incoming edges to chain nodes are removed except for the preceding chain edge.

\begin{table}[ht]
\centering
\caption{Structural graph-family prior.}
\label{tab:ses_graph_space}
\begin{tabular}{@{}lrl@{}}
\toprule
\textbf{Family} & \textbf{Probability} & \textbf{Additional range} \\
\midrule
Pipeline & 0.25 & Directed chain. \\
Fan-out & 0.15 & Out-degree 2--5. \\
Fan-in & 0.15 & In-degree 2--5. \\
Diamond & 0.10 & 2--4 parallel branches. \\
Layered DAG & 0.15 & 3--6 layers; edge probability $[0.2,0.6]$. \\
Cascade tree & 0.10 & 2--4 children per internal node. \\
Grown DAG & 0.10 & Incremental random attachment. \\
\bottomrule
\end{tabular}
\end{table}

\subsection{Transition Matrices for Markov Worlds}
\label{sssec:ses_markov_worlds}

Conditional on Markov mode, EventSS samples one of the transition structures in Table~\ref{tab:ses_markov_space}. Each connected component is seeded with one event at time zero.

\begin{table}[ht]
\centering
\caption{Markov graph-family prior.}
\label{tab:ses_markov_space}
\begin{tabular}{@{}lr@{}}
\toprule
\textbf{Family} & \textbf{Probability} \\
\midrule
Dense & 0.15 \\
Bursty & 0.35 \\
Sparse & 0.35 \\
Block & 0.15 \\
\bottomrule
\end{tabular}
\end{table}

Dense rows place mass over all marks with Dirichlet concentration sampled log-uniformly from $[0.1,3]$. Sparse rows select one to four destinations and use concentration sampled log-uniformly from $[0.03,0.5]$. Bursty worlds designate $\max(1,\lfloor0.4K\rfloor)$ marks as bursty, sample concentration log-uniformly from $[0.01,0.5]$, assign bursty self-transition probability uniformly on $[0.4,0.8]$, and assign other self-transition probabilities uniformly on $[0,0.15]$. Block worlds create two or three disconnected recurrent components and use dense rows within each component. After each event, the transition row selects one successor and its delay law schedules one opportunity. Markov execution does not evaluate the structural map or opportunity policy.

\paragraph{Cycle motifs.}
With probability 0.35, EventSS samples an ordered tuple of marks, increases the corresponding cycle-transition probabilities, and proportionally reduces other transition weights.

\subsection{Root Source Processes \texorpdfstring{$B_r$}{B} and Markov Initialization}
\label{ssec:ses_root_process_appendix}

For structural worlds, root nodes follow one of three arrival processes: stationary renewal, periodic Poisson, or decaying Poisson, with probabilities given in Table~\ref{tab:ses_root_space}. These processes initialize and subsequently update the opportunity queue. Markov worlds do not use exogenous root processes; instead, each connected component places one initial opportunity at time zero.

\begin{table}[ht]
\centering
\caption{Root source-process prior.}
\label{tab:ses_root_space}
\begin{tabular}{@{}lr@{}}
\toprule
\textbf{Root mode} & \textbf{Probability} \\
\midrule
Stationary renewal & 0.60 \\
Periodic Poisson & 0.20 \\
Decaying Poisson & 0.20 \\
\bottomrule
\end{tabular}
\end{table}

Stationary roots follow a renewal process with a delay distribution from Appendix~\ref{ssec:delay_law_appendix}. Periodic and decaying roots follow Poisson processes with initial rate multipliers sampled log-uniformly from $[0.5,2]$. Periodic amplitudes are uniform on $[0.3,1.5]$, with periods spanning 4--20 characteristic root intervals. Decaying roots select linear or exponential decay with equal probability, use floors between 0.02 and 0.15 of the initial rate, and sample scaled decay parameters log-uniformly from $[0.005,0.08]$.

\subsection{State Encoder \texorpdfstring{$S_\kappa$}{S}}
\label{ssec:state_encoder_appendix}
Each event type has a state encoder that summarizes its mark-restricted history up to time $t$ for use by the opportunity policy. From
$\mathcal{H}_t^\kappa=\{(\tau_i,\kappa_i)\in\mathcal{H}_t:\kappa_i=\kappa\}$,
it computes summary statistics $a_\kappa(t)=A_\kappa(\mathcal H_t^\kappa)$,
including count, span, recency, and rate, over a history capacity sampled
uniformly from $\{1,2,3\}$. A perceptron then produces
$s_\kappa(t) = \boldsymbol{\eta}_\kappa\odot \left[\sigma_\kappa^S\!\left(W_\kappa a_\kappa(t)\right)+\mathbf b_\kappa\right]$.
Its per-type parameters $\boldsymbol{\eta}_\kappa, \sigma_\kappa^S, W_\kappa, \mathbf b_\kappa$ are sampled with the world as specified in Table~\ref{tab:ses_state_space}.
\begin{table}[ht]
\centering
\caption{Sample space for the state encoder $S_\kappa$.}
\label{tab:ses_state_space}
\begin{tabularx}{\textwidth}{@{}p{3.2cm}X@{}}
\toprule
\textbf{Parameter} & \textbf{Sample space} \\
\midrule
Raw statistics $a_\kappa(t)$ & Capacity-normalized count, normalized span, transformed recency, normalized empirical rate, exponentially decayed activity, and inverted clipped inter-arrival coefficient of variation. \\
Projection matrix $W_\kappa$ & Gaussian entries with Xavier scale $2/(d+6)$. \\
Bias $\mathbf b_\kappa$ & Each coordinate uniform on $[-0.5,0.5]$. \\
Activation $\sigma_\kappa^S$ & Uniform over identity, tanh, sine, absolute value, SiLU, and sigmoid. \\
Output amplitude $\boldsymbol{\eta}_\kappa$ & Each coordinate uniform on $[-1,1]$. \\
Output dimension & $d=6$. \\
\bottomrule
\end{tabularx}
\end{table}

\subsection{Structural Map \texorpdfstring{$\phi_\kappa$}{phi}}
\label{ssec:structural_map_appendix}

Each mark receives a fixed attribute vector $a_\kappa^{\mathrm{attr}}$ sampled with the world. For a trigger $j\!\to\!\kappa$ at time $t$, the structural map combines the attributes and current states of the target, its parents, and the triggering parent:
\begin{equation}
x_{\kappa\leftarrow j}(t)
=
\operatorname{Concat}\!\left(
a_\kappa^{\mathrm{attr}},
s_\kappa(t),
\{a_p^{\mathrm{attr}},s_p(t)\}_{p\in\mathcal P_\kappa},
a_j^{\mathrm{attr}},
s_j(t)
\right),
\label{eq:ses_structural_map_input}
\end{equation}
and maps it to the latent structural response
\begin{equation}
z_{\kappa\leftarrow j}(t)
=
\phi_\kappa\!\left(x_{\kappa\leftarrow j}(t)\right)
=
\sigma_\kappa^\phi\!\left(
\operatorname{Norm}\!\left(
W_\kappa^{\phi}x_{\kappa\leftarrow j}(t)+b_\kappa^{\phi}
\right)
\right).
\label{eq:ses_structural_map}
\end{equation}
The response $z_{\kappa\leftarrow j}(t)$ conditions both the opportunity policy and delay law.

Each world samples complexity $c\sim\operatorname{Beta}(2.5,2.0)$. The state-dependence scale is zero with probability 0.25 and otherwise uniform on $[0.1,1]$. It scales the Xavier-Gaussian projection $W_\kappa^{\phi}$ and enables normalization. Zero state dependence sets the map weights to zero and uses the identity activation. The activation $\sigma_\kappa^\phi$ is sampled according to the complexity regime in Table~\ref{tab:ses_map_space}.

\begin{table}[ht]
\centering
\caption{Complexity-dependent activation vocabulary for $\phi_\kappa$.}
\label{tab:ses_map_space}
\begin{tabularx}{\textwidth}{@{}p{3.0cm}X@{}}
\toprule
\textbf{Complexity regime} & \textbf{Activation vocabulary} \\
\midrule
$c<0.33$ & Identity or tanh. \\
$0.33\le c<0.66$ & Identity, tanh, sine, SiLU, or sigmoid. \\
$c\ge0.66$ & The preceding functions plus absolute value, logarithmic, smooth-ReLU, stepwise, and modulo. \\
Zero state dependence & Identity activation with zero map weights. \\
\bottomrule
\end{tabularx}
\end{table}

\subsection{Opportunity Policy \texorpdfstring{$\Pi_\kappa$}{Pi}}
\label{ssec:opportunity_policy_appendix}

The opportunity policy $\Pi_\kappa$ converts the structural response
$z_{\kappa\leftarrow j}(t)$ produced by a trigger $j\!\to\!\kappa$ into a
queue update
\begin{equation}
\mathcal O^{+}
=
\Pi_\kappa\!\left(
\mathcal O^{-},
z_{\kappa\leftarrow j}(t)
\right).
\label{eq:ses_policy_appendix}
\end{equation}
Unlike an intensity update, this operation acts directly on individually
represented pending opportunities: it may create new opportunities, reschedule
existing ones, suppress them, or gate creation on the current structural
response.

\paragraph{Base policy families.}
Each structural non-root type draws one of three base policies:
\begin{table}[ht]
\centering
\caption{Base opportunity-policy prior for structural non-root marks.}
\label{tab:ses_policy_space}
\begin{tabular}{@{}lrl@{}}
\toprule
\textbf{Policy} & \textbf{Base probability} & \textbf{Parameter} \\
\midrule
One-to-one  & 0.80 & Creation probability $p_\kappa\sim\operatorname{Uniform}(0.3,1)$ \\
One-to-many & 0.10 & Poisson mean $\lambda_\kappa\sim\operatorname{Uniform}(2,4)$ \\
Many-to-one & 0.10 & Threshold $\theta_\kappa\sim\operatorname{Uniform}(-2,2)$ \\
\bottomrule
\end{tabular}
\end{table}

For a \emph{one-to-one} policy, each activation creates at most one new
opportunity, with a sampled creation probability. A \emph{one-to-many} policy
draws the number of new opportunities from a Poisson distribution, allowing a
single event to initiate several concurrent downstream consequences. A
\emph{many-to-one} policy instead applies a sampled threshold to the structural
response, arming or disarming a gate so that multiple upstream events can
jointly control downstream creation.

The one-to-many and many-to-one mixture weights are multiplied by world
complexity $c$ before normalization. Creation probabilities and Poisson means
are scaled by $0.25+0.75s$, where $s\sim\operatorname{Uniform}(0.6,1)$ is the structure strength, and
then by a shared offspring-budget factor. After all type-specific policies are
sampled, this factor is chosen so that the largest expected child count from
any source mark respects the sampled world-level offspring budget.

\paragraph{Offspring budget.} A world selects the low, medium, or high regime with probabilities 0.20, 0.55, and 0.25. Their ranges are $[0.05,0.20]$, $[0.20,0.55]$, and $[0.55,0.85]$. After type-specific policies are sampled, a shared creation scale ensures that the largest expected child count from any source mark does not exceed $b$.

\paragraph{Pending-opportunity updates.}
Each type receives a pending capacity sampled uniformly from $\{1,2,3\}$.
Beyond its base creation rule, a policy may alter opportunities already in the
queue. For non-self-triggering types, rescheduling is enabled with probability
$0.15c$. A rescheduled opportunity retains its original uniform delay draw but
re-evaluates its scheduled time under the current structural response and delay
law. Thus, new evidence can move an existing consequence in time without
replacing its identity.

For types with at least two parents, suppression is enabled with probability
$0.05c$. When active, pending opportunities are removed individually with a
cancellation probability sampled uniformly from $[0.3,0.7]$. Because
opportunities remain distinct queue objects, suppression can cancel selected
future consequences rather than reducing a shared aggregate rate.

\paragraph{Recurrence.}
Self-triggering is enabled with probability $0.15c$. Recursive one-to-one
creation uses probability sampled uniformly from $[0.3,0.6]$, allowing an
executed event to schedule a future event of the same type. Conditional on
self-triggering, the self-aware-only mode is selected with probability
$0.30(0.25+0.75c)$.

Together, creation, gating, rescheduling, suppression, and recurrence allow $\Pi_\kappa$ to represent one-to-one triggers, branching workflows, many-to-one gates, cancellable consequences, and overlapping event chains within the same queue.

\subsection{Delay Law \texorpdfstring{$F_\kappa$}{F}}
\label{ssec:delay_law_appendix}

For both Markov and structural worlds, delay times for opportunities of each mark follow a selected distribution family from Table~\ref{tab:ses_delay_space} with the given prior probabilities. All non-root (child) marks share the same delay family; for structural worlds, the root delay family equals the child family with probability 0.5 and is otherwise sampled independently from the same list.

\begin{table}[ht]
\centering
\caption{Delay-family prior for EventSS roots and children.}
\label{tab:ses_delay_space}
\begin{tabular}{@{}lrl@{}}
\toprule
\textbf{Family} & \textbf{Probability} & \textbf{Shape range} \\
\midrule
Deterministic & 0.05 & Not applicable \\
Exponential & 0.25 & Not applicable \\
Rayleigh & 0.15 & Not applicable \\
Log-normal & 0.20 & Log standard deviation $[0.2,1.3]$ \\
Gamma & 0.15 & Shape $[1.2,8]$ \\
Weibull & 0.10 & Shape $[0.5,3]$ \\
Uniform & 0.05 & Width fraction $[0.3,0.8]$ \\
Inverse Gaussian & 0.05 & Shape multiplier $[1,10]$ \\
\bottomrule
\end{tabular}
\end{table}
Each mark receives independently sampled delay parameters.

For a non-deterministic law, the structural response modulates the mean as
\begin{equation}
\mu_\kappa(z)
=
\mu_{\kappa,0}
\left[
1+\frac{9}{11}m
\tanh(w_{\kappa,\mu}^{\mathsf T}\bar z)
\right],
\label{eq:ses_delay_modulation}
\end{equation}
where $\bar z$ is the normalized structural response, $w_{\kappa,\mu}$ is a sampled projection, and $m$ is zero with probability 0.30 and otherwise uniform on $[0.05,1]$. A second projected coordinate controls shape where required. Each delay uses inverse-CDF sampling with fresh uniform noise.

\section{Synthetic Scenario Forecasts}
\label{app:synthetic_forecasts}

This appendix extends Figure~\ref{fig:synthetic_trajectories} with representative
trajectories from the targeted zero-shot synthetic datasets. Examples were selected to be representative of the aggregate metrics. Each plot places \efm above the
ground-truth continuation and shows zero-shot FIM-PP and EVIL in the two rows below it.
Marker shape and color identify event type, and capped bars show P10--P90 intervals.

\begin{figure}[p]
\centering
\includegraphics[width=\linewidth]{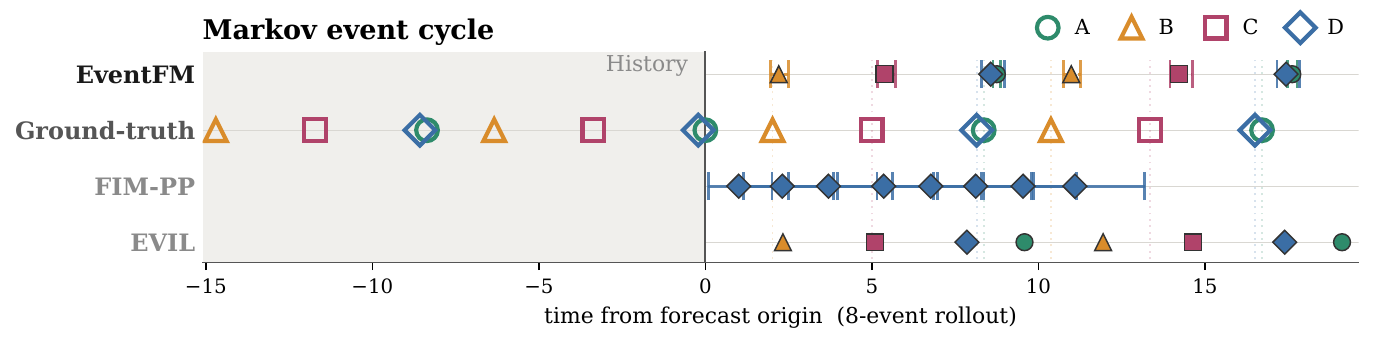}
\vspace{-0.5em}
\includegraphics[width=\linewidth]{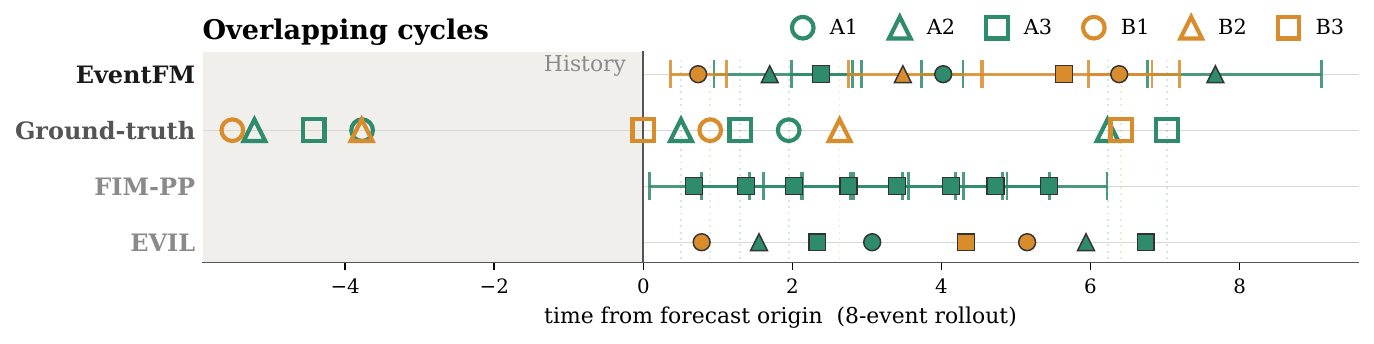}
\vspace{-0.5em}
\includegraphics[width=\linewidth]{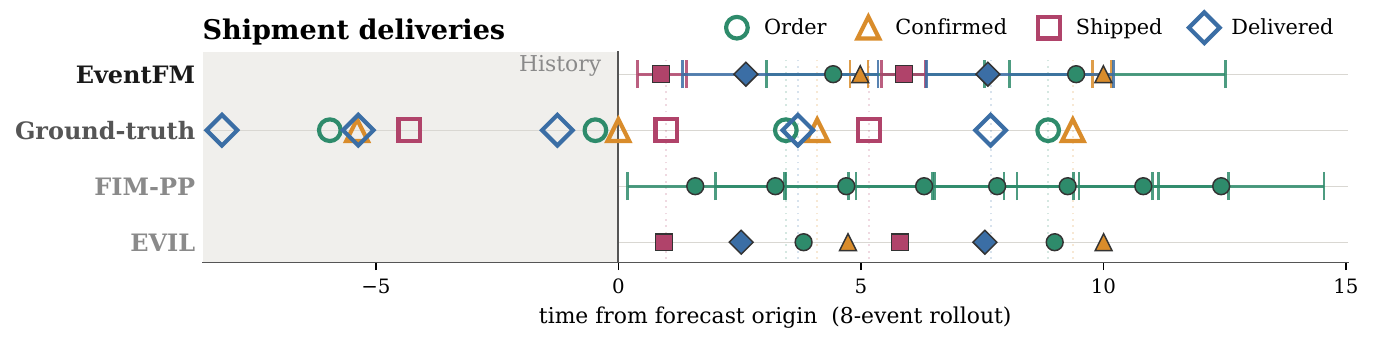}
\caption{\textbf{Deterministic cycles and workflow structure.}
Top: on the Markov event cycle, \efm and EVIL recover the event types, but EVIL's
point forecasts drift in time and FIM-PP collapses to one type. Middle: \efm follows both
interleaved cycles, whereas FIM-PP again concentrates on one type and EVIL only partially
preserves the ordering. Bottom: on overlapping shipment workflows, \efm and EVIL recover
the stage sequence while FIM-PP repeats a single type; EVIL is stronger on aggregate type
accuracy and OTD, while \efm has slightly lower timing error.}
\label{fig:appendix_structured_dual}
\end{figure}

\begin{figure}[p]
\centering
\includegraphics[width=\linewidth]{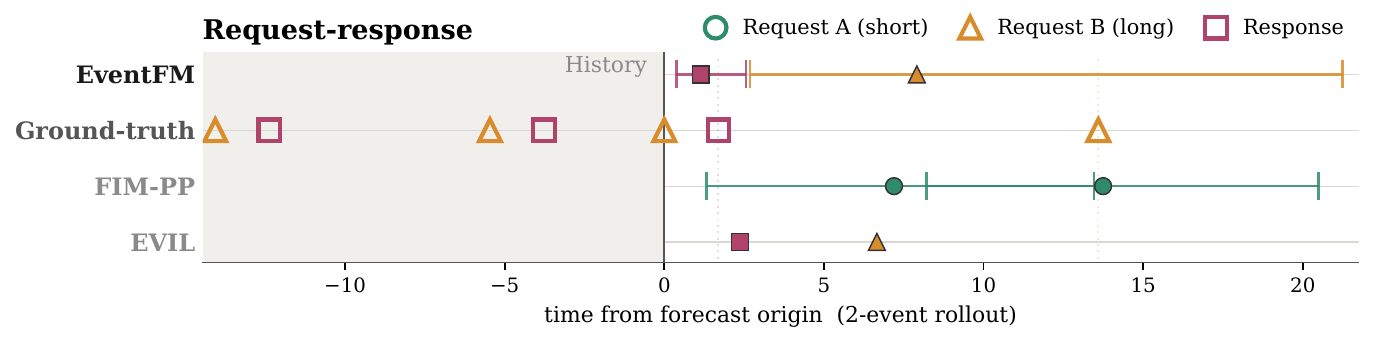}
\vspace{-0.5em}
\includegraphics[width=\linewidth]{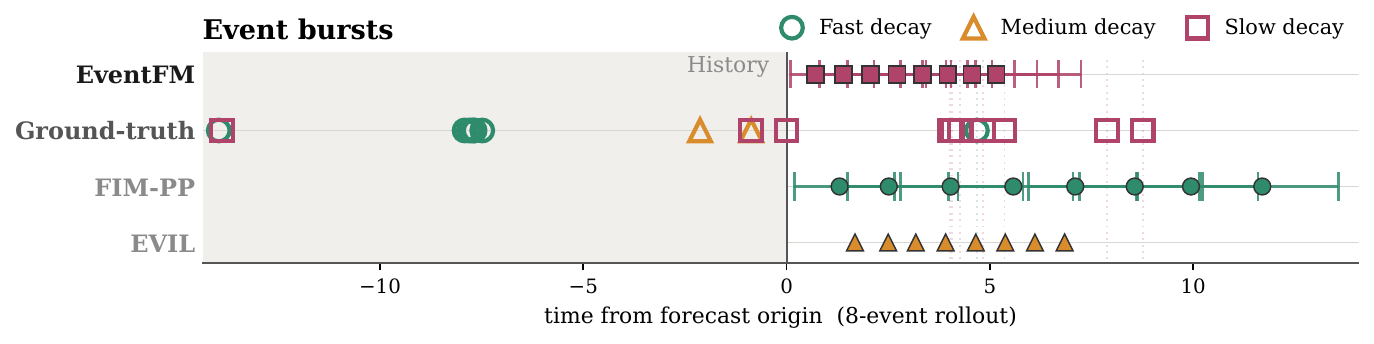}
\vspace{-0.5em}
\includegraphics[width=\linewidth]{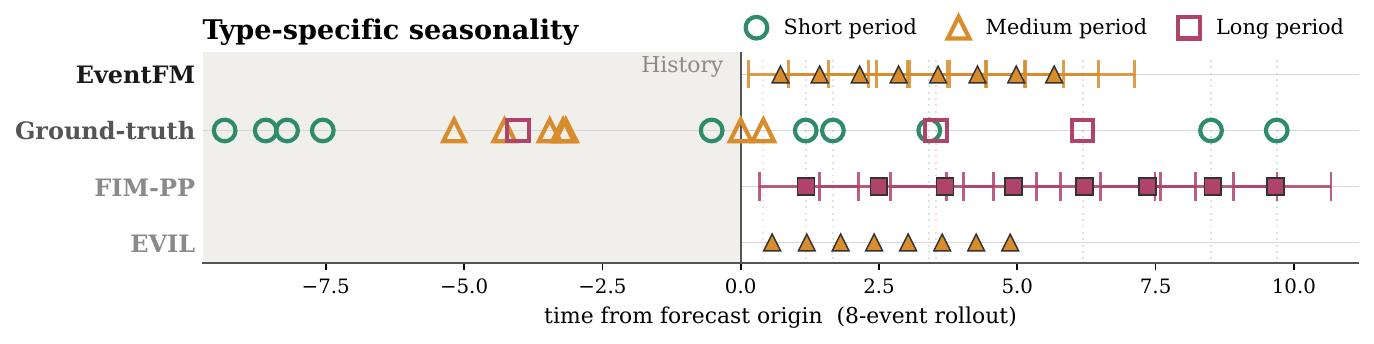}
\caption{\textbf{Request--response and stochastic structure.}
Top: after a request, \efm predicts the response and the following request with distinct
uncertainty, while FIM-PP and EVIL fail in different ways. Middle: \efm identifies the active
slow-decay burst, whereas FIM-PP and EVIL lock onto different event types. Bottom:
type-specific seasonality remains difficult: all three models reduce the mixed continuation
to a coarse dominant-period forecast rather than following the changing event types.}
\label{fig:appendix_stochastic_dual}
\end{figure}

\paragraph{Strengths and weaknesses.}
Figures~\ref{fig:appendix_structured_dual}--\ref{fig:appendix_stochastic_dual}
show \efm's clearest advantage on processes that require local state: following a
type-dependent cycle, composing interleaved schedules, or distinguishing a pending response from a new
request. FIM-PP's additive type-pair intensity prior often preserves coarse cadence but loses
this fine ordering, while EVIL frequently classifies structured event types well but is less
accurate on narrow type-dependent timing.

The examples also expose limits. EVIL is stronger than \efm on aggregate shipment type
accuracy and OTD, and FIM-PP remains competitive on aggregate burst timing and OTD.
Type-specific seasonality is a shared failure mode: the models often settle on one dominant
period class instead of tracking the mixed continuation. Thus the qualitative trajectories
support the aggregate results without implying that \efm dominates every process or metric.

\clearpage

\section{Problem Statement: An Idealized Model of EventSS and EventFM Training}
\label{app:problem}

This appendix provides an idealized mathematical abstraction of the EventSS prior
and EventFM training objective used in the analyses in
Appendices~\ref{app:bayes}--\ref{app:misspec}. The abstraction retains the key design
choices of EventSS and EventFM:
(a) a new world is sampled for every sequence;
(b) the world is executed as an explicit queue of pending opportunities, processed in time order;
(c) generative mechanisms read finite-memory, mark-local states;
(d) triggered stochastic queue updates schedule delays by inverse-CDF sampling;
(e) the model sees the history only up to time shift, time rescaling and mark
relabeling; and
(f) the model is trained with the loss specified in Section~\ref{sec:method}.
Implementation-specific details are omitted. Exact thinning for root processes is
replaced by an equivalent time-change construction; retry and fallback sampling,
data-structure choices, and batch-level caps on $K$ are omitted, with the latter
absorbed into the prior over $K$. Regularity is imposed only where required and is
stated explicitly as a restriction (Definition~\ref{def:regular}).

\subsection{Event sequences}

A world has a finite mark vocabulary $\mathcal V=\{1,\dots,K\}$, where $K$ is itself random. An event is a pair $e_i=(\tau_i,\kappa_i)\in\mathbb R_{\ge0}\times\mathcal V$.
Sequences are ordered with $\tau_1\le\tau_2\le\cdots$. Simultaneous events are possible, for example under deterministic delays, and they are ordered by the fixed rule of Section~\ref{app:problem-exec}. We write $H_n=(e_1,\dots,e_n)$ for the first $n$ events, $H_t=\{e_i:\tau_i\le t\}$ for the history up to time $t$, and $H^\kappa_t=\{e_i\in H_t:\kappa_i=\kappa\}$ for its type-$\kappa$ restriction.
The \emph{candidate set} $\mathcal K_n=\{\kappa_1,\dots,\kappa_n\}$ is the set of
marks that appear in $H_n$.

\subsection{Structural worlds}

\begin{definition}[World]\label{def:world}
A world is a pair $W=(S,\vartheta)$. The \emph{structure}
$S\in\mathcal S$ takes values in a finite set. It comprises the execution mode
(structural or Markov), the number of mark types $K$, the dependency graph $G$, the policy family of
each type, the delay family of each type, the activation of each structural
map, and the mode of each source, and discrete settings such as pending capacity and memory capacity. The \emph{parameters}
$\vartheta\in\Theta_S\subset\mathbb R^{p(S)}$ are continuous: projection
weights, rates, shapes, creation probabilities, thresholds and time scales.
The prior factorizes as $P(W)=P(S)\,P(\vartheta\mid S)$, with the coupling
through the world-level variables $\xi$ absorbed into this joint law.
\end{definition}

The split into $S$ and $\vartheta$ matters later because $S$ has finite Shannon
entropy and $\vartheta$ does not. The information-theoretic bounds we derive that use $H(W)$
apply at the level of $S$, and parameters require separate treatment.

Conditionally on $W$, a world specifies the following components.

\paragraph{(i) Graph and sources.}
$G=(\mathcal V,E)$ is a directed dependency graph. In structural worlds, $G$ is acyclic and
recurrence is represented separately by a self-triggering policy. In Markov worlds, the transition
graph may contain cycles and self-loops. Let
$\mathcal P_\kappa=\{j:(j,\kappa)\in E\}$ denote the parents of $\kappa$ and
$\mathcal C_j=\{\kappa:(j,\kappa)\in E\}$ its children. A set
$\mathcal R\subseteq\mathcal V$ of \emph{source types} receives exogenous
activity. In structural worlds $\mathcal R$ is the set of parentless types. In
Markov worlds $\mathcal R=\emptyset$ and activity comes only from the initial
configuration $\mathcal O_0$, which contains one opportunity at time $0$ per
connected component.

\paragraph{(ii) Mark-local memory and state.}
Each type $\kappa$ carries a finite-dimensional memory
$m_\kappa(t)\in\mathcal M_\kappa$. The memory is updated by a map
$m_\kappa\leftarrow U_\kappa(m_\kappa,\tau)$ when an event of type $\kappa$
occurs at $\tau$, and is constant between such events. The state is
\begin{equation}
  s_\kappa(t)=S_\kappa\big(m_\kappa(t),\,t\big)\in\mathbb R^d ,
\end{equation}
where $S_\kappa$ is continuous in $t$. This covers the finite-capacity
statistics of Appendix~\ref{ssec:state_encoder_appendix}: counts, span and rate over the last $c_\kappa$
events, recency, and exponentially decayed activity.
\paragraph{(iii) Opportunities.}
The queue $\mathcal O$ is a finite set of individually identified
opportunities $o=(\kappa_o,\tilde\tau_o,u_o,\zeta_o)$. Here $\kappa_o$ is the
target mark, $\tilde\tau_o$ the scheduled time, $u_o\in(0,1)$ the stored
uniform draw, and $\zeta_o$ the trigger record (triggering event, mark and
time). Each type also carries a mechanism state $g_\kappa$ from a finite set;
this holds the gate status of many-to-one policies.

\paragraph{(iv) Delay laws.}
For each type, $F_\kappa(\cdot\mid z)$ is a distribution on $(0,\infty)$
indexed by a response $z$. It may have atoms, as with deterministic families.
Scheduling is by inverse CDF:
\begin{equation}\label{eq:J-delay}
  \tilde\tau_o=t_{\mathrm{ref}}+F_\kappa^{-1}(u_o\mid z).
\end{equation}
A newly created opportunity uses a fresh draw $u_o\sim\mathrm{Unif}(0,1)$ and
sets $t_{\mathrm{ref}}$ equal to the trigger time. A rescheduled opportunity keeps
its stored $u_o$ and re-evaluates~\eqref{eq:J-delay} under the current
response. Delays are strictly positive, so every opportunity is
scheduled strictly after the event that created or rescheduled it.

\paragraph{(v) Sources.}
The source of type $r\in\mathcal R$, denoted $B_r$ in Appendix~\ref{ssec:ses_root_process_appendix}, always holds exactly one pending source opportunity.
When it executes at time $t$, the next one is scheduled at
$t+F_r^{-1}(u\mid t,m_r(t))$ with a fresh $u$. Stationary renewal sources do
not depend on $t$. Periodic, decaying and envelope-modulated Poisson sources do,
through the time change $F_r(\delta\mid t)=1-\exp\{-\int_t^{t+\delta}\lambda_r(v)\,dv\}$.
This generates the same law as thinning.

\paragraph{(vi) Triggered response.}
When an event of type $j$ occurs at time $t$, the queue and mechanism states are
updated by a stochastic operator
\begin{equation}\label{eq:J-response}
  (\mathcal O^+,g^+)\sim\Gamma^W_j\big(\cdot\mid \mathcal O^-,g^-,s(t),t\big),
\end{equation}
where $s(t)=(s_1(t),\dots,s_K(t))$. Two constraints encode the queue semantics
of EventSS:
(a) $\Gamma^W_j$ may create, cancel or reschedule only opportunities whose
target mark is a child of $j$, and may change only the mechanism states of
those children;
(b) it respects the per-type pending capacities.
The two execution modes are instances of this operator.
\begin{itemize}[leftmargin=*]
\item \emph{Structural.} The children $\kappa\in\mathcal C_j$ are processed in
a fixed order. For each child, a latent response
$z_{\kappa\leftarrow j}(t)=\phi_\kappa\big(s_\kappa(t),s_{\mathcal P_\kappa}(t),s_j(t)\big)$
is computed, and the child's policy then applies
$(\mathcal O,g_\kappa)\leftarrow\Pi_\kappa(\mathcal O,g_\kappa,z_{\kappa\leftarrow j}(t))$.
The policy covers creation (one-to-one, one-to-many or gated), suppression and
rescheduling, with delays drawn by~\eqref{eq:J-delay}. Persistent mark
attributes are constants of $W$ and are absorbed into $\phi_\kappa$.
\item \emph{Markov.} A single successor $\kappa\sim T_W(j,\cdot)$ is drawn, and
one opportunity for $\kappa$ is created with delay law $F_\kappa$.
\end{itemize}

\subsection{Execution}\label{app:problem-exec}

The simulator state is
$Z_t=\big(t,\mathcal O_t,(m_\kappa(t))_\kappa,(g_\kappa(t))_\kappa\big)$.
Between events it changes only through $t$, so $(Z_t)$ is a
piecewise-deterministic Markov process. For worlds whose sources do not depend
on absolute time, the $t$ coordinate can be dropped. Starting from
$\mathcal O_0$, which contains the initial source opportunities or Markov
seeds, the simulator repeats four steps:
\begin{enumerate}
\item Select $o^\star=\arg\min_{o\in\mathcal O}(\tilde\tau_o,\iota_o)$, where
$\iota_o$ is a fixed tie-breaking key such as the creation index. Emit
$e_{n+1}=(\tilde\tau_{o^\star},\kappa_{o^\star})$ and remove $o^\star$ from
the queue.
\item Update the memory $m_{\kappa_{n+1}}$.
\item If $\kappa_{n+1}\in\mathcal R$, schedule the next source opportunity as
in item~(v).
\item Apply $\Gamma^W_{\kappa_{n+1}}$ from~\eqref{eq:J-response}.
\end{enumerate}
We write $P(\cdot\mid W)$ for the induced law of the event sequence, and
$P(e_{n+1}\in\cdot\mid H_n,W)$ for its next-event conditional. We assume that
every world produces infinitely many events almost surely. This holds for Markov worlds, and for structural worlds with at least one
source, provided each Poisson-type source has rate bounded below; renewal
sources always generate infinitely many events. Retry and fallback sampling is therefore not modeled.

\begin{remark}[The queue is latent]\label{rem:latent}
The history $H_n$ does not determine $Z_{\tau_n}$. Pending opportunities,
their stored draws and the gate states are all unobserved. Hence
$P(e_{n+1}\mid H_n,W)$ is a filtering distribution that integrates over the
hidden queue, and the event sequence is a \emph{hidden}-state process even
when $W$ is known. Properties of $(Z_t)$, such as stability and ergodicity, do
not transfer automatically to properties of $P(e_{n+1}\mid H_n,W)$.
\end{remark}

\begin{definition}[Regularity restrictions]\label{def:regular}
Later results may assume a subset of the following conditions.
\begin{description}
\item[(R1) Continuous delays.] Every $F_\kappa(\cdot\mid z)$ and every source
delay law has a density with respect to Lebesgue measure. This excludes the
deterministic family and deterministic motif delays; under (R1), ties occur
with probability zero apart from initial seeds.
\item[(R2) Time homogeneity.] Sources do not depend on absolute time. This
excludes periodic and decaying modes and the global envelope.
\item[(R3) Single seeding.] $\mathcal O_0$ contains at most one opportunity at
any given time.
\end{description}
\end{definition}

\subsection{Model class and training objective}

\paragraph{Invariances.}
For $n\ge2$ with $s_n=\tau_n-\tau_1>0$, let $\nu(H_n)$ be the equivalence class of $H_n$ under time shifts, positive time rescalings and relabelings of marks.
This is the information EventFM reads. Its inputs are
$(\tau_i-\tau_1)/s_n$, the ratios $\Delta\tau_i/\bar\Delta_n$ with
$\bar\Delta_n=s_n/(n-1)$, per-pass random mark codes, and the relabeling-invariant
mark-context features (Section~\ref{sec:method}). When all context events share one
timestamp, $\nu$ is undefined; under (R1) and (R3) this has probability zero.
Write $\delta_{n+1}=(\tau_{n+1}-\tau_n)/\bar\Delta_n$ for the normalized next
delay, which is invariant to shift and rescaling.

Because $\nu$ forgets mark identities, marks are identified by their canonical labels, i.e., by order of first appearance in $H_n$, with a new mark receiving label $|\mathcal K_n|+1$ (Appendix~\ref{app:bayes}). Events
such as $\{\kappa_{n+1}=k\}$ are read in these labels, and
$e^\circ_{n+1}=(\ell_{n+1}(\kappa_{n+1}),\delta_{n+1})$.

\paragraph{Outputs.}
Given $H_n$, the model outputs two quantities, both of which depend on $H_n$
only through $\nu(H_n)$, equivariantly in the candidate labels:
\begin{itemize}
\item a distribution $p_\theta(\cdot\mid H_n)$ on $\mathcal K_n$;
\item for each $k\in\mathcal K_n$, nondecreasing normalized-delay quantiles
$q_{\theta,\alpha}(k,H_n)$, $\alpha\in\mathcal A$, with absolute quantiles
$\hat Q_\alpha(k,H_n)=\tau_n+\bar\Delta_n\,q_{\theta,\alpha}(k,H_n)$.
\end{itemize}

\paragraph{Training distribution.}
Each training example is generated by drawing $N\sim P_N$ on
$\{3,\dots,N_{\max}\}$ (uniform, with $N_{\max}=256$), then $W\sim P(W)$ and
$H_N\sim P(\cdot\mid W)$. The first event is shifted to time $0$, and the
example is $(H_n,e_{n+1})$ with $n=N-1$. Let $\mathbb P$ denote the joint law
of $(N,W,H_N)$.

\paragraph{Objective.}
EventFM minimizes
\begin{equation}\label{eq:J-loss}
\mathcal L(\theta)=\mathbb E_{\mathbb P}\Big[\mathbb 1\{\kappa_{n+1}\in\mathcal K_n\}
\Big(\lambda_\kappa\big(-\log p_\theta(\kappa_{n+1}\mid H_n)\big)
+\frac{\lambda_\tau}{|\mathcal A|}\sum_{\alpha\in\mathcal A}
\rho_\alpha\big(\delta_{n+1}-q_{\theta,\alpha}(\kappa_{n+1},H_n)\big)\Big)\Big],
\end{equation}
where $\rho_\alpha(u)=u(\alpha-\mathbb 1\{u<0\})$ is the pinball loss. This is~\eqref{eq:efm_pretraining_loss} written in the normalized units in which it is evaluated
(Appendix~\ref{app:training_details}). Examples whose target mark does not appear in the context
contribute to neither term. Evaluating the pinball loss on normalized delays
matters for what is learned. In absolute time, the identity
$\rho_\alpha(\bar\Delta_n x)=\bar\Delta_n\rho_\alpha(x)$ would weight each
example by $\bar\Delta_n$, which is not a function of $\nu(H_n)$. The learned
quantiles would then be quantiles of a scale-reweighted law rather than of the
conditional law in Proposition~\ref{prop:target}(b).

\paragraph{Decoding.}
The quantities used at inference are constructed from the outputs above. Let
$\mathcal A=\{\alpha_1<\dots<\alpha_J\}$. The \emph{candidate CDF}
$\hat F_k(\cdot\mid H_n)$ is the continuous, nondecreasing function obtained by
linear interpolation through the knots $(q_{\theta,\alpha_j}(k,H_n),\alpha_j)$.
Below the first knot it interpolates to the lower endpoint $(0,0)$; above the last knot it continues with the slope of the last interior segment to the upper endpoint $\big(u_k(H_n),1\big)$, where $u_k(H_n)=q_{\theta,\alpha_J}(k,H_n)+\big(q_{\theta,\alpha_J}(k,H_n)-q_{\theta,\alpha_{J-1}}(k,H_n)\big)$, and equals 1 beyond it.

The \emph{marginal CDF} is
$\hat F(\cdot\mid H_n)=\sum_{k\in\mathcal K_n}p_\theta(k\mid H_n)\hat F_k(\cdot\mid H_n)$.
The time point forecast is the marginal median $\hat m_n$, a solution of
$\hat F(\hat m_n\mid H_n)=1/2$, reported in absolute time as
$\tau_n+\bar\Delta_n\hat m_n$. The mark point forecast is
$\arg\max_{k\in\mathcal K_n}p_\theta(k\mid H_n)$. Autoregressive decoding samples a
mark from $p_\theta$ and uses the median of $\hat F_k$ for its delay.

\begin{assumption}[Realizability]\label{ass:realizable}
The model class contains every pair $(p,q)$ that satisfies the invariance
constraints above.
\end{assumption}

\begin{proposition}[Population target of EventFM]\label{prop:target}
Suppose Assumption~\ref{ass:realizable} holds and $\theta^\star$ minimizes~\eqref{eq:J-loss}. Then, for $\mathbb P$-almost every history $H_n$ with
$n\in\{2,\dots,N_{\max}-1\}$ and $\mathbb P(\kappa_{n+1}\in\mathcal K_n\mid\nu(H_n))>0$:
\begin{enumerate}
\item[(a)] $p_{\theta^\star}(k\mid H_n)=\mathbb P\big(\kappa_{n+1}=k\mid\nu(H_n),\,\kappa_{n+1}\in\mathcal K_n\big)$
for every $k\in\mathcal K_n$;
\item[(b)] for each $k$ with positive conditional probability,
$q_{\theta^\star,\alpha}(k,H_n)$ is an $\alpha$-quantile of
$\mathbb P\big(\delta_{n+1}\in\cdot\mid\nu(H_n),\,\kappa_{n+1}=k\big)$, and it is
the unique such quantile whenever that quantile is unique.
\end{enumerate}
\end{proposition}

\begin{proof}
The outputs depend on $H_n$ only through $\nu(H_n)$, so $\mathcal L$ can be
minimized separately for each value of $\nu(H_n)$, by conditioning on it.
The mark term and the time term involve disjoint outputs. Each can therefore
be minimized separately, and the weights $\lambda_\kappa,\lambda_\tau>0$ do
not affect the minimizer.
For (a): minimizing $\mathbb E[\mathbb 1\{\kappa\in\mathcal K_n\}(-\log p(\kappa))\mid\nu]$
over distributions on $\mathcal K_n$ gives
$p(k)\propto\mathbb P(\kappa_{n+1}=k\mid\nu)$, by strict propriety of the log
score.
For (b): for fixed $k$ and $\alpha$, the conditional expected pinball loss is
minimized exactly on the $\alpha$-quantiles of the conditional law of
$\delta_{n+1}$. The true quantiles are nondecreasing in $\alpha$, so the
monotonicity constraint does not bind.
\end{proof}

\begin{remark}[Interpretation]\label{rem:interp}
By construction,
\[
\mathbb P\big(e^\circ_{n+1}\in\cdot\mid\nu(H_n)\big)=\int
\mathbb P\big(e^\circ_{n+1}\in\cdot\mid\nu(H_n),W\big)\,
\mathbb P\big(dW\mid\nu(H_n)\big),
\]
where $e^\circ_{n+1}=(\delta_{n+1},\ell_{n+1}(\kappa_{n+1}))$. EventFM therefore targets a
Bayesian posterior predictive in which the world, the time origin, the time
unit and the mark identities are all unknown and are inferred from the single
observed history. This is the precise sense in which it performs in-context
inference. The target differs from the posterior predictive of the raw
history, because it discards absolute scale. Under the EventSS prior, absolute
scale can be informative about the latent world, so discarding it is a cost incurred by the invariance
design.
\end{remark}

\begin{remark}[What training does and does not determine]\label{rem:limits}
Proposition~\ref{prop:target} determines EventFM's outputs only in the
following sense.
\begin{enumerate}[leftmargin=*]
\item[(i)] It fixes the restricted mark probabilities and the conditional
quantiles at the levels in $\mathcal A$. It does not fix a time density or the
CDF between knots. The candidate and marginal CDFs, the marginal median,
samples and CRPS values are therefore post-hoc constructions from these
outputs. At the population optimum, $\hat F_k$ agrees with the Bayes
conditional CDF to within the level spacing of $\mathcal A$; see
Proposition~\ref{prop:K-transfer}(d). The marginal median is the Bayes decision
for absolute error, not for squared error.

\item[(ii)] It says nothing about first occurrences. Marks outside
$\mathcal K_n$ receive probability zero, so the model cannot forecast the first
occurrence of a type.

\item[(iii)] It covers only context lengths $n\le N_{\max}-1$.

\item[(iv)] It covers only histories in the support of $\mathbb P$. On
  real-world histories outside that support the minimizer is not
  constrained by~\eqref{eq:J-loss}, and behavior there reflects the
  inductive bias of the architecture.

\end{enumerate}
For analysis it is convenient to work with the full normalized predictive
$\mathbb P(e^\circ_{n+1}\mid\nu(H_n))$ and its log loss, which we call the
\emph{idealized log-loss predictor}. EventFM's outputs are functionals of this
predictor, and Appendices~\ref{app:bayes} and~\ref{app:misspec} state which of
their conclusions transfer to these functionals.
\end{remark}

\section{In-context excess risk of the Bayes-optimal predictor}
\label{app:bayes}

This appendix examines how quickly predictions from a single history approach
those of an oracle that knows the generating world. The object of study is the
Bayes predictor of Proposition~\ref{prop:target}. We bound its cumulative and average excess log loss relative to
the oracle and derive rates. We then transfer these bounds to the outputs
EventFM actually produces, namely mark probabilities and conditional
quantiles. None of the results requires stability, ergodicity or
identifiability of the simulator.
The techniques are classical: we adapt the information-theoretic analysis of
Bayes mixture predictors \citep{clarke1990information,barron1999information}
to the PFN setting \citep{muller2022transformers,nagler2023statistical}. What
is specific to EventFM is the observation model (normalized, relabeled
histories of a hidden-queue event process) and the transfer of the bounds to
the mark probabilities and quantiles it actually outputs. The bounds are
asymptotic in character and serve to interpret EventFM's behavior, not to
certify it. 
In this appendix and the next, we assume that the true world $W^\star$ satisfies (R1) and (R3) of Definition~\ref{def:regular}. The prior may contain worlds that violate them; on histories whose context events all share one timestamp we set $X_n$ to a fixed symbol $\star$, an event of
$P_{W^\star}$-probability zero, so the results below are unaffected.
Corollary~\ref{cor:K-average}, which averages over the prior, requires (R1)
and (R3) for $P$-almost every world.

\subsection{Normalized observations}

For $n\ge2$ let $\bar\Delta_n=(\tau_n-\tau_1)/(n-1)$. The \emph{canonical form}
of a history is
\[
X_n=c(H_n)=\Big(\tfrac{\tau_i-\tau_1}{\bar\Delta_n},\,\ell_n(\kappa_i)\Big)_{i=1}^n,
\]
where $\ell_n$ relabels marks by order of first appearance. $X_n$ is a maximal
invariant for time shift, time rescaling and mark relabeling, so it carries
exactly the information in $\nu(H_n)$. The \emph{normalized next event} is
\[
e^\circ_{n+1}=\big(\delta_{n+1},\,\ell_{n+1}(\kappa_{n+1}),\big),
\qquad \delta_{n+1}=\frac{\tau_{n+1}-\tau_n}{\bar\Delta_n}.
\]
Its label is either an existing label in $\{1,\dots,|\mathcal K_n|\}$ or the
new label $|\mathcal K_n|+1$.

\begin{lemma}[Sequential structure]\label{lem:K-bijection}
For $n\ge2$, $X_{n+1}$ is a measurable bijective function of
$(X_n,e^\circ_{n+1})$.
\end{lemma}

\begin{proof}
Write $t'_i=(\tau_i-\tau_1)/\bar\Delta_n$ for $i\le n+1$. For $i\le n$ these are the time coordinates of $X_n$, and $t'_{n+1}=t'_n+\delta_{n+1}$. Since $\bar\Delta_{n+1}=\bar\Delta_n t'_{n+1}/n$, the time coordinates of $X_{n+1}$ are $n\,t'_i/t'_{n+1}$ for $i\le n+1$. Labels by first appearance are unchanged for existing
marks, and a new mark receives label $|\mathcal K_n|+1$. Conversely, $X_n$ is obtained from $X_{n+1}$ by dropping the last event and rescaling, and $\delta_{n+1}$ is the rescaled difference of its last two time coordinates.
\end{proof}

For a world $W$ and $N\ge2$, let $P^{(N)}_W$ denote the law of $X_N$ under
$P(\cdot\mid W)$. Let
\[
M^{(N)}=\int P^{(N)}_W\,P(dW)
\]
be the corresponding mixture. The \emph{Bayes predictor}
$B_n(\cdot\mid X_n)=M(e^\circ_{n+1}\in\cdot\mid X_n)$ satisfies
\[
B_n(\cdot\mid X_n)=\int P_W(e^\circ_{n+1}\in\cdot\mid X_n)\,P(dW\mid X_n).
\]
Because $N$ is drawn independently of $W$, $B_n$ equals the conditional law
$\mathbb P(e^\circ_{n+1}\in\cdot\mid\nu(H_n))$ of Proposition~\ref{prop:target}
at every context length $n\le N_{\max}-1$. The \emph{oracle predictor}
$P_{W^\star}(e^\circ_{n+1}\in\cdot\mid X_n)$ knows the world but sees the same
normalized history. By Remark~\ref{rem:latent} it is still a filter over the
hidden queue, so it does not predict perfectly.

\begin{definition}[In-context excess risk]\label{def:K-risk}
For a world $W^\star$ and $n\ge2$, the excess risk at step $n+1$ is
\[
R_n(W^\star)=\mathbb E_{X_n\sim P^{(n)}_{W^\star}}
\Big[D_{\mathrm{KL}}\big(P_{W^\star}(e^\circ_{n+1}\in\cdot\mid X_n)\,\big\|\,B_n(\cdot\mid X_n)\big)\Big].
\]
This is the expected additional log loss of the Bayes predictor over the
oracle. The cumulative excess risk is
$C_N(W^\star)=\sum_{n=2}^{N-1}R_n(W^\star)$.
If $D_{\mathrm{KL}}(P^{(N)}_{W^\star}\|M^{(N)})=\infty$, the Bayes predictor
need not be defined on the support of $P^{(n)}_{W^\star}$, and we set
$C_N(W^\star)=+\infty$.
\end{definition}
   
\subsection{Bounds}

\begin{lemma}[Redundancy identity]\label{lem:K-redundancy}
For every $W^\star$ and $N\ge3$ with $D_{\mathrm{KL}}(P^{(N)}_{W^\star}\|M^{(N)})<\infty$,
\[
C_N(W^\star)
=D_{\mathrm{KL}}\big(P^{(N)}_{W^\star}\,\|\,M^{(N)}\big)
-D_{\mathrm{KL}}\big(P^{(2)}_{W^\star}\,\|\,M^{(2)}\big)
\le D_{\mathrm{KL}}\big(P^{(N)}_{W^\star}\,\|\,M^{(N)}\big).
\]
\end{lemma}

\begin{proof}
By Lemma~\ref{lem:K-bijection}, $X_N$ is in bijection with
$(X_2,e^\circ_3,\dots,e^\circ_N)$. Apply the chain rule for the KL divergence
to this sequence under $P_{W^\star}$ and $M$. The conditional laws of $M$ are
$B_n$. The chain rule holds for general laws on standard Borel spaces, so no
densities are required.
\end{proof}

\begin{lemma}[Prior-mass bound]\label{lem:K-mass}
Let $W^\star=(S^\star,\vartheta^\star)$ with $P(S^\star)>0$, and let
$A\subseteq\Theta_{S^\star}$ satisfy $\Pi(A)=P(\vartheta\in A\mid S^\star)>0$.
Then
\[
D_{\mathrm{KL}}\big(P^{(N)}_{W^\star}\,\|\,M^{(N)}\big)\le
\log\frac1{P(S^\star)}+\log\frac1{\Pi(A)}
+\sup_{\vartheta\in A}D_{\mathrm{KL}}\big(P^{(N)}_{W^\star}\,\|\,P^{(N)}_{(S^\star,\vartheta)}\big).
\]
\end{lemma}

\begin{proof}
Let $M_A=\int_A P^{(N)}_{(S^\star,\vartheta)}\,\Pi(d\vartheta)/\Pi(A)$. Then
$M^{(N)}\ge P(S^\star)\,\Pi(A)\,M_A$ as measures. Hence
$\log\frac{dP_{W^\star}}{dM^{(N)}}\le\log\frac{dP_{W^\star}}{dM_A}+\log\frac1{P(S^\star)\Pi(A)}$
wherever the left side is defined. Integrating under $P_{W^\star}$ gives
the first two terms plus $D_{\mathrm{KL}}(P_{W^\star}\|M_A)$. Convexity of the
KL divergence in its second argument gives
$D_{\mathrm{KL}}(P_{W^\star}\|M_A)\le\sup_{\vartheta\in A}D_{\mathrm{KL}}(P_{W^\star}\|P_{(S^\star,\vartheta)})$.
If the supremum is infinite, the bound holds trivially.
\end{proof}

\begin{assumption}[Local regularity at $W^\star$]\label{ass:K-local}
Let $p=p(S^\star)$, and suppose $\vartheta^\star$ lies in the interior of
$\Theta_{S^\star}\subseteq\mathbb R^p$. There exist $r_0>0$, $L<\infty$,
$\beta\in(0,2]$ and $\pi_{\min}>0$ such that for every $\vartheta$ with
$\|\vartheta-\vartheta^\star\|\le r_0$ the following hold.
\begin{enumerate}
\item[(a)] (\emph{KL growth}) For all $N\ge3$,
$D_{\mathrm{KL}}\big(P^{(N)}_{W^\star}\,\|\,P^{(N)}_{(S^\star,\vartheta)}\big)\le L\,N\,\|\vartheta-\vartheta^\star\|^\beta$.
\item[(b)] (\emph{Prior density}) $\vartheta\mid S^\star$ has a Lebesgue
density of at least $\pi_{\min}$ at $\vartheta$.
\end{enumerate}
\end{assumption}

By the data-processing inequality, condition (a) may be checked on the raw
histories $H_N$, or on any richer record that determines them
(Remark~\ref{rem:K-sufficient}). The case $\beta=2$ is the smooth case.
Smaller $\beta$ covers mechanisms whose laws change non-smoothly in
$\vartheta$.

\begin{theorem}[In-context excess risk]\label{thm:K-main}
Suppose Assumption~\ref{ass:K-local} holds, and let $v_p$ denote the volume of
the unit ball in $\mathbb R^p$. Then for all $N\ge\max(3,r_0^{-\beta})$,
\begin{equation}\label{eq:K-main}
C_N(W^\star)\;\le\;
\underbrace{\log\frac1{P(S^\star)}}_{\text{structure}}
\;+\;\underbrace{\frac p\beta\log N}_{\text{parameters}}
\;+\;L+\log\frac1{\pi_{\min}v_p}.
\end{equation}
Consequently, the average excess risk satisfies
\[
\frac1{N-2}\sum_{n=2}^{N-1}R_n(W^\star)
=O\!\Big(\frac{\log(1/P(S^\star))+(p/\beta)\log N}{N}\Big)\to0 .
\]
\end{theorem}

\begin{proof}
By Lemma~\ref{lem:K-mass}, the KL divergence to $M^{(N)}$ is finite, so Lemma~\ref{lem:K-redundancy} applies. Combine Lemmas~\ref{lem:K-redundancy} and~\ref{lem:K-mass} with the ball
$A=\{\vartheta:\|\vartheta-\vartheta^\star\|\le N^{-1/\beta}\}$. This ball
lies within radius $r_0$ because $N\ge r_0^{-\beta}$. On it,
Assumption~\ref{ass:K-local}(a) gives a KL divergence of at most $L$, and (b)
gives $\Pi(A)\ge\pi_{\min}v_pN^{-p/\beta}$.
\end{proof}

\begin{corollary}[All but logarithmically many steps]\label{cor:K-steps}
Under the conditions of Theorem~\ref{thm:K-main}, for every $t>0$,
\[
\#\{n\in\{2,\dots,N-1\}:R_n(W^\star)>t\}\le C_N(W^\star)/t
=O\big((\log(1/P(S^\star))+(p/\beta)\log N)/t\big).
\]
\end{corollary}

\begin{proof}
$R_n\ge0$, so the sum of the terms exceeding $t$ is at most $C_N$.
\end{proof}

\begin{corollary}[Prior-averaged risk]\label{cor:K-average}
For every $N\ge3$, with $I$ denoting mutual information under the joint law of
$(W,X_N)$,
\[
\mathbb E_{W^\star\sim P}\big[C_N(W^\star)\big]
= I(W;X_N)-I(W;X_2)
\le H(S)+I(\vartheta;X_N\mid S).
\]
If Assumption~\ref{ass:K-local} holds with constants $r_0,L,\beta,\pi_{\min}$
that do not depend on $W^\star$, then for $N\ge\max(3,r_0^{-\beta})$,
\[
\mathbb E_{W^\star}\big[C_N(W^\star)\big]\le H(S)
+\mathbb E\Big[\tfrac{p(S)}\beta\log N+\log\tfrac1{\pi_{\min}v_{p(S)}}\Big]+L.
\]
\end{corollary}

\begin{proof}
For the identity, average Lemma~\ref{lem:K-redundancy} over $W^\star$ and use
$\mathbb E_W D_{\mathrm{KL}}(P_W\|M)=I(W;X)$. For the first inequality, apply
the chain rule $I(W;X_N)=I(S;X_N)+I(\vartheta;X_N\mid S)$ and use
$I(S;X_N)\le H(S)<\infty$, since $S$ is finite-valued. For the second, average~\eqref{eq:K-main} and use $\mathbb E[\log(1/P(S))]=H(S)$.
\end{proof}

\subsection{Transfer to EventFM's outputs}

EventFM outputs the restricted mark probabilities and the conditional
quantiles of the Bayes predictor (Proposition~\ref{prop:target}). Excess log
loss controls both. For a history $X_n$, define the following quantities:
\begin{itemize}[leftmargin=*]
\item the oracle mark probabilities
$\pi_k(X_n)=P_{W^\star}(\ell_{n+1}(\kappa_{n+1})=k\mid X_n)$;
\item the oracle probability that the next mark is already in the context,
$a(X_n)=\sum_{k\le|\mathcal K_n|}\pi_k(X_n)$;
\item the total-variation gap
$\mathrm{TV}_n(X_n)=\sup_E\big|P_{W^\star}(e^\circ_{n+1}\in E\mid X_n)-B_n(E\mid X_n)\big|$.
\end{itemize}

\begin{proposition}[Mark and quantile accuracy]\label{prop:K-transfer}
Suppose Assumption~\ref{ass:realizable} holds, $2\le n\le N_{\max}-1$, and $D_{\mathrm{KL}}(P^{(N)}_{W^\star}\|M^{(N)})<\infty$ for some $N>n$ (for example under Assumption~\ref{ass:K-local}, by Lemma~\ref{lem:K-mass}). Then $P^{(n)}_{W^\star}\ll M^{(n)}$, and for $P_{W^\star}$-almost every $X_n$ the following hold.
\begin{enumerate}
\item[(a)] EventFM's mark distribution satisfies
$\big\|p_{\theta^\star}(\cdot\mid H_n)-\pi(\cdot\mid X_n,\kappa_{n+1}\in\mathcal K_n)\big\|_{\mathrm{TV}}
\le 2\,\mathrm{TV}_n(X_n)/a(X_n)$.
Here the second argument is the oracle's mark distribution restricted to
marks in the context.
\item[(b)] Fix a mark $k$ with $\pi_k(X_n)>0$, and let
$\eta_k=2\,\mathrm{TV}_n(X_n)/\pi_k(X_n)$. Let $F^\star_k$ be the oracle's
conditional distribution function of $\delta_{n+1}$ given label $k$. Then
every EventFM quantile $q=q_{\theta^\star,\alpha}(k,H_n)$ satisfies
\[
F^\star_k(q^-)\le\alpha+\eta_k
\quad\text{and}\quad
F^\star_k(q)\ge\alpha-\eta_k .
\]
That is, $q$ is an oracle quantile at a level within $\eta_k$ of $\alpha$.
\item[(c)] In expectation, $\mathbb E\big[\mathrm{TV}_n\big]\le\sqrt{R_n(W^\star)/2}$,
and under Assumption~\ref{ass:K-local}
\[
\frac1{N-2}\sum_{n=2}^{N-1}\mathbb E\big[\mathrm{TV}_n\big]
\le\sqrt{\frac{C_N(W^\star)}{2(N-2)}}
=O\!\Big(\sqrt{\tfrac{\log(1/P(S^\star))+(p/\beta)\log N}{N}}\Big).
\]
\item[(d)] (\emph{Marginal median.}) Let $\mathcal A=\{\alpha_1<\dots<\alpha_J\}$
and define the level spacing
$\Delta_{\mathcal A}=\max\{\alpha_1,\ \max_j(\alpha_{j+1}-\alpha_j),\ 1-\alpha_J\}$.
Let $F^\star$ be the oracle's distribution function of $\delta_{n+1}$,
restricted to marks in the context, i.e.\ conditioned on
$\ell_{n+1}(\kappa_{n+1})\le|\mathcal K_n|$. Then EventFM's normalized
marginal median $\hat m_n$ (Appendix~\ref{app:problem}, Decoding) satisfies
\[
F^\star(\hat m_n^-)\le\tfrac12+\varepsilon_n
\quad\text{and}\quad
F^\star(\hat m_n)\ge\tfrac12-\varepsilon_n,
\qquad
\varepsilon_n=\Delta_{\mathcal A}+\frac{2\,\mathrm{TV}_n(X_n)}{a(X_n)} .
\]
That is, $\hat m_n$ is an oracle quantile at a level within $\varepsilon_n$ of
$1/2$.
\end{enumerate}
\end{proposition}

\begin{proof}
For probability measures $P,Q$ and an event $E$ with $P(E)>0$, the conditional
laws satisfy $\|P(\cdot\mid E)-Q(\cdot\mid E)\|_{\mathrm{TV}}\le2\|P-Q\|_{\mathrm{TV}}/P(E)$.
To see this, write
\[
P(D\mid E)-Q(D\mid E)=\frac{P(D\cap E)-Q(D\cap E)}{P(E)}
+\frac{Q(D\cap E)}{Q(E)}\cdot\frac{Q(E)-P(E)}{P(E)},
\]
and note that each term is at most $\|P-Q\|_{\mathrm{TV}}/P(E)$ in absolute
value.
Part (a) follows by taking $E=\{\text{label}\le|\mathcal K_n|\}$, marginalizing
to the mark, and using Proposition~\ref{prop:target}(a).
For part (b), take $E=\{\text{label}=k\}$. The Kolmogorov distance between
the two conditional delay laws is bounded by their total-variation distance,
which is at most $\eta_k$. By Proposition~\ref{prop:target}(b), $q$ is an
$\alpha$-quantile of the Bayes conditional law $F^B_k$, so
$F^B_k(q^-)\le\alpha\le F^B_k(q)$. Moving from $F^B_k$ to $F^\star_k$ changes
each side by at most $\eta_k$.
For part (c), fix a history $X_n$ and apply Pinsker's inequality to the pair
of next-event laws $P_{W^\star}(e^\circ_{n+1}\in\cdot\mid X_n)$ (the oracle) and
$B_n(\cdot\mid X_n)$ (the Bayes predictor). This gives
\[
\mathrm{TV}_n(X_n)\le\sqrt{\tfrac12\,D_{\mathrm{KL}}\big(P_{W^\star}(e^\circ_{n+1}\in\cdot\mid X_n)\,\big\|\,B_n(\cdot\mid X_n)\big)} .
\]
Take expectations over $X_n\sim P^{(n)}_{W^\star}$. Since $x\mapsto\sqrt x$ is
concave, Jensen's inequality lets us move the expectation inside the square
root, and the expected KL divergence is $R_n(W^\star)$ by
Definition~\ref{def:K-risk}. This yields
$\mathbb E[\mathrm{TV}_n]\le\sqrt{R_n(W^\star)/2}$. For the averaged bound,
apply Jensen's inequality once more, now to the uniform average over the
$N-2$ steps:
\[
\frac1{N-2}\sum_{n=2}^{N-1}\sqrt{\frac{R_n(W^\star)}{2}}
\le\sqrt{\frac1{N-2}\sum_{n=2}^{N-1}\frac{R_n(W^\star)}{2}}
=\sqrt{\frac{C_N(W^\star)}{2(N-2)}} .
\]
The rate then follows from Theorem~\ref{thm:K-main}.

For part (d), let $F^B_k$ be the Bayes conditional CDF of $\delta_{n+1}$ given
label $k$, and $F^B=\sum_{k}p_{\theta^\star}(k\mid H_n)F^B_k$ the Bayes marginal
restricted to $\mathcal K_n$. The argument has three steps.
\begin{enumerate}[leftmargin=*]
\item[(1)] \emph{Interpolation error.} By Proposition~\ref{prop:target}(b), the
knots of $\hat F_k$ are Bayes quantiles $q_j$ at levels $\alpha_j$, so
$F^B_k(q_j^-)\le\alpha_j\le F^B_k(q_j)$. Since both functions are
nondecreasing, for $x\in[q_j,q_{j+1})$ both $\hat F_k(x)$ and $F^B_k(x)$ lie
in $[\alpha_j,\alpha_{j+1}]$, and for $x\in(q_j,q_{j+1}]$ so do their left
limits. Below $q_1$ both lie in $[0,\alpha_1]$, and above $q_J$ both lie in
$[\alpha_J,1]$. Hence
$\sup_x|\hat F_k(x)-F^B_k(x)|\le\Delta_{\mathcal A}$, and the same bound holds
with left limits.
Taking the mixture with weights $p_{\theta^\star}$ gives
$\|\hat F-F^B\|_\infty\le\Delta_{\mathcal A}$.
\item[(2)] \emph{Bayes versus oracle.} By Proposition~\ref{prop:target}(a),
$F^B$ is the delay marginal of the Bayes law conditioned on
$E=\{\text{label}\le|\mathcal K_n|\}$. By the conditioning inequality above,
its Kolmogorov distance to $F^\star$ is at most $2\,\mathrm{TV}_n/a(X_n)$.
\item[(3)] \emph{Median.} $\hat F$ is continuous, so
$\hat F(\hat m_n)=1/2$. Combining this with (1) and (2) gives the claim.
\end{enumerate}
\end{proof}

\subsection{Interpretation, scope and limitations}

\begin{remark}[What the bound says]\label{rem:K-interp}
\Eqref{eq:K-main} splits the cost of learning in context into two
parts.
\begin{itemize}[leftmargin=*]
\item \emph{Structure.} Identifying the structure (execution mode, graph,
mechanism families) costs at most $\log(1/P(S^\star))$ nats in total, however
long the history. Averaged over the prior, this is at most the finite entropy
$H(S)$. Structures to which EventSS assigns little prior mass are therefore
learned more slowly. This makes explicit how the design of the prior
determines which kinds of dynamics EventFM adapts to quickly.
\item \emph{Parameters.} Continuous parameters cost $(p/\beta)\log N$. This is the
familiar $\tfrac p2\log N$ in the smooth case. The average excess risk
therefore decays as $O(p\log N/N)$, not $O(1/N)$.
\end{itemize}
Corollary~\ref{cor:K-steps} converts this into a per-step statement: only
logarithmically many steps can have excess risk above any fixed level. We do not claim a rate for $R_n$ at each individual step. Such a rate would follow if $R_n$ were nonincreasing, but this is guaranteed only for the prior-averaged risk under exchangeability, not for a fixed world or for hidden-state, possibly nonstationary event processes.
Proposition~\ref{prop:K-transfer} shows how the guarantee reaches EventFM's
outputs. Mark probabilities and quantile levels converge at rate
$O(\sqrt{p\log N/N})$ on average. The guarantee is weaker for marks the oracle
itself considers unlikely, because of the factor $1/\pi_k$. The timing of rare
marks is therefore learned more slowly than their occurrence. The marginal
median used for point forecasts avoids this factor; it divides only by the
probability $a(X_n)$ that the next mark has already been seen. It does,
however, carry a discretization floor $\Delta_{\mathcal A}$ that does not
shrink with $N$. This is a limitation of predicting finitely many quantiles,
not of in-context inference.
\end{remark}

\begin{remark}[What is not needed]\label{rem:K-not-needed} The bounds
  require neither identifiability, nor ergodicity, nor queue
  stability, nor time homogeneity; (R2) is not assumed. Directions of
  $\vartheta$ that do not affect the normalized law cost nothing,
  because Assumption~\ref{ass:K-local}(a) is an upper bound and is
  trivially satisfied along them. Examples are the absolute time
  scale, which the normalization removes, and reparametrizations that
  yield the same process. More precisely, split
  $\vartheta=(\vartheta_a,\vartheta_b)$ with $p_a=\dim\vartheta_a$,
  and replace Assumption~\ref{ass:K-local} by the following variant,
  in which the KL bound depends only on $\vartheta_a$. There exist a
  neighborhood $U_b$ of $\vartheta_b^\star$, a radius $r_0>0$ and a
  constant $\pi_{a,\min}>0$ such that, whenever $\vartheta_b\in U_b$
  and $\|\vartheta_a-\vartheta_a^\star\|\le r_0$, two conditions hold.
  First,
  $D_{\mathrm{KL}}\big(P^{(N)}_{W^\star}\,\|\,P^{(N)}_{(S^\star,\vartheta)}\big)\le
  LN\|\vartheta_a-\vartheta_a^\star\|^\beta$. Second, the conditional
  prior density of $\vartheta_a$ given $\vartheta_b$ is at least
  $\pi_{a,\min}$. The proof of Theorem~\ref{thm:K-main} then goes
  through with
  $A=\{\|\vartheta_a-\vartheta_a^\star\|\le N^{-1/\beta}\}\times U_b$,
  because
  $\Pi(A)\ge\Pi(\vartheta_b\in
  U_b)\,\pi_{a,\min}\,v_{p_a}N^{-p_a/\beta}$. In~\eqref{eq:K-main},
  $p$ is replaced by $p_a$, and $\pi_{\min}v_p$ by
  $\Pi(\vartheta_b\in U_b)\,\pi_{a,\min}\,v_{p_a}$.
\end{remark}

\begin{remark}[Sufficient conditions for Assumption~\ref{ass:K-local}(a)]\label{rem:K-sufficient}
Consider the complete record of a run up to the $N$-th event: every mechanism
invocation, the discrete choices it makes (creation counts, successors,
cancellations, gate outcomes), and every realized delay. For a fixed
structure, $H_N$ is a world-independent function of this record. By data
processing and the chain rule, the KL divergence on $H_N$ is therefore at most
the expected sum, over the invocations made before the $N$-th event, of the
per-invocation KL divergences.

Each executed event triggers at most $K+1$ invocations, so at most $(K+1)N$
invocations precede the $N$-th event. Hence (a) holds with $\beta=2$ whenever
each invocation's law, including the delays of the opportunities it creates,
is smooth in $\vartheta$, with the expected Hessian of its negative
log-likelihood bounded uniformly over states and over the ball
$\|\vartheta-\vartheta^\star\|\le r_0$. This holds for the continuous delay
families on bounded parameter ranges and for smooth activations.

Components that act \emph{deterministically} through a continuous parameter
can violate (a), and they are excluded from the analysis. Deterministic delays
and hard gate thresholds can make the KL divergence infinite. Step and modulo
activations typically reduce the bound to $\beta=1$.
\end{remark}

\begin{remark}[Scope and limitations]\label{rem:K-scope}
\leavevmode
\begin{enumerate}[leftmargin=*]
\item[(i)] \emph{Continuous delays.} (R1) is essential for a log-loss
analysis. Suppose a delay is deterministic with a parameter-dependent value.
Before observing it, the Bayes predictor spreads mass continuously over the
possible values, while the truth has an atom. The excess risk at that step is
then infinite. Proposition~\ref{prop:target} itself needs no densities, and
quantile predictions remain well defined in this case.

\item[(ii)] \emph{Finite contexts and dimension.} EventFM is trained only for
  $n\le N_{\max}-1=255$. For even moderate $K$, the raw parameter count $p(S^\star)$ runs to hundreds or
  thousands, and~\eqref{eq:K-main} is numerically vacuous at $N \leq 255$ unless the
  effective dimension (Remark~\ref{rem:K-not-needed}) is much smaller.
The theorem explains the \emph{form} of in-context learning:
a structural cost that does not grow with $N$, a logarithmic parameter cost,
and only effective dimensions counting (Remark~\ref{rem:K-not-needed}). It
does not supply numerical guarantees.
\item[(iii)] \emph{Comparator.} The oracle observes the normalized history.
Two costs lie outside the bound. The first is the oracle's own irreducible
risk, which reflects the hidden queue (Remark~\ref{rem:latent}). The second is
the cost of invariance,
\[
\mathbb E\,D_{\mathrm{KL}}\big(P_{W^\star}(e^\circ_{n+1}\mid H_n)\,\|\,P_{W^\star}(e^\circ_{n+1}\mid X_n)\big)
=I\big(e^\circ_{n+1};H_n\mid X_n,W^\star\big)\ge0,
\]
which is the information about the next normalized event carried by the
discarded origin, scale, and mark identities. It need not vanish, for example under
nonstationary sources.
\item[(iv)] \emph{Realizability and support.} The transfer to EventFM uses
Assumption~\ref{ass:realizable}, and it concerns histories generated by worlds
in the support of the prior. Approximation error and out-of-prior targets are
treated in Appendix~\ref{app:misspec}.
\end{enumerate}
\end{remark}

\section{Misspecified targets: prediction outside the prior}
\label{app:misspec}

This appendix studies prediction on event data that were not generated by
EventSS. Let $D$ be an arbitrary law on event sequences, for example the law
of sequences in a real dataset. We assume only that, under $D$, timestamps are
almost surely distinct and $n\ge2$ events span positive time, so the canonical
form $X_n$ of Appendix~\ref{app:bayes} is well defined. Write $D^{(N)}$ for the
law of $X_N$ under $D$, and $D(e^\circ_{n+1}\in\cdot\mid X_n)$ for $D$'s own
next-event law given the normalized history.

The analysis has three parts. First, an oracle inequality compares the Bayes
predictor with the best world in the prior's support, with an explicit
estimation cost. Second, we identify when EventFM's outputs on $D$-histories
still equal the Bayes functionals of Proposition~\ref{prop:target}. Third, we
give accuracy guarantees for EventFM's outputs with an explicit approximation
term. We make no claim that the posterior concentrates on a best world. The
Bayes predictor is a mixture and can outperform every single world.

\subsection{Risk and misspecification}

\begin{definition}[Target risk and misspecification]\label{def:M-risk}
The excess risk of the Bayes predictor on $D$ at step $n+1$ is
\[
R^D_n=\mathbb E_{X_n\sim D^{(n)}}\Big[D_{\mathrm{KL}}\big(D(e^\circ_{n+1}\in\cdot\mid X_n)\,\big\|\,B_n(\cdot\mid X_n)\big)\Big],
\]
and the cumulative excess risk is $C^D_N=\sum_{n=2}^{N-1}R^D_n$. If
$D_{\mathrm{KL}}\big(D^{(N)}\,\|\,M^{(N)}\big)=\infty$, the Bayes predictor
need not be defined on the support of $D^{(n)}$, and we set $C^D_N=+\infty$.
For a world $W$, the \emph{cumulative misspecification} is
$\Psi_N(W)=D_{\mathrm{KL}}\big(D^{(N)}\,\|\,P^{(N)}_W\big)$, and the
\emph{misspecification gap} is the per-event average
$\psi_N(W)=\mathcal{M}_N(W)/(N-2)$.
\end{definition}

By the chain rule, $\Psi_N(W)$ is the expected excess log loss, relative to
$D$'s own predictor, of an oracle that knows $W$ and believes it to be true,
accumulated over the first $N$ events. The gap $\psi_N(W)$ is zero when
$D=P_W$. If $D$ lies outside the model, then $\psi_N(W)$ is typically
bounded away from zero for every $W$, however large $N$ becomes.

\begin{lemma}[Redundancy identity under misspecification]\label{lem:M-redundancy}
For every $N\ge3$ with $D_{\mathrm{KL}}(D^{(N)}\|M^{(N)})<\infty$,
\[
C^D_N
=D_{\mathrm{KL}}\big(D^{(N)}\,\|\,M^{(N)}\big)-D_{\mathrm{KL}}\big(D^{(2)}\,\|\,M^{(2)}\big)
\le D_{\mathrm{KL}}\big(D^{(N)}\,\|\,M^{(N)}\big).
\]
\end{lemma}

\begin{proof}
The proof of Lemma~\ref{lem:K-redundancy} never uses that the first argument
is a member of the model family. It therefore applies verbatim with $D$ in
place of $P_{W^\star}$.
\end{proof}

\subsection{Oracle inequality}

\begin{theorem}[Oracle inequality]\label{thm:M-oracle}
Let $S^\dagger$ be any structure with $P(S^\dagger)>0$, and let
$A\subseteq\Theta_{S^\dagger}$ be any set with $\Pi(A)>0$. Then for every
$N\ge3$,
\begin{equation}\label{eq:M-oracle}
C^D_N\le\log\frac1{P(S^\dagger)}+\log\frac1{\Pi(A)}
+\sup_{\vartheta\in A}\mathcal{M}_N\big((S^\dagger,\vartheta)\big).
\end{equation}
\end{theorem}

\begin{proof}
If the right-hand side is infinite there is nothing to prove; otherwise Lemma~\ref{lem:K-mass} shows $D_{\mathrm{KL}}(D^{(N)}\|M^{(N)})<\infty$, so Lemma~\ref{lem:M-redundancy} applies.
Combine Lemma~\ref{lem:M-redundancy} with Lemma~\ref{lem:K-mass}. The proof of
the latter uses only the measure inequality
$M^{(N)}\ge P(S^\dagger)\,\Pi(A)\,M_A$ and convexity of the KL divergence, so
it holds with $D$ in place of $P_{W^\star}$.
\end{proof}

The bound holds for every choice of $(S^\dagger,A)$, so the Bayes predictor
competes with the best trade-off between how well a region of worlds fits $D$
and how much prior mass that region receives. To obtain a rate, we localize
around a comparator world.

\begin{assumption}[Local regularity at a comparator]\label{ass:M-local}
Let $W^\dagger=(S^\dagger,\vartheta^\dagger)$, and suppose $\vartheta^\dagger$
lies in the interior of $\Theta_{S^\dagger}\subseteq\mathbb R^p$, where
$p=p(S^\dagger)$. There exist $r_0>0$, $L<\infty$, $\beta\in(0,2]$ and
$\pi_{\min}>0$ such that for every $\vartheta$ with
$\|\vartheta-\vartheta^\dagger\|\le r_0$ the following hold.
\begin{enumerate}
\item[(a)] For all $N\ge3$,
$\Psi_N\big((S^\dagger,\vartheta)\big)\le\Psi_N(W^\dagger)+L\,N\,\|\vartheta-\vartheta^\dagger\|^\beta$.
\item[(b)] $\vartheta\mid S^\dagger$ has a Lebesgue density of at least
$\pi_{\min}$ at $\vartheta$.
\end{enumerate}
\end{assumption}

When $D=P_{W^\star}$ and $W^\dagger=W^\star$, the first term on the right of
(a) vanishes, and Assumption~\ref{ass:M-local} reduces to
Assumption~\ref{ass:K-local}. If $\vartheta^\dagger$ is a minimizer for all $N$ (or of the per-event limit) and the dependence is
smooth, the first-order term vanishes and $\beta=2$ is natural. For an
arbitrary comparator, a Lipschitz bound with $\beta=1$ is the natural
condition.

\begin{corollary}[Rate under misspecification]\label{cor:M-rate}
Suppose Assumption~\ref{ass:M-local} holds. Then for all
$N\ge\max(3,r_0^{-\beta})$,
\begin{equation}\label{eq:M-rate}
\frac{C^D_N}{N-2}\;\le\;
\underbrace{\psi_N(W^\dagger)}_{\text{misspecification}}
\;+\;\underbrace{\frac{\log\frac1{P(S^\dagger)}+\frac p\beta\log N+L+\log\frac1{\pi_{\min}v_p}}{N-2}}_{\text{in-context estimation}} .
\end{equation}
In particular, the average excess risk of the Bayes predictor exceeds the
comparator's misspecification gap by at most $O(p\log N/N)$.
\end{corollary}

\begin{proof}
Apply Theorem~\ref{thm:M-oracle} with $A$ the ball of radius $N^{-1/\beta}$
around $\vartheta^\dagger$, exactly as in the proof of
Theorem~\ref{thm:K-main}, and divide by $N-2$.
\end{proof}

\subsection{What EventFM computes on target histories}

Proposition~\ref{prop:target} identifies EventFM's outputs with the Bayes
functionals only almost everywhere under the training law. A priori this
says nothing about histories from $D$. The next result shows that the
oracle inequality closes this gap whenever it is informative.

\begin{proposition}[Target histories lie in the training support]\label{prop:M-support}
Suppose $D_{\mathrm{KL}}(D^{(N)}\,\|\,M^{(N)})<\infty$. This holds, for
example, whenever the right-hand side of~\eqref{eq:M-oracle} is finite
for some $(S^\dagger,A)$. Then $D^{(n)}\ll M^{(n)}$ for every
$2\le n\le N$. Consequently, under Assumption~\ref{ass:realizable}, the
conclusions of Proposition~\ref{prop:target} hold for $D$-almost every history
$X_n$ with $n\le\min(N,N_{\max}-1)$: EventFM's mark probabilities and
quantiles on target histories are the Bayes functionals.
\end{proposition}

\begin{proof}
Finite KL divergence implies absolute continuity, so $D^{(N)}\ll M^{(N)}$.
The map $X_N\mapsto X_n$ is measurable (Lemma~\ref{lem:K-bijection}), so
absolute continuity is preserved under marginalization. Since $N$ is drawn
independently of $W$, the training law of the context at length $n$ is
$M^{(n)}$, so a property that holds $M^{(n)}$-almost everywhere holds
$D^{(n)}$-almost everywhere.
\end{proof}

Proposition~\ref{prop:M-support} is an idealized statement. It assumes an
exact minimizer. In practice, the trained network differs from the Bayes
functionals, and this difference is controlled only on average under the
training law. We therefore state accuracy guarantees with explicit
approximation terms. Let $\theta$ be a trained model, and let $\theta^\star$
denote the idealized minimizer of Proposition~\ref{prop:target}. For a history
$H_n$ with canonical form $X_n$, define the approximation errors
\[
\varepsilon_\kappa(X_n)=\big\|p_\theta(\cdot\mid H_n)-p_{\theta^\star}(\cdot\mid H_n)\big\|_{\mathrm{TV}},
\qquad
\varepsilon_F(X_n)=\sup_x\big|\hat F_\theta(x\mid H_n)-\hat F_{\theta^\star}(x\mid H_n)\big|.
\]
Here $\hat F$ is the decoded marginal CDF of Appendix~\ref{app:problem}. Both
errors lie in $[0,1]$. Define also $a_D(X_n)$, the $D$-probability that the
next mark is already in the context; $F^D$, $D$'s distribution function of
$\delta_{n+1}$ restricted to marks in the context; and
$\mathrm{TV}^D_n(X_n)$, the total-variation distance between
$D(e^\circ_{n+1}\in\cdot\mid X_n)$ and $B_n(\cdot\mid X_n)$.

\begin{proposition}[Accuracy of EventFM's outputs on target data]\label{prop:M-transfer}
Suppose the conclusion of Proposition~\ref{prop:M-support} holds, and let
$2\le n\le\min(N,N_{\max}-1)$. Then for $D$-almost every $X_n$ with
$a_D(X_n)>0$ the following hold.
\begin{enumerate}
\item[(a)] \emph{Marks.}
$\big\|p_\theta(\cdot\mid H_n)-D(\cdot\mid X_n,\kappa_{n+1}\in\mathcal K_n)\big\|_{\mathrm{TV}}
\le\varepsilon_\kappa(X_n)+2\,\mathrm{TV}^D_n(X_n)/a_D(X_n)$.
\item[(b)] \emph{Marginal median.} EventFM's normalized marginal median
$\hat m_n$ satisfies $F^D(\hat m_n^-)\le\tfrac12+\varepsilon_n$ and
$F^D(\hat m_n)\ge\tfrac12-\varepsilon_n$, where
\[
\varepsilon_n=\Delta_{\mathcal A}+\varepsilon_F(X_n)+\frac{2\,\mathrm{TV}^D_n(X_n)}{a_D(X_n)} .
\]
\item[(c)] \emph{Averages.}
\[
\frac1{N-2}\sum_{n=2}^{N-1}\mathbb E_D\big[\mathrm{TV}^D_n\big]
\le\sqrt{\frac{C^D_N}{2(N-2)}},
\]
which under Assumption~\ref{ass:M-local} is at most
$\sqrt{\psi_N(W^\dagger)/2+O(p\log N/N)}$.
\end{enumerate}
\end{proposition}

\begin{proof}
Parts (a) and (b) repeat the arguments of Proposition~\ref{prop:K-transfer}(a)
and (d), with $D$ in place of the oracle. Those arguments use only that the
comparator is a probability law for $e^\circ_{n+1}$ given $X_n$. Each part adds
one triangle-inequality step for the approximation error. In (b), $\hat
F_\theta$ is continuous, so $\hat F_\theta(\hat m_n)=1/2$. Then
$\|\hat F_\theta-F^D\|_\infty\le\varepsilon_F+\Delta_{\mathcal A}+2\,\mathrm{TV}^D_n/a_D$.
Part (c) repeats the Pinsker and Jensen argument of
Proposition~\ref{prop:K-transfer}(c), followed by
Corollary~\ref{cor:M-rate}.
\end{proof}

\subsection{Interpretation and limitations}

\begin{remark}[Three sources of error]\label{rem:M-interp}
Corollary~\ref{cor:M-rate} and Proposition~\ref{prop:M-transfer} separate the
error of EventFM on non-EventSS data into three parts.
\begin{itemize}[leftmargin=*]
\item \emph{Misspecification}, $\psi_N(W^\dagger)$. This is fixed by the
prior. It does not shrink with longer contexts or better training, and in
part (c) it enters under a square root, as an error floor. Reducing it
requires changing EventSS so that its support contains worlds closer to $D$.
\item \emph{In-context estimation}, $O\big((\log(1/P(S^\dagger))+p\log N)/N\big)$.
This is the same cost as in Theorem~\ref{thm:K-main}, now paid for the
comparator.
\item \emph{Approximation}, $\varepsilon_\kappa$ and $\varepsilon_F$. This
reflects finite capacity and finite training.
\end{itemize}
Because~\eqref{eq:M-oracle} holds for every comparator, the Bayes
predictor behaves like a minimum-description-length procedure~\citep{grunwald2007minimum}. On short
contexts it competes with simple worlds of high prior mass. As $N$ grows, it
competes with better-fitting worlds that are a priori rarer. This gives a
precise sense in which prior design governs out-of-distribution behavior, and
it is consistent with the prior-sensitivity results of Table~\ref{tab:sesv3_prior_ablations}.
\end{remark}

\begin{remark}[Approximation error off the prior]\label{rem:M-approx}
Training controls $\varepsilon_\kappa$ and $\varepsilon_F$ only on average
under $M^{(n)}$, not under $D^{(n)}$. For any $f$ with values in $[0,1]$,
Cauchy--Schwarz gives
\[
\mathbb E_D[f(X_n)]
\le\sqrt{\big(1+\chi^2(D^{(n)}\,\|\,M^{(n)})\big)\,\mathbb E_M[f(X_n)]},
\]
where $\chi^2$ is the chi-squared divergence. Since
$1+\chi^2\ge\exp D_{\mathrm{KL}}$, the amplification factor is at least
$\exp\big(D_{\mathrm{KL}}(D^{(n)}\|M^{(n)})/2\big)$. It typically grows with $n$
when $D$ is misspecified. In-distribution accuracy therefore implies little
about accuracy on real data. EventFM's out-of-distribution performance rests
on the misspecification analysis above together with the inductive biases of
the architecture, and the empirical results are what establish it.
\end{remark}

\begin{remark}[Scope]\label{rem:M-scope}
\leavevmode
\begin{enumerate}[leftmargin=*]
\item[(i)] If $D$ assigns positive probability to events that every world in
the prior's support rules out, then $\psi_N(W)=\infty$ for all $W$ and the
bounds are vacuous. Examples are marks beyond the vocabulary or deterministic regularities that the prior can represent only with
continuous delays. Proposition~\ref{prop:M-support} then does not apply, and
EventFM's behavior on such histories is not constrained by training. The analysis does not apply for simultaneous events (datasets with tied timestamps) as we assume distinct timestamps in several results and proofs.
\item[(ii)] The comparator in Definition~\ref{def:M-risk} is $D$'s predictor
given the \emph{normalized} history and canonical labels. If absolute time carries information under $D$, for example time-of-day effects, or true label identities carry information, the cost of discarding this information, $I\big(e^\circ_{n+1};H_n\mid X_n\big)$ under $D$, is additional to these bounds.
\item[(iii)] $D$ is the law of the dataset's sequences, and all bounds are in
$D$-expectation. They say nothing about any individual sequence.
\item[(iv)] All statements about EventFM's outputs require
$n\le N_{\max}-1=255$. For longer real sequences, they apply only if the
context is truncated to at most 255 events.
\end{enumerate}
\end{remark}

\section{Event-Sequence Feature Space and Generator Coverage}
\label{app:generator_coverage}

\subsection{Coverage Results}
\label{subsec:ses_coverage_discussion_of_results_app}

We compare EventSS with an additive intensity-kernel prior in a common, scale-invariant
feature space. From each sequence, we draw one prefix, normalize its time axis by the
observed span, and compute 32 features describing timing, mark dynamics, and
type--time dependence. Features are standardized using medians and interquartile
ranges fit on the pooled real data. Each comparison uses 400 real sources per corpus
and an equal number of synthetic sequences, repeated 30 times.

Coverage is measured locally and globally. For each real sequence, local coverage is
summarized by the distance to its nearest synthetic neighbour and by the number of
same-corpus real neighbours that are closer. Global coverage is measured by energy
distance, normalized by the mean pairwise distance within the real corpus. The UMAP
in Figure~\ref{fig:eventss_coverage} is fit only on real sequences and is used for
visualization; all reported statistics are computed in the standardized feature space.

Table~\ref{tab:eventss_vs_prior} shows that EventSS has a lower macro-average median
rank (13.2 versus 19.0), a lower mean nearest-neighbour distance (4.267 versus
4.664), and a lower normalized energy distance (0.141 versus 0.211). EventSS is
closer for 69.4\% of the 2000 paired real sources. Its normalized energy distance is
lower on every corpus. The kernel prior has slightly lower median rank on Amazon and
StackOverflow, and the raw-distance difference on StackOverflow is not significant;
thus, the advantage is in overall distributional and tail coverage rather than every
local summary.

\begin{table}[H]
\centering\small
\caption{\textbf{Local and global coverage of EventSS versus the additive intensity-kernel prior.}
\emph{Rank}: number of same-corpus real neighbours closer than the nearest synthetic sample. \emph{Mean distance}: paired standardized distance over 400 sources per corpus. $^{\ast}$ EventSS is closer by $t$-, Wilcoxon-, and sign tests at $p<10^{-3}$; $^{\ddagger}$ Amazon by the first two only; $^{\dagger}$ StackOverflow shows no significant difference. $e$: energy distance normalized by the real-set mean pairwise distance.}
\label{tab:eventss_vs_prior}
\begin{tabular}{llrrrrrr}
\toprule
& prior & Taxi & Amazon & Retweet & StackOv. & Taobao & macro \\
\midrule
local: median rank $\downarrow$ & EventSS      & \textbf{19.5} & 24.3 & \textbf{13.2} & 5.2 & \textbf{4.0} & \textbf{13.2} \\
                              & kernel prior & 42.5 & \textbf{22.9} & 19.9 & \textbf{4.5} & 5.1 & 19.0 \\
\addlinespace
local: mean distance $\downarrow$ & EventSS    & \textbf{3.407}$^{\ast}$ & \textbf{6.693}$^{\ddagger}$ & \textbf{4.052}$^{\ast}$ & 3.278$^{\dagger}$ & \textbf{3.903}$^{\ast}$ & \textbf{4.267}$^{\ast}$ \\
                              & kernel prior & 3.923 & 7.210 & 4.824 & 3.306 & 4.056 & 4.664 \\
\addlinespace
global: $e$ $\downarrow$      & EventSS      & \textbf{0.191} & \textbf{0.149} & \textbf{0.175} & \textbf{0.087} & \textbf{0.104} & \textbf{0.141} \\
                              & kernel prior & 0.321 & 0.216 & 0.217 & 0.140 & 0.161 & 0.211 \\
\bottomrule
\end{tabular}
\end{table}

\subsection{Prefix sampling and normalization}
\label{app:prefix}

\paragraph{Sampling.}
For each source sequence of $n$ events, we draw one context length uniformly from
$\{5,\dots,n\}$. Sequences with fewer than five events, non-finite timestamps, or
negative gaps are excluded; this removes 10 of the 2000 EventSS sources and no real
sources. When several prefixes are used in the paired analysis, their distances are
averaged within source so that the source remains the unit of analysis.

\paragraph{Time normalization.}
Each prefix is shifted to start at zero and divided by its observed span, mapping its
timestamps to $[0,1]$. The resulting features therefore describe temporal shape
rather than absolute duration or time units.

\paragraph{Mark permutation and cardinality.}
Mark features depend on counts, transitions, and type-conditioned timing, but not on
mark identities, so the representation is invariant to relabeling. Raw mark count is
not included, although effective type count remains a feature; the representation is
therefore relabeling-invariant but not fully invariant to mark cardinality.

\paragraph{Standardization and estimation.}
Each feature is standardized as
$(x_j-\operatorname{median}_j)/\operatorname{IQR}_j$, with both statistics estimated
from pooled real sequences. A zero IQR is replaced by one, and undefined values are
imputed with the real-data median. Macro values are unweighted means over the five
corpora; Monte Carlo intervals are percentiles over the 30 replicates.

\subsection{Event-sequence feature representation}
\label{app:features}

The representation contains 32 closed-form statistics in four groups: timing,
counting, marks, and type--time coupling (Table~\ref{tab:features}). Candidate
features were screened using real data only. We removed near-constant features,
one member of pairs with Spearman correlation above $0.8$ both pooled and within
every corpus, and features with rank-based variance inflation factor at least 10
under the same criterion.

\begin{table}[H]
\centering\footnotesize
\renewcommand{\arraystretch}{1.0}
\caption{The 32 features in their fixed matrix-column order. A \emph{gap} is an inter-event time on the normalized axis of Appendix~\ref{app:prefix}, making all timing features unitless. A \emph{type} is a mark. Shuffle-null adjustments subtract the same statistic after permuting the sequence's marks to reduce short-sequence bias.}
\label{tab:features}
\begin{tabularx}{\textwidth}{@{}l >{\raggedright\arraybackslash}X@{}}
\toprule
\textbf{Feature} & \textbf{What It Measures} \\
\midrule
\textbf{Timing (11)} & \emph{Gap distribution and order, independent of marks} \\
\addlinespace[2pt]
Log-gap dispersion & standard deviation of log inter-event gaps \\
Upper-decile gap ratio & 90th-percentile gap divided by the median gap \\
Minimum-to-median gap ratio & minimum gap divided by the median gap \\
Gap autocorrelation, lag 1 & serial dependence of consecutive gaps \\
Gap autocorrelation, lag 2 & serial dependence at lag 2 \\
Gap autocorrelation, lag 3 & serial dependence at lag 3 \\
Local variation & mean squared normalized difference between consecutive gaps \\
Gap skewness & asymmetry of the gap distribution \\
Gap excess kurtosis & excess tail weight relative to a Gaussian \\
Gap--index rank correlation & Spearman correlation between event index and gap \\
Terminal-gap surprise & final gap standardized by the preceding gaps \\
\midrule
\textbf{Counting (6)} & \emph{Nonstationarity and periodicity of arrivals} \\
\addlinespace[2pt]
Second-half rate ratio & event-rate ratio between the second and first halves \\
Changepoint statistic & normalized Pettitt statistic for a level shift in the gap series \\
Periodogram peak & peak of the Rayleigh point-process periodogram in $[0,1]$ \\
Dominant gap frequency & strongest Hann-windowed gap frequency in cycles per event \\
Spectral concentration & share of gap-series power at the dominant frequency \\
Seasonal-period power & largest power share over the predefined seasonal periods \\
\midrule
\textbf{Marks (9)} & \emph{Type usage and type-to-type dependence, independent of type identity} \\
\addlinespace[2pt]
Normalized type entropy & Chao--Shen entropy divided by $\log$(number of types) \\
Effective type count & exponentiated type entropy \\
Type-usage Gini & Gini coefficient of the type-count vector \\
Dominant-type share & share of events with the most frequent type \\
Conditional next-type entropy & $H(\text{next type}\mid\text{current type})$ in nats \\
Excess lag-1 type information & mutual information between consecutive types, minus its shuffle null \\
Excess lag-2 type information & conditional lag-2 type information, minus its shuffle null \\
Excess lag-3 type information & the same at lag 3, beyond the two previous types \\
Self-transition rate & fraction of consecutive pairs that share a type \\
\midrule
\textbf{Type--Timing Coupling (6)} & \emph{Timing explained by types through one-way $\eta^2$ on log gaps} \\
\addlinespace[2pt]
Preceding-type timing effect & share of log-gap variance explained by the \emph{preceding} type \\
\quad Excess over shuffle & preceding-type share minus its shuffle null \\
Arriving-type timing effect & share explained by the \emph{arriving} type \\
\quad Excess over shuffle & arriving-type share minus its shuffle null \\
Type-pair timing effect & share explained by the ordered (previous, arriving) type pair \\
\quad Excess over shuffle & pair share minus its shuffle null \\
\bottomrule
\end{tabularx}
\end{table}

\subsection{Distribution-comparison metrics}
\label{app:metrics}

Let $X=\{x_i\}_{i=1}^m$ denote a real sample, $Y=\{y_j\}_{j=1}^m$ a
synthetic sample, and $d$ Euclidean distance in the standardized feature space.
For each real point, define its nearest-synthetic distance
$d_i^{\mathrm{syn}}=\min_j d(x_i,y_j)$ and rank
\[
c_i
=
\sum_{i'\ne i}
\mathbf 1\!\left\{d(x_i,x_{i'})<d_i^{\mathrm{syn}}\right\}.
\]
We report the median rank and mean nearest-synthetic distance within each corpus.
Smaller values indicate that synthetic sequences lie closer to real sequences.

Global agreement is measured by normalized energy distance. Writing
$\bar d_{XY}$, $\bar d_{XX'}$, and $\bar d_{YY'}$ for mean pairwise
distances, we use
\[
e
=
\frac{2\bar d_{XY}-\bar d_{XX'}-\bar d_{YY'}}
{\bar d_{XX'}}.
\]
This statistic is zero when the real and synthetic feature distributions agree.

\subsection{The intensity-kernel prior}
\label{app:arms}

The comparison prior samples additive cross-mark excitation and inhibition kernels
and generates sequences by thinning. Table~\ref{tab:hparams} summarizes the
sequence-shape supports used in the reported comparison.

\begin{table}[H]
\centering\footnotesize
\caption{Sequence-shape support used for the coverage comparison.}
\label{tab:hparams}
\begin{tabular}{lll}
\toprule
\textbf{Quantity} & \textbf{EventSS} & \textbf{Intensity-kernel prior} \\
\midrule
Events per sequence & 3--256 & 50--500 \\
Marks per sequence  & 2--30  & 2--10 \\
\bottomrule
\end{tabular}
\end{table}

The reported kernel configuration is the best-performing of three evaluated
sequence-shape settings. Because effective mark count is one of the features, we
also repeated the comparison after matching the kernel prior to EventSS's event
and mark supports. The matched-support kernel prior attained macro median rank
22.4 and normalized energy distance 0.240, compared with 13.2 and 0.141 for
EventSS. Thus, matching sequence length and mark-count support did not explain
the observed coverage difference.

\subsection{Local and global coverage}
\label{app:local}

Table~\ref{tab:local_full} separates typical local coverage, tail coverage, and
global distributional agreement. The tail statistic $\Pr[c\ge40]$ is the
fraction of real sequences for which at least 10\% of the same-corpus real sample
is closer than the nearest synthetic sequence.

\begin{table}[H]
\centering\footnotesize
\renewcommand{\arraystretch}{0.94}
\caption{Local and global coverage. $\Pr[c \ge 40]$ is the fraction of real points more than a tenth of the
real corpus away from any synthetic point. EventSS attains the lower $e$ in every corpus, its Monte-Carlo
95\% interval disjoint from the kernel prior's on Taxi, StackOverflow and Taobao; the intervals overlap on
Amazon (0.149~[0.108, 0.190] against 0.216~[0.155, 0.271]) and Retweet (0.175~[0.148, 0.202] against
0.217~[0.185, 0.240]).}
\label{tab:local_full}
\begin{tabular}{llrrrrrr}
\toprule
& prior & Taxi & Amazon & Retweet & StackOv. & Taobao & macro \\
\midrule
\multirow{2}{*}{\begin{tabular}{@{}l@{}}local:\\ med.\ $c$ $\downarrow$\end{tabular}}
 & EventSS      & \textbf{19.5} & 24.3 & \textbf{13.2} & 5.2 & \textbf{4.0} & \textbf{13.2} \\
 & kernel prior & 42.5 & \textbf{22.9} & 19.9 & \textbf{4.5} & 5.1 & 19.0 \\
\addlinespace
\multirow{2}{*}{\begin{tabular}{@{}l@{}}local:\\ $\Pr[c \ge 40]$ $\downarrow$\end{tabular}}
 & EventSS      & \textbf{0.216} & \textbf{0.283} & \textbf{0.194} & \textbf{0.016} & \textbf{0.008} & \textbf{0.143} \\
 & kernel prior & 0.525 & 0.330 & 0.339 & 0.055 & 0.051 & 0.260 \\
\addlinespace
\multirow{2}{*}{\begin{tabular}{@{}l@{}}global:\\ $e$ $\downarrow$\end{tabular}}
 & EventSS      & \textbf{0.191} & \textbf{0.149} & \textbf{0.175} & \textbf{0.087} & \textbf{0.104} & \textbf{0.141} \\
 & kernel prior & 0.321 & 0.216 & 0.217 & 0.140 & 0.161 & 0.211 \\
\bottomrule
\end{tabular}
\end{table}

EventSS has lower tail failure probability and lower normalized energy distance
on all five corpora. The kernel prior has slightly lower median rank on Amazon
and StackOverflow, but its energy distance is higher on both. The comparison
therefore supports broader aggregate coverage by EventSS while retaining two
local exceptions.

\subsection{Paired significance test on the raw distance}
\label{app:paired}

We test the raw nearest-synthetic distances using paired real sources. Synthetic
pools are truncated to the common size of 1986, and distances from multiple
prefixes are averaged within source. This gives 400 independent observations per
corpus and 2000 pooled observations. Table~\ref{tab:paired_pooled} reports a
one-sided paired $t$-test; Wilcoxon signed-rank and sign tests are used as
distribution-free checks.

\begin{table}[H]
\centering\footnotesize
\caption{Paired test of nearest-synthetic distance over 2000 real sources.
$\Delta$ is EventSS minus the intensity-kernel prior, so negative values favor
EventSS. Win rate is the fraction of sources for which EventSS is closer.}
\label{tab:paired_pooled}
\begin{tabular}{lrrrrrrr}
\toprule
prior & mean $d$ & $\Delta$ & 95\% CI & $t$ & $p$ & win & geo.\ ratio \\
\midrule
kernel prior & 4.664 & $-0.397$ & $[-0.443, -0.351]$ & $-16.98$ & $8\times10^{-61}$ & 0.694 & 0.924 \\
\bottomrule
\end{tabular}
\end{table}

EventSS reduces mean nearest-synthetic distance by 0.397
(95\% CI $[-0.443,-0.351]$), with a paired effect size of
$d_z=-0.38$ and a 69.4\% win rate. The difference is strongest on Taxi,
Retweet, and Taobao. On Amazon, the mean difference favors EventSS but the win
rate is 57\%. On StackOverflow, none of the three paired tests finds a
significant difference.

\section{Full Synthetic Evaluation}
\label{app:synthetic_evaluation}

\subsection{In-Distribution Reconstruction}

Table~\ref{tab:app_indist_r9} reports the in-distribution reconstruction results:
the frozen \efm against the two naive zero-shot baselines on held-out sequences from the EventSS training mixture. \efm is significantly best on every metric except sequence OTD, where it ties mean/mode and significantly beats last.

\providecommand{\resultci}[3]{\begin{tabular}[t]{@{}c@{}}#1\\[-2pt]{\scriptsize [#2,#3]}\end{tabular}}
\providecommand{\bestresultci}[3]{\begin{tabular}[t]{@{}c@{}}\textbf{#1}\\[-2pt]{\scriptsize [#2,#3]}\end{tabular}}
\providecommand{\secondresultci}[3]{\begin{tabular}[t]{@{}c@{}}\underline{#1}\\[-2pt]{\scriptsize [#2,#3]}\end{tabular}}

\begin{table}[H]
\centering
\caption{In-distribution EventSS reconstruction ($1000$ held-out training-mixture sequences of $64$ events each). \efm versus the naive zero-shot baselines. Entries report point estimates and sequence-bootstrap 95\% confidence intervals. Best point estimates are bold and second-best point estimates are underlined.}
\label{tab:app_indist_r9}
\small
\setlength{\tabcolsep}{0pt}
\begin{tabular*}{\textwidth}{@{\extracolsep{\fill}}l cccccc@{}}
\toprule
\textbf{Model} & Acc.\ $\uparrow$ & Time RMSE $\downarrow$ & CRPS $\downarrow$ & Brier $\downarrow$ & Seq.\ OTD $\downarrow$ & Count RMSE $\downarrow$ \\
\midrule
\efm      & \bestresultci{0.593}{0.582}{0.603} & \bestresultci{28.80}{22.88}{36.82} & \bestresultci{3.239}{2.801}{3.867} & \bestresultci{0.528}{0.517}{0.539} & \secondresultci{129.9}{43.78}{382.1} & \bestresultci{1.263}{1.062}{1.477} \\
Mean/mode & \secondresultci{0.533}{0.521}{0.544} & \secondresultci{29.24}{23.40}{37.24} & \secondresultci{4.342}{3.799}{5.100} & \secondresultci{0.588}{0.578}{0.599} & \bestresultci{123.2}{44.48}{340.1} & \secondresultci{1.469}{1.258}{1.697} \\
Last      & \resultci{0.435}{0.424}{0.446} & \resultci{38.42}{32.39}{46.65} & \resultci{5.913}{5.175}{6.877} & \resultci{1.130}{1.108}{1.152} & \resultci{191.8}{64.95}{530.1} & \resultci{2.826}{2.445}{3.208} \\
\bottomrule
\end{tabular*}
\end{table}

\subsection{OOD EventSS Shifts}

The out-of-distribution results compare the frozen \efm against the two naive
zero-shot baselines on EventSS sequences shifted along the four controlled levers,
one table per lever, each including the in-distribution reference for comparison.
Table~\ref{tab:app_kmarks_r9} (event-type cardinality, exact-$K$ worlds with $K\in\{7,8,10\}$) and
Table~\ref{tab:app_timescale_r9} (temporal scale, $a\in\{0.01,0.1,10,100\}$) cover
the two scaling levers: \efm stays more accurate than both baselines at every $K$,
and its accuracy and Brier are essentially constant as the time scale changes, confirming
that its predictions are calibrated in relative rather than absolute time, while
its raw-time CRPS scales with $a$ by construction.
Table~\ref{tab:app_delaylaw_r9} (unseen delay-law families) and
Table~\ref{tab:app_composition_r9} (mechanism compositions) cover the two structural
levers: \efm is best on type accuracy and CRPS throughout, while on
sequence OTD it is on par with the mean/mode baseline and ahead of last.
Because the raw-time OTD depends on each setting's time magnitude, it should be
compared within a column rather than across columns.

\begin{table}[t]
\centering
\caption{EventSS shift to higher event-type cardinality via exact-$K$ worlds (the world contains exactly $K$ event types), with the in-distribution reference. $K\in\{7,8,10\}$ is $1.3\times/1.6\times/2\times$ the in-distribution realized mark count. Entries report point estimates and sequence-bootstrap 95\% confidence intervals. Best point estimates are bold and second-best point estimates are underlined.}
\label{tab:app_kmarks_r9}
\small
\setlength{\tabcolsep}{4pt}
\begin{tabular}{@{}l cccc@{}}
\toprule
\textbf{Model} & In-dist. & 7 & 8 & 10 \\
\midrule
\multicolumn{5}{c}{\emph{Type accuracy $\uparrow$}} \\
\efm      & \bestresultci{0.593}{0.582}{0.603} & \bestresultci{0.526}{0.515}{0.538} & \bestresultci{0.489}{0.478}{0.501} & \bestresultci{0.458}{0.447}{0.469} \\
Mean/mode & \secondresultci{0.533}{0.521}{0.544} & \secondresultci{0.349}{0.338}{0.359} & \secondresultci{0.296}{0.286}{0.306} & \secondresultci{0.260}{0.251}{0.270} \\
Last      & \resultci{0.435}{0.424}{0.446} & \resultci{0.246}{0.236}{0.256} & \resultci{0.224}{0.215}{0.233} & \resultci{0.197}{0.188}{0.206} \\
\midrule
\multicolumn{5}{c}{\emph{Time RMSE $\downarrow$}} \\
\efm      & \bestresultci{28.80}{22.88}{36.82} & \secondresultci{22.13}{16.78}{33.40} & \bestresultci{11.74}{8.809}{16.71} & \secondresultci{12.41}{6.799}{21.69} \\
Mean/mode & \secondresultci{29.24}{23.40}{37.24} & \bestresultci{21.32}{16.21}{32.69} & \secondresultci{12.40}{9.429}{17.83} & \bestresultci{12.12}{6.653}{21.31} \\
Last      & \resultci{38.42}{32.39}{46.65} & \resultci{31.25}{25.42}{40.83} & \resultci{15.89}{12.60}{20.39} & \resultci{15.96}{10.53}{23.81} \\
\midrule
\multicolumn{5}{c}{\emph{CRPS $\downarrow$}} \\
\efm      & \bestresultci{3.239}{2.801}{3.867} & \bestresultci{2.101}{1.762}{2.641} & \bestresultci{1.385}{1.206}{1.674} & \bestresultci{1.124}{0.945}{1.501} \\
Mean/mode & \secondresultci{4.342}{3.799}{5.100} & \secondresultci{2.824}{2.434}{3.420} & \secondresultci{1.984}{1.765}{2.329} & \secondresultci{1.538}{1.343}{1.939} \\
Last      & \resultci{5.913}{5.175}{6.877} & \resultci{3.979}{3.368}{4.778} & \resultci{2.444}{2.146}{2.860} & \resultci{1.917}{1.647}{2.401} \\
\midrule
\multicolumn{5}{c}{\emph{Brier $\downarrow$}} \\
\efm      & \bestresultci{0.528}{0.517}{0.539} & \bestresultci{0.621}{0.611}{0.631} & \bestresultci{0.661}{0.651}{0.671} & \bestresultci{0.693}{0.684}{0.703} \\
Mean/mode & \secondresultci{0.588}{0.578}{0.599} & \secondresultci{0.752}{0.744}{0.760} & \secondresultci{0.803}{0.796}{0.810} & \secondresultci{0.832}{0.825}{0.839} \\
Last      & \resultci{1.130}{1.108}{1.152} & \resultci{1.508}{1.489}{1.527} & \resultci{1.551}{1.533}{1.570} & \resultci{1.606}{1.588}{1.623} \\
\midrule
\multicolumn{5}{c}{\emph{Sequence OTD $\downarrow$}} \\
\efm      & \secondresultci{129.9}{43.78}{382.1} & \secondresultci{81.76}{30.38}{312.0} & \bestresultci{27.07}{19.59}{37.97} & \secondresultci{26.49}{20.86}{33.67} \\
Mean/mode & \bestresultci{123.2}{44.48}{340.1} & \bestresultci{64.31}{30.72}{202.6} & \secondresultci{31.24}{22.26}{53.32} & \bestresultci{25.96}{20.96}{32.20} \\
Last      & \resultci{191.8}{64.95}{530.1} & \resultci{130.8}{41.65}{513.0} & \resultci{35.71}{26.03}{52.06} & \resultci{31.28}{25.08}{39.64} \\
\midrule
\multicolumn{5}{c}{\emph{Count RMSE $\downarrow$}} \\
\efm      & \bestresultci{1.263}{1.062}{1.477} & \bestresultci{1.303}{1.117}{1.505} & \bestresultci{1.222}{1.020}{1.461} & \bestresultci{1.265}{1.112}{1.424} \\
Mean/mode & \secondresultci{1.469}{1.258}{1.697} & \secondresultci{1.558}{1.393}{1.738} & \secondresultci{1.501}{1.342}{1.675} & \secondresultci{1.464}{1.337}{1.602} \\
Last      & \resultci{2.826}{2.445}{3.208} & \resultci{3.259}{2.944}{3.516} & \resultci{3.091}{2.747}{3.397} & \resultci{2.905}{2.577}{3.166} \\
\bottomrule
\end{tabular}
\end{table}

\begin{table}[t]
\centering
\caption{EventSS shift along temporal scale $a$, with the in-distribution reference ($a{=}1$). Accuracy is scale-invariant, while raw-time metrics scale with $a$. Entries report point estimates and sequence-bootstrap 95\% confidence intervals. Best point estimates are bold and second-best point estimates are underlined.}
\label{tab:app_timescale_r9}
\small
\setlength{\tabcolsep}{4pt}
\begin{tabular}{@{}l ccccc@{}}
\toprule
\textbf{Model} & In-dist. & 0.01 & 0.1 & 10 & 100 \\
\midrule
\multicolumn{6}{c}{\emph{Type accuracy $\uparrow$}} \\
\efm      & \bestresultci{0.593}{0.582}{0.603} & \bestresultci{0.594}{0.583}{0.605} & \bestresultci{0.595}{0.584}{0.606} & \bestresultci{0.594}{0.583}{0.605} & \bestresultci{0.594}{0.583}{0.605} \\
Mean/mode & \secondresultci{0.533}{0.521}{0.544} & \secondresultci{0.533}{0.521}{0.544} & \secondresultci{0.533}{0.521}{0.544} & \secondresultci{0.533}{0.521}{0.544} & \secondresultci{0.533}{0.521}{0.544} \\
Last      & \resultci{0.435}{0.424}{0.446} & \resultci{0.435}{0.424}{0.446} & \resultci{0.435}{0.424}{0.446} & \resultci{0.435}{0.424}{0.446} & \resultci{0.435}{0.424}{0.446} \\
\midrule
\multicolumn{6}{c}{\emph{Time RMSE $\downarrow$}} \\
\efm      & \bestresultci{28.80}{22.88}{36.82} & \bestresultci{0.288}{0.229}{0.368} & \bestresultci{2.880}{2.289}{3.682} & \bestresultci{288.0}{228.8}{368.0} & \bestresultci{2.9k}{2.3k}{3.7k} \\
Mean/mode & \secondresultci{29.24}{23.40}{37.24} & \secondresultci{0.292}{0.234}{0.372} & \secondresultci{2.924}{2.340}{3.724} & \secondresultci{292.4}{234.0}{372.4} & \secondresultci{2.9k}{2.3k}{3.7k} \\
Last      & \resultci{38.42}{32.39}{46.65} & \resultci{0.384}{0.324}{0.467} & \resultci{3.842}{3.239}{4.665} & \resultci{384.2}{323.9}{466.5} & \resultci{3.8k}{3.2k}{4.7k} \\
\midrule
\multicolumn{6}{c}{\emph{CRPS $\downarrow$}} \\
\efm      & \bestresultci{3.239}{2.801}{3.867} & \bestresultci{0.033}{0.028}{0.039} & \bestresultci{0.324}{0.281}{0.387} & \bestresultci{32.40}{28.03}{38.68} & \bestresultci{324.1}{280.4}{387.1} \\
Mean/mode & \secondresultci{4.342}{3.799}{5.100} & \secondresultci{0.043}{0.038}{0.051} & \secondresultci{0.434}{0.380}{0.510} & \secondresultci{43.42}{37.99}{51.00} & \secondresultci{434.2}{379.9}{510.0} \\
Last      & \resultci{5.913}{5.175}{6.877} & \resultci{0.059}{0.052}{0.069} & \resultci{0.591}{0.517}{0.688} & \resultci{59.13}{51.75}{68.77} & \resultci{591.3}{517.5}{687.7} \\
\midrule
\multicolumn{6}{c}{\emph{Brier $\downarrow$}} \\
\efm      & \bestresultci{0.528}{0.517}{0.539} & \bestresultci{0.528}{0.518}{0.539} & \bestresultci{0.528}{0.518}{0.539} & \bestresultci{0.528}{0.518}{0.539} & \bestresultci{0.528}{0.517}{0.539} \\
Mean/mode & \secondresultci{0.588}{0.578}{0.599} & \secondresultci{0.588}{0.578}{0.599} & \secondresultci{0.588}{0.578}{0.599} & \secondresultci{0.588}{0.578}{0.599} & \secondresultci{0.588}{0.578}{0.599} \\
Last      & \resultci{1.130}{1.108}{1.152} & \resultci{1.130}{1.108}{1.152} & \resultci{1.130}{1.108}{1.152} & \resultci{1.130}{1.108}{1.152} & \resultci{1.130}{1.108}{1.152} \\
\midrule
\multicolumn{6}{c}{\emph{Sequence OTD $\downarrow$}} \\
\efm      & \secondresultci{129.9}{43.78}{382.1} & \secondresultci{1.297}{0.437}{3.823} & \secondresultci{12.95}{4.342}{38.15} & \secondresultci{1.3k}{433.7}{3.8k} & \secondresultci{12.9k}{4.3k}{38.1k} \\
Mean/mode & \bestresultci{123.2}{44.48}{340.1} & \bestresultci{1.232}{0.445}{3.401} & \bestresultci{12.32}{4.448}{34.01} & \bestresultci{1.2k}{444.8}{3.4k} & \bestresultci{12.3k}{4.4k}{34.0k} \\
Last      & \resultci{191.8}{64.95}{530.1} & \resultci{1.918}{0.650}{5.301} & \resultci{19.18}{6.495}{53.01} & \resultci{1.9k}{649.5}{5.3k} & \resultci{19.2k}{6.5k}{53.0k} \\
\midrule
\multicolumn{6}{c}{\emph{Count RMSE $\downarrow$}} \\
\efm      & \bestresultci{1.263}{1.062}{1.477} & \bestresultci{1.249}{1.039}{1.462} & \bestresultci{1.228}{1.032}{1.441} & \bestresultci{1.224}{1.022}{1.438} & \bestresultci{1.244}{1.047}{1.452} \\
Mean/mode & \secondresultci{1.469}{1.258}{1.697} & \secondresultci{1.469}{1.258}{1.697} & \secondresultci{1.469}{1.258}{1.697} & \secondresultci{1.469}{1.258}{1.697} & \secondresultci{1.469}{1.258}{1.697} \\
Last      & \resultci{2.826}{2.445}{3.208} & \resultci{2.826}{2.445}{3.208} & \resultci{2.826}{2.445}{3.208} & \resultci{2.826}{2.445}{3.208} & \resultci{2.826}{2.445}{3.208} \\
\bottomrule
\end{tabular}
\end{table}

\begin{table}[t]
\centering
\caption{EventSS shift to unseen delay-law families, with the in-distribution reference. Raw-time metrics not comparable across families. Entries report point estimates and sequence-bootstrap 95\% confidence intervals. Best point estimates are bold and second-best point estimates are underlined.}
\label{tab:app_delaylaw_r9}
\small
\setlength{\tabcolsep}{4pt}
\begin{tabular}{@{}l ccccc@{}}
\toprule
\textbf{Model} & In-dist. & Pareto & Log-log. & Triang. & Mixed \\
\midrule
\multicolumn{6}{c}{\emph{Type accuracy $\uparrow$}} \\
\efm      & \bestresultci{0.593}{0.582}{0.603} & \bestresultci{0.559}{0.548}{0.570} & \bestresultci{0.561}{0.550}{0.571} & \bestresultci{0.596}{0.585}{0.607} & \bestresultci{0.600}{0.589}{0.611} \\
Mean/mode & \secondresultci{0.533}{0.521}{0.544} & \secondresultci{0.503}{0.492}{0.514} & \secondresultci{0.512}{0.500}{0.523} & \secondresultci{0.512}{0.501}{0.523} & \secondresultci{0.542}{0.530}{0.553} \\
Last      & \resultci{0.435}{0.424}{0.446} & \resultci{0.431}{0.420}{0.442} & \resultci{0.416}{0.405}{0.427} & \resultci{0.419}{0.407}{0.430} & \resultci{0.455}{0.444}{0.466} \\
\midrule
\multicolumn{6}{c}{\emph{Time RMSE $\downarrow$}} \\
\efm      & \bestresultci{28.80}{22.88}{36.82} & \bestresultci{59.72}{38.16}{102.7} & \secondresultci{32.58}{19.18}{53.39} & \bestresultci{28.66}{22.70}{36.72} & \bestresultci{29.16}{24.45}{35.55} \\
Mean/mode & \secondresultci{29.24}{23.40}{37.24} & \secondresultci{59.92}{38.99}{100.8} & \bestresultci{32.54}{19.25}{53.16} & \secondresultci{29.09}{23.23}{37.13} & \secondresultci{30.16}{25.10}{37.01} \\
Last      & \resultci{38.42}{32.39}{46.65} & \resultci{76.67}{56.09}{112.0} & \resultci{45.21}{31.94}{63.96} & \resultci{38.23}{32.17}{46.49} & \resultci{36.05}{31.39}{42.26} \\
\midrule
\multicolumn{6}{c}{\emph{CRPS $\downarrow$}} \\
\efm      & \bestresultci{3.239}{2.801}{3.867} & \bestresultci{4.251}{3.403}{5.977} & \bestresultci{3.775}{3.280}{4.762} & \bestresultci{2.537}{2.099}{3.166} & \bestresultci{3.544}{3.082}{4.148} \\
Mean/mode & \secondresultci{4.342}{3.799}{5.100} & \secondresultci{5.502}{4.470}{7.331} & \secondresultci{5.171}{4.632}{6.148} & \secondresultci{3.376}{2.834}{4.126} & \secondresultci{4.640}{4.045}{5.412} \\
Last      & \resultci{5.913}{5.175}{6.877} & \resultci{7.503}{6.064}{9.666} & \resultci{6.725}{5.912}{7.974} & \resultci{4.667}{3.927}{5.633} & \resultci{5.946}{5.223}{6.833} \\
\midrule
\multicolumn{6}{c}{\emph{Brier $\downarrow$}} \\
\efm      & \bestresultci{0.528}{0.517}{0.539} & \bestresultci{0.563}{0.553}{0.574} & \bestresultci{0.559}{0.549}{0.570} & \bestresultci{0.526}{0.515}{0.537} & \bestresultci{0.516}{0.505}{0.527} \\
Mean/mode & \secondresultci{0.588}{0.578}{0.599} & \secondresultci{0.597}{0.587}{0.608} & \secondresultci{0.604}{0.594}{0.614} & \secondresultci{0.595}{0.585}{0.606} & \secondresultci{0.569}{0.559}{0.580} \\
Last      & \resultci{1.130}{1.108}{1.152} & \resultci{1.138}{1.116}{1.160} & \resultci{1.167}{1.145}{1.190} & \resultci{1.163}{1.141}{1.185} & \resultci{1.091}{1.069}{1.113} \\
\midrule
\multicolumn{6}{c}{\emph{Sequence OTD $\downarrow$}} \\
\efm      & \secondresultci{129.9}{43.78}{382.1} & \bestresultci{66.68}{33.58}{150.4} & \secondresultci{108.8}{61.44}{243.5} & \secondresultci{115.6}{29.30}{370.8} & \bestresultci{128.3}{54.53}{302.7} \\
Mean/mode & \bestresultci{123.2}{44.48}{340.1} & \secondresultci{104.2}{44.26}{256.3} & \bestresultci{98.24}{59.13}{211.6} & \bestresultci{109.0}{30.31}{326.7} & \secondresultci{151.8}{61.24}{381.9} \\
Last      & \resultci{191.8}{64.95}{530.1} & \resultci{132.8}{54.95}{356.1} & \resultci{156.2}{76.52}{415.5} & \resultci{170.8}{42.85}{510.6} & \resultci{163.1}{66.23}{385.3} \\
\midrule
\multicolumn{6}{c}{\emph{Count RMSE $\downarrow$}} \\
\efm      & \bestresultci{1.263}{1.062}{1.477} & \bestresultci{1.347}{1.125}{1.570} & \bestresultci{1.676}{1.398}{2.003} & \bestresultci{1.288}{1.108}{1.496} & \bestresultci{1.359}{1.134}{1.611} \\
Mean/mode & \secondresultci{1.469}{1.258}{1.697} & \secondresultci{1.396}{1.159}{1.639} & \secondresultci{1.808}{1.540}{2.108} & \secondresultci{1.489}{1.277}{1.726} & \secondresultci{1.450}{1.257}{1.684} \\
Last      & \resultci{2.826}{2.445}{3.208} & \resultci{2.978}{2.532}{3.441} & \resultci{3.058}{2.601}{3.517} & \resultci{2.871}{2.494}{3.248} & \resultci{2.551}{2.157}{2.957} \\
\bottomrule
\end{tabular}
\end{table}

\begin{table}[t]
\centering
\caption{EventSS shift to enriched mechanism compositions, with the in-distribution reference. Entries report point estimates and sequence-bootstrap 95\% confidence intervals. Best point estimates are bold and second-best point estimates are underlined.}
\label{tab:app_composition_r9}
\small
\setlength{\tabcolsep}{4pt}
\begin{tabular}{@{}l ccc@{}}
\toprule
\textbf{Model} & In-dist. & Excitatory & Many-to-one \\
\midrule
\multicolumn{4}{c}{\emph{Type accuracy $\uparrow$}} \\
\efm      & \bestresultci{0.593}{0.582}{0.603} & \bestresultci{0.573}{0.562}{0.584} & \bestresultci{0.634}{0.623}{0.644} \\
Mean/mode & \secondresultci{0.533}{0.521}{0.544} & \secondresultci{0.522}{0.511}{0.533} & \secondresultci{0.597}{0.586}{0.607} \\
Last      & \resultci{0.435}{0.424}{0.446} & \resultci{0.420}{0.409}{0.431} & \resultci{0.507}{0.496}{0.518} \\
\midrule
\multicolumn{4}{c}{\emph{Time RMSE $\downarrow$}} \\
\efm      & \bestresultci{28.80}{22.88}{36.82} & \bestresultci{21.12}{13.12}{34.37} & \bestresultci{35.65}{28.51}{45.39} \\
Mean/mode & \secondresultci{29.24}{23.40}{37.24} & \secondresultci{21.96}{13.65}{35.20} & \secondresultci{35.98}{28.94}{45.69} \\
Last      & \resultci{38.42}{32.39}{46.65} & \resultci{29.07}{21.28}{39.33} & \resultci{43.51}{36.39}{52.76} \\
\midrule
\multicolumn{4}{c}{\emph{CRPS $\downarrow$}} \\
\efm      & \bestresultci{3.239}{2.801}{3.867} & \bestresultci{2.075}{1.767}{2.661} & \bestresultci{3.698}{3.153}{4.444} \\
Mean/mode & \secondresultci{4.342}{3.799}{5.100} & \secondresultci{2.756}{2.385}{3.433} & \secondresultci{4.790}{4.096}{5.710} \\
Last      & \resultci{5.913}{5.175}{6.877} & \resultci{3.800}{3.268}{4.603} & \resultci{6.198}{5.349}{7.265} \\
\midrule
\multicolumn{4}{c}{\emph{Brier $\downarrow$}} \\
\efm      & \bestresultci{0.528}{0.517}{0.539} & \bestresultci{0.545}{0.535}{0.556} & \bestresultci{0.465}{0.455}{0.476} \\
Mean/mode & \secondresultci{0.588}{0.578}{0.599} & \secondresultci{0.591}{0.581}{0.601} & \secondresultci{0.500}{0.490}{0.510} \\
Last      & \resultci{1.130}{1.108}{1.152} & \resultci{1.160}{1.138}{1.182} & \resultci{0.987}{0.965}{1.009} \\
\midrule
\multicolumn{4}{c}{\emph{Sequence OTD $\downarrow$}} \\
\efm      & \secondresultci{129.9}{43.78}{382.1} & \secondresultci{38.22}{28.82}{54.01} & \secondresultci{52.56}{29.96}{133.4} \\
Mean/mode & \bestresultci{123.2}{44.48}{340.1} & \bestresultci{37.11}{28.69}{50.01} & \bestresultci{50.20}{29.51}{123.7} \\
Last      & \resultci{191.8}{64.95}{530.1} & \resultci{49.11}{37.72}{64.41} & \resultci{74.36}{39.32}{204.4} \\
\midrule
\multicolumn{4}{c}{\emph{Count RMSE $\downarrow$}} \\
\efm      & \bestresultci{1.263}{1.062}{1.477} & \bestresultci{1.177}{0.983}{1.384} & \bestresultci{1.403}{1.175}{1.713} \\
Mean/mode & \secondresultci{1.469}{1.258}{1.697} & \secondresultci{1.425}{1.202}{1.738} & \secondresultci{1.482}{1.243}{1.768} \\
Last      & \resultci{2.826}{2.445}{3.208} & \resultci{2.647}{2.196}{3.132} & \resultci{2.899}{2.433}{3.369} \\
\bottomrule
\end{tabular}
\end{table}

\clearpage
\section{Architecture Ablation: THP Trained on EventSS}
\label{app:thp_eventss}

The ablation without EventSS in Table~\ref{tab:main_results} holds the architecture fixed and replaces the prior. Here we hold the EventSS prior fixed and replace \efm's architecture with a Transformer Hawkes Process (THP) style encoder~\citep{zuo2020transformerhawkes}.

\paragraph{Setup.}
The THP-style model follows THP's encoder. A learned type-embedding table gives each event its initial state, a temporal encoding is added before every causal self-attention layer, and the next event is predicted from the last event's state through a per-type output layer. Everything else matches \efm. The model receives \efm's input features (Section~\ref{sec:method}), with the THP temporal encoding applied to $(\tau_i-\tau_1)/\bar\Delta_n$. It is trained with \efm's objective, \eqref{eq:efm_pretraining_loss}, and predicts a type logit and the same median-anchored time quantiles for every type observed in the history. Type labels are randomly reassigned for each history at every forward pass, as \efm's type codes are, so a label carries no meaning across histories. With seven layers of width 96, the model has 928,560 trainable parameters, versus 910,188 for \efm. It is trained from initialization on the same EventSS batches as \efm, with the budget and optimization of Table~\ref{tab:eventfm_training}, and evaluated with the protocol of Table~\ref{tab:main_results}.

\begin{table}[ht]
\centering
\caption{\efm and a THP-style model trained on the same EventSS batches with matched inputs, objective, and budget. $\Delta$ is THP minus \efm, with a paired sequence-bootstrap 95\% interval over identical test sequences. \efm values are those of Table~\ref{tab:main_results}. Synthetic accuracy is averaged unweighted within each group, and synthetic CRPS is normalized by scenario mean inter-arrival time before averaging. Retweet CRPS is in raw time units. Better values are bold.}
\label{tab:thp_eventss}
\small
\setlength{\tabcolsep}{4pt}
\begin{tabular}{@{}l ccl ccl@{}}
\toprule
& \multicolumn{3}{c}{\emph{Type accuracy $\uparrow$}} & \multicolumn{3}{c}{\emph{CRPS $\downarrow$}} \\
\cmidrule(lr){2-4} \cmidrule(lr){5-7}
\textbf{Dataset} & \efm & THP & $\Delta$ [95\% CI] & \efm & THP & $\Delta$ [95\% CI] \\
\midrule
Retweet & \textbf{0.592} & 0.577 & $-$0.015 {\scriptsize [$-$0.017, $-$0.013]} & \textbf{2219.6} & 2274.6 & +55.0 {\scriptsize [+50.7, +59.4]} \\
Taxi & \textbf{0.855} & 0.571 & $-$0.284 {\scriptsize [$-$0.292, $-$0.276]} & \textbf{0.137} & 0.139 & +0.002 {\scriptsize [+0.001, +0.003]} \\
Taobao & \textbf{0.596} & 0.536 & $-$0.061 {\scriptsize [$-$0.067, $-$0.054]} & \textbf{0.042} & \textbf{0.042} & 0.000 {\scriptsize [0.000, 0.000]} \\
StackOv. & \textbf{0.414} & 0.389 & $-$0.025 {\scriptsize [$-$0.029, $-$0.020]} & \textbf{0.556} & \textbf{0.556} & 0.000 {\scriptsize [$-$0.002, +0.002]} \\
Amazon & \textbf{0.319} & 0.303 & $-$0.016 {\scriptsize [$-$0.019, $-$0.013]} & \textbf{0.225} & 0.238 & +0.013 {\scriptsize [+0.013, +0.014]} \\
\midrule
Det. & \textbf{0.801} & 0.355 & $-$0.445 {\scriptsize [$-$0.451, $-$0.440]} & \textbf{0.145} & 0.282 & +0.137 {\scriptsize [+0.134, +0.140]} \\
Stoch. & \textbf{0.515} & 0.408 & $-$0.107 {\scriptsize [$-$0.110, $-$0.103]} & 0.701 & \textbf{0.698} & $-$0.003 {\scriptsize [$-$0.003, $-$0.002]} \\
Mixed & \textbf{0.687} & 0.343 & $-$0.345 {\scriptsize [$-$0.349, $-$0.341]} & \textbf{0.525} & 0.663 & +0.138 {\scriptsize [+0.135, +0.141]} \\
\bottomrule
\end{tabular}
\end{table}

\paragraph{Results.}
With the prior held fixed, the THP-style model has lower type accuracy than \efm on all five real datasets and all three synthetic groups, and every paired interval excludes zero (Table~\ref{tab:thp_eventss}). The gaps are largest on Taxi and the deterministic and mixed scenarios, where the mean/mode and last-event baselines are also weakest relative to \efm (Table~\ref{tab:main_results}). There, accuracy drops from 0.855 to 0.571, from 0.801 to 0.355, and from 0.687 to 0.343. On Retweet, StackOverflow, and Amazon, where the mean/mode baseline is within 0.02 of \efm or better, the gaps are 0.015--0.025. CRPS degrades on the deterministic and mixed groups, from 0.145 to 0.282 and from 0.525 to 0.663, and stays within 6\% of \efm's on the real datasets. The ablation without EventSS has its largest effects on the same three settings (Taxi accuracy 0.182, deterministic 0.286, mixed 0.283), so replacing either the prior or the architecture causes its largest accuracy drops on Taxi and the deterministic and mixed scenarios.

\section{Calibration of the Time Distribution}
\label{app:calibration}

A low quantile loss does not establish that \efm's predictive time distributions are calibrated. We therefore measure calibration directly, with probability integral transform (PIT) histograms and quantile coverage, and state how the CRPS of Table~\ref{tab:main_results} is computed from \efm's nine predicted quantiles.

\paragraph{Setup.}
We evaluate the frozen \efm of Table~\ref{tab:main_results} at its forecast origins (Appendix~\ref{subsec:eval_procedure}) on the five real datasets and, as an in-distribution reference, on a fresh held-out set of 1000 EventSS sequences drawn from the training prior with an unused seed (Appendix~\ref{app:ses_details}), which gives 124{,}632 targets.

\paragraph{Predictive distribution.}
For each candidate type $k$, \efm predicts quantiles $q_{k,\alpha}$, $\alpha\in\mathcal A=\{0.1,\ldots,0.9\}$, of the normalized delay. The candidate CDF $\hat F_k$ is linear between the knots $(0,0)$, $(q_{k,\alpha},\alpha)$ and $(u_k,1)$, and equals 1 beyond the upper endpoint
\begin{equation}
  u_k = q_{k,0.9} + \big(q_{k,0.9}-q_{k,0.8}\big),
  \label{eq:upper_endpoint}
\end{equation}
which keeps the slope of the last interior segment. The marginal CDF is $\hat F=\sum_k p_k\hat F_k$ (\eqref{eq:time_marginal_cdf}), with quantiles $\hat Q_\alpha$ obtained by inverting it. All metrics below use this $\hat F$.

\paragraph{Metrics.}
For a target with true normalized delay $z^\star$, $\mathrm{PIT}=\hat F(z^\star)$, which is uniform on $[0,1]$ if $\hat F$ is the true conditional distribution. Over the $N$ targets of a dataset: coverage $\widehat{\mathrm{cov}}(\alpha)=\frac1N\sum_i\mathbf 1\{z^\star_i\le\hat Q_{\alpha,i}\}$; 80\% PI coverage, the share with $\hat Q_{0.1}\le z^\star\le\hat Q_{0.9}$; mean $|$cov.\ err.$|=\frac19\sum_\alpha|\widehat{\mathrm{cov}}(\alpha)-\alpha|$; PIT KS, $\sup_u|\frac1N\sum_i\mathbf 1\{\mathrm{PIT}_i\le u\}-u|$; and the share of targets beyond every endpoint $u_k$, where PIT $=1$. Intervals are sequence-bootstrap 95\% intervals (10{,}000 resamples).

\paragraph{Scoring the nine quantiles.}
Table~\ref{tab:main_results} computes the CRPS of \eqref{eq:time_crps} through its quantile representation, approximated on the nine levels:
\begin{equation}
  \mathrm{CRPS}_9(\hat F,y)=\frac{2}{9}\sum_{\alpha\in\mathcal A}\rho_\alpha\big(y-\hat Q_\alpha\big),
  \qquad \rho_\alpha(e)=e\,(\alpha-\mathbf 1\{e<0\}).
  \label{eq:crps_nine_level}
\end{equation}
All methods are scored this way on their own nine quantiles (FIM-PP: empirical quantiles of 100 samples; point forecasts: point masses, for which $\mathrm{CRPS}_9$ equals the absolute error and the exact CRPS). $\mathrm{CRPS}_9$ ignores the shape of $\hat F$ between and beyond the quantiles, so for \efm we also report the exact integral of \eqref{eq:time_crps}, computed in closed form because $\hat F$ is piecewise linear.

\providecommand{\appendixresultci}[3]{\begin{tabular}[t]{@{}c@{}}#1\\[-2pt]{\scriptsize [#2,#3]}\end{tabular}}
\providecommand{\stackhead}[2]{\begin{tabular}[b]{@{}c@{}}#1\\#2\end{tabular}}
\begin{table}[ht]
\centering
\caption{Calibration of \efm's next-event time distribution, zero-shot, at the forecast origins of Table~\ref{tab:main_results}, on the five real datasets and a fresh held-out EventSS set. Nominal values: 80\% PI coverage $0.80$; mean $|$cov.\ err.$|$, PIT KS and beyond-$u$ share $0$. CRPS (9-level) is the estimator of Table~\ref{tab:main_results} (values reproduced from it for the real datasets); CRPS (exact) integrates \eqref{eq:time_crps} over the full decoded CDF. CRPS is in raw time units. Brackets: sequence-bootstrap 95\% intervals. The scoring procedure is described in Appendix~\ref{app:calibration}.}
\label{tab:calibration}
\small
\setlength{\tabcolsep}{4pt}
\begin{tabular}{@{}lrccccrr@{}}
\toprule
& & \multicolumn{4}{c}{\emph{Calibration}} & \multicolumn{2}{c}{\emph{CRPS $\downarrow$}} \\
\cmidrule(lr){3-6} \cmidrule(lr){7-8}
\textbf{Dataset} & Targets & \stackhead{80\% PI}{coverage} & \stackhead{Mean $|$cov.}{err.$|$ $\downarrow$} & \stackhead{PIT KS}{$\downarrow$} & \stackhead{Beyond}{$u$ $\downarrow$} & 9-level & exact \\[2pt]
\midrule
Retweet & 214{,}465 & \appendixresultci{0.652}{0.648}{0.656} & \appendixresultci{0.066}{0.065}{0.068} & \appendixresultci{0.140}{0.138}{0.142} & \appendixresultci{0.136}{0.135}{0.138} & 2219.6 & 2157.6 \\[3pt]
Taxi & 14{,}020 & \appendixresultci{0.795}{0.789}{0.800} & \appendixresultci{0.020}{0.015}{0.026} & \appendixresultci{0.037}{0.035}{0.042} & \appendixresultci{0.031}{0.028}{0.033} & 0.137 & 0.128 \\[3pt]
Taobao & 27{,}455 & \appendixresultci{0.738}{0.731}{0.745} & \appendixresultci{0.087}{0.083}{0.092} & \appendixresultci{0.147}{0.141}{0.155} & \appendixresultci{0.053}{0.050}{0.056} & 0.042 & 0.040 \\[3pt]
StackOv. & 25{,}716 & \appendixresultci{0.784}{0.779}{0.790} & \appendixresultci{0.043}{0.038}{0.048} & \appendixresultci{0.050}{0.045}{0.057} & \appendixresultci{0.014}{0.012}{0.015} & 0.556 & 0.512 \\[3pt]
Amazon & 80{,}346 & \appendixresultci{0.699}{0.692}{0.705} & \appendixresultci{0.052}{0.049}{0.055} & \appendixresultci{0.144}{0.138}{0.150} & \appendixresultci{0.009}{0.008}{0.010} & 0.225 & 0.206 \\
\midrule
EventSS (held-out) & 124{,}632 & \appendixresultci{0.802}{0.799}{0.805} & \appendixresultci{0.003}{0.001}{0.005} & \appendixresultci{0.030}{0.029}{0.031} & \appendixresultci{0.029}{0.028}{0.031} & 4.297 & 3.961 \\[3pt]
\bottomrule
\end{tabular}
\end{table}

\begin{figure}[ht]
\centering
\begin{minipage}[b]{0.62\linewidth}
  \centering
  \includegraphics[width=\linewidth]{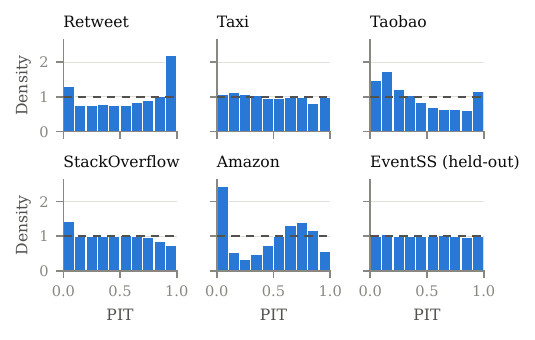}\\[-2pt]
  {\small (a) PIT histograms}
\end{minipage}\hfill
\begin{minipage}[b]{0.35\linewidth}
  \centering
  \includegraphics[width=\linewidth]{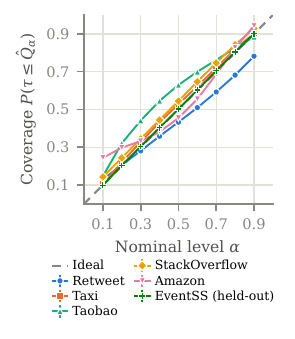}\\[-2pt]
  {\small (b) Quantile coverage}
\end{minipage}
\caption{Calibration of \efm's marginal time distribution. (a) PIT histograms (density); calibrated forecasts are flat at 1 (dashed). (b) Coverage $\widehat{\mathrm{cov}}(\alpha)$ against $\alpha$; calibrated forecasts lie on the diagonal. Bootstrap intervals are narrower than the markers.}
\label{fig:calibration}
\end{figure}

\paragraph{Results.}
On held-out EventSS, \efm is calibrated. Coverage matches the nominal level at all nine quantiles and the PIT histogram is flat (Table~\ref{tab:calibration}, Figure~\ref{fig:calibration}). On real data, calibration varies by dataset. Taxi and StackOverflow are close to calibrated. On Retweet, the upper tail is wider than predicted ($21.8\%$ of true times exceed $\hat Q_{0.9}$) and $4.2\%$ of targets are simultaneous events (PIT $=0$), giving a U-shaped histogram. On Taobao, predicted delays tend to be too long ($63\%$ of true times fall below the predicted median). On Amazon, $24\%$ of true times fall below $\hat Q_{0.1}$ while mid-range quantiles are under-covered. \efm has the lowest CRPS on Retweet and Amazon in Table~\ref{tab:main_results}, so a low CRPS does not by itself imply good calibration.

\paragraph{Multimodal delays.}
On Amazon, calibration is affected by bimodal next-event delays (Appendix~\ref{exp:failure_modes}). $31\%$ of targets fall in a short-delay mode (median $0.03$ mean inter-event times) and $68\%$ in a main mode around one mean inter-event time, within every event type. \efm predicts a single mode. Its $0.1$-quantile exceeds the true delay for $79\%$ of short-mode targets, which gives the PIT spike at 0. Main-mode delays lie above the predicted median, which gives the hump at $0.6$--$0.8$. Taxi, whose delays are unimodal, is close to calibrated. Nine quantiles per type with linear interpolation can represent two separated modes only coarsely, and a single median point forecast cannot be close to both.

\paragraph{Tails and scoring.}
The endpoint rule of \eqref{eq:upper_endpoint} ends each candidate's distribution at $u_k$, so a delay beyond every $u_k$ receives probability zero. Such delays are $0.9$--$13.6\%$ of targets on real data and $2.9\%$ on held-out EventSS: the extrapolated tail is often shorter than the observed one. To test the sensitivity to this choice, we replace $u_k$ by $q_{k,0.9}+c\,(q_{k,0.9}-q_{k,0.8})$, where $c=1$ is the rule of \eqref{eq:upper_endpoint}. For $c\in\{0.5,2,4\}$, $\mathrm{CRPS}_9$ changes by at most $0.7\%$, the exact CRPS by at most $1.6\%$ and the 80\% PI coverage by at most $0.011$ on every dataset. Longer tails mainly reduce the share of delays beyond the endpoint (Retweet: $16.1\%$ at $c=0.5$ to $6.4\%$ at $c=4$) and the PIT KS distance (held-out EventSS: $0.041$ to $0.014$). Separately, the exact CRPS is $3$--$8\%$ lower than $\mathrm{CRPS}_9$ on every dataset.

\section{EventFM failure modes} \label{exp:failure_modes}
While we designed the EventSS prior to handle as broad a list of generating mechanisms as possible, there still exist dynamics and patterns in real datasets that are challenging for our model. To identify some of these%
, we used the following method:
\begin{enumerate}
    \item We inspected the 10 worst performing examples in each of the 5 real datasets we benchmark over, and identified potential causes for these failures (either associated with one of the 32 features we used for UMAP or a different metric).
    \item To validate the causes against selection bias, we also examined simple synthetic examples which ablated over the candidate cause (i.e., a synthetic control against a synthetic treatment) to ensure that the proposed cause is not spurious, i.e., that the identified cause associated with the anecdote actually causes regression. If the model degrades in the same direction on the synthetic treatment over the synthetic control as the real anecdote compared to the median real example from the same dataset, this is taken as evidence that the anecdote degrades due to the proposed cause.
    \item Synthetic control examples were generated per anecdote from a simple Markov world with a log-normal waiting time scaled to the real data example's mean inter-event gap, while the synthetic treatment is generated by modifying a single aspect of the generating distribution affecting the proposed failure mode, and selecting treatment examples that are as extreme on a chosen metric tracking the failure mode as the real data anecdote we wish to investigate. Anecdotes are counted as valid if the type and direction of error in the real data example is reproduced in the synthetic experiment. A cause is identified as valid if the above test passes for a majority of anecdotes assigned to the cause.
    \item Among the valid causes, we identified three common failure modes, associated with 20 of the 50 chosen examples: (i) heavy tailed waiting times, (ii) multi-modal waiting times, and (iii) unseen next event type. The synthetic treatment samples were derived by multiplying a log-uniform scaler to waiting times for (i), randomly multiplying a fixed scalar to the log gap distribution for (ii), and creating a uniform transition matrix with single rare event for (iii). We also investigated the non-LLM zero shot methods (EVIL and FIM-PP) to see (i). if they suffered from similar issues for these examples using the synthetic test, (ii) how they compared to EventFM in raw metrics on the real anecdotes,  and (iii) prior coverage of these anecdotes and their associated synthetic treatment examples (for the FIM-PP and EventFM priors). 
\end{enumerate}
\subsection{Identified failure modes}
\begin{enumerate}[label=(\roman*).]
    \item \textbf{Heavy tailed waiting times (5)}: Retweet has a much heavier tailed waiting time distribution than other examples in the benchmark set. While our prior does have similar examples by construction, we still see regression in the 5 identified outliers from Retweet. This leads to a time bias of +1.09 units and a 1.54x QL increase. In this case, only FIM-PP regresses in the synthetic experiment, and matches EventFM on these examples, while EVIL shows no regression and has an 8\% better QL than EventFM.
    \item \textbf{Multi-modal waiting time distribution (5)}: The Amazon reviews dataset has a bimodal waiting time distribution, with the second higher mode having less probability mass. Such strongly bimodal gaps are rare in EventSS. The bimodality coefficient of the anecdotes' log gaps is 0.90--0.93, above the 99th percentile of EventSS sequences (0.89), where values above 0.555 indicate two modes. While this leads to only a 1.06x QL, we do see a time bias of -0.52 units on 5 identified anecdotes. Only EVIL regresses in the associated synthetic experiments, but both EVIL and FIM-PP show much worse QL than EventFM (1.30x and 1.49x respectively) on the 5 real data examples.
    \item \textbf{Unseen next type (10)}: EventFM by construction predicts event types that it has seen in context. As a result, rare types in datasets can occasionally disappear from the model context. This is identified as a cause in 10 anecdotes across Amazon, StackOverflow and Taobao, leading to a 1.34x type misclassification rate compared to the median example. This is difficult to solve under the current zero-shot setup, where the model only operates on time and type context, and is constructed to be invariant to type relabeling. FIM-PP and EVIL also regress in the associated synthetic experiments, and perform 4-8\% worse than EventFM on real anecdotes in misclassification rate.
\end{enumerate}
The first two causes are not outlier behavior. Bimodal waiting time distributions are common in Amazon, as are heavy-tailed ones in Retweet. Unseen next types are relatively rare in real datasets, especially those suitable for zero-shot prediction, since we assume enough history exists per event-sequence to account for the lack of training examples as a constraint. 

The unseen next type problem is an event prediction analogue of the cold-start problem in time series, where a time series lacks sufficient history (either due to sparsity or the starting point being recent) to be a strong self-predictor, and we must rely on extraneous covariates to suggest future trends and jumps in forecast magnitude. Analogously, to suggest that an unseen event type may appear in future, zero-shot forecasting must rely on an event encoding with rich metadata, which can identify the event type and suggest new types not seen in context without dataset-specific prior bias for likely types. One application domain which includes rich enough event metadata to identify a missing type includes script event prediction in video data, where events are associated with the snapshot frame at their timestamp \citep{su2025eventformer}, identifying the event type without it having appeared in the past. Any domain with sufficient textual metadata is also accessible with the current state of text embeddings. To the best of our knowledge, no existing zero-shot event prediction model attempts the inclusion of metadata signals, and an interesting future problem is to incorporate textual embeddings and other zero-shot feature inclusion techniques learned from time series foundation model research \citep{potapczynski2026apollopfn} towards this direction. Appendix~\ref{app:unseen_event_types} quantifies unseen-target frequency and timing errors, and follows recurring types after their first appearance to assess how predictions change as they enter the history.

The other failure modes are potentially solvable through increasing their coverage in the training data prior. However, the regression of EVIL and FIM-PP in certain cases, as well as our ablations on EventSS hyperparameters (Appendix~\ref{subsubsec:ses_ablations}) while holding the current model capacity constant, indicate that changing training prior hyperparameters to increase data diversity or to put more weight on outlier regions of the coverage set (to emphasize heavy tails, for example) can result in trade-offs against more typical examples and lower overall accuracy. We leave further investigation on this front, including scaling laws which investigate varying model capacity together with training data diversity, for future research.

\subsection{Anecdote coverage and visualization}
\begin{figure}
\centering
\includegraphics[width=\textwidth,alt={All kept causes: UMAP over (a) the EventSS prior and (b) the FIM-PP prior}]{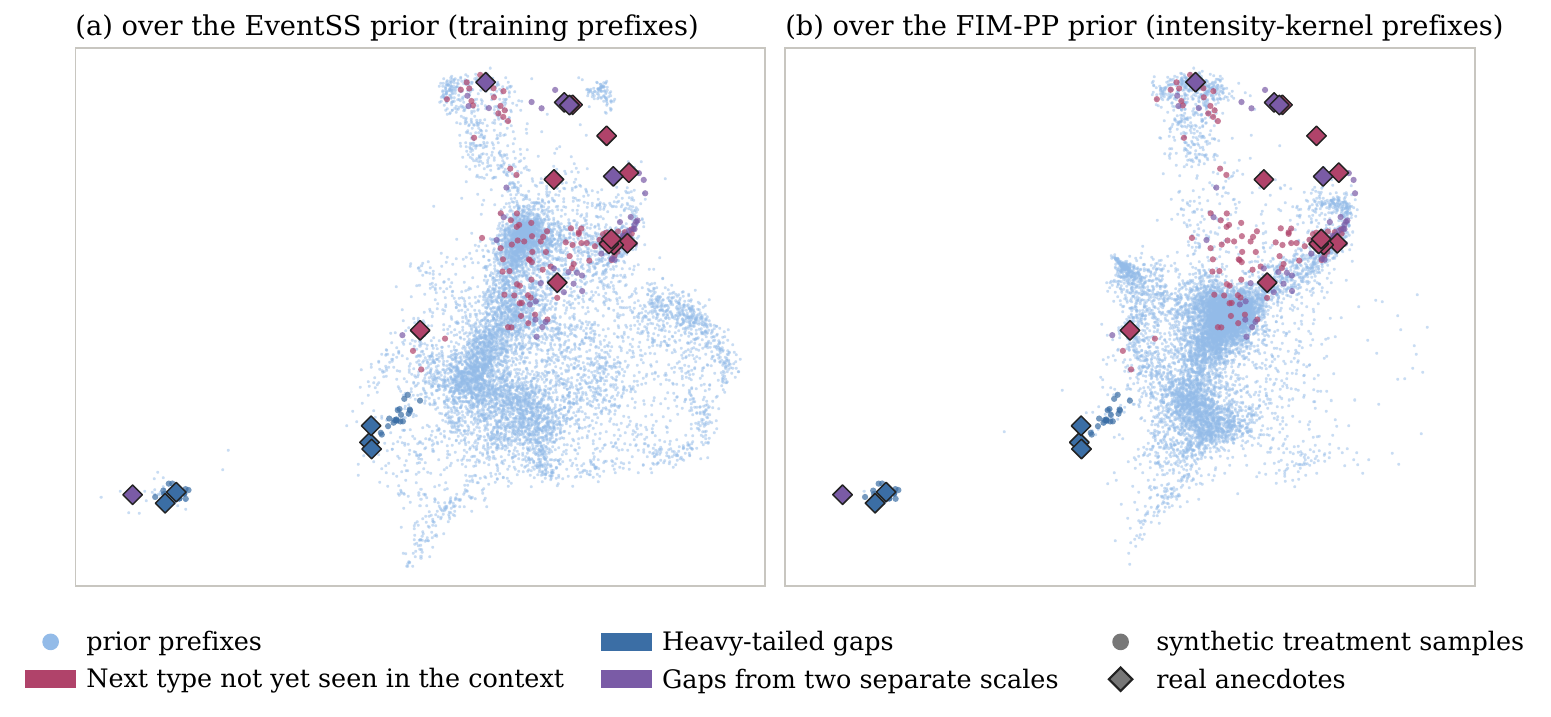}
\caption{Failure modes: UMAP over (a) the EventSS prior and (b) the
FIM-PP prior}
\label{fig:failure_mode_umap}
\end{figure}

\begin{figure}[!h]
\centering
\includegraphics[width=\textwidth,alt={Time-loss causes: real anecdote, synthetic control and synthetic treatment for each cause and dataset}]{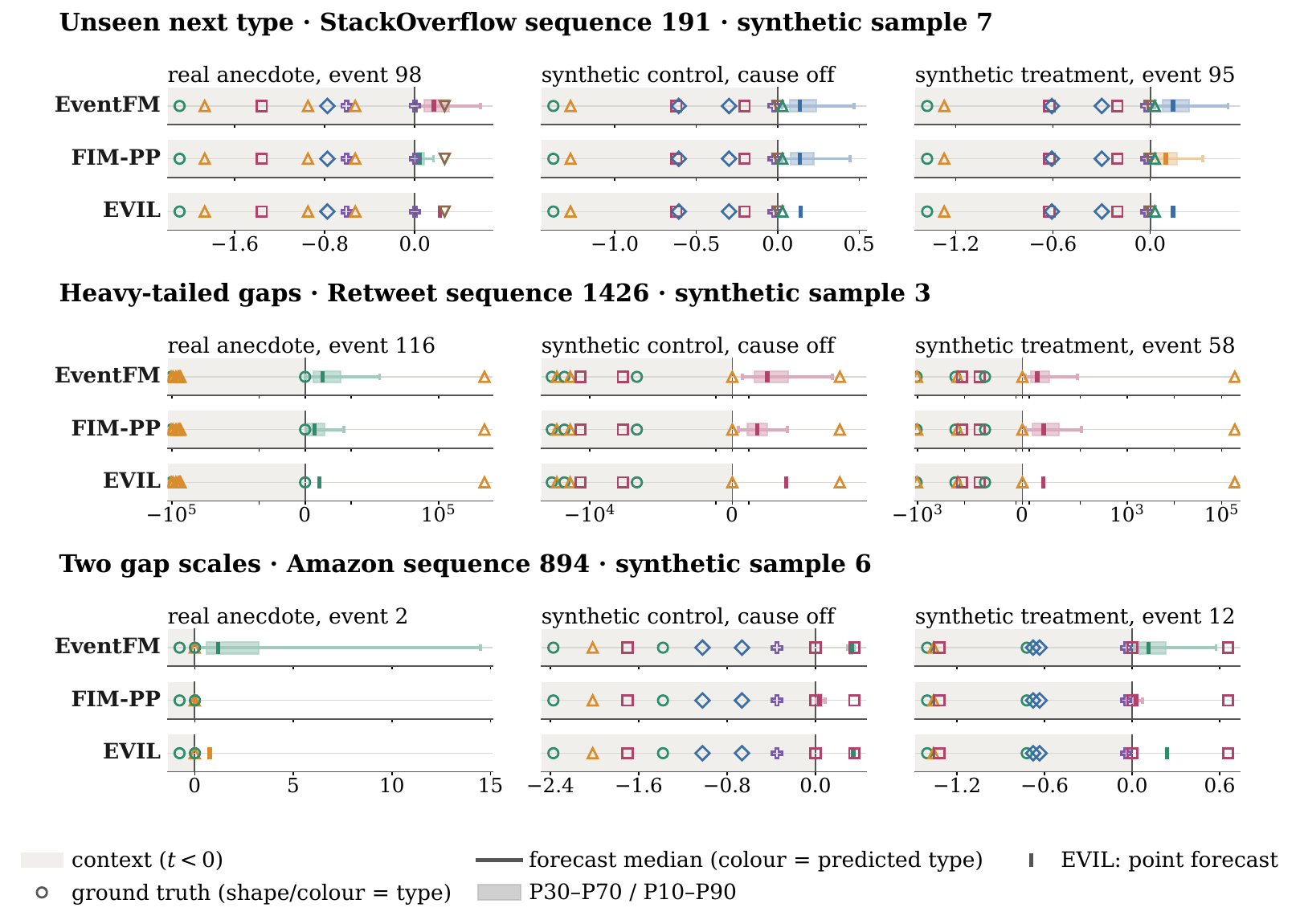}
\caption{Time-loss causes: real anecdote, synthetic control and
synthetic treatment for each cause and dataset; x axis is time scaled to unit mean inter-event gap. The plot for heavy tailed gaps is in symlog scale (log over 3x median gap, linear below).}
\label{fig:failure_anecdotes}
\end{figure}

In this section, we investigate the coverage of prior distribution of the above anecdotes and associated synthetic examples, and look at how the generated next event prediction looks like for real, synthetic control, and synthetic treatment examples for selected cases. The anecdotes are labeled according to their occurrence order in the parent dataset (and for synthetic examples, numeric order in the respective sample when they are labeled). The coverage of cause-specific real and synthetic examples is presented in Figure~\ref{fig:failure_mode_umap}, and generated prediction examples in Figure~\ref{fig:failure_anecdotes}.

While we broadly expect that better prior coverage of a real data anecdote and synthetic samples associated with it leads to better accuracy, we find cases both for and against this heuristic.
\begin{enumerate}
    \item Heavy-tailed gaps (Retweet 1426). As expected, neither prior covers the anecdote or its synthetic samples, and both models fail on both. However, coverage does not explain why FIM-PP fails much worse than EventFM.
    \item Unseen next type (StackOverflow 191). This is the clearest discrepancy. The anecdote sits in dense parts of the EventSS prior, yet EventFM's type accuracy is poor. FIM-PP covers it less well but has lower type loss. None of the 32 summary features used for UMAP tracks this issue, which depends on the context of each forecast and not on the sequence as a whole, so coverage misses this cause.
    \item Two gap scales (Amazon 894). This case has low coverage without a large failure. The example lies outside both priors, yet EventFM does about as well on it as on the rest of Amazon. The bimodal delay distribution is present throughout the Amazon dataset, not just in the anecdotes, so the identified cause, while valid, does not distinguish this anecdote from the rest of the Amazon dataset.
\end{enumerate}
The findings support the intuition that better coverage leads to better accuracy. However, they also indicate that our ad-hoc 32 feature set, while designed to be comprehensive, leaves room for improvement to better identify patterns in event sequences. Possible future approaches towards this end include contrastive learning over events using a neural autoencoder for event time, type, and tabular metadata, and context feature reconstruction \citep{raza2026cloudsplat,khosla2020supervised}.

\section{Forecasting Performance versus Distance to EventSS}
\label{app:distance_to_prior}

EventSS cannot cover every real-world process (Appendix~\ref{app:generator_coverage}). We therefore test whether \efm's real-data performance depends on how far a test sequence lies from EventSS in the coverage feature space of Appendix~\ref{app:generator_coverage}, and whether any degradation is specific to \efm.

\paragraph{Setup.}
For each of the 5,152 EasyTPP test sequences, we draw five prefixes as in Appendix~\ref{app:prefix} and compute each prefix's Euclidean distance to its nearest neighbour among EventSS samples, using the 32 features and the real-data standardization of Appendix~\ref{app:features}. We then average the five distances, so that the sequence is the unit of analysis. To reduce nearest-neighbour noise, the EventSS pool has 10,000 sequences from the training prior (9,926 after the exclusions of Appendix~\ref{app:prefix}) rather than the 2,000 of Appendix~\ref{app:generator_coverage}. Within each dataset, sequences are split into distance quintiles, because distance scales differ between datasets. The next-event scores of Table~\ref{tab:main_results} are pooled over all forecast origins of the sequences in each quintile, and no model is re-run. A drop in \efm's performance with distance could reflect prior misspecification or simply harder sequences. To separate the two, we compare \efm with the strongest zero-shot baseline of Table~\ref{tab:main_results} for each dataset and metric, selected on the full test set. None of these baselines uses EventSS. Intervals are 95\% sequence-bootstrap percentiles (2,000 resamples).

\begin{figure}[ht]
\centering
\includegraphics[width=\linewidth]{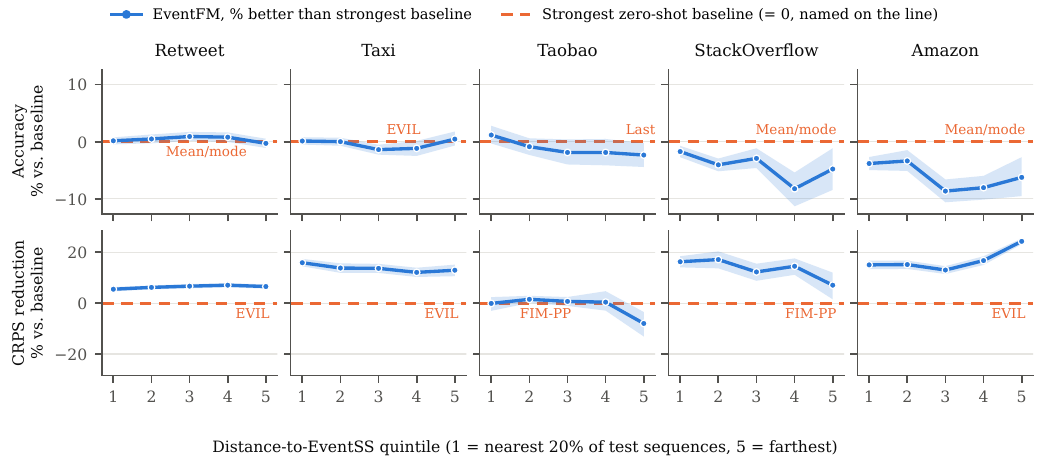}
\caption{\efm relative to the strongest zero-shot baseline of Table~\ref{tab:main_results} (dashed line at 0, named on the line), by within-dataset quintile of distance to the nearest EventSS sample (1 = nearest 20\% of test sequences). Positive values favour \efm. Top: $100\,(\mathrm{acc}_{\text{\efm}}/\mathrm{acc}_{\mathrm{base}}-1)$. Bottom: $100\,(1-\mathrm{CRPS}_{\text{\efm}}/\mathrm{CRPS}_{\mathrm{base}})$. Bands are 95\% sequence-bootstrap intervals. Because the accuracy difference is relative to the baseline's accuracy, which roughly halves from quintile 1 to 5 on StackOverflow and Amazon, a nearly constant gap in points (Table~\ref{tab:near_far}) appears there as a growing percentage deficit.}
\label{fig:perf_vs_distance}
\end{figure}

\begin{table}[ht]
\centering
\caption{Farthest versus nearest distance quintile. Accuracy: \efm and the strongest accuracy baseline (in parentheses); $\Delta$ margin is the far-minus-near change in \efm's accuracy minus the baseline's. CRPS ratio: \efm's CRPS divided by that of the strongest CRPS baseline (below 1 favours \efm); $\Delta$ is far minus near. Brackets are 95\% sequence-bootstrap intervals.}
\label{tab:near_far}
\resizebox{\linewidth}{!}{%
\begin{tabular}{@{}l ccc l cc@{}}
\toprule
& \multicolumn{3}{c}{Accuracy $\uparrow$, near $\to$ far} & \multicolumn{3}{c}{CRPS ratio EventFM\,/\,baseline $\downarrow$} \\
\cmidrule(lr){2-4}\cmidrule(l){5-7}
Dataset & EventFM & Strongest baseline & $\Delta$ margin [95\% CI] & Baseline & near $\to$ far & $\Delta$ [95\% CI] \\
\midrule
Retweet & 0.625 $\to$ 0.570 & 0.624 $\to$ 0.572 (Mean/mode) & $-$0.003 [$-$0.008, $+$0.003] & EVIL & 0.945 $\to$ 0.935 & $-$0.011 [$-$0.023, $+$0.001] \\
Taxi & 0.915 $\to$ 0.804 & 0.914 $\to$ 0.800 (EVIL) & $+$0.003 [$-$0.008, $+$0.015] & EVIL & 0.841 $\to$ 0.871 & $+$0.030 [$+$0.004, $+$0.057] \\
Taobao & 0.748 $\to$ 0.519 & 0.739 $\to$ 0.531 (Last) & $-$0.021 [$-$0.037, $-$0.005] & FIM-PP & 1.001 $\to$ 1.080 & $+$0.079 [$+$0.024, $+$0.133] \\
StackOv. & 0.501 $\to$ 0.311 & 0.510 $\to$ 0.327 (Mean/mode) & $-$0.007 [$-$0.020, $+$0.006] & FIM-PP & 0.837 $\to$ 0.930 & $+$0.092 [$+$0.039, $+$0.150] \\
Amazon & 0.429 $\to$ 0.217 & 0.446 $\to$ 0.231 (Mean/mode) & $+$0.003 [$-$0.007, $+$0.013] & EVIL & 0.850 $\to$ 0.757 & $-$0.093 [$-$0.113, $-$0.072] \\
\bottomrule
\end{tabular}%
}
\end{table}

\paragraph{Results.}
\efm's accuracy falls and its CRPS rises with distance on every dataset. From the nearest to the farthest quintile, its accuracy drops by 5.5--23 points (Table~\ref{tab:near_far}). The strongest baseline loses nearly the same accuracy. Between the nearest and farthest quintile, \efm's accuracy gap to it changes by less than one point on four datasets and by $-2.1$ points on Taobao. These are point estimates, and all intervals lie within about $\pm 2$ points. On StackOverflow and Amazon, Figure~\ref{fig:perf_vs_distance} shows \efm's relative deficit growing from about $-2\%$ to $-5\%$ and from $-4\%$ to $-6\%$. This growth comes from the baseline's falling accuracy, and the gap in points does not widen. For CRPS, \efm's ratio to the strongest baseline rises by 0.03--0.09 on Taxi, Taobao and StackOverflow. On Taobao, it moves from parity with FIM-PP (1.00) to 1.08, so Taobao is the one dataset where \efm loses ground in both metrics. On Amazon, the ratio falls by 0.09, but this partly reflects a jump in EVIL's CRPS on the farthest quintile. Against the best baseline within each quintile, the ratio moves only from 0.85 to 0.81. On the farthest quintile, \efm still has the lowest CRPS of all six zero-shot models on every dataset except Taobao, with ratio intervals below 1.

\paragraph{What makes sequences far from EventSS.}
On Retweet, Taobao and Amazon, the farthest sequences mostly have heavier-tailed gaps than EventSS generates. Their median ratio of 90th- to 50th-percentile gap lies above the 95th percentile of EventSS samples. On Amazon, this single feature dominates the distance. On Taxi and StackOverflow, the farthest sequences differ from the nearest mainly in type--timing coupling and the number of active types, within the range EventSS covers. Distance is correlated with sequence length on StackOverflow and Amazon (Spearman $-0.44$ and $-0.38$). A per-sequence weighted regression on distance percentile and log length, with robust standard errors, gives the same conclusions for every dataset and metric.

\paragraph{Limitations.}
Feature-space distance is only a proxy for misspecification, and the analysis is correlational. The strongest CRPS baselines (EVIL, FIM-PP) are themselves trained on synthetic priors, so for timing this analysis cannot separate distance from EventSS from distance from synthetic priors in general.

\section{Few-Shot Evaluation of FIM-PP and EVIL}
\label{app:fewshot_baselines}

FIM-PP and EVIL were designed for few-shot inference, in which separate target-domain sequences provide context, but Table~\ref{tab:main_results} evaluates them zero-shot, with the observed history as their only context (Appendix~\ref{subsec:baselines}). Here we evaluate both in their native few-shot setting to quantify how much this adaptation changes their performance. Few-shot rows receive target-domain information that \efm does not use, so they are not a like-for-like comparison with \efm.

\paragraph{Setup.}
Both models are frozen and are those of Table~\ref{tab:main_results}: the released FIM-PP checkpoint and the EVIL variant created from synthetic data. Nothing is retrained or tuned. Each forecast uses the observed prefix of the query sequence as the inference path and $k\in\{1,5,20,100\}$ sequences from the dataset's training split as context (FIM-PP: context paths; EVIL: the sequences its program pools statistics over). For every evaluation batch of eight forecasts, a fresh random ordering of the training split is drawn from a seeded stream, and its first $k$ sequences are used, so context sets are nested across $k$. We repeat this with three sampling seeds and report seed means. Test sequences, forecast origins, batches, quantiles and metrics are those of Table~\ref{tab:main_results}. The zero-shot rows ($k=0$) and the \efm row are the results of Table~\ref{tab:main_results}, and all changes are measured against the zero-shot results, paired over identical test sequences.

\begin{table}[ht]
\centering
\caption{Next-event type accuracy and CRPS of FIM-PP and EVIL with $k$ training sequences of the target dataset as context ($k=0$: the zero-shot results of Table~\ref{tab:main_results}). Few-shot values are means over three context-sampling seeds. \efm uses only the query history; its values are those of Table~\ref{tab:main_results}. Bold: best value over $k$ within each baseline. Retweet CRPS is in raw time units.}
\label{tab:fewshot_baselines}
\small
\begin{tabular}{@{}l c ccccc@{}}
\toprule
Model & $k$ & Retweet & Taxi & Taobao & StackOv. & Amazon \\
\midrule
\multicolumn{7}{c}{\emph{Type accuracy} $\uparrow$} \\
\midrule
FIM-PP & 0 & \textbf{0.521} & 0.280 & 0.373 & 0.330 & \textbf{0.255} \\
 & 1 & 0.484 & 0.435 & 0.274 & 0.286 & 0.167 \\
 & 5 & 0.487 & \textbf{0.462} & 0.428 & 0.416 & 0.169 \\
 & 20 & 0.488 & 0.449 & 0.498 & 0.434 & 0.171 \\
 & 100 & 0.488 & 0.443 & \textbf{0.517} & \textbf{0.440} & 0.178 \\
\midrule
EVIL & 0 & \textbf{0.571} & 0.858 & 0.564 & 0.376 & 0.292 \\
 & 1 & 0.491 & 0.867 & 0.355 & 0.325 & 0.195 \\
 & 5 & 0.534 & 0.898 & 0.471 & 0.390 & 0.240 \\
 & 20 & 0.551 & 0.906 & 0.545 & 0.414 & 0.273 \\
 & 100 & 0.555 & \textbf{0.911} & \textbf{0.590} & \textbf{0.431} & \textbf{0.300} \\
\midrule
\efm & 0 & 0.592 & 0.855 & 0.596 & 0.414 & 0.319 \\
\midrule
\multicolumn{7}{c}{\emph{CRPS} $\downarrow$} \\
\midrule
FIM-PP & 0 & \textbf{2.45k} & 0.166 & 0.042 & 0.642 & 0.440 \\
 & 1 & 5.41k & 0.143 & 0.042 & 0.560 & 0.424 \\
 & 5 & 9.40k & 0.138 & \textbf{0.040} & 0.550 & \textbf{0.421} \\
 & 20 & 13.01k & 0.133 & \textbf{0.040} & 0.547 & 0.423 \\
 & 100 & 16.57k & \textbf{0.129} & \textbf{0.040} & \textbf{0.545} & 0.424 \\
\midrule
EVIL & 0 & \textbf{2.37k} & 0.158 & 0.049 & 0.714 & 0.270 \\
 & 1 & 2.41k & 0.154 & 0.048 & 0.705 & 0.284 \\
 & 5 & 2.38k & 0.153 & 0.048 & 0.684 & 0.276 \\
 & 20 & \textbf{2.37k} & \textbf{0.151} & 0.046 & 0.674 & 0.268 \\
 & 100 & \textbf{2.37k} & \textbf{0.151} & \textbf{0.045} & \textbf{0.668} & \textbf{0.262} \\
\midrule
\efm & 0 & 2.22k & 0.137 & 0.042 & 0.556 & 0.225 \\
\bottomrule
\end{tabular}
\end{table}

\paragraph{Results.}
The zero-shot adaptation costs the baselines little on some datasets and much on others (Table~\ref{tab:fewshot_baselines}). EVIL changes little. At $k=100$, its accuracy rises by 0.025 on average, most on Taxi ($+0.052$) and StackOverflow ($+0.055$), and its CRPS falls by 4\%. With up to 20 context sequences it is below its zero-shot accuracy on Retweet, Taobao and Amazon (and on Retweet still at $k=100$), because its program estimates type-transition statistics from the context sequences rather than from the query's own history. FIM-PP benefits more. At $k=100$, its accuracy rises by 0.11--0.16 on Taxi, Taobao and StackOverflow, and its CRPS falls by 22\% on Taxi and 15\% on StackOverflow. It loses 0.03--0.09 accuracy on Retweet and Amazon at every $k$. On Retweet, its CRPS grows with $k$, from 2.45k to 16.6k, because the released model rescales time by the largest event time or gap in its context set, and adding Retweet training sequences with heavy-tailed gaps inflates that constant and its predicted delays. Every change at $k=100$ has a paired 95\% interval that excludes zero, although EVIL's Retweet CRPS changes by only $+0.1\%$. Context-sampling seeds move accuracy by at most 0.010 and CRPS by at most 0.7\% (standard deviation).

Even with 100 target-domain sequences, the best few-shot baseline exceeds zero-shot \efm on two of five real datasets in accuracy (Taxi and StackOverflow) and on three in CRPS (Taxi, Taobao and StackOverflow). \efm remains ahead on Retweet and Amazon in both metrics. Paired over identical test sequences, its lead over the best few-shot baseline there is 3.6 and 1.9 accuracy points and 7\% and 17\% in CRPS, with sequence-bootstrap 95\% intervals that exclude zero.

\section{Next Event Types Absent from the History}
\label{app:unseen_event_types}

This appendix evaluates \efm on forecasts whose next event belongs to a type that does not occur in the observed history. \efm forecasts zero-shot, conditioning only on the history of the target sequence, which is assumed to summarize the process well enough to forecast what happens next. Type identities are local to each sequence, so a history carries no information about a type that has not yet occurred. Anticipating such a type is a different problem, type cold start, which requires information from outside the sequence, such as type metadata or a vocabulary shared across sequences. \efm builds one candidate query per observed type, so it gives a type that has not yet occurred zero probability, and it still forecasts the time of the next event from the observed types. We ask how often such forecasts occur and how accurate their timing is (Section~\ref{app:unseen_next}), and how quickly \efm incorporates a new type once it has been observed (Section~\ref{app:exp9_delayed_type}).

\paragraph{Data and protocol.}
We use the five real test sets and 2,000 held-out sequences of 128 events, drawn from the EventSS training prior with an unused seed. Every forecast origin is scored with the protocol of Table~\ref{tab:main_results}. CRPS is in the units of Table~\ref{tab:main_results}, and EventSS CRPS is divided by each sequence's mean inter-event time.

\subsection{Forecasts Whose Next Type Is Absent}
\label{app:unseen_next}

Table~\ref{tab:unseen_next} splits the forecasts with at least 32 observed events by whether the true next type occurs in the history. Once 32 events have been observed, the next type is absent for 5.0--5.9\% of forecasts on Taxi, Taobao, StackOverflow and Amazon, for 0.3\% on Retweet and for 0.7\% on EventSS. For these forecasts, \efm's type accuracy is zero, but its timing forecast remains informative. The table compares \efm's CRPS with that of mean/mode on the same forecasts. Mean/mode's timing forecast does not use event types, so the comparison accounts for how hard these forecasts are. On forecasts whose next type is absent, \efm's CRPS is 6--28\% lower than that of mean/mode on every dataset. On Retweet, StackOverflow, Amazon and EventSS, this is close to its advantage on the other forecasts. The advantage narrows on Taxi, from 24\% to 6\%, and on Taobao, from 34\% to 22\%.

\begin{table}[ht]
\centering
\caption{Forecasts with at least 32 observed events, split by whether the true next type occurs in the history (seen) or not (unseen). \emph{Unseen share}: the share of these forecasts whose next type is absent. The last two columns give \efm's mean CRPS relative to that of mean/mode on the same forecasts, $100\,(\mathrm{CRPS}_{\text{\efm}}/\mathrm{CRPS}_{\text{mean/mode}}-1)$, so negative values favour \efm. Mean/mode is a point forecast, so its CRPS equals its absolute error. EventSS CRPS is divided by each sequence's mean inter-event time. Every value in the unseen column has a sequence-bootstrap 95\% interval that excludes zero.}
\label{tab:unseen_next}
\small
\setlength{\tabcolsep}{0pt}
\begin{tabular*}{0.75\textwidth}{@{\extracolsep{\fill}}l c cc@{}}
\toprule
& & \multicolumn{2}{c}{\textbf{\efm CRPS vs.\ mean/mode}} \\
\cmidrule(l){3-4}
\textbf{Dataset} & \textbf{Unseen share} & Seen & Unseen \\
\midrule
Retweet & 0.3\% & $-12.4\%$ & $-10.5\%$ \\
Taxi & 5.5\% & $-24.3\%$ & $-6.2\%$ \\
Taobao & 5.7\% & $-33.9\%$ & $-22.2\%$ \\
StackOverflow & 5.0\% & $-28.9\%$ & $-27.4\%$ \\
Amazon & 5.9\% & $-25.8\%$ & $-25.5\%$ \\
EventSS & 0.7\% & $-28.1\%$ & $-28.1\%$ \\
\bottomrule
\end{tabular*}
\end{table}

\subsection{Forecasts After a Type's First Occurrences}
\label{app:exp9_delayed_type}

\begin{figure}[ht]
\centering
\includegraphics[width=\linewidth]{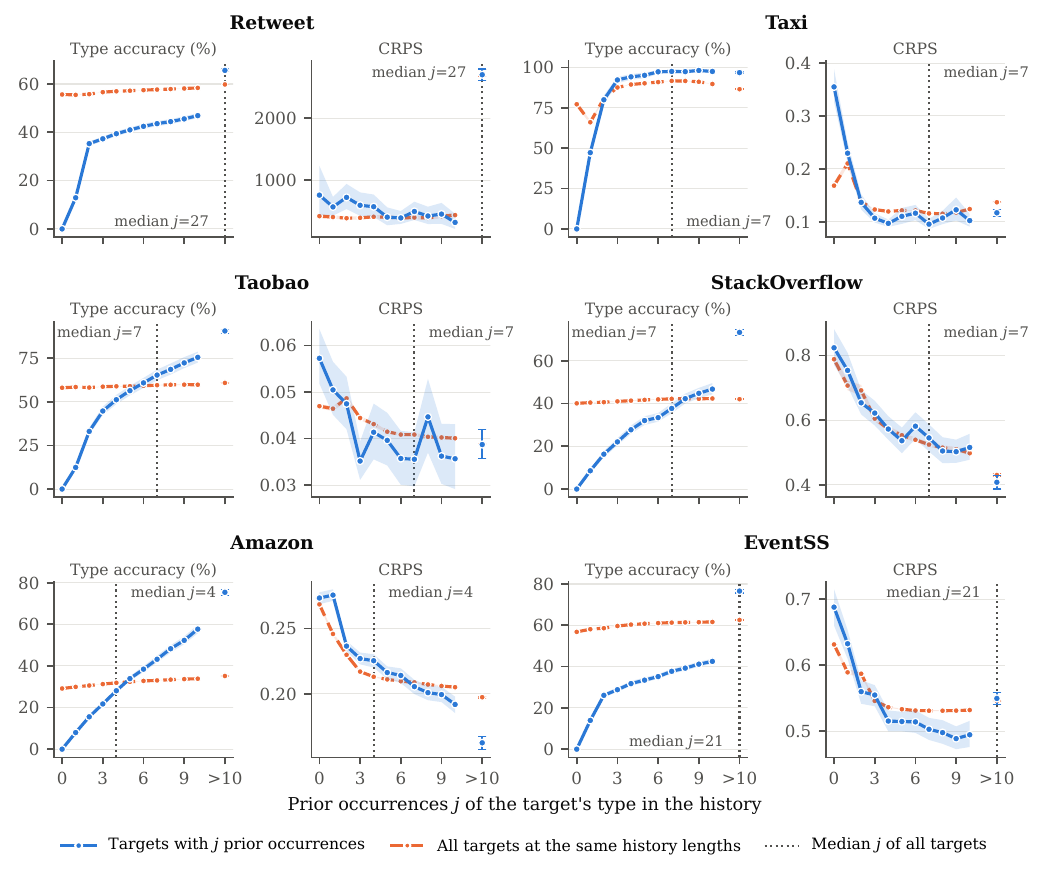}
\caption{Type accuracy and CRPS of \efm by the number of prior occurrences $j$ of the target's type (blue), and for all targets at the same history lengths (orange). The last point pools all $j>10$. Bands and bars are 95\% sequence-bootstrap intervals. CRPS is in the units of Table~\ref{tab:main_results}, with EventSS CRPS divided by each sequence's mean inter-event time.}
\label{fig:unseen_by_j}
\end{figure}

We now follow how \efm's forecasts change as a type is observed. For every forecast, $j$ is the number of times the target's type has occurred in the history, so $j=0$ is a type that has not yet occurred. Figure~\ref{fig:unseen_by_j} groups the forecasts by $j$ and compares each group with a reference. For every target, the reference is the average over all forecasts of the same dataset at the same history length, and it is averaged over the targets of the group. This gives the expected performance at exactly the group's history lengths, whatever the type of the target. The dotted line marks the median $j$ over all forecasts, which is the number of times the type of a typical target has already occurred.

\paragraph{Timing.}
At a type's first occurrence, \efm's CRPS is above the reference, by 2--22\% on Amazon, StackOverflow, EventSS and Taobao, and by a factor of 1.8 on Retweet and 2.1 on Taxi. After two observations of the type, it is at most 3\% above the reference on every dataset except Retweet, which reaches the reference after five. After a few observations, far fewer than the median $j$, the timing of a new type is forecast as well as that of a typical target.

\paragraph{Type accuracy.}
A single observation is enough for \efm to start predicting a new type. After one observation, its accuracy for the type rises from zero to 8--47\%, and it keeps rising with every further observation. On Taxi, two observations bring it to the reference (80\% vs.\ 81\%), and it exceeds the reference after three. On Amazon, Taobao and StackOverflow, it reaches the reference after 5, 6 and 8 observations. On Retweet and EventSS, it rises steadily but stays below the reference up to $j=10$. On these two datasets, the type of a typical target has already occurred 27 and 21 times (median $j$), which sets a high reference. The curves keep rising above the reference because only types that are frequent in their sequence reach high $j$.

\paragraph{Summary.}
Once a moderate history is available, a next type that is absent from the history is uncommon. \efm gives such a type zero probability, since its identity cannot be inferred from the history, but it still forecasts the time of the next event better than mean/mode. Once the type has been observed, \efm starts predicting it after a single observation, its type accuracy improves with every further observation, and its timing is forecast as well as that of a typical target within a few observations.

\section{What \efm Transfers from EventSS}
\label{app:what_transfers}

\efm is trained only on EventSS and then applied, frozen, to real event sequences. This appendix asks which properties of EventSS this transfer depends on. To answer this, we ask which changes to the training prior change \efm's performance on the real benchmarks and synthetic scenarios of Table~\ref{tab:main_results}. Each section retrains \efm on a modified prior to answer one question. Section~\ref{app:shuffle_controls} asks whether \efm learns conditional structure from EventSS (which type and delay follow a given history) or only its marginal statistics (how often each type occurs and how long gaps are). Section~\ref{app:mechanism_breadth} asks whether EventSS's gains over the intensity-kernel prior come from its generation mechanism or from the breadth of the families it samples. Section~\ref{app:leave_one_out} asks whether any single specific EventSS component is critical. Section~\ref{app:target_properties} relates the gains to properties of the real target sequences.

\paragraph{Common protocol.}
Only the training prior changes between models. We train \efm on each prior from initialization, with the architecture, objective and training configuration of Appendix~\ref{app:training_details}, and evaluate it with the protocol of Table~\ref{tab:main_results}. Differences to \efm are paired over identical test sequences, and every gain or loss reported below has a paired sequence-bootstrap 95\% interval that excludes zero.

\subsection{Conditional Structure versus Marginal Statistics}
\label{app:shuffle_controls}

We remove conditional structure from EventSS while keeping its marginal statistics. Within each generated sequence, the \emph{type shuffle} randomly reassigns the event types to the events and keeps all timestamps. Type counts and inter-event gaps are unchanged, but which type follows which history is lost. Shuffling \emph{types and gaps} also permutes the gaps, leaving only the sequence's type counts and gap distribution. These are reassignments, not the relabelings to which \efm is invariant. We retrain \efm on each shuffled EventSS stream (Table~\ref{tab:shuffle_train}) and, separately, apply the type shuffle to the real test sequences for the frozen \efm (Table~\ref{tab:shuffle_test}).

\begin{table}[ht]
\centering
\caption{\efm retrained on EventSS with conditional structure removed. \emph{Types shuffled} keeps each sequence's type counts and timestamps; \emph{types and gaps shuffled} keeps only its type counts and gap distribution. Synthetic accuracy is averaged within each group, and synthetic CRPS is normalized by scenario mean inter-arrival time. The \efm row is the published model, re-evaluated together with the other rows; it differs from Table~\ref{tab:main_results} by at most 0.001. Mean/mode is a point forecast, so its CRPS equals its absolute error.}
\label{tab:shuffle_train}
\small
\setlength{\tabcolsep}{0pt}
\begin{tabular*}{\textwidth}{@{\extracolsep{\fill}}l ccccc ccc@{}}
\toprule
& \multicolumn{5}{c}{\textbf{Real}} & \multicolumn{3}{c}{\textbf{Synthetic}} \\
\cmidrule(lr){2-6} \cmidrule(l){7-9}
\textbf{Training prior} & Retweet & Taxi & Taobao & StackOv. & Amazon & Det. & Stoch. & Mixed \\
\midrule
\multicolumn{9}{c}{\emph{Type accuracy $\uparrow$}} \\
\midrule
\efm{} (EventSS) & 0.592 & 0.855 & 0.596 & 0.414 & 0.319 & 0.801 & 0.515 & 0.687 \\
Types shuffled & 0.587 & 0.234 & 0.514 & 0.427 & 0.331 & 0.321 & 0.381 & 0.308 \\
Types and gaps shuffled & 0.589 & 0.318 & 0.515 & 0.426 & 0.331 & 0.286 & 0.384 & 0.272 \\
Mean/mode & 0.589 & 0.191 & 0.515 & 0.430 & 0.338 & 0.277 & 0.384 & 0.364 \\
\midrule
\multicolumn{9}{c}{\emph{CRPS $\downarrow$}} \\
\midrule
\efm{} (EventSS) & 2.22k & 0.137 & 0.042 & 0.556 & 0.225 & 0.145 & 0.701 & 0.525 \\
Types shuffled & 2.30k & 0.133 & 0.041 & 0.541 & 0.219 & 0.258 & 0.694 & 0.642 \\
Types and gaps shuffled & 2.50k & 0.132 & 0.041 & 0.538 & 0.222 & 0.257 & 0.694 & 0.649 \\
Mean/mode & 2.54k & 0.174 & 0.061 & 0.757 & 0.282 & 0.346 & 0.975 & 0.924 \\
\bottomrule
\end{tabular*}
\end{table}

\begin{table}[ht]
\centering
\caption{Frozen models on the real test sequences: type accuracy on the original $\to$ type-shuffled sequences (type counts and timestamps preserved). Taxi never repeats a type consecutively, so the prefix mode is mostly wrong on its original sequences.}
\label{tab:shuffle_test}
\small
\setlength{\tabcolsep}{0pt}
\begin{tabular*}{\textwidth}{@{\extracolsep{\fill}}l ccccc@{}}
\toprule
\textbf{Model} & Retweet & Taxi & Taobao & StackOv. & Amazon \\
\midrule
\efm{} & 0.592 $\to$ 0.576 & 0.855 $\to$ 0.397 & 0.596 $\to$ 0.501 & 0.414 $\to$ 0.404 & 0.319 $\to$ 0.306 \\
Mean/mode & 0.589 $\to$ 0.588 & 0.191 $\to$ 0.374 & 0.515 $\to$ 0.514 & 0.430 $\to$ 0.428 & 0.338 $\to$ 0.339 \\
\bottomrule
\end{tabular*}
\end{table}

\paragraph{Event types.}
Training on type-shuffled EventSS reduces accuracy to near the mean/mode level on Taxi (0.855 to 0.234, mean/mode 0.191), Taobao (0.596 to 0.514, mean/mode 0.515) and all three synthetic groups, removing over 90\% of \efm's advantage over mean/mode there. On Retweet, StackOverflow and Amazon, where \efm is within two points of mean/mode, accuracy changes by at most 1.3 points. Shuffling the real test sequences has the same effect on the frozen \efm. Its accuracy drops by 46 points on Taxi and 9.5 on Taobao, but by 1.0--1.6 points elsewhere, while mean/mode changes by at most 0.002 except on Taxi. For event types, \efm transfers conditional structure from EventSS and uses the conditional structure of the observed real history.

\paragraph{Timing.}
With types and gaps shuffled, CRPS is clearly worse on the deterministic (0.257 vs.\ 0.145) and mixed (0.649 vs.\ 0.525) groups and on Retweet, by $12.5\%$. Shuffling types alone raises it by $3.4\%$, and removing decaying root sources has a similar effect (Section~\ref{app:leave_one_out}). On Taxi, Taobao, StackOverflow and Amazon, this marginal-only prior is as good as \efm or slightly better. On these datasets, timing forecasts rely on the gap distribution of the history, and EventSS's conditional timing structure gives no measurable benefit. Conditional timing matters on the structured scenarios and Retweet.

\subsection{Generation Mechanism versus Prior Breadth}
\label{app:mechanism_breadth}
EventSS differs from the intensity-kernel prior of the w/o EventSS ablation in two ways: its generation mechanism, a queue of pending event opportunities rather than additive kernels, and the breadth of the graph, delay and source families it samples. Broader families generate more diverse sequences. Either difference could explain why EventSS transfers better. We separate them with a $2\times2$ design that crosses mechanism with breadth (Table~\ref{tab:mech_breadth_design}), adding two priors: a broad kernel prior and a narrow EventSS. If breadth explained the gains, the first would match EventSS. If the mechanism did, the second would.

\paragraph{Priors.}
The broad kernel prior keeps additive kernels but adds root and non-root types with heterogeneous rates; constant, periodic, decaying and bump baselines; DAG, random and ring interaction graphs; seven kernel shapes (exponential, gamma, log-normal, Weibull, Lomax, Rayleigh, near-deterministic); self- and cross-inhibition; stable branching; and EventSS's distributions of sequence length and type count. With these additions it covers real data as well as EventSS (Table~\ref{tab:mech_breadth_design}). It is simulated exactly with the cluster representation and thinning. The narrow EventSS keeps both world types and all queue rules, which make up EventSS's mechanism, but is restricted to the delay shapes of the w/o EventSS prior (exponential and Rayleigh), one structural graph family (pipelines), one Markov graph family (sparse transitions) and stationary root sources, without the Poisson-chain motif.

\begin{table}[ht]
\centering
\caption{The four training priors, with coverage of real data in brackets: the median nearest-neighbour rank of Appendix~\ref{app:generator_coverage} (lower is better), from 2,000 sequences per prior over three generation seeds. The w/o EventSS prior's rank (27.0) is that of the corpus its model was trained on; the kernel prior of Table~\ref{tab:eventss_vs_prior} (19.0) differs in sequence length and type count, chosen there for best coverage.}
\label{tab:mech_breadth_design}
\small
\begin{tabular}{@{}lll@{}}
\toprule
& \textbf{Narrow families} & \textbf{Broad families} \\
\midrule
\textbf{Kernel mechanism} & w/o EventSS prior (27.0) & Broad kernel prior (13.8) \\
\textbf{Queue mechanism} & Narrow EventSS (16.0) & EventSS, i.e.\ \efm (13.6) \\
\bottomrule
\end{tabular}
\end{table}

\begin{table}[ht]
\centering
\caption{\efm trained on each prior of Table~\ref{tab:mech_breadth_design}. Synthetic accuracy is averaged within each group, and synthetic CRPS is normalized by scenario mean inter-arrival time.}
\label{tab:mech_breadth}
\small
\setlength{\tabcolsep}{0pt}
\begin{tabular*}{\textwidth}{@{\extracolsep{\fill}}l ccccc ccc@{}}
\toprule
& \multicolumn{5}{c}{\textbf{Real}} & \multicolumn{3}{c}{\textbf{Synthetic}} \\
\cmidrule(lr){2-6} \cmidrule(l){7-9}
\textbf{Training prior} & Retweet & Taxi & Taobao & StackOv. & Amazon & Det. & Stoch. & Mixed \\
\midrule
\multicolumn{9}{c}{\emph{Type accuracy $\uparrow$}} \\
\midrule
Kernel, narrow (w/o EventSS) & 0.594 & 0.182 & 0.599 & 0.421 & 0.329 & 0.286 & 0.510 & 0.283 \\
Kernel, broad & 0.590 & 0.742 & 0.607 & 0.419 & 0.328 & 0.607 & 0.525 & 0.525 \\
Queue, narrow & 0.583 & 0.869 & 0.581 & 0.395 & 0.290 & 0.747 & 0.511 & 0.701 \\
Queue, broad (\efm) & 0.592 & 0.855 & 0.596 & 0.414 & 0.319 & 0.801 & 0.515 & 0.687 \\
\midrule
\multicolumn{9}{c}{\emph{CRPS $\downarrow$}} \\
\midrule
Kernel, narrow (w/o EventSS) & 2.29k & 0.127 & 0.041 & 0.516 & 0.248 & 0.361 & 0.679 & 0.672 \\
Kernel, broad & 2.13k & 0.133 & 0.041 & 0.536 & 0.240 & 0.274 & 0.687 & 0.607 \\
Queue, narrow & 2.48k & 0.138 & 0.044 & 0.559 & 0.251 & 0.240 & 0.713 & 0.517 \\
Queue, broad (\efm) & 2.22k & 0.137 & 0.042 & 0.556 & 0.225 & 0.145 & 0.701 & 0.525 \\
\bottomrule
\end{tabular*}
\end{table}

\paragraph{Results.}
The prior matters most on Taxi and the deterministic and mixed groups (Table~\ref{tab:main_results}). For these settings we measure each prior by the fraction of the gap between the w/o EventSS prior and EventSS that it closes.

\emph{Coverage explains part of the gain.} The broad kernel prior covers real data as well as EventSS (rank 13.8 vs.\ 13.6), and closes 83\% of the Taxi accuracy gap, 62\% and 60\% of the deterministic and mixed gaps, and 40\% and 44\% of their CRPS gaps. Three further broadened kernel priors (types 1--30; original graph and kernel shapes; only lengths and type counts broadened) reach at most 0.732 Taxi and 0.631 deterministic accuracy.

\emph{The mechanism explains the rest.} The narrow EventSS covers real data worse than the broad kernel prior (rank 16.0 vs.\ 13.8), yet it is as accurate as EventSS on Taxi (0.869 vs.\ 0.855) and the mixed group (0.701 vs.\ 0.687) and closes 90\% of the deterministic accuracy gap (0.747 vs.\ 0.801). At either breadth, the queue mechanism raises accuracy in all three settings and lowers deterministic and mixed CRPS.

\emph{Broader families add a smaller gain on the other datasets.} The narrow EventSS and EventSS share the mechanism and differ only in breadth. EventSS is 0.9--2.9 points more accurate on Retweet, Taobao, StackOverflow and Amazon, and has lower deterministic (0.145 vs.\ 0.240) and Retweet (2.22k vs.\ 2.48k) CRPS. Broader families do not improve Taxi or mixed accuracy. On these four real datasets, the mechanism itself matters little, as both kernel priors are within $-0.2$ to $+1.1$ points of EventSS's accuracy.

\subsection{Removing Individual EventSS Components}
\label{app:leave_one_out}

Table~\ref{tab:eventss_component_ablations} ablates EventSS in coarse groups: it removes a whole world type, both heavy-tailed delay families, or both nonstationary root sources at once. Here we refine that study to test whether any single specific component is critical. We retrain \efm on 16 variants of EventSS, each without one component and with the remaining mixture weights renormalized (Table~\ref{tab:leave_one_out}):
\begin{itemize}
  \item \textbf{World types}: Markov or structural worlds, as in Table~\ref{tab:eventss_component_ablations}, for reference.
  \item \textbf{Graph families} of structural worlds: merging (fan-in, diamond, layered, grown DAG) or branching (fan-out, diamond, layered, cascade tree, grown DAG). Other graphs and motifs can still produce some merging or branching.
  \item \textbf{Event rules}: one-to-many creation, many-to-one gating, rescheduling, cancellation or recurrence.
  \item \textbf{Delay families}: log-normal or inverse-Gaussian, the two heavy-tailed families that Table~\ref{tab:eventss_component_ablations} removes together.
  \item \textbf{Root sources}: periodic or decaying, the two nonstationary sources that Table~\ref{tab:eventss_component_ablations} removes together.
  \item \textbf{State mechanisms}: multi-event state memory (the one-event history of Table~\ref{tab:eventss_component_ablations}), state-dependent structural response, or state-dependent delay means.
\end{itemize}

\begin{table}[ht]
\centering
\caption{Change from \efm when one component is removed from EventSS. Accuracy is in points; CRPS changes are in percent, where positive is worse. Synthetic accuracy is averaged within each group. \textbf{Bold}: changes of at least 1.0 accuracy point or at least 5\% CRPS. The world-type and one-event-memory rows are the evaluations of Table~\ref{tab:eventss_component_ablations}. Ret.: Retweet; Tao.: Taobao; SO: StackOverflow; Ama.: Amazon.}
\label{tab:leave_one_out}
\scriptsize
\setlength{\tabcolsep}{0pt}
\begin{tabular*}{\textwidth}{@{\extracolsep{\fill}}l ccccc ccc ccccc@{}}
\toprule
& \multicolumn{8}{c}{\textbf{$\Delta$ type accuracy (points)}} & \multicolumn{5}{c}{\textbf{$\Delta$ CRPS (\%)}} \\
\cmidrule(lr){2-9} \cmidrule(l){10-14}
\textbf{Removed from EventSS} & Ret. & Taxi & Tao. & SO & Ama. & Det. & Sto. & Mix. & Ret. & Taxi & Tao. & SO & Ama. \\
\midrule
\multicolumn{14}{@{}l}{\emph{World types}} \\
\quad No Markov worlds & $+0.1$ & \boldmath{$-9.6$} & \boldmath{$-4.1$} & $+0.7$ & $+0.4$ & \boldmath{$-3.8$} & \boldmath{$-1.3$} & \boldmath{$-5.5$} & $+0.3$ & \boldmath{$+30.8$} & \boldmath{$+7.5$} & \boldmath{$+17.8$} & \boldmath{$+30.3$} \\
\quad No structural worlds & $-0.9$ & \boldmath{$-1.0$} & \boldmath{$-1.1$} & \boldmath{$-3.3$} & \boldmath{$-2.9$} & \boldmath{$-7.1$} & $-0.4$ & \boldmath{$-3.7$} & \boldmath{$+11.5$} & \boldmath{$-6.9$} & $-0.1$ & $-3.8$ & $-4.5$ \\
\multicolumn{14}{@{}l}{\emph{Graph families}} \\
\quad No merging families & $+0.2$ & $-0.6$ & $-0.1$ & $0.0$ & $+0.1$ & \boldmath{$-1.8$} & $-0.5$ & $-0.8$ & $-0.1$ & $-0.5$ & $0.0$ & $-0.1$ & $-0.4$ \\
\quad No branching families & $+0.1$ & $+0.6$ & $+0.1$ & $-0.1$ & $-0.2$ & \boldmath{$+2.0$} & $+0.5$ & $+0.4$ & $0.0$ & $-0.4$ & $-1.2$ & $-0.6$ & $-1.5$ \\
\multicolumn{14}{@{}l}{\emph{Event rules}} \\
\quad No one-to-many creation & $0.0$ & $-0.1$ & $0.0$ & $-0.1$ & $+0.1$ & \boldmath{$+1.3$} & $+0.2$ & $+0.6$ & $0.0$ & $-0.6$ & $-0.6$ & $+0.1$ & $-0.3$ \\
\quad No many-to-one gating & $-0.1$ & $0.0$ & $-0.2$ & $+0.1$ & $+0.2$ & $-0.2$ & $-0.2$ & $+0.2$ & $+0.1$ & $-0.7$ & $-0.8$ & $-0.7$ & $-0.3$ \\
\quad No rescheduling & $0.0$ & $+0.6$ & $-0.1$ & $+0.1$ & $+0.1$ & $-0.1$ & $-0.1$ & $-0.5$ & $0.0$ & $-0.6$ & $-0.3$ & $-0.2$ & $+0.3$ \\
\quad No cancellation & $-0.1$ & $0.0$ & $+0.2$ & $0.0$ & $-0.2$ & $-0.7$ & $+0.1$ & $+0.3$ & $-0.1$ & $-0.1$ & $0.0$ & $+0.1$ & $+0.3$ \\
\quad No recurrence & $+0.1$ & $-0.1$ & $+0.1$ & $0.0$ & $+0.4$ & \boldmath{$-1.4$} & $+0.2$ & \boldmath{$-1.4$} & $+0.3$ & $-0.3$ & $+0.1$ & $0.0$ & $+0.2$ \\
\multicolumn{14}{@{}l}{\emph{Delay families}} \\
\quad No log-normal delays & $-0.1$ & $0.0$ & $0.0$ & $0.0$ & $+0.1$ & $+0.7$ & $0.0$ & $-0.5$ & $+0.1$ & $+0.4$ & $+0.4$ & $-0.4$ & $-0.5$ \\
\quad No inverse-Gaussian delays & $0.0$ & $+0.8$ & $+0.1$ & $0.0$ & $0.0$ & $+0.2$ & $-0.1$ & $-0.1$ & $-0.2$ & $-0.4$ & $-0.3$ & $-0.3$ & $-0.5$ \\
\multicolumn{14}{@{}l}{\emph{Root sources}} \\
\quad No periodic sources & $-0.1$ & $+0.1$ & $-0.4$ & $-0.3$ & $-0.1$ & \boldmath{$-1.5$} & $-0.1$ & $-0.2$ & $+0.6$ & $+0.2$ & $+1.2$ & $+0.5$ & $-0.8$ \\
\quad No decaying sources & $-0.5$ & $+0.8$ & $0.0$ & $-0.2$ & $+0.1$ & \boldmath{$+1.4$} & $+0.3$ & $+0.2$ & \boldmath{$+10.6$} & $-1.6$ & $-1.6$ & $-1.1$ & $-0.8$ \\
\multicolumn{14}{@{}l}{\emph{State mechanisms}} \\
\quad One-event memory & $0.0$ & $+0.7$ & $-0.2$ & $-0.2$ & $+0.1$ & \boldmath{$-3.5$} & $-0.1$ & \boldmath{$-1.1$} & $+0.8$ & $-0.4$ & $-0.5$ & $-0.1$ & $-0.2$ \\
\quad No state-dependent response & $0.0$ & $+0.3$ & $+0.2$ & $-0.2$ & $+0.1$ & \boldmath{$+1.5$} & $+0.3$ & $+0.3$ & $+0.7$ & $-1.5$ & $-0.8$ & $-0.9$ & $-1.5$ \\
\quad No delay-mean modulation & $-0.1$ & $+0.6$ & $-0.1$ & $0.0$ & $-0.2$ & $+0.1$ & $+0.1$ & $+0.1$ & $+0.3$ & $-0.7$ & $-0.4$ & $-0.3$ & $-1.3$ \\
\bottomrule
\end{tabular*}
\end{table}

\paragraph{Results.}
No single graph family, event rule, delay family, root source or state mechanism is critical for the real benchmarks. Across the 14 single-component removals, real-data accuracy changes by at most 0.8 points and CRPS by at most 1.7\%. The one exception is Retweet CRPS, which rises by 10.6\% without decaying root sources. The higher Retweet CRPS of the stationary-roots variant in Table~\ref{tab:eventss_component_ablations} comes from removing decaying sources, not periodic ones ($+0.6\%$). Retweet is the one benchmark whose activity clearly slows down within a sequence (Section~\ref{app:target_properties}), and shuffling its gaps has a similar effect (Section~\ref{app:shuffle_controls}). The same benchmarks respond strongly to removing a world type. Without Markov worlds, Taxi accuracy falls by 9.6 points and Taobao accuracy by 4.1. Without structural worlds, accuracy falls by 0.9--3.3 points on all five datasets. On the synthetic groups, single removals change accuracy by at most 2.0 points, except one-event memory on the deterministic group ($-3.5$). Individually, the components are largely redundant, so the results do not depend on the manual choice of any one of them. Removing many at once, as in the narrow EventSS of Section~\ref{app:mechanism_breadth}, does cost accuracy on four real datasets.

\subsection{Structural Properties Associated with EventSS's Improvements}
\label{app:target_properties}

The w/o EventSS ablation of Table~\ref{tab:main_results} preserves or improves some real-data results and sharply lowers others, so the contribution of EventSS depends on the dataset. Here we identify which structural properties of the target process are associated with EventSS's improvements. We take the structural properties that the feature space of Appendix~\ref{app:generator_coverage} already measures, and pair each with the EventSS component that generates it (Table~\ref{tab:target_properties}). For each property, we ask which datasets show it and whether \efm improves on these datasets. We compare \efm with the w/o EventSS model, with \efm trained without the matching component (Section~\ref{app:leave_one_out}), and with mean/mode.

\paragraph{Design.}
We measure each property by one feature of Table~\ref{tab:features}. Predictable type transitions are measured by the excess lag-1 type information, type--timing coupling by the excess preceding-type timing effect, slowing activity by the gap--index rank correlation, periodic activity by the periodogram peak, and heavy-tailed gaps by the upper-decile gap ratio. Same-type repetition uses the self-transition rate minus its expectation under a random order of the sequence's types, like the other excess features. A dataset shows a property when its median value of the feature is more than half an interquartile range above the median of all real sequences, in the standardization of Appendix~\ref{app:features}. Each comparison is reported as a dataset-level difference and as a within-dataset association, the partial Spearman correlation across the test sequences of a dataset between the feature and the per-sequence gain of \efm, adjusted for sequence length and number of types. We report every property and every dataset, with sequence-bootstrap 95\% intervals.

\begin{table}[ht]
\centering
\caption{Structural properties of the target process, the EventSS component that generates each, and \efm's improvements on the datasets that show the property. \emph{Shown by}: datasets whose median value of the feature exceeds 0.5 in the standardization of Appendix~\ref{app:features} (value in brackets). Differences are \efm minus the other model, with accuracy in points and CRPS in percent of the other model, so positive accuracy and negative CRPS differences favour \efm. (a)~The w/o EventSS model. (b)~\efm trained without the matching component (Section~\ref{app:leave_one_out}). (c)~Mean/mode.}
\label{tab:target_properties}
\small
\setlength{\tabcolsep}{4pt}
\resizebox{\linewidth}{!}{%
\begin{tabular}{@{}lll rr rr rr@{}}
\toprule
& & & \multicolumn{2}{c}{\textbf{(a) w/o EventSS}} & \multicolumn{2}{c}{\textbf{(b) w/o component}} & \multicolumn{2}{c}{\textbf{(c) Mean/mode}} \\
\cmidrule(lr){4-5} \cmidrule(lr){6-7} \cmidrule(l){8-9}
\textbf{Property} & \textbf{EventSS component} & \textbf{Shown by} & Acc. & CRPS & Acc. & CRPS & Acc. & CRPS \\
\midrule
Predictable type transitions & Markov worlds & Taxi (1.29) & $+67.3$ & $+7.5\%$ & $+9.6$ & $-23.5\%$ & $+66.4$ & $-21.3\%$ \\
Same-type repetition & Recurrence & Taobao (1.90) & $-0.3$ & $+3.1\%$ & $-0.1$ & $-0.1\%$ & $+8.1$ & $-30.8\%$ \\
Type--timing coupling & State-dependent delay means & Taxi (0.65) & $+67.3$ & $+7.5\%$ & $-0.6$ & $+0.7\%$ & $+66.4$ & $-21.3\%$ \\
Slowing activity & Decaying root sources & Retweet (0.96) & $-0.3$ & $-3.2\%$ & $+0.5$ & $-9.5\%$ & $+0.2$ & $-12.6\%$ \\
Periodic activity & Periodic root sources & Amazon (1.75) & $-0.9$ & $-9.5\%$ & $+0.1$ & $+0.8\%$ & $-1.9$ & $-20.4\%$ \\
Heavy-tailed gaps & Log-normal delays & Retweet (0.96) & $-0.3$ & $-3.2\%$ & $+0.1$ & $-0.1\%$ & $+0.2$ & $-12.6\%$ \\
 &  & Taobao (0.91) & $-0.3$ & $+3.1\%$ & $0.0$ & $-0.4\%$ & $+8.1$ & $-30.8\%$ \\
 & Inverse-Gaussian delays & Retweet (0.96) &  &  & $0.0$ & $+0.2\%$ &  &  \\
 &  & Taobao (0.91) &  &  & $-0.1$ & $+0.3\%$ &  &  \\
\bottomrule
\end{tabular}%
}
\end{table}

\paragraph{Properties associated with the improvements.}
Two properties are associated with EventSS's improvements over the w/o EventSS model. The first is predictable type transitions. This property is strongest on Taxi, where \efm is 67 points more accurate than the w/o EventSS model and 9.6 points more accurate than \efm trained without Markov worlds, the component that produces such transitions. Within every dataset, the accuracy gain over the w/o EventSS model grows with the property (partial Spearman correlation $+0.08$ to $+0.18$). The gain from Markov worlds grows with it on Taxi and Taobao, and is weakly positive on the other three datasets. On Retweet, StackOverflow and Amazon, type order carries little information beyond type frequencies (Section~\ref{app:shuffle_controls}). On these datasets, the two priors are within one point of each other in accuracy, and mean/mode is more accurate than \efm on StackOverflow and Amazon.

The second property is slowing activity. This property is strongest on Retweet, where \efm's CRPS is 3.2\% lower than that of the w/o EventSS model and 9.5\% lower than that of \efm trained without decaying root sources. Within every dataset, the CRPS gain over the w/o EventSS model grows with slowdown ($+0.12$ to $+0.53$). The gain from decaying root sources grows with it on four of the five datasets.

\paragraph{Properties without a clear association.}
Same-type repetition, type--timing coupling, periodic activity and heavy-tailed gaps also occur in the benchmarks. Same-type repetition is strongest on Taobao, type--timing coupling on Taxi, periodic activity on Amazon, and heavy-tailed gaps on Retweet and Taobao. On these datasets, removing the matching component changes accuracy by at most 0.6 points and CRPS by at most 0.8\%. The associations of these properties with the gain over the w/o EventSS model are weak or differ in sign across datasets. This does not rule out an effect. Each of these properties is clearly present in only one or two benchmarks. Type--timing coupling appears only on Taxi, where predictable transitions dominate the gain. The intensity-kernel prior also represents same-type repetition through additive self-excitation, which leaves little difference between the priors to detect. The gain over the w/o EventSS model is also smaller on more repetitive sequences, on four of the five datasets ($-0.12$ to $-0.31$). \efm still improves on mean/mode on these datasets, most clearly in timing. Its CRPS gain over mean/mode grows with the heaviness of the gap tails within every dataset ($+0.45$ to $+0.67$).

\end{document}

%% file: math_commands.tex
\usepackage{amsmath,amsfonts,bm}

\def\eqref#1{equation~\ref{#1}}
\def\Eqref#1{Equation~\ref{#1}}

\def\1{\bm{1}}

\DeclareMathAlphabet{\mathsfit}{\encodingdefault}{\sfdefault}{m}{sl}
\SetMathAlphabet{\mathsfit}{bold}{\encodingdefault}{\sfdefault}{bx}{n}

